\documentclass{article}

\usepackage[english]{babel}
\usepackage{newunicodechar}
\newunicodechar{ﬃ}{ffi}
\usepackage[letterpaper,top=2cm,bottom=2cm,left=3cm,right=3cm,marginparwidth=1.75cm]{geometry}

\usepackage{amsmath,amsfonts,amssymb,amsthm,mathtools,bm}
\usepackage{aliascnt}
\usepackage{bbm}
\usepackage{dsfont}
\usepackage{isomath}
\DeclareMathSymbol{\Gamma}{\mathalpha}{operators}{"00}
\DeclareMathSymbol{\Delta}{\mathalpha}{operators}{"01}
\DeclareMathSymbol{\Theta}{\mathalpha}{operators}{"02}
\DeclareMathSymbol{\Lambda}{\mathalpha}{operators}{"03}
\DeclareMathSymbol{\Xi}{\mathalpha}{operators}{"04}
\DeclareMathSymbol{\Pi}{\mathalpha}{operators}{"05}
\DeclareMathSymbol{\Sigma}{\mathalpha}{operators}{"06}
\DeclareMathSymbol{\Upsilon}{\mathalpha}{operators}{"07}
\DeclareMathSymbol{\Phi}{\mathalpha}{operators}{"08}
\DeclareMathSymbol{\Psi}{\mathalpha}{operators}{"09}
\DeclareMathSymbol{\Omega}{\mathalpha}{operators}{"0A}
\allowdisplaybreaks

\def\eqref#1{(\ref{#1})}

\def\1{\bm{1}}

\def\eps{{\varepsilon}}

\DeclareMathAlphabet{\mathsfit}{\encodingdefault}{\sfdefault}{m}{sl}
\SetMathAlphabet{\mathsfit}{bold}{\encodingdefault}{\sfdefault}{bx}{n}

\def\gA{{\mathcal{A}}}

\def\gF{{\mathcal{F}}}

\def\gM{{\mathcal{M}}}

\def\gO{{\mathcal{O}}}

\def\gS{{\mathcal{S}}}

\def\sN{{\mathbb{N}}}

\def\sP{{\mathbb{P}}}

\def\sR{{\mathbb{R}}}

\newcommand{\E}{\mathbb{E}}

\DeclareMathOperator*{\argmax}{arg\,max}
\DeclareMathOperator*{\argmin}{arg\,min}

\newcommand{\Reg}{\operatorname{Reg}_T}

\newcommand{\wtO}{\widetilde{\gO}}

\newcommand{\cS}{\mathcal S}
\newcommand{\cA}{\mathcal A}
\newcommand{\cF}{\mathcal F}

\newcommand{\cH}{\mathcal H}
\newcommand{\cP}{\mathcal P}
\newcommand{\cE}{\mathcal E}
\newcommand{\DeltaA}{\Delta(\cA)}

\newcommand{\Et}{\mathbb E_t}
\newcommand{\ind}{\mathbbm 1}

\newcommand{\ip}[2]{\left\langle #1,#2\right\rangle}
\newcommand{\one}{\bm 1}
\newcommand{\al}{\alpha}
\newcommand{\mut}{\widetilde\mu}
\newcommand{\mubar}{\overline\mu}
\newcommand{\mulow}{\underline\mu}
\newcommand{\Rlow}{\mathsf R_{\mathrm{low}}}
\newcommand{\Rbar}{\overline{\mathsf R}_{\mathrm{low}}}
\newcommand{\GamSum}{\mathsf G_T}
\newcommand{\LamT}{\Lambda_T}
\newcommand{\DL}{\mathsf D}

\newcommand{\XiT}{\mathsf X_T}
\newcommand{\UpsilonT}{\mathsf Y_T}
\newcommand{\ThetaT}{\mathsf Z_T}
\newcommand{\Dcomp}{\mathsf D_T}
\newcommand{\AT}{\mathsf A_T}
\newcommand{\BT}{\mathsf B_T}
\newcommand{\qhalf}{q_\eps}
\newcommand{\Rzero}{\mathsf R_0^{\rm unk}}
\newcommand{\Rnu}{\mathsf R_\nu}

\newcommand{\Tbar}{\overline T}

\newcommand{\Lsigma}{L_\sigma}
\newcommand{\Kcen}{\mathsf K}

\usepackage[table]{xcolor}
\usepackage{booktabs,tabularx,longtable,array}
\newcolumntype{C}[1]{>{\centering\arraybackslash}m{#1}}
\newcolumntype{Y}{>{\centering\arraybackslash}X}
\usepackage{graphicx}
\usepackage{multirow}
\usepackage{footnotehyper}
\usepackage{placeins}
\usepackage{enumitem}
\usepackage{algorithm}
\usepackage{algpseudocode}
\usepackage{arydshln}
\usepackage[expansion=false]{microtype}

\usepackage[authoryear,round]{natbib}
\setcitestyle{authoryear,round,citesep={;},aysep={,},yysep={;}}
\usepackage{hyperref}
\usepackage{cleveref}
\hypersetup{
  colorlinks=true,
  urlcolor=blue,
  linkcolor=blue,
  citecolor=blue,
  pdftitle={Best-of-both-worlds Proximal Policy Optimization for Heavy-tailed Markov Decision Processes},
  pdfauthor={Canzhe Zhao, Shinji Ito, Fang Kong, Jinhang Zuo, Vincent Y. F. Tan}
}

\makeatletter
\providecommand{\theHALG@line}{}
\renewcommand{\theHALG@line}{\thealgorithm.\arabic{ALG@line}}
\makeatother

\newtheorem{theorem}{Theorem}[section]
\newaliascnt{lemma}{theorem}
\newtheorem{lemma}[lemma]{Lemma}
\aliascntresetthe{lemma}
\newaliascnt{proposition}{theorem}
\newtheorem{proposition}[proposition]{Proposition}
\aliascntresetthe{proposition}
\newaliascnt{corollary}{theorem}

\aliascntresetthe{corollary}
\newaliascnt{assumption}{theorem}

\aliascntresetthe{assumption}
\newaliascnt{definition}{theorem}
\newtheorem{definition}[definition]{Definition}
\aliascntresetthe{definition}
\newaliascnt{remark}{theorem}
\newtheorem{remark}[remark]{Remark}
\aliascntresetthe{remark}
\newaliascnt{claim}{theorem}

\aliascntresetthe{claim}

\crefname{theorem}{theorem}{theorems}
\Crefname{theorem}{Theorem}{Theorems}
\crefname{lemma}{lemma}{lemmas}
\Crefname{lemma}{Lemma}{Lemmas}
\crefname{proposition}{proposition}{propositions}
\Crefname{proposition}{Proposition}{Propositions}
\crefname{corollary}{corollary}{corollaries}
\Crefname{corollary}{Corollary}{Corollaries}
\crefname{assumption}{assumption}{assumptions}
\Crefname{assumption}{Assumption}{Assumptions}
\crefname{definition}{definition}{definitions}
\Crefname{definition}{Definition}{Definitions}
\crefname{remark}{remark}{remarks}
\Crefname{remark}{Remark}{Remarks}
\crefname{claim}{claim}{claims}
\Crefname{claim}{Claim}{Claims}

\title{Best-of-both-worlds Proximal Policy Optimization for Heavy-tailed Markov Decision Processes}
\author{
  Canzhe Zhao\thanks{National University of Singapore. Email: \href{mailto:canzhezhao@nus.edu.sg}{\nolinkurl{canzhezhao@nus.edu.sg}}.}
  \quad Shinji Ito\thanks{The University of Tokyo and RIKEN AIP. Email: \href{mailto:shinji@mist.i.u-tokyo.ac.jp}{\nolinkurl{shinji@mist.i.u-tokyo.ac.jp}}.}
  \quad Fang Kong\thanks{Southern University of Science and Technology. Email: \href{mailto:kongf@sustech.edu.cn}{\nolinkurl{kongf@sustech.edu.cn}}.}
  \\[0.4em]
  Jinhang Zuo\thanks{Corresponding author. City University of Hong Kong. Email: \href{mailto:jinhang.zuo@cityu.edu.hk}{\nolinkurl{jinhang.zuo@cityu.edu.hk}}.}
  \quad Vincent Y. F. Tan\thanks{National University of Singapore. Email: \href{mailto:vtan@nus.edu.sg}{\nolinkurl{vtan@nus.edu.sg}}.}
}
\date{}

\begin{document}
\addtocontents{toc}{\protect\setcounter{tocdepth}{-1}}
\maketitle

\begin{abstract}
We study finite-horizon tabular Markov decision processes (MDPs) with heavy-tailed loss functions (\textit{i.e.}, every one-step loss is assumed only to have a bounded $\varepsilon$-th raw moment for a known $\varepsilon \in (1,2]$). Previously, a \textit{best-of-both-worlds} (BOBW) guarantee for this problem has only been achieved by \citet{ChenEtAl2026} using an \textit{occupancy measure} (OM)-based algorithm.
In this work, we develop a \textit{policy optimization} (PO)-based approach, which is preferable to OM-based approaches in practice because PO updates the policy locally at each state and does not require solving a global optimization problem.
In particular, we propose \textit{heavy-tailed proximal policy optimization} (HT-PPO), an adaptive Tsallis entropy-regularized variant of \textit{proximal policy optimization} (PPO) \citep{SchulmanEtAl2017} with BOBW guarantees for heavy-tailed MDPs.
Our key ingredient is a centered importance-weighted advantage estimator whose heavy-tail moment bound gains a vanishing policy-concentration factor. Together with carefully designed clipping and bias compensation, this estimator yields regret bounds whose heavy-tail terms, for known transitions, improve upon those of \citet{ChenEtAl2026} by factors of $\mathcal{O}(S^{2-2/\varepsilon}A^{2-3/\varepsilon+1/\varepsilon^2})$ and $\mathcal{O}(S^2A^{2-1/\varepsilon})$ in the adversarial and stochastic regimes, respectively, where $S$ and $A$ denote the sizes of the state and action spaces. For unknown transitions, our method does \textit{not} require the truncated non-negativity assumption imposed by \citet{ChenEtAl2026}; moreover,
our heavy-tail terms are smaller by factors of \(\mathcal{O}(S^{3-2/\varepsilon}A^{3-3/\varepsilon+1/\varepsilon^2})\) and \(\mathcal{O}(HS^3A^{3-1/\varepsilon}\log T)\) in the adversarial and stochastic regimes, respectively, where \(T\) denotes the number of episodes.
\end{abstract}

\section{Introduction}\label{sec:introduction}

Heavy-tailed feedback is common in sequential decision-making problems where rare yet consequential observations cannot be ruled out.  In such
problems, the boundedness and sub-Gaussian assumptions may be restrictive: the
feedback may have infinite variance even though a lower-order moment is
finite.
In this line of research,
\citet{BubeckCesaBianchiLugosi2013} pioneer the study
of stochastic heavy-tailed multi-armed bandits (MABs), where each arm $a$ is associated with an unknown but fixed distribution $\nu_a$ and the i.i.d. losses $Y_{t,a}\sim\nu_a$ satisfy
$\E[|Y_{t,a}|^\eps]\leq\sigma$ for some known $\eps\in(1,2]$ and $\sigma>0$.
This work initiates a broad line of research on stochastic heavy-tailed MABs
\citep{AgrawalJunejaKoolen2021}, heavy-tailed linear bandits
\citep{MedinaYang2016,ShaoEtAl2018}, and reinforcement learning (RL) with heavy-tailed losses \citep{ZhuangSui2021}.

  Heavy-tailed feedback is not the only challenge a learner may face in practice:
the nature of the underlying environment may also be unknown.
   This nature is commonly modeled through two canonical regimes.  In the \textit{adversarial regime}, the loss
distributions may be selected arbitrarily and may vary across rounds.  In the \textit{stochastic regime}, by contrast, the loss distributions are unknown yet fixed,
and the learner receives i.i.d. samples from them in each round.
Although many algorithms achieve (nearly) optimal regret in one of these regimes,
regime-specific algorithms typically require the regime to be known in
advance. If the nature of the regime is unknown, an adversarially robust algorithm may therefore be overly
conservative in a stochastic regime, whereas an algorithm tailored to
stochastic regimes may incur linear regret under adversarial losses.  This
motivates the study of \textit{best-of-both-worlds} (BOBW) algorithms, which, \textit{without} knowing the
regime in advance, simultaneously achieve (nearly) optimal worst-case regret in
adversarial regimes and (nearly) optimal gap-dependent regret in stochastic regimes.

Beginning with the seminal work on MABs \citep{BubeckSlivkins2012},
BOBW learning has been studied
for combinatorial semi-bandits \citep{ZimmertLuoWei2019}, linear bandits
\citep{LeeEtAl2021}, and episodic MDPs with known and unknown transitions
\citep{JinLuo2020,JinHuangLuo2021}.  For MDPs with bounded feedback,
\citet{DannWeiZimmert2023} further show that BOBW guarantees can be achieved
through \textit{policy optimization} (PO) rather than global \textit{occupancy-measure} (OM) updates. Meanwhile, the BOBW property under heavy-tailed feedback has subsequently been studied for MABs and linear bandits
\citep{HuangDaiHuang2022,ZhaoItoLi2025}, but its extension to MDPs remained unexplored until very recently, when
\citet{ChenEtAl2026} developed OM-based algorithms with the first BOBW guarantees for heavy-tailed MDPs.  Their approach,
however, requires solving a global constrained optimization problem over the OM polytope instead of performing local policy updates.
More
importantly, in the known-transition setting with $\eps=2$, which includes
bounded losses as a special case, the leading terms in their regret bounds in the adversarial and stochastic regimes incur additional factors of $SA^{3/4}$ and $S^2A^{3/2}$,
respectively, compared with the best-known BOBW bounds for bounded-loss MDPs
\citep{DannWeiZimmert2023}. In
addition, the unknown-transition guarantee of \citet{ChenEtAl2026} relies on a
truncated non-negativity condition, which is generally difficult to verify in practice even for the special case of heavy-tailed MABs \citep{ChengZhouJi2024}, and \citet{ChenEtAl2026}
explicitly identify removing this assumption as an open problem.
   These limitations, along with the tremendous empirical successes of PO-based algorithms \citep{silver2016mastering,silver2017mastering,schulman2015trust,SchulmanEtAl2017} in various practical scenarios,
    motivate our central question:
can a state-wise PO method provably achieve both heavy-tail robustness
and BOBW adaptation, for known as well as unknown transitions, without
imposing a truncated non-negativity assumption?

\begin{table}[!t]
\caption{
Qualitative comparisons with existing literature for BOBW MDPs.
      }
\label{tab:methods-losses-transitions}
\centering
\footnotesize
\ADLnullwidehline
\arrayrulecolor{black}
\setlength{\tabcolsep}{5pt}
\renewcommand{\arraystretch}{1.7}
\resizebox{\textwidth}{!}{%
\begin{tabular}{|C{0.22\textwidth}|C{0.14\textwidth}|C{0.36\textwidth}|C{0.18\textwidth}|}\hline
\textbf{Algorithm}
& \textbf{Method}
& \textbf{Loss Model}
& \textbf{Transitions} \\\hline
\citet{JinLuo2020}
& OM-based
& Nonnegative Bounded Losses
& Known \\\hline
& & & Known \\\cdashline{4-4}
\multirow{-2}{=}{\centering\citet{JinHuangLuo2021}}
& \multirow{-2}{=}{\centering OM-based}
& \multirow{-2}{=}{\centering Nonnegative Bounded Losses}
& Unknown \\\hline
& & & Known \\\cdashline{4-4}
\multirow{-2}{=}{\centering\citet{DannWeiZimmert2023}}
& \multirow{-2}{=}{\centering PO-based}
& \multirow{-2}{=}{\centering Nonnegative Bounded Losses}
& Unknown \\\hline
& & Heavy-tailed Losses & Known \\\cdashline{3-4}
\multirow{-2}{=}{\centering\citet{ChenEtAl2026}}
& \multirow{-2}{=}{\centering OM-based}
& Heavy-tailed Losses w/ Truncated Non-negativity
& Unknown \\\hline
\rowcolor{lightgray!30}
& & & Known \\\cdashline{4-4}
\rowcolor{lightgray!30}
\multirow{-2}{=}{\centering HT-PPO
\\  (\textbf{Ours})}
& \multirow{-2}{=}{\centering PO-based}
& \multirow{-2}{=}{\centering Heavy-tailed Losses}
& Unknown \\\hline
\end{tabular}}
\end{table}

\paragraph{Challenges of BOBW PO for Heavy-Tailed MDPs}
We answer the above question by proposing \textit{heavy-tailed proximal policy optimization} (HT-PPO), an adaptive Tsallis entropy-regularized \textit{proximal policy optimization} (PPO) method for tabular MDPs with heavy-tailed bandit feedback.
The key challenge in designing a BOBW algorithm for online learning problems with heavy-tailed losses is that heavy-tail robustness and BOBW adaptation pull a learner in opposite directions. In heavy-tailed MDPs, robustification asks the learner to clip or skip rare observations, but achieving a stochastic fast rate in the BOBW adaptation requires every clipping,
exploration, and transition-estimation cost to shrink with the probability mass assigned to suboptimal decisions.  The tension is sharper for PO: the learner does not optimize a single global OM.  Instead, it updates its policy locally at every state and must strategically propagate all local guarantees through the transition dynamics without incurring an occupancy-distribution mismatch.
The main difficulties and corresponding technical ideas are as follows.

\begin{enumerate}[leftmargin=2.2em,label=(\roman*)]
\item
\emph{Advantage function estimation and centered clipping compensation.}
We construct an importance-weighted estimator of the (loss-based) advantage function $\bar Q_t(s,a)\coloneq Q_t^{\pi_t}(s,a)-V_t^{\pi_t}(s)$ \citep{SuttonBarto2018}, rather than estimating the standard uncentered $Q$-value (for example, the $Q$-function estimator used by previous PO-based methods of \citet{LuoWeiLee2021,DannWeiZimmert2023}).
This construction makes the action-dependent factor in its $\eps$-th absolute-moment bound vanish as the probability of that action approaches one.
Thus, advantage estimation controls the cost of heavy-tail robustification even when the variance need not exist.
   Together with our clipping thresholds, this enables
a tail-compensation bonus $d_t(s,a)$ controlled by a comparator-independent proxy that vanishes at every deterministic policy.
It can therefore be absorbed into a local bonus and propagated by the dilated Bellman recursion
of \citet{LuoWeiLee2021,DannWeiZimmert2023}, without requiring the algorithm to know the optimal action $\pi^\star(s)$.

\item
\emph{Signed visitation bias compensation.}
In PO with bounded non-negative losses \citep{LuoWeiLee2021,DannWeiZimmert2023}, visitation inflation and transition estimation produce positive bias. In the heavy-tailed setting, the bias can take either sign, so the previous one-sided treatment no longer applies. To this end, we bound the bias by a statewise upper bound $c_t$ and define a backward compensation function $C_t$ whose recursion
transports twice the future $c_t$. The factor-two construction ensures that the induced auxiliary loss has a nonnegative Bellman residual.  The performance difference identity can then be used to control the entire signed-bias contribution.

\item
\emph{Comparator removal before the heavy-tail power.}
In the bounded-loss case, to obtain the final BOBW guarantee, \citet{DannWeiZimmert2023} establish a second-order
bound of $\widetilde{\gO}(
\sum_{s,a}
(\E[
\sum_{t=1}^T
\mut_t(s)\pi_t(a\mid s)
(1-\pi_t(a\mid s))
])^{\frac{1}{2}}
)$, where $\mut_t(s)$ is an inflated state-occupancy proxy and $\pi_t$ is the policy adopted by the learner in episode $t$.
In the heavy-tailed case,
the corresponding local geometry is fractional
rather than quadratic.
We instead prove,
for every deterministic comparator policy $\pi$, a data-dependent bound of the
form $\widetilde{\gO}(
\sum_s\sum_{a\ne\pi(s)}
\widetilde n_T(s,a)^{1/\eps})$, where $\widetilde n_T(s,a)
\coloneq
\E[
\sum_{t=1}^T\mut_t(s)\pi_t(a\mid s)]$.
In this way, transition uncertainty can be converted into visitation counts before applying the fractional \(1/\eps\) power, and
can still be absorbed by the self-bounding
inequality, which thus
permits a polylogarithmic
stochastic regret guarantee even when transitions are unknown.

\end{enumerate}

\paragraph{Main Results and Broader Implications}
We compare our results with those in the most closely related works in \Cref{tab:methods-losses-transitions,tab:quantitative-comparison}. Moreover, when $\eps=2$, the main terms in our results across both transition settings and both regimes match those of \citet{DannWeiZimmert2023} on all parameters.
Algorithmically, we believe some developments in our work may also be of interest beyond heavy-tailed MDPs.
The centered clipping-compensation mechanism and our new dilated-bonus design avoid the conditional ``loss-shifting'' operation used in the BOBW analysis for PO with a Tsallis regularizer by \citet{DannWeiZimmert2023}.
Moreover, combining the clipping compensation bonus with a $\mut_t$-adaptive learning-rate schedule removes the need for the action-level explicit exploration, which is required even in previous BOBW algorithms for heavy-tailed MABs \citep{ZhaoItoLi2025}.

\begin{table}[!t]
\centering
\footnotesize
\setlength{\tabcolsep}{2pt}
\renewcommand{\arraystretch}{1.18}
\ADLnullwidehline
\arrayrulecolor{black}
\caption{
      Comparisons with the regret bounds of \citet{ChenEtAl2026} regarding the main terms with polynomial dependence on either $T$ or $\Delta$, where $\Delta\in\sR_{+}^{SA}$ is defined in \Cref{pre:def:selfbound}.
      All the additive remainders of order $\gO_{\eps}(\operatorname{poly}(\sigma,H,S,A,\log T))$ with no dependence on $\Delta$, which are dominated by the main terms for sufficiently large $T$ in the adversarial regime and for sufficiently small $\Delta(s,a)$'s in the stochastic regime, are omitted.
The common heavy-tail terms of \citet{ChenEtAl2026} and our work are
$B_{\mathrm{adv}}^{\mathrm{ht}}\coloneq
\sigma^{1/\eps}H^{1+1/\eps}(SA)^{1-1/\eps}T^{1/\eps}$ and
$B_{\mathrm{stoc}}^{\mathrm{ht}}\coloneq
H^{\eps/(\eps-1)}\sigma^{1/(\eps-1)}
\omega_{1/\eps}(\Delta)\log T$, where $\omega_q(\Delta)\coloneq
      \sum_{s\ne s_H, a\ne\pi^\star(s)}
      \Delta(s,a)^{-q/(1-q)}$ for $q\in(0,1)$, with $\Delta_{\min}\coloneq\min_{s\ne s_H,a\ne\pi^\star(s)}\Delta(s,a)>0$.
The additional term of \citet{ChenEtAl2026} is
$G \coloneq
H^6\sigma^{2/\eps}S^2
(\omega_{1/2}(\Delta)+\Delta_{\min}^{-1})\log T$ and the additional terms in our work are
$B_{\mathrm{adv}}^{\mathrm{tr}}\coloneq
      \sigma^{1/\eps}H^2S\sqrt{AT}$,
      $B_{\mathrm{stoc}}^{\mathrm{frac}}\coloneq
      H^{\frac{2\eps+1}{2\eps-1}}
      \sigma^{\frac{2}{2\eps-1}}
      S^{\frac{2}{2\eps-1}}A^{\frac{1}{2\eps-1}}
      \omega_{1/(2\eps)}(\Delta)
      (\log T)^{\frac{2\eps}{2\eps-1}}$, and
      $B_{\mathrm{stoc}}^{\mathrm{tr}}
      \coloneq
      \sigma^{2/\eps}H^4S^2A(\log T)^2/\Delta_{\min}$.
The final column reports the improvements in heavy-tail terms, which are the only main terms for known $P$.
For unknown $P$, these terms dominate the other main terms contributed by learning the unknown $P$ when $1<\eps<2$ in adversarial regimes and when $1<\eps<2$ and the gaps $\Delta(s,a)$ are sufficiently small in stochastic regimes; even when they do not dominate, our main terms still improve upon those of \citet{ChenEtAl2026} by an $\gO_{\eps}(S^{3 / 2} A^{7 / 4}/\sqrt{H})$ factor in adversarial regimes and an $\gO_{\eps}(SA^{2-1 / \varepsilon}/H)$ factor in stochastic regimes.
}
\label{tab:quantitative-comparison}
{\renewcommand{\tabularxcolumn}[1]{m{#1}}%
\begin{tabularx}{\textwidth}{|C{0.09\textwidth}|C{0.08\textwidth}|Y|C{0.25\textwidth}|C{0.20\textwidth}|}\hline
\textbf{Trans.}
& \textbf{Regime}
& \textbf{\citet{ChenEtAl2026}}
& \textbf{Ours}
& \textbf{Improvement in Heavy-tail Term}
\\\hline
\multirow{2}{*}{Known}
& \textbf{Adv.}
&
\(
   \wtO_\eps(
   S^{2-2/\eps}A^{2-3/\eps+1/\eps^2}B_{\mathrm{adv}}^{\mathrm{ht}}
   )\)
& \( \wtO_\eps(B_{\mathrm{adv}}^{\mathrm{ht}})\)
& \( S^{2-2/\eps}A^{2-3/\eps+1/\eps^2}\)
\\\cdashline{2-5}

& \textbf{Stoc.}
& \(
   \mathcal O_\eps(S^2A^{2-1/\eps}B_{\mathrm{stoc}}^{\mathrm{ht}})\)
& \( \mathcal O_\eps(B_{\mathrm{stoc}}^{\mathrm{ht}})\)
& \( S^2A^{2-1/\eps}\)
\\\hline
\multirow{2}{*}{Unknown}
& \textbf{Adv.}
& \(
   \wtO_\eps(
   S^{3-2/\eps}A^{3-3/\eps+1/\eps^2}B_{\mathrm{adv}}^{\mathrm{ht}}
   )\)
& \(
   \wtO_\eps(B_{\mathrm{adv}}^{\mathrm{ht}}+B_{\mathrm{adv}}^{\mathrm{tr}})\)
& \( S^{3-2/\eps}A^{3-3/\eps+1/\eps^2}\)
\\\cdashline{2-5}

& \textbf{Stoc.}
& \(
   \mathcal O_\eps(
   HS^3A^{3-1/\eps}\log T\cdot B_{\mathrm{stoc}}^{\mathrm{ht}}+G
   )\)
& \(
   \mathcal O_\eps(
   B_{\mathrm{stoc}}^{\mathrm{ht}}+B_{\mathrm{stoc}}^{\mathrm{frac}}
   +B_{\mathrm{stoc}}^{\mathrm{tr}})\)
& \( HS^3A^{3-1/\eps}\log T\)
\\\hline
\end{tabularx}}

\end{table}

\section{Preliminaries}\label{sec:preliminaries}

We consider a finite-horizon episodic tabular MDP $\gM=(\gS,\gA,H,P,\{\ell_t\}_{t=1}^T)$ with a finite state space $\cS$, a finite action
space $\cA$, a horizon $H$, a transition kernel $P$, and loss functions $\{\ell_t:\gS\times\gA\to \sR\}_{t=1}^T$.
W.l.o.g., we assume $\gS$ consists of disjoint layers
$\cS=\cS_0\cup\cdots\cup\cS_H$, where $\cS_0=\{s_0\}$ and
$\cS_H=\{s_H\}$ are the initial and terminal layers.
Let $h(s)$ denote the layer containing state $s$.
Transitions are only possible between consecutive layers; that is, $P(\cdot\mid s,a)$ is supported only on $\cS_{h(s)+1}$.
We denote the sizes of the state and action spaces by
$S\coloneq|\cS|$
and $A\coloneq|\cA|$, respectively.
A randomized Markov policy $\pi$ assigns an action distribution
$\pi(\cdot\mid s)\in\Delta(\cA)$ to each state $s$; for a
deterministic policy, let $\pi(s)$ be its chosen action. For any transition
kernel $\widetilde P$ and policy $\pi$, the state and state-action occupancy
measures are $\mu^{\widetilde P,\pi}(s)\coloneq
\sP_{\widetilde P,\pi}(s_{h(s)}=s)$ and
$\mu^{\widetilde P,\pi}(s,a)\coloneq
\mu^{\widetilde P,\pi}(s)\pi(a\mid s)$, respectively; we abbreviate
$\mu^{P,\pi}$ as $\mu^\pi$ when the context is clear.

\paragraph{Learning Protocol}
The learner interacts with the environment for $T$ episodes, knowing
$\cS$, its layer structure, and $\cA$. We consider both known and unknown
transitions.
Let $\cF_{t-1}$ be the $\sigma$-algebra generated by all the observations before episode $t$.
At the beginning of episode $t$, the learner uses $\cF_{t-1}$ to specify
a fixed policy $\pi_t$.
Meanwhile, the environment chooses a conditional joint
distribution for the loss table
$Y_t=\{Y_t(s,a)\}_{s\in\cS,a\in\cA}$, possibly depending on $\gF_{t-1}$, but the coordinates of $Y_t$ may be arbitrarily
dependent.
We write $\Et[\cdot]\coloneq\E[\cdot\mid\cF_{t-1}]$ and
$\ell_t(s,a)\coloneq\Et[Y_t(s,a)]$.
Conditional on $\cF_{t-1}$, the loss table is sampled independently of
the randomness in the learner's actions and the transitions.
Starting from $s_{t,0}=s_0$, at each stage $h=0,\ldots,H-1$, the learner
draws $a_{t,h}\sim\pi_t(\cdot\mid s_{t,h})$, incurs loss
$Y_t(s_{t,h},a_{t,h})$, and observes the next state
$s_{t,h+1}\sim P(\cdot\mid s_{t,h},a_{t,h})$. Upon reaching
$s_{t,H}=s_H$, the learner receives the individual losses
$\{Y_t(s_{t,h},a_{t,h})\}_{h=0}^{H-1}$, and then moves on to episode $t+1$.
Note that the learner observes only the losses at visited state-action pairs; the remaining table entries and the loss distribution are not revealed.

In this work, we impose only the
heavy-tailed condition on the losses \citep{BubeckCesaBianchiLugosi2013}.
\begin{definition}[Heavy-tailed Loss Distributions]
\label{pre:ass:moment}
There exist some fixed $\eps\in(1,2]$ and $\sigma>0$ such that the $\eps$-th (raw) moment of the loss satisfies $\Et[|Y_t(s,a)|^\eps]\le\sigma$ almost surely for every $t,s,a$.
\end{definition}
We write $\Lsigma\coloneq\sigma^{1/\eps}$ for the corresponding loss scale.
In the previous work on BOBW MDPs with heavy-tailed losses by \citet{ChenEtAl2026}, the truncated non-negativity assumption \citep{HuangDaiHuang2022,chen2025uniinf} is imposed in the unknown-transition case: the heavy-tailed loss distribution chosen by the environment satisfies %
{$\E_t[Y_t(s,a)\cdot \ind\{|Y_t(s,a)|\le M\}]\ge 0$} for arbitrary %
{$M>0$}. In this work, we do not need such an assumption. Nevertheless, we assume the learner knows $(\eps,\sigma)$, which is also required by \citet{ChenEtAl2026}. Moreover, \citet{genalti2024varepsilon} have shown that the worst-case lower bound for the setting with known $(\eps,\sigma)$ cannot be attained when either $\eps$ or $\sigma$ is unknown, even in the special case of heavy-tailed MABs.

For a policy $\pi$, let $Q_t^\pi(s,a)$ and $V_t^\pi(s)$ denote its
expected cumulative loss from $(s,a)$ and $s$, respectively, under the
true kernel $P$ and the conditional mean loss function $\ell_t$. With
$V_t^\pi(s_H)\coloneq0$, they satisfy the Bellman equations
\begin{align*}
Q_t^\pi(s,a)
\coloneq\ell_t(s,a)+\E_{s'\sim P(\cdot\mid s,a)}[V_t^\pi(s')]\,,\quad
V_t^\pi(s)
\coloneq\sum_a\pi(a\mid s)Q_t^\pi(s,a) \,.
\end{align*}
The learner's performance is measured by its \textit{regret}
against a fixed deterministic policy $\pi$:
\begin{equation}\label{pre:eq:regret-def}
\Reg(\pi)=\E\!\left[
\sum_{t=1}^T\bigl(V_t^{\pi_t}(s_0)-V_t^\pi(s_0)\bigr)
\right] \,,
\end{equation}
where the expectation is taken over the randomness of the learner, transitions, and losses.
In the \textit{adversarial regime}, the environment may determine the loss distributions arbitrarily. We also consider the \textit{adversarial regime with a self-bounding constraint} \citep{ZimmertSeldin2021,JinHuangLuo2021}.
\begin{definition}[Adversarial Regime with a Self-bounding Constraint]\label{pre:def:selfbound}
    Fix a deterministic policy $\pi^\star$, a gap function
$\Delta\in\sR^{SA}_{\ge 0}$
satisfying
$\Delta(s,\pi^\star(s))=0$ and
$\Delta(s,a)>0$, $\forall s\ne s_H$ and $a\ne\pi^\star(s)$,
and a corruption level $\mathcal C\ge0$.
The environment satisfies a $(\pi^\star,\Delta,\mathcal{C})$ self-bounding condition if
\begin{equation}
\label{pre:eq:selfbound}
\Reg(\pi^\star)\ge\E\!\left[
\sum_{t=1}^T\sum_{s\neq s_H\,,a\neq \pi^\star(s)}\mu^{\pi_t}(s,a)\Delta(s,a)
\right]-\mathcal{C} \,.
\end{equation}
\end{definition}
In the \textit{stochastic regime}, the loss tables are drawn i.i.d.
across episodes from a fixed distribution with mean $\ell$. In this case,
$\pi^\star\in\argmax_{\pi}\Reg(\pi)$ is
the deterministic optimal policy
and
$\Delta(s,a)= Q^{\pi^\star}(s,a)-V^{\pi^\star}(s)$.
The performance difference identity
then gives \eqref{pre:eq:selfbound} with equality and $\mathcal{C}=0$.
More generally, $\mathcal{C}$ allows for the cumulative violation
of this gap identity due to adversarial corruption, which subsumes the \textit{stochastic regime with adversarial corruptions} \citep{lykouris2018stochastic}.
\begingroup
Additionally, we assume the optimal action at each state is unique in \Cref{pre:def:selfbound}, which is also assumed in all existing studies on BOBW MDPs \citep{JinLuo2020, JinHuangLuo2021, DannWeiZimmert2023, ChenEtAl2026}.
\endgroup

\paragraph{Additional Notation}
We use $\gO_{\eps}(\cdot)$ to suppress all constants that may depend on $\eps$ but not on any other parameters.
 $\widetilde{\gO}_{\eps}(\cdot)$ suppresses all constants (possibly depending on $\eps$) and all logarithmic factors. For $f,g:\sN_{+}\to \sR_{+}$, we sometimes write $f\lesssim g$ if $f=\gO(g)$ and $f\lesssim_{\eps} g$ if $f=\gO_{\eps}(g)$.
For arbitrary $s\in\gS$ and $a\in\gA$, we sometimes write $p_{t,s}\coloneq\pi_t(\cdot\mid s)$ and $p_{t,s,a}\coloneq\pi_t(a\mid s)$.

\section{Algorithm}\label{un:sec:algorithm}

Our HT-PPO algorithm is an adaptive variant of PPO \citep{SchulmanEtAl2017}. The proximal policy update of HT-PPO uses the Bregman divergence induced by Tsallis entropy, together with an entropy term that accounts for the changing learning rate. This update is equivalent to using follow-the-regularized-leader (FTRL) with Tsallis entropy regularization (see \Cref{prop:tsallis-ppo-equivalence}).
In addition, the policy updates of HT-PPO leverage a centered advantage estimator and three bonus terms to compensate for clipping and visitation-denominator biases and to propagate local regret through the MDP.

For ease of discussion, this section only presents the HT-PPO algorithm for MDPs with a known transition kernel $P$. The complete pseudocode is given in Algorithm~\ref{un:alg:uob-htpo}.
This setting suffices to exhibit the main technical difficulties in our problem and to explain how we address them.
We defer the extension to unknown $P$ to Appendix~\ref{app:unknwon-P-algo}.

\paragraph{Advantage Function Estimator $\widetilde Q_t$ and Clipping Compensation Bonus $d_t$}\label{un:sec:estimator-setup}
  In heavy-tailed online learning, the constructed loss estimator may have a prohibitively large magnitude, which can make the FTRL update unstable. A typical way to address this is to clip the estimator when it becomes too large. However, this can introduce a prohibitively large bias for the optimal action, which cannot be directly controlled by FTRL and in turn requires the truncated non-negativity assumption \citep{HuangDaiHuang2022,ChenEtAl2026}.
  To eliminate this assumption, following the bonus-shifted FTRL principle of \citet{ZhaoItoLi2025}, we
construct a
 bonus term $d_t(s,a)$
and subtract it from the clipped loss estimate used by FTRL to compensate for the clipping bias.

However, the standard importance-weighted estimator of the uncentered $Q$-value used by \citet{LuoWeiLee2021,DannWeiZimmert2023} would leave the clipping-compensation
cost too large to be propagated through a comparator-independent dilated
bonus $B_t$ (introduced below).
  Specifically,
let $R_{t,h}\coloneq\sum_{j=h}^{H-1}Y_t(s_{t,j},a_{t,j})$
and $\mut_t(s)$ be the inflated occupancy defined below.
The standard estimator is $Q_t^{\mathrm{IW}}(s,a)
\coloneq\frac{\ind\{s_{t,h}=s\}R_{t,h}}{\mut_t(s)}\cdot
\frac{\ind\{a_{t,h}=a\}}{p_{t,s,a}}$.
For $X=Q_t^{\mathrm{IW}}(s,a)$ and $X^M=X\ind\{|X|\le M\}$, the clipping bias can only be bounded as $\left|\Et[X-X^M]\right|
\le M^{1-\eps}\Et[|X|^\eps]
\le
  \frac{H^\eps\sigma}{\mut_t(s)^{\eps-1}M^{\eps-1}}
  \cdot
  p_{t,s,a}^{1-\eps}$.
Even as $p_{t,s,a}\to1$, the factor $p_{t,s,a}^{1-\eps}$ tends to one.
This is problematic for obtaining $\gO(\operatorname{poly}(\log T))$-type regret: when $p_{t,s}\to e_{\pi^\star(s)}$,
we need the clipping bias and thus the clipping-compensation upper bound to decrease with the
probability of choosing suboptimal actions.

We instead construct an importance-weighted estimator of the (loss-based) \textit{advantage function} $\bar Q_t(s,a)\coloneq Q_t^{\pi_t}(s,a)-V_t^{\pi_t}(s)$ \citep{SuttonBarto2018}.
  The key insight behind this improvement is that the clipping bias for an uncentered estimator of $Q_t^{\pi_t}(s,a)$ depends on the magnitude of $Q_t^{\pi_t}(s,a)$, which does not tend to zero even as $p_{t,s}\to e_{a}$ as explained above, while (a) the clipping bias for a centered estimator of $\bar Q_t^{\pi_t}(s,a)$ depends only on the magnitude of $\bar Q_t^{\pi_t}(s,a)$, which approaches zero if $p_{t,s}\to e_{a}$, and (b)
subtracting the state-value baseline does not change the performance difference identity.
As a result, the clipping compensation bonus $d_t(s,a)$ will have an additional policy-concentration factor and can thus be incorporated into a local bonus $b_t$ and propagated by the dilated Bellman recursion $B_t$ of \citet{LuoWeiLee2021,DannWeiZimmert2023}, without requiring the algorithm to know $\pi^\star(s)$.
More precisely,
for $p\in\operatorname{int}(\DeltaA)$, we define a \textit{centered} importance-weighting kernel and its $\eps$-th moment
\begin{equation}
\label{un:eq:centered-kernel}
\Kcen_p(a,b)\coloneq\frac{\ind\{a=b\}}{p_a}-1 \,,
\qquad
\DL_p(a)
\coloneq
\sum_b p_b|\Kcen_p(a,b)|^\eps \,.
\end{equation}
  In contrast to the \textit{uncentered} importance-weighting kernel $\frac{\ind\{a_{t,h}=a\}}{p_{t,s,a}}$, whose $\eps$-th moment is $p_{t,s,a}^{1-\eps}$, the centered kernel, in line with the above insight, satisfies $\DL_{p_{t,s}}(a)=\gO(1-p_{t,s,a})\to 0$ as $p_{t,s,a}\to 1$.
We then construct the advantage function estimator
\begin{align}
\widetilde Q_t(s,a)
\coloneq\frac{\ind\{s_{t,h}=s\}R_{t,h}}{\mut_t(s)}\cdot
\Kcen_{p_{t,s}}(a,a_{t,h}) \,,
\label{un:eq:centered-Q}
\end{align}
where
{$\mut_t(s)\coloneq\mu^{\pi_t}(s)+\gamma_t$ is the inflated true occupancy}
with $\gamma_t\coloneq\min\{1,\Gamma/t\}$
($\Gamma$ is specified in the learning-rate schedule below).
Since $P$ is known, the exact state occupancies can be computed by forward recursion: $\mu^{\pi_t}(s)=\sum_{x\in\cS_{h-1}}\sum_b
\mu^{\pi_t}(x)\pi_t(b\mid x)P(s\mid x,b)$, $\forall s\in\cS_h$, with $\mu^{\pi_t}(s_0)=1$.
The positive $\gamma_t$ keeps the estimator well defined even at
unvisited states and controls the effect of small visitation probabilities.
Via the identity $\sum_b p_b\Kcen_p(a,b)q_b=q_a-\ip pq$ for any
 $q\in\mathbb R^A$, we can show that $\E_t[\widetilde Q_t(s,a)]=\frac{\mu^{\pi_t}(s)}{\mut_t(s)}\bar Q_t(s,a)$.

For $p\in\Delta(\gA)$, let $\rho(p)\coloneq\min\{\|p\|_\infty,1-\|p\|_\infty\}$ and $\bar p_a\coloneq\min\{p_a,\rho(p)\}$.
After constructing $\widetilde Q_t(s,a)$, we truncate the estimator and compensate for the resulting bias.
Define the local
moment scale
$\Sigma_t(s)\coloneq H^\eps\sigma\mut_t(s)^{1-\eps}$ and the threshold
constant $k_\al\coloneq(1-\al)/64$.
{The conditional}
$\eps$-th moment of $\widetilde Q_t(s,a)$ is at most
$\Sigma_t(s)\DL_{p_{t,s}}(a)$.
Therefore, we define the clipped advantage estimator $\widehat Q_t(s,a)$ and the clipping compensation bonus $d_t(s,a)$ by
\begin{align}
\widehat Q_t(s,a)\coloneq\widetilde Q_t(s,a)
\ind\{|\widetilde Q_t(s,a)|\le M_t(s,a)\}\,,\quad
d_t(s,a)\coloneq\Sigma_t(s)\DL_{p_{t,s}}(a)M_t(s,a)^{1-\eps} \,,
\label{un:eq:tail-bonus}
\end{align}
where $M_t(s,a)\coloneq k_\al\beta_t(s)\bar p_{t,s,a}^{\al-1}$ is the clipping threshold and $\beta_t(s)$ is the (inverse) learning rate specified in \eqref{un:eq:clock} below.
In particular,
$d_t(s,a)$ upper bounds the clipping bias $\tau_t(s,a)\coloneq \mathbb{E}_t [\widetilde{Q}_t(s, a)-\widehat{Q}_t(s, a) ]$ and is subtracted from the estimate in the FTRL update \eqref{un:eq:ftrl-update}.

\begin{algorithm}[t]
\caption{Proximal Policy Optimization for Heavy-tailed MDPs with Known Transitions}\label{un:alg:uob-htpo}
\begin{algorithmic}[1]
\Statex \textbf{Input:} $T,H,\cS,\cA,\eps,\sigma ,P$.
\State Set $G_0(s)=1$.
\For{$t=1,\ldots,T$}
  \For{$h=0,\ldots,H-1$}
    \State Compute $\mu^{\pi_t}(s)$, $\mut_t(s),G_t(s)$, set $\beta_t(s)$ via \eqref{un:eq:clock}, and solve \eqref{un:eq:ftrl-update} for $\pi_t(\cdot\mid s)$.
  \EndFor
  \State Compute $c_t$, then compute $C_t$ backward via \eqref{un:eq:C-recursion}.
  \State Compute $h_t,z_t$ via \eqref{un:eq:tsallis}, $\nu_t,b_t$ via \eqref{un:eq:nu-def} and \eqref{un:eq:b-local}, and $B_t$ backward via \eqref{un:eq:B-recursion}.
  \State Compute $\DL_{\pi_t(\cdot\mid s)}(a)$ via \eqref{un:eq:centered-kernel}, $M_t(s,a)$, and $d_t(s,a)$ via \eqref{un:eq:tail-bonus}.
  \State Execute $\pi_t$ in the true MDP and observe $\{Y_t(s_{t,h},a_{t,h})\}_{h=0}^{H-1}$.
  \State Compute $R_{t,h}$, then $\widetilde Q_t$ via \eqref{un:eq:centered-Q} and $\widehat Q_t$ via \eqref{un:eq:tail-bonus}.
  \State Set $g_t$ via \eqref{un:eq:g-def}.
\EndFor
\end{algorithmic}
\end{algorithm}

\paragraph{Signed Visitation-Bias Compensation Bonus $C_t$}\label{un:sec:compensation-setup}
The visitation denominator $\mut_t(s)$ in $\widetilde Q_t(s,\cdot)$ creates a bias $r_t(s,\cdot)\coloneq\bar Q_t(s,\cdot)-\Et[\widetilde Q_t(s,\cdot)]$ even before truncation.
{For known $P$, we have
$\mut_t(s)-\mu^{\pi_t}(s)=\gamma_t$, so
$r_t(s,a)=\gamma_t\bar Q_t(s,a)/\mut_t(s)$.}
Let
{$c_t(s)\coloneq2H\Lsigma\gamma_t/\mut_t(s)$} be the statewise
upper bound on $|r_t(s,a)|$ for every action $a$.
To control the regret contributed by $r_t(s,\cdot)$, we follow \citet{DannWeiZimmert2023} to construct a Bellman equation $C_t(s,\cdot)$ for $c_t(s,\cdot)$ and include $C_t(s,\cdot)$ in the FTRL update \eqref{un:eq:ftrl-update}.
However, for the canonical bounded nonnegative losses considered by \citet{DannWeiZimmert2023}, the corresponding shrinkage bias admits a one-sided treatment using the standard Bellman equation for $c_t(s,\cdot)$, whereas in our case, the advantage function $\bar Q_t(s,a)$ can take either sign, so that argument no longer applies.
To cope with this issue, we propagate this $c_t$ backward through an amplified Bellman recursion:
\begin{equation}\label{un:eq:C-recursion}
C_t(s,a)\coloneq
\E_{\substack{s'\sim P(\cdot\mid s,a),\ a'\sim\pi_t(\cdot\mid s')}}
\left[2c_t(s')+C_t(s',a')\right] \,,
\end{equation}
with $C_t(s_H,a)=0$ %
{and $c_t(s_H)=0$}.
Importantly, the recursion defining the backward compensation function $C_t$ transports \textit{twice} the future values of $c_t$.
The factor-two construction ensures that
the artificial loss $\mathcal L_t^{\mathrm{bias}}(s,a)
\coloneq r_t(s,a)+C_t(s,a)+c_t(s)$ has a nonnegative Bellman residual, which allows the performance difference identity to control its contribution to regret.

\paragraph{Dilated Bonus $B_t$}\label{un:sec:bonus-setup}
For $p\in\DeltaA$, let $\psi_\al(p)\coloneq-\frac1\al\sum_a(p_a^\al-p_a)$ be the $\alpha$-Tsallis entropy regularizer with $\alpha\in (0,1)$. Define
\begin{equation}\label{un:eq:tsallis}
h_\al(p)\coloneq-\psi_\al(p)
=
\frac1\al\sum_a p_a^\al-\frac1\al
\,,\quad
z_\al(p)\coloneq\sum_a\bar p_a^\al\,,
\end{equation}
  which correspond to the penalty and stability terms in the FTRL regret bound, respectively.
We denote
$h_t(s)\coloneq h_\al(p_{t,s})$ and
$z_t(s)\coloneq z_\al(p_{t,s})$, and set
$K_{\mathrm{ht}}\coloneq2^{14}(1-\al)^{1-\eps}$.
To tackle the occupancy mismatch between $\pi_t$ and the optimal policy, following \citet{LuoWeiLee2021,DannWeiZimmert2023}, we construct a local bonus $b_t$; its dilated Bellman recursion defines $B_t$, which is included as a bonus in the FTRL update.
Formally, in our problem, $b_t(s)$ is defined as
\begin{align}
  b_t(s)&\coloneq\ind\{t\ge2\}
\bigl(\beta_t(s)-\beta_{t-1}(s)\bigr)h_t(s)
+K_{\mathrm{ht}}\Sigma_t(s)\beta_t(s)^{1-\eps}z_t(s)+\nu_t(s)
\,,
\label{un:eq:b-local}\\
\nu_t(s)&\coloneq
\frac{16\rho(p_{t,s})^{1-\al}}{(1-\al)\beta_t(s)}
\sum_a\pi_t(a\mid s)C_t(s,a)^2
\label{un:eq:nu-def}
\,,
\end{align}
where (a) the first term in \eqref{un:eq:b-local} accounts for the penalty term of FTRL, (b) the second term comes from the stability term of FTRL, the clipping bias $\tau_t$, and the clipping bonus $d_t$, and (c) the third term accounts for the visitation-bias bonus $C_t$.
We then
construct a dilated Bellman equation for $b_t$:
\begin{equation}\label{un:eq:B-recursion}
B_t(s,a)\coloneq b_t(s)+\left(1+\frac1H\right)
\E_{\substack{s'\sim P(\cdot\mid s,a),\ a'\sim\pi_t(\cdot\mid s')}}[B_t(s',a')] \,,
\end{equation}
with $B_t(s_H,a)=b_t(s_H)=0$.
The dilation factor
$1+1/H$ enables the local regret bounds to be propagated backward and
  controlled in terms of the bonus value under the learner's occupancy $\mu^{\pi_t}$.

\paragraph{Learning-Rate Schedule and Overall FTRL Update}\label{un:sec:clock-setup}

To balance (a) the regret contributed by the penalty term of FTRL and (b) the regret contributed by the stability term of FTRL as well as the clipping cost,
we propose the following $\mut_t(s)$-dependent (inverse) learning rate $\beta_t(s)$:
\begin{equation}
\beta_t(s)\coloneq\beta_0+c_\beta H\Lsigma G_t(s)^{1/\eps} \,,
\label{un:eq:clock}
\end{equation}
where $G_t(s)\coloneq G_{t-1}(s)+\mut_t(s)^{1-\eps}$ and $G_0(s)\coloneq1$.
The initial learning rate is set to $\beta_0\coloneq 2^{12}eK_{\mathrm{saf}}H^3A^{1-\al}\Lsigma/(1-\al)$ to ensure a stable FTRL update, where $\Gamma
\coloneq
\left\lceil
\left(
2^{12}eK_{\mathrm{saf}}
H^2A^{1-\al}/((1-\al)c_\beta)
\right)^\eps
\right\rceil$, $c_\beta\coloneq 2^{12}/(1-\al)$, and $K_{\mathrm{saf}}
\coloneq c_\beta/\al+K_{\mathrm{ht}}c_\beta^{1-\eps}+1$.
Further, we define the loss function $g_t(s,\cdot)$ used in FTRL as
\begin{equation}\label{un:eq:g-def}
g_t(s,\cdot)
\coloneq
\widehat Q_t(s,\cdot)-d_t(s,\cdot)
-B_t(s,\cdot)-C_t(s,\cdot) \,.
\end{equation}
At the beginning of episode $t$, HT-PPO (\Cref{un:alg:uob-htpo}) solves the following FTRL problem at each state $s\in\gS$:
\begin{equation}\label{un:eq:ftrl-update}
\pi_t(\cdot\mid s)
\in
\argmin_{p\in\DeltaA}
\left\{
\ip p{\sum_{\tau=1}^{t-1}g_\tau(s,\cdot)}
+\beta_t(s)\psi_\al(p)
\right\} \,.
\end{equation}
Note that the vanilla PPO of \citet{SchulmanEtAl2017} uses a proximal update, or equivalently, online mirror descent (OMD). Typically, FTRL may not be equivalent to OMD if a time-varying learning rate $\beta_t$ is used. However, it is still straightforward to see that our FTRL update in \eqref{un:eq:ftrl-update} is equivalent to (see \Cref{prop:tsallis-ppo-equivalence})
\begin{equation}\label{ppo:eq:proximal-update}
\pi_t(\cdot\mid s)
=\argmin_{p\in\DeltaA}
\left\{
\ip p{g_t}
+\beta_t D_{\psi_\al}(p,p_t)
+(\beta_{t+1}-\beta_t)\psi_\al(p)
\right\} \,,
\end{equation}
where
$D_\psi(p,q)\coloneq\psi(p)-\psi(q)-\ip{\nabla\psi(q)}{p-q}$ is the Bregman divergence. Thus, our FTRL update in \eqref{un:eq:ftrl-update} is still equivalent to a proximal update corrected by $(\beta_{t+1}-\beta_t)\psi_\al(p)$.
In addition, our formulation generalizes the KL-proximal policy updates studied in \textit{optimistic PPO} (OPPO) \citep{CaiEtAl2020,ZhongZhang2023}.
In particular, the $\alpha$-Tsallis regularizer
$\phi_\al\coloneq\psi_\al/(1-\al)$ satisfies
\[
\lim_{\al\uparrow1}\phi_\al(p)=\sum_a p_a\log p_a \,,
\qquad
\lim_{\al\uparrow1}D_{\phi_\al}(p,q)
=D_{\mathrm{KL}}(p\Vert q)
\quad(q\in\operatorname{int}(\DeltaA)) \,.
\]
Therefore, when $\al\uparrow1 $, the $\alpha$-Tsallis regularizer $\psi_\al$ reproduces the Shannon entropy regularizer. If a fixed learning rate $\beta$ is also used,
the solution of \eqref{ppo:eq:proximal-update} is exactly the canonical exponential-weights update $\pi_{t+1}(a\mid s)\propto \pi_t(a\mid s)\exp(-\beta g_{t,a})$ studied by \citet{CaiEtAl2020,ZhongZhang2023}.

\section{Analysis}\label{sec:analysis}
In this section, we present unified results for both known and unknown transitions.
Define the expected actual and inflated local counts as
$n_T(s,a)\coloneq \E[\sum_{t=1}^T\mu^{\pi_t}(s)\pi_t(a\mid s)]$ and
$\widetilde n_T(s,a)\coloneq \E[\sum_{t=1}^T\mut_t(s)\pi_t(a\mid s)]$.
For a deterministic comparator $\pi$, let
$\Dcomp(\pi)\coloneq\E\left[\sum_{t=1}^T\sum_{s,a}
[\mu^{\pi_t}(s,a)-\mu^\pi(s,a)]_+\right]$.
We write $\ind^U\{x\}$ for $x$ when transitions are unknown and for $0$ when they are known.
We present only the main terms in the bounds below; the full statements, including additive terms of order $\gO_{\eps}(\operatorname{poly}(\sigma,H,S,A,\log T))$ without dependence on $\Delta$, are given in Appendices~\ref{app:known} and \ref{app:unknown}.
We first present the following theorem.
\begin{theorem}[Data-dependent Bound (Informal)]\label{kn:thm:master}
Under \Cref{pre:ass:moment}, HT-PPO (\Cref{un:alg:uob-htpo}) with $\alpha=1/\eps$ satisfies, for every
deterministic policy $\pi$,
\begin{equation*}
\Reg(\pi)
\lesssim_\eps
H\sigma^{1/\eps}(\log T)^{1-1/\eps}
\sum_{s\in\cS\setminus\cS_H}\sum_{a\ne\pi(s)}
\widetilde n_T(s,a)^{1/\eps}
+\ind^U\!\left\{
\sigma^{1/\eps}H^{3/2}S\log T\cdot \sqrt{A\Dcomp(\pi)}
\right\} \,.
\end{equation*}
\end{theorem}
\begin{remark}
In general, a BOBW analysis needs to charge data-dependent costs to suboptimal state-action visits.
In the bounded-feedback analysis of
\citet{DannWeiZimmert2023}, this is achieved through a second-order
bound of $\widetilde{\gO}(
\sum_{s,a}\sqrt{\E[ \sum_{t=1}^T \mut_t(s)\pi_t(a\mid s)(1-\pi_t(a\mid s))]}) $.
In the heavy-tailed case, the corresponding local geometry is fractional
rather than quadratic.  The construction of our bonus $B_t$ instead
yields, for every deterministic comparator $\pi$, a data-dependent bound of $\widetilde{\gO}_\eps(\sum_s\sum_{a\ne\pi(s)} \widetilde n_T(s,a)^{1/\eps})$ as shown above.
For unknown transitions, \Cref{un:thm:uob-conversion} further guarantees a coordinatewise conversion $\widetilde n_T(s,a)
\lesssim
n_T(s,a)+\sqrt{\XiT\,n_T(s,a)}+\ThetaT$,
where $\XiT$ and $\ThetaT$ are confidence-complexity quantities.
We apply
this conversion
before taking the $1/\eps$ power.
Transition uncertainty therefore produces terms involving
$n_T(s,a)^{1/(2\eps)}$ that can still be absorbed by the self-bounding inequality, thereby yielding $\gO(\operatorname{poly}(\log T))$ regret even for unknown transitions.
\end{remark}
Before presenting the proof sketch of \Cref{kn:thm:master}, we first state the following regret guarantees,
which follow from \Cref{kn:thm:master}.

\begin{theorem}[Regret Guarantees (Informal)]
\label{kn:thm:regret}\label{un:thm:regret}
Under \Cref{pre:ass:moment}, HT-PPO (\Cref{un:alg:uob-htpo}) with $\alpha=1/\eps$ guarantees the following bound in the adversarial regime for every deterministic policy $\pi$:
\begin{equation}
\label{kn:eq:adv-explicit}
\Reg(\pi)
=\gO_\eps\!\left(
\sigma^{1/\eps}\left[
H^{1+1/\eps}(SA)^{1-1/\eps}T^{1/\eps}(\log T)^{1-1/\eps}
+\ind^U\!\left\{H^2S\log T\sqrt{AT}\right\}
\right]\right)\,.
\end{equation}
If the self-bounding condition in \Cref{pre:def:selfbound} also holds, HT-PPO (\Cref{un:alg:uob-htpo}) achieves
\begin{equation}
\label{kn:eq:selfbound-result}
\Reg(\pi^\star)
=\gO_\eps\!\left(
\mathcal U+\mathcal U^{1-1/\eps}\mathcal{C}^{1/\eps}
+\ind^U\!\left\{
\mathcal V+\mathcal V^{1-1/(2\eps)}\mathcal{C}^{1/(2\eps)}
+\mathcal Z+\sqrt{\mathcal Z\mathcal{C}}
\right\}\right)\,,
\end{equation}
where $\mathcal U\coloneq
H^{\eps/(\eps-1)}\sigma^{1/(\eps-1)}\omega_{1/\eps}(\Delta)\log T$,
$\mathcal V\coloneq
H^{(2\eps+1)/(2\eps-1)}\sigma^{2/(2\eps-1)}
S^{2/(2\eps-1)}A^{1/(2\eps-1)}
\times (\log T)^{(2\eps)/(2\eps-1)}
\omega_{1/(2\eps)}(\Delta)$, and
$\mathcal Z\coloneq\sigma^{2/\eps}H^4S^2A\log^2 T/\Delta_{\min}$.
\end{theorem}

\begingroup

For ease of discussion, we provide only a proof sketch of \Cref{kn:thm:master} in the known-transition case, which suffices to explain our centered clipping and signed-bias mechanisms. We first introduce the following lemma, which demonstrates the effect of the dilated bonus $B_t$ in \eqref{un:eq:B-recursion}.
In what follows, we denote
$\overline B_t(s)=\ip{p_{t,s}}{B_t(s,\cdot)}$ and $\kappa_H=1+1/H$.

\begin{lemma}[Adapted from Lemma~4.4 of \citet{DannWeiZimmert2023} and Lemma~B.1 of \citet{LuoWeiLee2021}]\label{lem:sketch-dilated-reduction}
Let $P$ be known.
For a deterministic comparator policy $\pi$, if there exists a function $X^\pi:\cS\to\mathbb R$ such that, $\forall s\in\gS$,
\begin{equation}
 \E\!\left[\sum_{t=1}^T
 \ip{p_{t,s}-e_{\pi(s)}}{Q_t^{\pi_t}(s,\cdot)-B_t(s,\cdot)}\right]
 \le X^\pi(s)+\E\!\left[\sum_{t=1}^T
 \left(b_t(s)+\frac{\overline B_t(s)}H\right)\right] \,,
 \label{eq:sketch-cited-condition}
\end{equation}
then
\begin{equation}
 \Reg(\pi)\le\sum_s\mu^\pi(s)X^\pi(s)
 +3\E\!\left[\sum_{t=1}^T V^{P,\pi_t}(s_0;b_t)\right] \,.
 \label{eq:sketch-cited-conclusion}
\end{equation}
\end{lemma}

\begin{proof}[Proof sketch of \Cref{kn:thm:master} for known $P$]
Fix a deterministic policy $\pi$.
Recall that $\mut_t(s)=\mu^{\pi_t}(s)+\gamma_t$.
We first substitute $Q_t^{\pi_t}$ with the advantage function $\bar Q_t(s,a)$ in the LHS of \eqref{eq:sketch-cited-condition}, which does not change the inner product, and we denote
it
by
$\mathsf{Loc}^\pi(s)=\E[\sum_t\ip{p_{t,s}-e_{\pi(s)}}
{\bar Q_t(s,\cdot)-B_t(s,\cdot)}]$.
With $\tau_t=\Et[\widetilde Q_t-\widehat Q_t]$ and
$r_t=\bar Q_t-\Et[\widetilde Q_t]$, the loss $g_t$ in \eqref{un:eq:g-def}
yields
\begin{align}
 \mathsf{Loc}^\pi(s)
 &=\underbrace{\E\!\left[\sum_t\ip{p_{t,s}-e_{\pi(s)}}{g_t(s,\cdot)}\right]}_
 {\mathsf{FTRL\text{-}Regret}^\pi(s)}
 +\underbrace{\E\!\left[\sum_t\ip{p_{t,s}-e_{\pi(s)}}{\tau_t(s,\cdot)+d_t(s,\cdot)}\right]}_
 {\mathsf{Clipping\text{-}Bias}^\pi(s)}\notag\\*
 &\quad+\underbrace{\E\!\left[\sum_t\ip{p_{t,s}-e_{\pi(s)}}{r_t(s,\cdot)+C_t(s,\cdot)}\right]}_
 {\mathsf{Estimator\text{-}Bias}^\pi(s)} \,.
 \label{eq:sketch:loc_decom}
\end{align}

\paragraph{Bounding $\mathsf{FTRL\text{-}Regret}^\pi(s)$}
We fix an arbitrary $s$ and suppress the dependence on $s$ when the context is clear. Let $a^{\star}=\pi(s)$.
Standard analysis of FTRL (see \Cref{aux:lem:ftrl-decomp}) shows that
\begin{align*}
    \mathsf{FTRL\text{-}Regret}^\pi(s)
    \le
    \mathcal I_s+\E[\sum_{t=2}^T(\beta_t-\beta_{t-1})h_t+\sum_t\mathsf S_t]\,,
\end{align*}
where
$\mathcal I_s=\E[\beta_1h_1]$,
$\mathsf S_t=\ip{p_t-\widetilde p_{t+1}}{g_t}
-\beta_tD_{\psi_\alpha}(\widetilde p_{t+1},p_t)$, and $ \widetilde p_{t+1}\in\argmin_{p\in\DeltaA}
 \{\langle p, \sum_{\tau=1}^t g_\tau \rangle+\beta_t\psi_\alpha(p)\}$.
 Typically, $(\beta_t-\beta_{t-1})h_t$ and $\mathsf S_t$ are called the \textit{penalty} and \textit{stability} terms, respectively.
 In BOBW problems, the key to obtaining $\gO(\operatorname{poly}(\log T))$-type regret in the stochastic regime is to eliminate the dependence on $a^{\star}$ in both the penalty and stability terms. It is usually straightforward to achieve this for the penalty term.
The challenge is to achieve this for the stability term.
\citet{DannWeiZimmert2023} achieve this for the stability term via a sophisticated ``loss shifting'' technique, which applies ``loss shifting'' depending on whether $H\lesssim \beta_t\mu_t$ holds. Our approach differs in that we do not apply this conditional ``loss shifting'' technique; instead, we
   directly control the stability term by the factor $z_t$ (recall $z_t\coloneq\sum_a\bar p_a^\al$ defined below \eqref{un:eq:tsallis}), which eliminates the dependence on $\|p_t\|_{\infty}$ and thus the dependence on $p_{_t,a^{\star}}$.
Specifically, we first incorporate $\bar p_{t,a}^{\al-1}$ into the clipping threshold $M_t(a)\coloneq k_\al\beta_t\bar p_{t,a}^{\al-1}$ as explained in \Cref{un:sec:algorithm}. Then, clipping guarantees
$|\widehat Q_t(a)|\le M_t(a)$, while the design of our learning rate $\beta_t$ in \eqref{un:eq:clock} and $\beta_0$ guarantees that (see \Cref{kn:lem:d-small,kn:lem:safety})
\begin{align}\label{eq:proof-sketch-Ct-Bt}
    d_t(a)\le M_t(a)\,,\quad
 0\le C_t(a)\le\frac{M_t(a)}{16}\,,
 \quad 0\le B_t(a)\le\frac{k_\alpha\beta_t}{32H}
 \le\frac{M_t(a)}{32H}\,.
\end{align}
Therefore, we have
$|g_t(a)|\le 4M_t(a)=\frac{1-\alpha}{16}\beta_t\bar p_{t,a}^{\alpha-1}$ and thus can guarantee $ \mathsf S_t\le\frac{16}{(1-\alpha)\beta_t}
 \sum_a\bar p_{t,a}^{2-\alpha}
 (\widehat Q_t(a)^2+d_t(a)^2+B_t(a)^2+C_t(a)^2 )$ via \Cref{aux:lem:vector-tsallis}.
 Compared to the $p_{t,a}^{2-\alpha}$ factor obtained from the standard FTRL stability analysis, which yields only a worst-case bound on the stability term, the key refinement here is the $\bar p_{t,a}^{2-\alpha}$ factor, which eliminates the dependence on $a^{\star}$.
 Importantly, such a bound on $\mathsf S_t$ tends to zero as $p_t$ approaches any deterministic policy, which is the key to obtaining $\gO(\operatorname{poly}(\log T))$-type regret in the stochastic regime.
The remaining calculations are straightforward, so we omit the details: for the contributions of $Q_t(a)$ and $d_t(a)$, we can show that $\Et[\widehat Q_t(a)^2] \le\Sigma_t\DL_{p_t}(a)M_t(a)^{2-\eps}$ and $d_t(a)^2\le \Sigma_t\DL_{p_t}(a)M_t(a)^{2-\eps}$ by their definitions; using
$\bar p_{t,a}^{2-\alpha}\le\rho(p_t)^{1-\alpha}p_{t,a}$,
the definition of $\nu_t$ in \eqref{un:eq:nu-def}, and \eqref{eq:proof-sketch-Ct-Bt}, we have $\frac{16}{(1-\alpha)\beta_t}\sum_a\bar p_{t,a}^{2-\alpha}C_t(a)^2\le \nu_t$ and $\frac{16}{(1-\alpha)\beta_t}\sum_a\bar p_{t,a}^{2-\alpha}B_t(a)^2\le \overline B_t/H$.
Collectively, with $c_{\mathrm{st}}=64k_\alpha^{2-\eps}/(1-\alpha)$, substituting $M_t(a)=k_\alpha\beta_t\bar p_{t,a}^{\alpha-1}$ and
using $\DL_{p_t}(a)\bar p_{t,a}^{\eps-1}\le2$ leads to
\begin{equation}
 \mathsf{FTRL\text{-}Regret}^\pi(s)
 \le\mathcal I_s+\E\!\left[\sum_{t=2}^T(\beta_t-\beta_{t-1})h_t
 +\sum_t\left(c_{\mathrm{st}}\Sigma_t\beta_t^{1-\eps}z_t
 +\nu_t+\frac{\overline B_t}H\right)\right]\,,
 \label{eq:sketch:ftrl_reg}
\end{equation}

\paragraph{Bounding $\mathsf{Clipping\text{-}Bias}^\pi(s)$}
    The second difficulty that arises in our problem is to ensure that
    $\mathsf{Clipping\text{-}Bias}^\pi(s)$ can also be absorbed into the bonus $b_t(s)$ defined in \eqref{un:eq:b-local}.
This is exactly the reason why we propose the advantage function estimator $\widetilde Q_t(s,a)$ in \eqref{un:eq:centered-Q}.
In particular,
first note that
\begin{align*}
 |\tau_t(a)|
 \le\Et\!\left[|\widetilde Q_t(a)|
 \ind\{|\widetilde Q_t(a)|>M_t(a)\}\right]
 \le M_t(a)^{1-\eps}\Et[|\widetilde Q_t(a)|^\eps]
 \le\Sigma_t\DL_{p_t}(a)M_t(a)^{1-\eps}=d_t(a) \,,
\end{align*}
where the key to obtaining the last inequality is the fact that the
\textit{centered} importance-weighting kernel in
\eqref{un:eq:centered-kernel} changes the return's weight from
$1/p_{t,a}$ to $(1-p_{t,a})/p_{t,a}$ (see \Cref{kn:lem:estimator-properties}).
Thus $0\le\tau_t(a)+d_t(a)\le2d_t(a)$ without any sign assumption on
the losses. It follows that
\begin{align*}
 \ip{p_t-e_{a^{\star}}}{\tau_t+d_t}
 =\sum_{a\ne a^{\star}}p_{t,a}\bigl(\tau_t(a)+d_t(a)\bigr)
 +\underbrace{(p_{t,a^{\star}}-1)
 \bigl(\tau_t(a^{\star})+d_t(a^{\star})\bigr)}_{\le0}
 \le2\sum_{a\ne a^{\star}}p_{t,a}d_t(a) \,.
\end{align*}
Note that $\sum_{a\ne a^{\star}}p_{t,a}d_t(a)$ is a function of $a^{\star}$, so this cannot be directly absorbed into a bonus function as the algorithm does not know $a^{\star}$. However, by the definition of $d_t$ in \eqref{un:eq:tail-bonus}, we have
\begin{align*}
 p_{t,a}d_t(a)
 =\Sigma_t p_{t,a}\DL_{p_t}(a)M_t(a)^{1-\eps}
 =k_\alpha^{1-\eps}\Sigma_t\beta_t^{1-\eps}
 \underbrace{p_{t,a}\DL_{p_t}(a)
 \bar p_{t,a}^{(\eps-1)(1-\alpha)}}_{\le2\bar p_{t,a}^\alpha}
 \le2k_\alpha^{1-\eps}\Sigma_t\beta_t^{1-\eps}\bar p_{t,a}^\alpha \,,
\end{align*}
where the inequality follows from \Cref{kn:lem:kernel}.
Consequently,
\begin{equation}
 \ip{p_t-e_{a^{\star}}}{\tau_t+d_t}
 \le4k_\alpha^{1-\eps}\Sigma_t\beta_t^{1-\eps}
 \sum_{a\ne a^{\star}}\bar p_{t,a}^\alpha
 \le4k_\alpha^{1-\eps}\Sigma_t\beta_t^{1-\eps}z_t \,.
 \label{eq:sketch:c_bias}
\end{equation}
Thus $\mathsf{Clipping\text{-}Bias}^\pi(s)$ can be incorporated into the comparator-independent bonus $b_t$ while retaining the factor
$z_t$.
Using \eqref{eq:sketch:ftrl_reg}, \eqref{eq:sketch:c_bias},
$c_{\mathrm{st}}+4k_\alpha^{1-\eps}\le K_{\mathrm{ht}}$, and the definition of $b_t$ in \eqref{un:eq:b-local}, we obtain
\begin{equation*}
 \mathsf{FTRL\text{-}Regret}^\pi(s)
 +\mathsf{Clipping\text{-}Bias}^\pi(s)
 \le\mathcal I_s+\E\!\left[\sum_t
 \left(b_t(s)+\frac{\overline B_t(s)}H\right)\right] \,.
\end{equation*}
Substituting this into \eqref{eq:sketch:loc_decom} verifies
\eqref{eq:sketch-cited-condition} with $X^\pi(s)=\mathcal I_s+\mathsf{Estimator\text{-}Bias}^\pi(s)$.
It remains to control the comparator-weighted estimator bias in this $X^\pi$.

\paragraph{Bounding $\mathsf{Estimator\text{-}Bias}^\pi(s)$}
    First note that $r_t(s,a)=\left(1-\mu^{\pi_t}(s)/\mut_t(s)\right)
 \bar Q_t(s,a)$ and
$ |r_t(s,a)|\le 2H\sigma^{1/\eps}\gamma_t/\mut_t(s)=c_t(s)$.
 The difficulty in bounding $\mathsf{Estimator\text{-}Bias}^\pi(s)$ is that we need to control the signed bias $r_t(s,a)$ under the \textit{comparator}'s occupancy $\mu^{\pi}$.
 Our idea here is to use the recursion with amplification by a factor of two for $C_t$, which makes $r_t(s,\cdot)+C_t(s,\cdot)+c_t(s)$ a
$Q$-function for a nonnegative artificial loss $\zeta_t$, so that the performance difference identity can transfer $\mathsf{Estimator\text{-}Bias}^\pi(s)$ into the cost of $\zeta_t$ weighted by the \textit{learner}'s occupancy $\mu^{\pi_t}$.
In particular, we set
$\mathcal L_t^{\mathrm{bias}}=r_t+C_t+c_t$ and define
$\bar r_t(s)=\ip{p_{t,s}}{r_t(s,\cdot)}$ and
$\bar C_t(s)=\ip{p_{t,s}}{C_t(s,\cdot)}$.
For known $P$, $C_t$ in \eqref{un:eq:C-recursion} is $C_t(s,a)=\E_P[2c_t(s')+\bar C_t(s')\mid s,a]$.
Therefore, we have
\begin{align}
 \zeta_t(s,a)
 &\coloneq\mathcal L_t^{\mathrm{bias}}(s,a)
 -\E_{P,\pi_t}[\mathcal L_t^{\mathrm{bias}}(s',a')\mid s,a]\notag\\*
 &=r_t(s,a)+C_t(s,a)+c_t(s)
 -\E_P[\bar r_t(s')+\bar C_t(s')+c_t(s')\mid s,a]\notag\\*
 &=r_t(s,a)+c_t(s)
 +\E_P\!\left[
        2c_t(s')-c_t(s')
 -\bar r_t(s')\,\middle|\,s,a\right]
 \notag\\*
 &
 =\underbrace{r_t(s,a)+c_t(s)}_{\ge0}
 +\underbrace{\E_P[c_t(s')-\bar r_t(s')\mid s,a]}_{\ge0}\ge 0\,,
 \label{eq:sketch-signed-residual}
\end{align}
where the third step follows directly from the factor of two in the recursion for $C_t$ in \eqref{un:eq:C-recursion}.
The non-negativity of $\zeta_t(s,a)$ then allows us to transfer the $\mu^{\pi}$-weighted cost into the $\mu^{\pi_t}$-weighted cost by the performance difference identity:
\begin{align}
 \sum_s\mu^\pi(s)\ip{p_{t,s}-e_{\pi(s)}}{r_t(s,\cdot)+C_t(s,\cdot)}
 =V^{P,\pi_t}(s_0;\zeta_t)-V^{P,\pi}(s_0;\zeta_t)
 \le
 V^{P,\pi_t}(s_0;\zeta_t)
 \,.\notag
\end{align}
    After taking expectations and summing over episodes, straightforward computations (see \Cref{kn:lem:signed-bias}) yield
\begin{equation*}
 \begin{aligned}
 \sum_s\mu^\pi(s)\mathsf{Estimator\text{-}Bias}^\pi(s)
 \le
 \E\left[\sum_{t=1}^T
V^{P,\pi_t}(s_0;\zeta_t)
 \right]
 \le 8SH\Lsigma\sum_{t=1}^T\gamma_t \,.
 \end{aligned}
\end{equation*}
\paragraph{Bounding $V^{P,\pi_t}(s_0;b_t)$}
It remains to bound $V^{P,\pi_t}(s_0;b_t)$ in \eqref{eq:sketch-cited-conclusion}.
    This step again relies on our carefully designed learning rate $\beta_t$ in \eqref{un:eq:clock}.
    In particular, our $\beta_t$ simultaneously guarantees that
\begin{align*}
 \beta_t(s)-\beta_{t-1}(s)
 &=c_\beta H\sigma^{1/\eps}\bigl(G_t^\alpha-G_{t-1}^\alpha\bigr)
 \le\alpha5^{1-\alpha}c_\beta H\sigma^{1/\eps}\mut_t(s)^{1-\eps} G_t^{\alpha-1} ,\\*
 \Sigma_t(s)\beta_t(s)^{1-\eps}
 &\le H^\eps\sigma x_t
 \bigl(c_\beta H\sigma^{1/\eps}G_t^\alpha\bigr)^{1-\eps}
 =c_\beta^{1-\eps}H\sigma^{1/\eps}\mut_t(s)^{1-\eps} G_t^{\alpha-1}\,.
\end{align*}
Therefore, $\beta_t$ balances (a) the contribution of the penalty term to $b_t$ and (b) the contributions of the stability term and $\mathsf{Clipping\text{-}Bias}^\pi(s)$ to $b_t$. This, together with $  h_t(s)\le\frac1\alpha\sum_{a\ne\pi(s)}p_{t,s,a}^\alpha$ and $ z_t(s)\le2\sum_{a\ne\pi(s)}p_{t,s,a}^\alpha$, yields $ \sum_t\mu^{\pi_t}(s)\bigl(b_t(s)-\nu_t(s)\bigr)
 \lesssim_\eps H\sigma^{1/\eps}
 \sum_{a\ne\pi(s)}\sum_t
 \mut_t(s)^{2-\eps}p_{t,s,a}^\alpha G_t^{\alpha-1}$,
which can be converted into visitation counts
$\sum_s\sum_{a\ne\pi(s)}\widetilde n_T(s,a)^\alpha$
via some algebraic manipulations
(see \Cref{kn:lem:clock,kn:lem:clock-count}).
Meanwhile, it is straightforward to show
$\E[\sum_tV^{P,\pi_t}(s_0;\nu_t)]\le4SH\sigma^{1/\eps}\sum_t\gamma_t$
(see \Cref{kn:lem:nu-global}).
Combining these bounds completes the proof.
\end{proof}

\endgroup

\section{Conclusion}
In this work, we develop HT-PPO, a BOBW variant of the PPO algorithm for heavy-tailed MDPs, improving the results of previous OM-based methods by \citet{ChenEtAl2026} while eliminating their truncated non-negativity assumption in the unknown-transition case and avoiding the need to solve a complicated global constrained optimization problem.
We believe the results in this work significantly advance the understanding of the remarkably strong empirical performance of the PPO algorithm, especially in extreme scenarios where heavy-tailed feedback arises.
One promising direction is to extend our algorithm and results to the function-approximation setting, which we leave for future work.

\subsection*{AI use statement}

The authors have developed the main ideas and guided the overall direction of this work. Generative AI tools have assisted in developing some proofs from ideas provided by the authors, helped write parts of the proofs, and improved the presentation of the paper.
We have not used generative AI tools for any other tasks that require disclosure.
We have checked and verified all proof derivations and text generated by LLMs.
We take responsibility for the final content of this work,
including text, claims or artifacts produced with the aid of generative AI.

\clearpage
\addtocontents{toc}{\protect\setcounter{tocdepth}{2}}
\tableofcontents
\clearpage
\appendix

\section{Additional Literature Review}\label{sec:literature}
\paragraph{Best-of-Both-Worlds Online Learning}
The BOBW objective is to design a single algorithm that guarantees worst-case robustness in adversarial regimes while achieving fast gap-dependent regret in stochastic regimes. Early BOBW bandit algorithms follow a detect-and-switch paradigm: they use statistical tests to distinguish the two regimes and then invoke an algorithm specialized to the detected regime \citep{BubeckSlivkins2012,SeldinSlivkins2014,AuerChiang2016,SeldinLugosi2017}.  A second line avoids explicit regime detection and derives adaptive guarantees from a single FTRL procedure, often through self-bounding analyses \citep{WeiLuo2018,ZimmertSeldin2021,Ito21,JinLiuLuo2023}.  Such analyses can also provide refined guarantees in intermediate regimes, including stochastic regimes with adversarial corruptions \citep{lykouris2018stochastic,ZimmertSeldin2021}.

The BOBW principle also extends to structured feedback models, including combinatorial semi-bandits \citep{ZimmertLuoWei2019,Ito21Hybrid,TsuchiyaIH23}, linear bandits \citep{LeeEtAl2021,KongZ023,ItoT23,DannWZ23,ItoT23EXO,ItoTsuchiyaHonda2024}, online learning to rank \citep{ChenZL22}, and bandits with graph feedback~\citep{ErezK21,Ito2022nearly,Rouyer2022nearoptimal,0002ZL22,DannWZ23,ito2024adaptive,tsuchiyasimple}.
For episodic MDPs with bounded losses, \citet{JinLuo2020} and \citet{JinHuangLuo2021} establish BOBW guarantees for known and unknown transitions, respectively, using OM-based methods.
Subsequently, \citet{DannWeiZimmert2023} develop PO-based BOBW algorithms using the dilated bonuses proposed by \citet{LuoWeiLee2021} to propagate state-wise regret bounds through the MDP.

\paragraph{Online Learning with Heavy-Tailed Losses}
\citet{BubeckCesaBianchiLugosi2013} initiate the study of stochastic MABs under heavy-tailed conditions, introducing robust estimators and establishing worst-case and gap-dependent upper and lower bounds.  Subsequent work sharpens minimax and instance-dependent guarantees and develops algorithms with different robustness and adaptivity properties \citep{VakiliLiuZhao2013,LeeEtAl2020,WeiSrivastava2021,AgrawalJunejaKoolen2021,AshutoshEtAl2021,LeeLim2024,genalti2024varepsilon}.  Furthermore, related works explore risk-aware bandits with unbounded rewards \citep{KagrechaNairJagannathan2019} and Lipschitz bandits with heavy-tailed feedback \citep{LuEtAl2019}.
For structured action spaces, \citet{MedinaYang2016} first study stochastic heavy-tailed linear bandits using truncation and median-of-means estimators.
Later work improves the regret guarantees, considers finite arm sets and weaker moment conditions, and develops regression-based approaches \citep{ShaoEtAl2018,XueEtAl2020,ZhongEtAl2021,KangKim2023,WangEtAl2025,TajdiniEtAl2025}.  Heavy-tailed reinforcement learning has also been studied in tabular MDPs \citep{ZhuangSui2021} and under linear function approximation \citep{HuangEtAl2023,LiSun2024}.

The adversarial and BOBW line for heavy-tailed MABs begins with \citet{HuangDaiHuang2022}, who obtain nearly optimal guarantees but require the truncated non-negativity assumption.  \citet{ChengZhouJi2024} use FTRL with a log-barrier regularizer to develop adversarial and detect-and-switch-based BOBW algorithms that do not rely on the truncated non-negativity assumption. Besides, \citet{chen2025uniinf} develop a parameter-free BOBW algorithm for heavy-tailed MABs without knowing the parameters of the heavy-tailed distribution $(\eps,\sigma)$, whereas the truncated non-negativity assumption is still required.
More recently, \citet{ZhaoItoLi2025} introduce bonus-shifted FTRL, obtain a purely FTRL-based BOBW heavy-tailed MAB algorithm without the truncated non-negativity assumption, and extend the framework to adversarial and BOBW heavy-tailed linear bandits.
Closest to the present work, \citet{ChenEtAl2026} provide the first BOBW guarantees for heavy-tailed MDPs using OM-based FTRL, whereas the truncated non-negativity assumption is needed in the unknown-transition case.

\paragraph{Policy Optimization-based Algorithms}

Policy optimization (PO) directly improves the policy and has achieved substantial empirical success in RL.
\citet{schulman2015trust} introduce trust region policy optimization (TRPO), which optimizes an advantage-based surrogate subject to a KL divergence constraint.
\citet{SchulmanEtAl2017} propose proximal policy optimization (PPO), using clipped or KL-penalized surrogates that support multiple epochs of minibatch updates with first-order optimization.
Other successful actor-critic approaches include deep deterministic policy gradient (DDPG) \citep{LillicrapEtAl2016} and maximum-entropy soft actor-critic (SAC) \citep{HaarnojaEtAl2018}, which learn deterministic and stochastic policies, respectively, for continuous-control tasks.
Policy learning also plays an important role in AlphaGo and AlphaGo Zero, which combine learned policies with tree search and self-play to achieve strong performance in Go \citep{silver2016mastering,silver2017mastering}.

On the theoretical side,
\citet{CaiEtAl2020} propose optimistic PPO for adversarial linear mixture MDPs with full-information reward feedback; \citet{HeZhouGu2022} improve the regret rate to nearly minimax optimal using weighted regression as in \citet{ZhouGuSzepesvari2021}.
\citet{ShaniEtAl2020} establish sublinear regret for tabular PO with unknown transitions and bandit feedback, and \citet{WuEtAl2022} sharpen the stochastic guarantees through a stability-at-any-time property.
\citet{FeiEtAl2020} and \citet{ZhongEtAl2021Nonstationary} extend optimistic PO to non-stationary environments and establish dynamic-regret guarantees.
For adversarial linear MDPs, \citet{ZhongZhang2023} provide regret guarantees for optimistic PPO under full-information reward feedback.
With bandit feedback, \citet{LuoWeiLee2021} develop dilated exploration bonuses for PO, alongside broader advances in adversarial MDPs with linear function approximation under different transition and exploration assumptions \citep{NeuOlkhovskaya2021,KongEtAl2023,DaiEtAl2023,ShermanEtAl2023,LiuWeiZimmert2024}.
Beyond known feature mappings, \citet{ZhaoEtAl2023} introduce POLO, the first PO-based algorithm to achieve sublinear regret for adversarial low-rank MDPs with unknown state-action feature mappings and full-information loss feedback.
  \citet{LiuEtAl2024LowRank} further improve the full-information regret guarantee and develop oracle-efficient PO algorithms for unknown-transition low-rank MDPs with bandit feedback under a linear-loss assumption.

Another line studies natural policy gradient (NPG), introduced by \citet{Kakade2001}, which accounts for the local geometry of policy distributions through the Fisher information matrix.
To support efficient exploration, \citet{AgarwalEtAl2020} develop PC-PG by combining optimistic policy updates with a cover of previously learned policies.
\citet{FengEtAl2021} extend this approach to nonlinear function approximation through ENIAC, while \citet{ZanetteEtAl2021} improve sample efficiency with COPOE using data reuse and refined optimism.
These works establish sample-complexity guarantees for learning near-optimal policies in stochastic MDPs under their respective approximation assumptions.

\clearpage

\begingroup

\section{Algorithm and Proof Sketch for the Unknown-Transition Case}\label{app:unknwon-P-algo}
\subsection{Transition Confidence Sets}\label{un:sec:confidence-setup}
When transitions are unknown, as in previous work \citep{JinEtAl2020,LuoWeiLee2021},
 we estimate them from previously observed
trajectories. For $s\in\cS_h$ and $s'\in\cS_{h+1}$, let
$N_t(s,a)\coloneq\sum_{\tau=1}^{t-1}\ind\{s_{\tau,h}=s,\ a_{\tau,h}=a\}$
denote the number of visits to $(s,a)$ before episode $t$, and let
$N_t(s,a,s')\coloneq\sum_{\tau=1}^{t-1}\ind\{s_{\tau,h}=s,\ a_{\tau,h}=a,\ s_{\tau,h+1}=s'\}$
denote the number of such visits followed by a transition to $s'$.
In particular, $N_1(s,a)=N_1(s,a,s')=0$. We use
$N_t^+(s,a)\coloneq\max\{1,N_t(s,a)\}$ and the empirical transition
$\widehat P_t(s'\mid s,a)\coloneq N_t(s,a,s')/N_t(s,a)$ whenever
$N_t(s,a)>0$; otherwise, $\widehat P_t(s'\mid s,a)=1/S_{h(s^\prime)}$.
Let
$\Tbar\coloneq\max\{2,T\}$, $\delta\coloneq\Tbar^{-64}$, and
$\iota\coloneq\log(16HS^2A\Tbar^2/\delta)$. For $s\in\cS_h$, we
construct a coordinatewise confidence radius and a confidence set of
transition kernels as follows:
\begin{align}
\operatorname{rad}_t(s,a,s')
&\coloneq 2\sqrt{\frac{\widehat P_t(s'\mid s,a)\iota}{N_t^+(s,a)}}
+\frac{14\iota}{3N_t^+(s,a)} \,,
\qquad
\cP_t
\coloneq\prod_{s,a}\cP_t(s,a)\,,
\label{un:eq:transition-radius}\\
\text{where }
\cP_t(s,a)
&\coloneq\left\{q\in\Delta(\cS_{h+1}):
|q(s')-\widehat P_t(s'\mid s,a)|\le\operatorname{rad}_t(s,a,s')\,,
\forall s'\in\cS_{h+1}
\right\} \,.
\label{un:eq:transition-confidence}
\end{align}
The confidence set induces upper and lower bounds on state visitation.
For any policy $\pi$, define
$\mubar_t^\pi(s)\coloneq\max_{\widetilde P\in\cP_t}
\mu^{\widetilde P,\pi}(s)$ and
$\mulow_t^\pi(s)\coloneq\min_{\widetilde P\in\cP_t}
\mu^{\widetilde P,\pi}(s)$.
On the event $\cE_t\coloneq\{P\in\cP_t\}$,
we have $\mulow_t^\pi(s)\le\mu^\pi(s)\le \mubar_t^\pi(s)$.
Let $\cE\coloneq\bigcap_{t=1}^T\cE_t$.

\subsection{Algorithmic Details for the Unknown-Transition Case}\label{un:sec:other-algorithmic-details}
In this section, we extend HT-PPO with known transitions in Section~\ref{un:sec:algorithm}
by replacing exact occupancies with confidence bounds and expectations
under $P$ with optimistic Bellman updates.
The centered action kernel,
clipping rule, Tsallis regularizer, and FTRL update remain the same as in the known-transition case.
The following specifies all changes needed to run
HT-PPO (Algorithm~\ref{un:alg:uob-htpo}) without access to $P$.
The complete pseudocode of HT-PPO with unknown transitions is summarized in Algorithm~\ref{un:alg:unknown-htpo}.

\begin{algorithm}[!t]
\caption{Proximal Policy Optimization for Heavy-tailed MDPs with Unknown Transitions}\label{un:alg:unknown-htpo}
\begin{algorithmic}[1]
\Statex \textbf{Input:} $T,H,\cS,\cA,\eps,\sigma$.
\State Set $G_0(s)=1$ and all transition counts to zero.
\For{$t=1,\ldots,T$}
  \State Construct $\widehat P_t$ and $\cP_t$ from
  \eqref{un:eq:transition-radius}--\eqref{un:eq:transition-confidence}.
  \For{$h=0,\ldots,H-1$}
    \State Using $\pi_t$ on layers $0,\ldots,h-1$, compute $\mubar_t(s),\mulow_t(s)$ according to their definitions in Appendix~\ref{un:sec:confidence-setup} for all $s\in\cS_h$.
    \State Compute $\mut_t(s)$ via \eqref{un:eq:unknown-inflated-occupancy} and $G_t(s)$, set $\beta_t(s)$ via \eqref{un:eq:clock}, and solve \eqref{un:eq:ftrl-update} for $\pi_t(\cdot\mid s)$.
  \EndFor
  \State Compute $c_t$ via \eqref{un:eq:unknown-bias-envelope}, then compute $C_t$ backward via \eqref{un:eq:C-recursion-unknown}.
  \State Compute $h_t,z_t$ via \eqref{un:eq:tsallis}, $\nu_t,b_t$ via \eqref{un:eq:nu-def} and \eqref{un:eq:b-local}, and $B_t$ backward via \eqref{un:eq:B-recursion-unknown}.
  \State Compute $\DL_{\pi_t(\cdot\mid s)}(a)$ via \eqref{un:eq:centered-kernel}, $M_t(s,a)$, and $d_t(s,a)$ via \eqref{un:eq:tail-bonus}.
  \State Execute $\pi_t$ in the true MDP and observe $\{Y_t(s_{t,h},a_{t,h})\}_{h=0}^{H-1}$.
  \State Compute $R_{t,h}$, then $\widetilde Q_t$ via \eqref{un:eq:centered-Q} and $\widehat Q_t$ via \eqref{un:eq:tail-bonus}.
  \State Set $g_t$ via \eqref{un:eq:g-def} and update transition counts.
\EndFor
\end{algorithmic}
\end{algorithm}

\paragraph{Transition Estimates and Upper Occupancies}
We remove $P$ from the inputs and initialize all transition counts to zero,
in addition to $G_0(s)=1$. At the start of episode $t$, we construct
$\widehat P_t$ and $\cP_t$ from the preceding trajectories as in
Appendix~\ref{un:sec:confidence-setup}. For the current policy, we abbreviate
$\mubar_t(s)=\mubar_t^{\pi_t}(s)$ and
$\mulow_t(s)=\mulow_t^{\pi_t}(s)$, and replace the denominator by
\begin{equation}
\mut_t(s)\coloneq\mubar_t(s)+\gamma_t,
\qquad \gamma_t=\min\{1,\Gamma/t\}\,.
\label{un:eq:unknown-inflated-occupancy}
\end{equation}
Use this same $\mut_t(s)$ in the estimator
\eqref{un:eq:centered-Q}, the moment scale
$\Sigma_t(s)=H^\eps\sigma\mut_t(s)^{1-\eps}$, and
$G_t(s)=G_{t-1}(s)+\mut_t(s)^{1-\eps}$. We use the same learning rate in
\eqref{un:eq:clock} and keep the constants $\beta_0,c_\beta,\Gamma$ unchanged. Then, we compute $M_t$ and $d_t$ with the resulting $\beta_t$ and $\Sigma_t$.
The policy is still constructed in increasing layer order: for
$s\in\cS_h$, both occupancy bounds depend only on policies in layers
$0,\ldots,h-1$, so they are available before the local FTRL update at $s$.
On $\cE_t$, $\mu^{\pi_t}(s)\le\mubar_t(s)\le\mut_t(s)$, which gives the
same conditional moment and clipping-bias bounds as in Section~\ref{un:sec:algorithm}.

\paragraph{Compensation for Visitation Uncertainty}
The denominator discrepancy now includes transition uncertainty as well
as $\gamma_t$. We substitute the known-transition upper bound $c_t(s)=2H\Lsigma\gamma_t/\mut_t(s)$ with
\begin{equation}
w_t(s)\coloneq\mubar_t(s)-\mulow_t(s)+\gamma_t,
\qquad c_t(s)\coloneq2H\Lsigma\frac{w_t(s)}{\mut_t(s)}\,.
\label{un:eq:unknown-bias-envelope}
\end{equation}
Indeed, on $\cE_t$,
$0\le\mut_t(s)-\mu^{\pi_t}(s)\le w_t(s)$, so the same signed bias
$r_t(s,a)=(1-\mu^{\pi_t}(s)/\mut_t(s))\bar Q_t(s,a)$ satisfies
$|r_t(s,a)|\le c_t(s)$. To propagate this upper bound without knowing $P$, we
substitute $C_t(s,a)$ in \eqref{un:eq:C-recursion} with
\begin{equation}
C_t(s,a)\coloneq\max_{\widetilde P\in\cP_t}
\E_{\substack{s'\sim\widetilde P(\cdot\mid s,a),\ a'\sim\pi_t(\cdot\mid s')}}
\left[2c_t(s')+C_t(s',a')\right]\,.
\label{un:eq:C-recursion-unknown}
\end{equation}
Importantly, we retain the same factor of two in the recursion for $C_t(s,a)$.
Maximization over the confidence set ensures
that, on $\cE_t$, this update dominates the corresponding expectation under
the true kernel, preserving the sign needed in the Bellman-residual argument.

\paragraph{Optimistic Dilated Bonuses and the Episode Update}
We compute $\nu_t$ and $b_t$ from \eqref{un:eq:nu-def} and
\eqref{un:eq:b-local} using the modified $C_t$, $\Sigma_t$, and $G_t(s)$.
The dilated bonus $B_t(s,a)$ in \eqref{un:eq:B-recursion} now becomes
\begin{equation}
B_t(s,a)\coloneq b_t(s)+\left(1+\frac1H\right)
\max_{\widetilde P\in\cP_t}
\E_{\substack{s'\sim\widetilde P(\cdot\mid s,a),\ a'\sim\pi_t(\cdot\mid s')}}
[B_t(s',a')]\,.
\label{un:eq:B-recursion-unknown}
\end{equation}
Both recursions are computed backward, with $c_t,b_t,C_t,B_t$ equal to zero
at the terminal state.
By the definition of $\cP_t$, the maxima can
be computed separately for each $(s,a)$.
Let
$\bar C_t(s')=\sum_{a'}\pi_t(a'\mid s')C_t(s',a')$ and
$\bar B_t(s')=\sum_{a'}\pi_t(a'\mid s')B_t(s',a')$. We choose
\begin{align}
P_t^C(\cdot\mid s,a)&\in\argmax_{q\in\cP_t(s,a)}
\sum_{s'}q(s')\bigl[2c_t(s')+\bar C_t(s')\bigr],\notag\\
P_t^B(\cdot\mid s,a)&\in\argmax_{q\in\cP_t(s,a)}
\sum_{s'}q(s')\bar B_t(s') \,,
\label{un:eq:optimistic-selectors}
\end{align}
where we use a fixed measurable tie-breaking rule.
We also denote
$P_{t,s,a}^C=P_t^C(\cdot\mid s,a)$ and
$P_{t,s,a}^B=P_t^B(\cdot\mid s,a)$, when the context is clear.
After executing $\pi_t$, we compute the same clipped estimator and loss
$g_t=\widehat Q_t-d_t-B_t-C_t$, and update both transition counts
$N_t(s,a)$ and $N_t(s,a,s')$ using the observed trajectory.

\FloatBarrier
\subsection{Proof Sketch for the Unknown-Transition Case}
For unknown $P$, we use the following version of \Cref{lem:sketch-dilated-reduction},
which includes the contribution from confidence-set failures.

\begin{lemma}[Dilated-bonus reduction for unknown transitions%
{; adapted from Lemma~4.4 of \citet{DannWeiZimmert2023} and Lemma~B.1 of \citet{LuoWeiLee2021}}]
\label{un:lem:sketch-dilated-reduction}
Let $b_t(s)\ge0$, let $B_t$ satisfy \eqref{un:eq:B-recursion-unknown}, and
let $P_t^B$ be the maximizing kernel in \eqref{un:eq:optimistic-selectors}.
For a deterministic comparator policy $\pi$, if there exists a function
$X^\pi:\cS\to\mathbb R$ such that, $\forall s\in\gS$,
\begin{equation}
 \E\!\left[\sum_{t=1}^T
 \ip{p_{t,s}-e_{\pi(s)}}{Q_t^{\pi_t}(s,\cdot)-B_t(s,\cdot)}\right]
 \le X^\pi(s)+\E\!\left[\sum_{t=1}^T
 \left(b_t(s)+\frac{\overline B_t(s)}H\right)\right] \,,
 \label{un:eq:sketch-cited-condition}
\end{equation}
then
\begin{equation}
 \Reg(\pi)\le\sum_s\mu^\pi(s)X^\pi(s)
 +3\E\!\left[\sum_{t=1}^T V^{P_t^B,\pi_t}(s_0;b_t)\right]
 +\mathcal F_{\mathrm{dil}}(\pi) \,,
 \label{un:eq:sketch-cited-conclusion}
\end{equation}
where $\mathcal F_{\mathrm{dil}}(\pi)
=\E[\sum_t\ind\{\cE_t^c\}|\mathcal D_t(\pi)|]$,
$\cE_t=\{P\in\cP_t\}$, and
$\mathcal D_t(\pi)=\sum_s\mu^\pi(s)
[b_t(s)+\kappa_H\overline B_t(s)-B_t(s,\pi(s))]$.
\end{lemma}
The reduction follows from the performance difference identity and
\Cref{un:lem:robust-dilated}, with $\mathcal F_{\mathrm{dil}}(\pi)$ bounding
the contribution on $\cE_t^c$.

\begin{proof}[Proof sketch of \Cref{kn:thm:master} for unknown $P$]
The local decomposition \eqref{eq:sketch:loc_decom}, the pathwise stability
bound \eqref{kn:eq:split-square}, the centered-kernel derivations, and
the learning-rate bounds used to control $b_t-\nu_t$
are the same as for known $P$; we omit their
derivations and explain the additional terms.

\paragraph{Confidence Events and the Local Condition}
Choose measurable maximizing kernels $P_t^B,P_t^C$ in the confidence set $\cP_t$.
We analyze the full FTRL sequence, using conditional estimates
on the predictable event $\cE_t$.
On the predictable event $\cE_t=\{P\in\cP_t\}$, the occupancy bounds
$\mulow_t\le\mu^{\pi_t}\le\mubar_t$ recover the conditional moment and
clipping estimates used above. The complementary-event contribution adds
$T\delta\mathsf F_{\mathrm{stab}}$ to \eqref{eq:sketch:ftrl_reg}
(\Cref{un:lem:conditional-stability}) and $T\delta\mathsf F_{\mathrm{clip}}$
to the clipping bound (\Cref{un:lem:clipping-compensation}).
Thus the first two terms of \eqref{eq:sketch:loc_decom} verify
\eqref{un:eq:sketch-cited-condition} with
\begin{equation}
 X^\pi(s)=\mathcal I_s+T\delta(\mathsf F_{\mathrm{stab}}+
 \mathsf F_{\mathrm{clip}})+\mathsf{Estimator\text{-}Bias}^\pi(s)\,.
 \label{eq:sketch-X-condition-unknown}
\end{equation}
Feasibility of $P$ on $\cE_t$ also gives
$B_t(s,a)\ge b_t(s)+\kappa_H\E_P[\overline B_t(s')\mid s,a]$;
the reduction's extra failure cost is at most $T\delta\mathsf F_{\mathrm{dil}}$
by \Cref{un:lem:failure-budget}.

\paragraph{Additional Signed Visitation Bias}
The denominator bias $r_t(s,a)=(1-\mu^{\pi_t}(s)/\mut_t(s))\bar Q_t(s,a)$
can still have either sign. On $\cE_t$, $|r_t(s,a)|\le c_t(s)$, now with
$c_t(s)=2H\sigma^{1/\eps}
(\mubar_t(s)-\mulow_t(s)+\gamma_t)/\mut_t(s)$.
With $\mathcal L_t^{\mathrm{bias}},\zeta_t,\bar r_t$ as above and
$\bar C_t(s)=\ip{p_{t,s}}{C_t(s,\cdot)}$, the residual becomes
\begin{align}
 \zeta_t(s,a)&=\underbrace{r_t(s,a)+c_t(s)}_{\ge0}
 +\underbrace{\E_P[c_t(s')-\bar r_t(s')\mid s,a]}_{\ge0}\notag\\*
 &\quad+\underbrace{\E_{P_t^C}[2c_t(s')+\bar C_t(s')\mid s,a]
 -\E_P[2c_t(s')+\bar C_t(s')\mid s,a]}_{\ge0}\,.
 \label{eq:sketch-unknown-residual}
\end{align}
The first two signs follow from $|r_t|\le c_t$, as in the known-transition residual \eqref{eq:sketch-signed-residual}; the last follows
from maximization over $\cP_t$ and $P\in\cP_t$. The magnitude of this new term is at most
$\sum_{s'}|P_t^C(s'\mid s,a)-P(s'\mid s,a)|(2c_t(s')+\bar C_t(s'))$.
As in the proof sketch for the known-transition case, the performance difference identity
transfers the comparator-weighted bias into
$V^{\pi_t}(s_0;\zeta_t)-V^\pi(s_0;\zeta_t)$.
Here, retaining the positive occupancy discrepancy gives
\begin{equation}
 \sum_s\mu^\pi(s)\ip{p_{t,s}-e_{\pi(s)}}{r_t(s,\cdot)+C_t(s,\cdot)}
 \le\sum_{s,a}d_t^\pi(s,a)\zeta_t(s,a)\,,
 \label{eq:sketch-positive-discrepancy}
\end{equation}
where $d_t^\pi(s,a)=[\mu^{\pi_t}(s,a)-\mu^\pi(s,a)]_+$.
This preserves the discrepancy $\Dcomp(\pi)$, rather than charging every
episode equally.
Applying the weighted occupancy bound to the current-state confidence width,
bounding the next-state and transition-error terms, and adding the
confidence-failure contribution $HT\delta\mathsf F_{\mathrm{bias}}$ yields (see \Cref{un:lem:signed-bias-global,un:lem:failure-budget})
\begin{align}
 \sum_s\mu^\pi(s)\mathsf{Estimator\text{-}Bias}^\pi(s)
 &\le c_{\eps,1}H\Lsigma\sqrt{\XiT\Dcomp(\pi)}
 +c_\eps\Lsigma H^2S^4A^2\mathcal L_T\notag\\
 &\quad+c_\eps H\Lsigma(\UpsilonT+S\GamSum)
 +HT\delta\mathsf F_{\mathrm{bias}}\,,
 \label{eq:prook_ske:nu_t}
\end{align}
where $\XiT=c_{\mathrm{occ}}HS^2A\mathcal L_T$ with
$\mathcal L_T=\iota(2+\log(eT))$,
$\UpsilonT=c_{\mathrm{occ}}HS^4A\mathcal L_T$ and
$\GamSum=\Gamma(1+\log(eT))$; the constants $c_{\eps,1}$ and $c_\eps$
depend only on $\eps$.

\paragraph{Optimistic Bonus and Visitation Counts}
Since $\mu^{P_t^B,\pi_t}(s)\le\mubar_t(s)\le\mut_t(s)$, the same
learning-rate estimates as for known $P$ apply with
$\mu^{\pi_t}(s)$ replaced by $\mu^{P_t^B,\pi_t}(s)$.
Then, applying
H\"older's inequality and
Jensen's inequality gives
\begin{equation}
 \E\left[\sum_{t=1}^T V^{P_t^B,\pi_t}(s_0;b_t-\nu_t)\right]
 \lesssim_\eps H\Lsigma\LamT^{1-\al}
 \sum_s\sum_{a\ne\pi(s)}\widetilde n_T(s,a)^\al\,,
 \label{eq:sketch-unknown-bonus-count}
\end{equation}
where $\LamT=1+\eps\log(eT)$ (see \Cref{un:lem:penalty-heavy-global}). These steps are identical to those
used to bound $b_t-\nu_t$ in the known-transition sketch, so we omit them here.
As in the known-transition case, it is straightforward to show (see \Cref{un:lem:nu-optimistic})
\begin{equation}
 \E\left[\sum_{t=1}^T V^{P_t^B,\pi_t}(s_0;\nu_t)\right]
 \le\Rnu+T\delta\mathsf F_\nu\,,
 \label{eq:sketch-unknown-nu-bound}
\end{equation}
where $\Rnu=\gO_\eps(\sigma^{1/\eps}H^4S^4A\log(eHSAT)\log(eT))$.
Substituting \eqref{eq:sketch-X-condition-unknown}, \eqref{eq:prook_ske:nu_t},
\eqref{eq:sketch-unknown-bonus-count}, and \eqref{eq:sketch-unknown-nu-bound}
into
\Cref{un:lem:sketch-dilated-reduction} and using
$\XiT=c_{\mathrm{occ}}HS^2A\mathcal L_T$ gives
\begin{equation}
 \Reg(\pi)
 \lesssim_\eps H\sigma^{1/\eps}\LamT^{1-1/\eps}
 \sum_s\sum_{a\ne\pi(s)}\widetilde n_T(s,a)^{1/\eps}
 +\sigma^{1/\eps}H^{3/2}S
 \sqrt{A\mathcal L_T\Dcomp(\pi)}+\Rzero\,.
 \label{eq:sketch-unknown-main-bound}
\end{equation}
Finally, the initialization bound
$\sum_s\mu^\pi(s)\mathcal I_s\le(2/\al)HA^{1-\al}\beta_0$,
together with the additive terms in \eqref{eq:prook_ske:nu_t},
$3\Rnu$, and all confidence-failure contributions, concludes the proof.
\end{proof}

\endgroup

\clearpage
\section{Experiments}\label{app:experiments}
\begingroup

\begin{figure}[t]
\centering
\includegraphics[width=\linewidth]{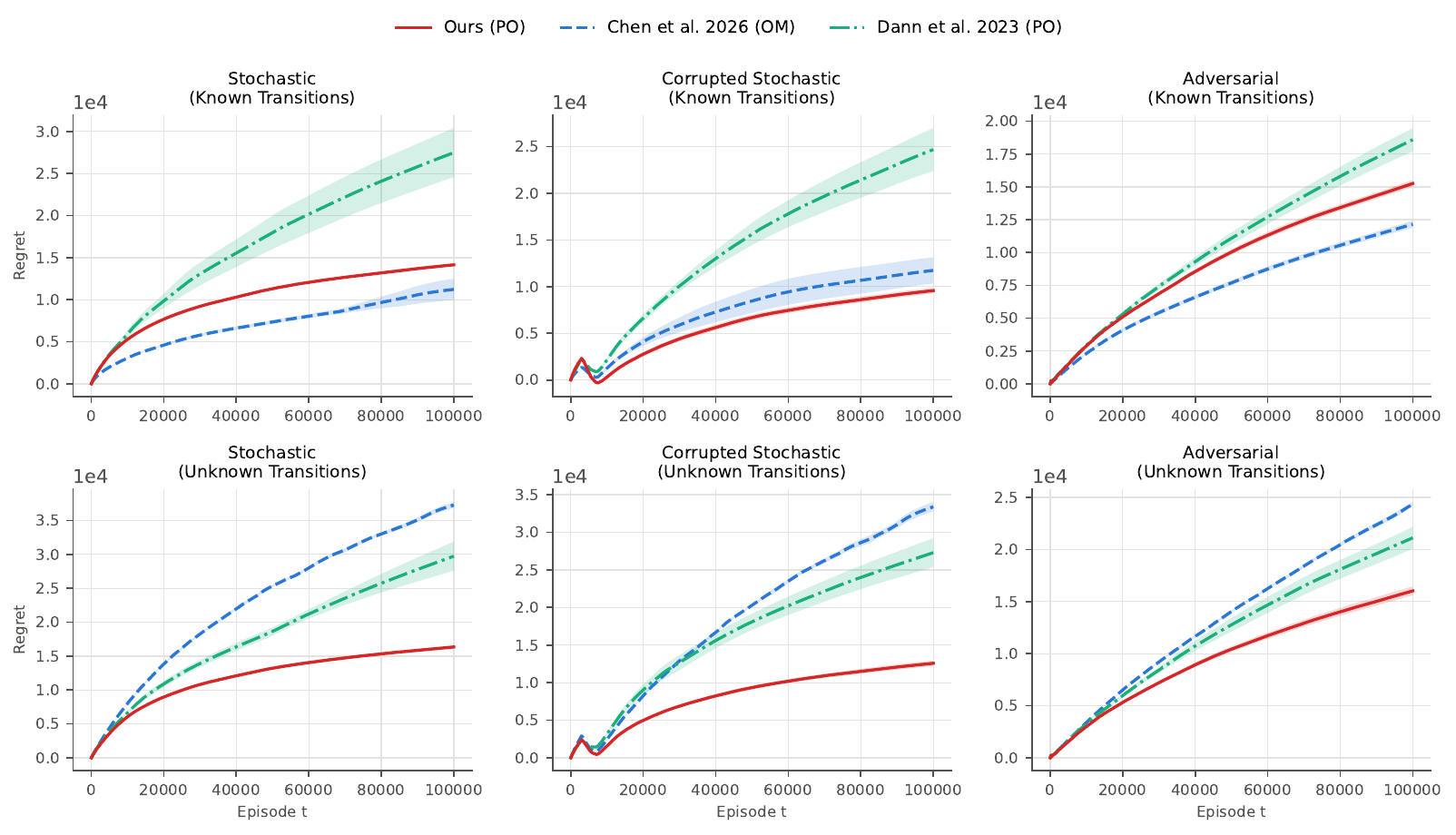}
\caption{Regret over $T=10^5$ episodes on the instance with $S=50$, $H=4$ and $A=3$ (mean $\pm$ standard error
over 10 seeds). Top: known transitions; bottom: unknown transitions.}
\label{fig:main}
\end{figure}

We present and discuss the experimental results in this section.
\paragraph{Experiment Setup}
The experiments are conducted on several instances with varying state-space sizes $S$ in both known- and unknown-transition settings. The detailed setup is as follows.
\begin{itemize}[leftmargin=2.2em]
    \item \textbf{MDP instances.} We evaluate the methods on layered episodic MDPs with $A=3$ actions, $H=4$ layers and random transitions.  The main
instance has $S=50$ states (layers of sizes $1,16,16,16,1$).
We also evaluate the methods on instances with $S\in\{10,20,100\}$.
Each loss is
$\ell_t(s,a)=m_t(s,a)+\xi$, where $\xi$ is Student-$t$ noise with $1.75$ degrees of freedom. Hence
$\mathbb{E}[|\ell|^{\varepsilon}]<\infty$ for $\varepsilon=1.5$, while the variance is infinite. The moment
bound $\sigma=\max_{s,a}\mathbb{E}[|\ell_t(s,a)|^{\varepsilon}]\approx 2.48$ is computed numerically, and
$(\varepsilon,\sigma)$ is given to all learners.
    \item \textbf{Regimes.} We consider three regimes:
(i) \emph{stochastic}, with fixed means;
(ii) \emph{corrupted stochastic}, where during the first $3{,}000$ episodes the optimal actions are made to look
suboptimal;
(iii) \emph{adversarial}, where two loss tables with different optimal policies alternate every $250$ episodes.
Each regime is run with known and with unknown transitions.
With unknown transitions, all methods use the same
Bernstein-type confidence sets.
    \item \textbf{Baselines.} We compare our HT-PPO
with the OM-based method of \citet{ChenEtAl2026}
and the PO-based method of \citet{DannWeiZimmert2023}.
We formulate the OM-FTRL step of \citet{ChenEtAl2026} using the convex optimization modeling framework CVXPY \citep{DiamondBoyd2016,AgrawalEtAl2018}, which solves it with the
interior-point conic solver Clarabel \citep{GoulartChen2026}.
For each method we tune a learning-rate scale, a bonus scale and, where
applicable, the truncation constant, with the same grid search for all methods, using $T=5\times10^4$ and 3 seeds in the stochastic and
adversarial regimes with known and unknown transitions.
Then, we use a single configuration per method for all
regimes, both transition settings and all problem sizes: the one with the smallest normalized regret averaged
over the tuning settings. We report the regret against the best fixed deterministic policy in
hindsight, over $T=10^5$ episodes, as mean $\pm$ standard error over 10 seeds.
\end{itemize}

\paragraph{Regret Comparisons}
The full regret curves of all the algorithms on the main instance with $S=50$ are shown in \Cref{fig:main}, and the regret at $T=10^5$ on instances with $S=10,20,50,100$ is shown in the top rows of \Cref{fig:scale-known,fig:scale-unknown}.
In general, when $P$ is known, the regret of our algorithm is competitive with that of the algorithm in \citet{ChenEtAl2026} in the stochastic and corrupted stochastic regimes, and our algorithm is outperformed by the algorithm of \citet{ChenEtAl2026} in the adversarial regime. However, in the unknown-transition case, on all instances with $S=10,20,50,100$ and in all three regimes, our algorithm significantly outperforms the algorithm of \citet{ChenEtAl2026}. This corroborates the improvement in our theoretical guarantees over those of \citet{ChenEtAl2026}.
The detailed comparisons are as follows.
\begin{itemize}[leftmargin=2.2em]
    \item \textbf{Known-transition case.} On the instance with $S=50$ in the known-transition case (\Cref{fig:main}, top), our algorithm slightly outperforms the OM-based algorithm of \citet{ChenEtAl2026} in the corrupted stochastic regime but is slightly outperformed by the algorithm of \citet{ChenEtAl2026} in the stochastic and adversarial regimes. In particular, our method improves over the PO baseline of \citet{DannWeiZimmert2023}
in every regime (49\%, 61\% and 18\% lower regret) and over \citet{ChenEtAl2026} in the corrupted stochastic regime
(18\% lower). In the stochastic and adversarial regimes, its regret is about 25\% above that of
\citet{ChenEtAl2026}.
Besides, our method is markedly more stable than that of \citet{ChenEtAl2026}:
in the stochastic and corrupted
regimes with known transitions, the standard error for the method of \citet{ChenEtAl2026} is 4--7 times larger.

On all instances with $S$ varying in $\{10,20,50,100\}$, with known transitions (top row of \Cref{fig:scale-known}), our method performs similarly to the method of \citet{ChenEtAl2026} for small $S$
and better in the corrupted regime up to $S=50$.
In contrast, in the adversarial regime, the regret of the method of \citet{ChenEtAl2026} is smaller than ours for all $S\in \{10,20,50,100\}$.

\item \textbf{Unknown-transition case.}
On the instance with $S=50$ in the unknown-transition case, our algorithm significantly outperforms the algorithm of \citet{ChenEtAl2026} in all regimes.
In specific, compared with \citet{ChenEtAl2026}, it reduces the final regret by 56\% (stochastic), 62\% (corrupted) and
34\% (adversarial); compared with \citet{DannWeiZimmert2023}, the reductions are 45\%, 54\% and 24\%.

On all instances with $S\in\{10,20,50,100\}$, with unknown transitions (top row of \Cref{fig:scale-unknown}), our method has the lowest regret for every $S$ in every
regime. Its regret is
0.36--0.48, 0.09--0.48 and 0.57--0.70 times that of \citet{ChenEtAl2026} in the stochastic, corrupted and
adversarial regimes, respectively.
\end{itemize}

\begin{figure}[!tbp]
\centering
\includegraphics[width=\linewidth]{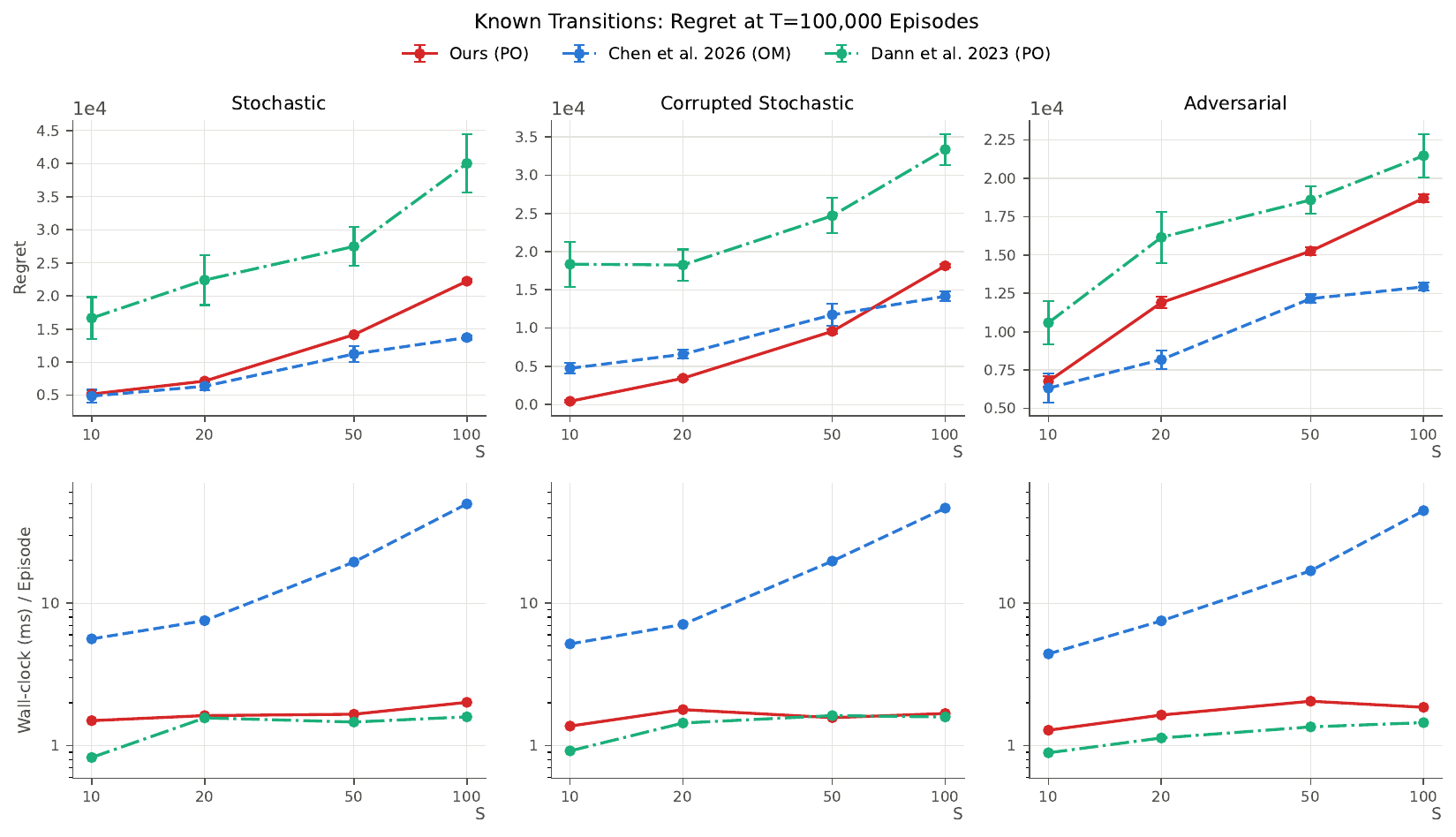}
\caption{Scaling with the number of states $S$ ($H=4$, $A=3$) with known transitions. Top: regret after
$T=10^5$ episodes (mean $\pm$ standard error over 10 seeds). Bottom: per-episode wall-clock time in milliseconds
(logarithmic scale).
}
\label{fig:scale-known}
\end{figure}
\begin{figure}[!tbp]
\centering
\includegraphics[width=\linewidth]{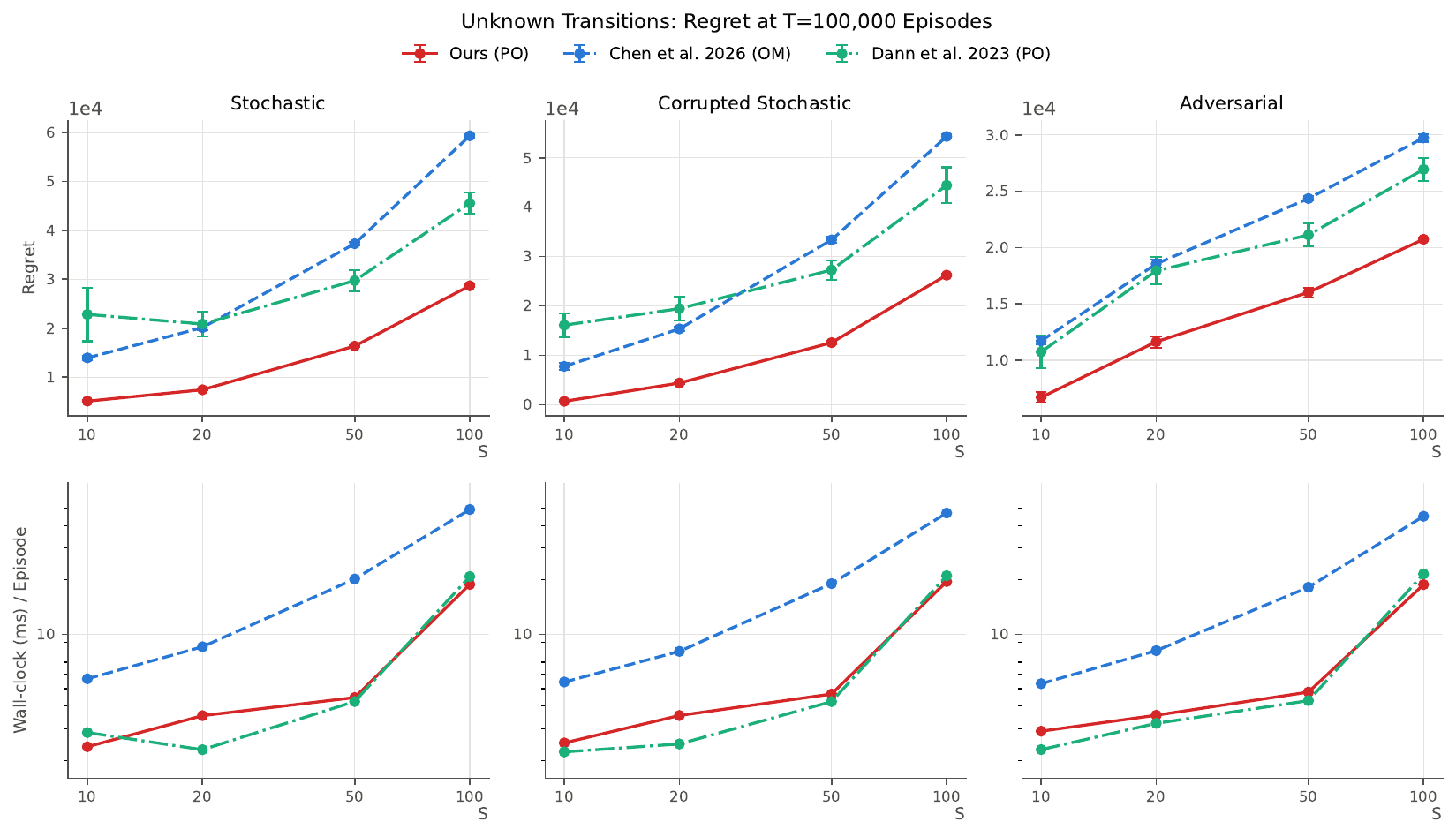}
\caption{Scaling with the number of states $S$ ($H=4$, $A=3$) with unknown transitions. Top: regret after
$T=10^5$ episodes (mean $\pm$ standard error over 10 seeds). Bottom: per-episode wall-clock time in milliseconds
(logarithmic scale).}
\label{fig:scale-unknown}
\end{figure}

\paragraph{Comparisons of Computational Efficiency}
In terms of computation (bottom rows of \Cref{fig:scale-known,fig:scale-unknown}), our method only performs
closed-form statewise updates. Its per-episode wall-clock time is comparable to that of \citet{DannWeiZimmert2023}.
With known transitions, our method and the method of \citet{DannWeiZimmert2023} are 3--4 times faster than the method of \citet{ChenEtAl2026} at $S=10$ and 24--28 times faster at
$S=100$, since the method of \citet{ChenEtAl2026} solves a constrained convex program over the occupancy polytope in every
episode. With unknown transitions, our method and the method of \citet{DannWeiZimmert2023} are still 2--4.5 times faster.

\FloatBarrier  %
\endgroup

\clearpage

\section{Proofs for the Known-transition Case}\label{app:known}
Let $c_{\mathrm{cnt},\eps}\coloneq 3 (5^{1-\al}c_\beta+2K_{\mathrm{ht}}c_\beta^{1-\eps} ) = \gO_{\eps}(1)$.
Recall from Section~\ref{sec:preliminaries} that
$\Lsigma=\sigma^{1/\eps}$, and from Section~\ref{un:sec:algorithm} that $K_{\mathrm{saf}}=\frac{2^{12}\eps^2}{\eps-1}
+2^{26-12\eps}+1$, and $\Gamma
=
\left\lceil
 e^\eps K_{\mathrm{saf}}^\eps H^{2\eps}A^{\eps-1}
\right\rceil$.
For ease of presentation, we define the following shorthand notation.
Let $\GamSum\coloneq \Gamma\bigl(1+\log(eT)\bigr)$ and $\LamT\coloneq 1+\eps\log(eT)$. Then $\sum_{t=1}^T\gamma_t\le\GamSum$.
Let $\mathcal L_T\coloneq\log\!\bigl(16HS^2A\Tbar^{66}\bigr)(2+\log(eT))$,
where we recall from Section~\ref{un:sec:algorithm} that $\Tbar=\max\{2,T\}$.
Define
\begin{align*}
\Rlow
\coloneq HA^{1-\al}(\beta_0+2^\al c_\beta H\Lsigma)/\al
+20SH\Lsigma\GamSum
=\gO_{\eps}\!\left(
\sigma^{\frac{1}{\eps}}\left[
H^4A^{2-\frac{2}{\eps}}+SH^{2\eps+1}A^{\eps-1}\log T
\right]\right)\,.
\end{align*}
\begin{theorem}[Formal Version of \Cref{kn:thm:master} for Known Transitions]
\label{kn:thm:master:formal}
Under \Cref{pre:ass:moment}, HT-PPO (\Cref{un:alg:uob-htpo}) satisfies, for every deterministic policy $\pi$,
\begin{equation}
\label{kn:eq:master-bound:formal}
\Reg(\pi)
\le
c_{\mathrm{cnt},\eps} H\Lsigma\LamT^{1-\al}
\sum_{s\in\cS\setminus\cS_H}
\sum_{a\ne\pi(s)}
\widetilde n_T(s,a)^\al
+\Rlow \,.
\end{equation}
\end{theorem}

For the self-bounding result under \Cref{pre:def:selfbound}, recall from Section~\ref{sec:introduction} that
\begin{equation}
\label{kn:eq:Wdelta}
\omega_{1/\eps}(\Delta)
= \sum_{s\in\cS\setminus\cS_H}
\sum_{a\ne\pi^\star(s)}
\Delta(s,a)^{-\frac{1}{\eps-1}}\,.
\end{equation}
Define
\begin{align}
\AT
&\coloneq c_{\mathrm{cnt},\eps} H\Lsigma\LamT^{1-\al}\,,
\label{kn:eq:AT}\\
\mathcal U
&\coloneq \AT^{\frac{1}{1-\al}}\omega_{1/\eps}(\Delta)
=\AT^{\frac{\eps}{\eps-1}}\omega_{1/\eps}(\Delta)\,,
\label{kn:eq:Ueps}\\
\mathsf R_{\mathrm{infl}}
&\coloneq \AT(SA)^{1-\al}(S\GamSum)^\al=\gO_{\eps}\!\left(
\sigma^{\frac{1}{\eps}}H^3SA^{2-\frac{2}{\eps}}\log T
\right)
\,,
\label{kn:eq:Rbar}\\*
\Rbar
&
\coloneq \Rlow+\mathsf R_{\mathrm{infl}}
=\gO_{\eps}\!\left(
\sigma^{\frac{1}{\eps}}H^3S\left[
A^{2-\frac{2}{\eps}}+H^{2\eps-2}A^{\eps-1}
\right]\log T\right)
\,.
\notag
\end{align}

\begin{theorem}[Formal Version of \Cref{kn:thm:regret} for Known Transitions]
\label{kn:thm:regret:formal}
Under \Cref{pre:ass:moment} and known transitions, HT-PPO (\Cref{un:alg:uob-htpo}) satisfies, for every adaptive adversarial loss sequence,
\begin{align}
\max_{\pi}\Reg(\pi)
= \gO_\eps \left(
\sigma^{\frac{1}{\eps}}H^{1+\frac{1}{\eps}}
(SA)^{1-\frac{1}{\eps}}T^{\frac{1}{\eps}}
\LamT^{1-\frac{1}{\eps}}
\right)
+\Rbar
\label{kn:eq:adv-explicit:formal}
\,.
\end{align}

Suppose the environment satisfies the $(\pi^\star,\Delta,\mathcal{C})$ self-bounding condition in \Cref{pre:def:selfbound}. Then
\begin{equation}
\label{kn:eq:selfbound-result:formal}
\Reg(\pi^\star)
=
\gO_\eps
\left(
\mathcal U+\mathcal U^{1-\frac{1}{\eps}}\mathcal{C}^{\frac{1}{\eps}}+\Rbar
\right) \,.
\end{equation}
\end{theorem}

\subsection{Proof of the Main Results}
\label{kn:sec:proof-main}
\subsubsection{Proof of the Master Bound}
\label{kn:sec:master-proof}
\label{kn:sec:local-to-global}
\label{kn:sec:local-regret}
\begin{proof}[Proof of \Cref{kn:thm:master:formal}]
Fix an arbitrary deterministic comparator policy $\pi$.
All state sums below range over nonterminal
states, and all occupancies use the true kernel $P$.
Recall $p_{t,s}=\pi_t(\cdot\mid s)$ and write
$B_t^\pi(s)\coloneq B_t(s,\pi(s))$,
$\overline B_t(s)\coloneq\ip{p_{t,s}}{B_t(s,\cdot)}$, and
$\kappa_H\coloneq1+1/H$.
We start with the regret decomposition:
\begin{align}
\Reg(\pi)
&=\E\left[\sum_{t=1}^T
\bigl(V_t^{\pi_t}(s_0)-V_t^\pi(s_0)\bigr)\right]
=\E\left[\sum_{t,s}\mu^\pi(s)
\ip{p_{t,s}-e_{\pi(s)}}{\bar Q_t(s,\cdot)}\right]
\notag\\*
&=\sum_s\mu^\pi(s)
\bigl(\mathsf{Loc}^\pi(s)+\mathsf{Bon}^\pi(s)\bigr)\,,
\label{kn:eq:master-regret-decomposition}
\end{align}
where
\begin{align*}
\mathsf{Loc}^\pi(s)
&\coloneq\E\left[\sum_{t=1}^T
\ip{p_{t,s}-e_{\pi(s)}}{\bar Q_t(s,\cdot)-B_t(s,\cdot)}\right]\,,\\
\mathsf{Bon}^\pi(s)
&\coloneq\E\left[\sum_{t=1}^T
\ip{p_{t,s}-e_{\pi(s)}}{B_t(s,\cdot)}\right]
=\E\left[\sum_{t=1}^T\bigl(\overline B_t(s)-B_t^\pi(s)\bigr)\right]\,.
\end{align*}
The second equality in \eqref{kn:eq:master-regret-decomposition} is
the performance difference identity: centering $Q_t^{\pi_t}(s,\cdot)$
by $V_t^{\pi_t}(s)\one$ leaves the inner product unchanged because
$\ip{p_{t,s}-e_{\pi(s)}}{\one}=0$.
Our goal is to bound $\mathsf{Loc}^\pi(s)$ by the local bonus
$b_t(s)+\overline B_t(s)/H$, an initial regularizer term, and the
estimator bias.  The bonus recursion will then cancel the
comparator-weighted contribution of $\mathsf{Bon}^\pi(s)$.

Recall the estimator-mean discrepancy and clipping-bias vector:
\begin{equation}
r_t(s,a)=\bar Q_t(s,a)-\Et[\widetilde Q_t(s,a)]
=\frac{\gamma_t}{\mut_t(s)}\bar Q_t(s,a)\,,
\label{kn:eq:r-def}
\end{equation}
where the last equality follows from \eqref{kn:eq:est-mean}, and
$\tau_t(s,\cdot)=\Et[\widetilde Q_t(s,\cdot)-\widehat Q_t(s,\cdot)]$.
The definition \eqref{un:eq:g-def} gives the exact vector identity
\begin{equation}
\bar Q_t(s,\cdot)-B_t(s,\cdot)
=\Et[g_t(s,\cdot)]+\tau_t(s,\cdot)+d_t(s,\cdot)
+r_t(s,\cdot)+C_t(s,\cdot)\,.
\label{kn:eq:local-decomp}
\end{equation}
Since $p_{t,s}-e_{\pi(s)}$ is $\cF_{t-1}$-measurable, taking its
inner product with this identity and applying the tower property yields
\begin{equation}
\mathsf{Loc}^\pi(s)
=\mathsf{FTRL\text{-}Regret}^\pi(s)
+\mathsf{Clipping\text{-}Bias}^\pi(s)
+\mathsf{Estimator\text{-}Bias}^\pi(s)\,,
\label{kn:eq:master-local-decomposition}
\end{equation}
with the same three terms as in the proof sketch:
\begin{align*}
\mathsf{FTRL\text{-}Regret}^\pi(s)
&\coloneq\E\left[\sum_{t=1}^T\ip{p_{t,s}-e_{\pi(s)}}{g_t(s,\cdot)}\right]\,,\\
\mathsf{Clipping\text{-}Bias}^\pi(s)
&\coloneq\E\left[\sum_{t=1}^T\ip{p_{t,s}-e_{\pi(s)}}{\tau_t(s,\cdot)+d_t(s,\cdot)}\right]\,,\\
\mathsf{Estimator\text{-}Bias}^\pi(s)
&\coloneq\E\left[\sum_{t=1}^T\ip{p_{t,s}-e_{\pi(s)}}{r_t(s,\cdot)+C_t(s,\cdot)}\right]\,.
\end{align*}

\paragraph{Bounding $\mathsf{FTRL\text{-}Regret}^\pi(s)$}
Fix $s$ and let $\widetilde p_{t+1}$ be the lookahead iterate in
\eqref{aux:eq:lookahead-point}, with the current inverse learning rate
$\beta_t(s)$.  Define its stability contribution by
\begin{equation*}
\mathsf S_t(s)\coloneq
\ip{p_{t,s}-\widetilde p_{t+1}}{g_t(s,\cdot)}
-\beta_t(s)D_{\psi_\al}(\widetilde p_{t+1},p_{t,s})\,.
\end{equation*}
The clock \eqref{un:eq:clock} makes $\beta_t(s)$ nondecreasing.
Thus \Cref{aux:lem:ftrl-decomp}, specifically
\eqref{aux:eq:ftrl-vertex} with comparator $e_{\pi(s)}$, gives
the pathwise inequality
\begin{equation}
\sum_{t=1}^T\ip{p_{t,s}-e_{\pi(s)}}{g_t(s,\cdot)}
\le\beta_1(s)h_1(s)
+\sum_{t=2}^T(\beta_t(s)-\beta_{t-1}(s))h_t(s)
+\sum_{t=1}^T\mathsf S_t(s)\,.
\label{kn:eq:expanded-one-state-ftrl}
\end{equation}
Taking expectations and applying the conditional stability bound in
\Cref{kn:lem:conditional-stability} to each $\mathsf S_t(s)$ yields
\begin{align}
\mathsf{FTRL\text{-}Regret}^\pi(s)
&\le\E[\beta_1(s)h_1(s)]
+\E\left[\sum_{t=2}^T(\beta_t(s)-\beta_{t-1}(s))h_t(s)\right]
\notag\\
&\quad+\E\left[\sum_{t=1}^T\left[
\frac{64}{1-\al}k_\al^{2-\eps}\Sigma_t(s)\beta_t(s)^{1-\eps}z_t(s)
+\nu_t(s)+\frac{\overline B_t(s)}H\right]\right]\,.
\label{kn:eq:expanded-one-state-after-stability}
\end{align}

\paragraph{Bounding $\mathsf{Clipping\text{-}Bias}^\pi(s)$}
\Cref{kn:lem:clipping-compensation} gives
$|\tau_t(s,a)|\le d_t(s,a)$, hence
$0\le\tau_t(s,a)+d_t(s,a)\le2d_t(s,a)$.
For $a^{\star}=\pi(s)$, the comparator coordinate has coefficient
$p_{t,s,a^{\star}}-1\le0$, so
\begin{equation*}
\ip{p_{t,s}-e_{a^{\star}}}{\tau_t(s,\cdot)+d_t(s,\cdot)}
\le2\sum_{a\ne a^{\star}}p_{t,s,a}d_t(s,a)
\le4k_\al^{1-\eps}\Sigma_t(s)\beta_t(s)^{1-\eps}z_t(s)\,.
\end{equation*}
The last inequality is \eqref{kn:eq:tail-z-bound}, obtained by
substituting the clipping thresholds and compensation $d_t$.
Consequently,
\begin{equation}
\mathsf{Clipping\text{-}Bias}^\pi(s)
\le4k_\al^{1-\eps}\E\left[\sum_{t=1}^T
\Sigma_t(s)\beta_t(s)^{1-\eps}z_t(s)\right]\,.
\label{kn:eq:expanded-one-state-after-clipping}
\end{equation}
The heavy-tail coefficients in
\eqref{kn:eq:expanded-one-state-after-stability} and
\eqref{kn:eq:expanded-one-state-after-clipping} obey
\begin{equation}
\frac{64}{1-\al}k_\al^{2-\eps}+4k_\al^{1-\eps}
=5\cdot 64^{\eps-1}(1-\al)^{1-\eps}
\le320(1-\al)^{1-\eps}\le K_{\mathrm{ht}}\,,
\label{kn:eq:expanded-one-state-coefficient}
\end{equation}
using $k_\al=(1-\al)/64$, $1<\eps\le2$, and
$K_{\mathrm{ht}}=2^{14}(1-\al)^{1-\eps}$.
Thus the changing-rate term, both heavy-tail terms, and $\nu_t(s)$
are bounded by $b_t(s)$ as defined in \eqref{un:eq:b-local}.
Substituting these bounds into \eqref{kn:eq:master-local-decomposition}
proves the one-state inequality
\begin{equation}
\mathsf{Loc}^\pi(s)
\le\E[\beta_1(s)h_1(s)]
+\E\left[\sum_{t=1}^T\left(b_t(s)+\frac{\overline B_t(s)}H\right)\right]
+\mathsf{Estimator\text{-}Bias}^\pi(s)\,.
\label{kn:eq:one-state}
\end{equation}
The same argument holds for every comparator action $a^{\star}$.

We now substitute \eqref{kn:eq:one-state} into
\eqref{kn:eq:master-regret-decomposition} and combine its
$\overline B_t(s)/H$ term with $\mathsf{Bon}^\pi(s)$:
\begin{equation}
\Reg(\pi)\le\mathcal I_0(\pi)
+\E\left[\sum_{t=1}^T\mathcal D_t(\pi)\right]+\mathsf S(\pi)\,,
\label{kn:eq:master-before-dilation}
\end{equation}
where $\mathcal I_0(\pi)\coloneq
\E\left[\sum_s\mu^\pi(s)\beta_1(s)h_1(s)\right]$,
$\mathsf S(\pi)\coloneq\sum_s\mu^\pi(s)
\mathsf{Estimator\text{-}Bias}^\pi(s)$, and
$\mathcal D_t(\pi)\coloneq\sum_s\mu^\pi(s)
[b_t(s)+\kappa_H\overline B_t(s)-B_t^\pi(s)]$.
The bonus recursion \eqref{un:eq:B-recursion} and the comparator
occupancy flow cancel all noninitial terms:
\begin{equation*}
\mathcal D_t(\pi)
=\kappa_H\left[\sum_s\mu^\pi(s)\overline B_t(s)
-\sum_{s\ne s_0}\mu^\pi(s)\overline B_t(s)\right]
=\kappa_H\overline B_t(s_0)\,.
\end{equation*}
Unrolling the same recursion under $\pi_t$, using $b_t\ge0$ and
$\kappa_H^H<e<3$, gives
$\mathcal D_t(\pi)\le3V^{\pi_t}(s_0;b_t)$.
These are precisely the cancellation and unrolling steps of
\Cref{kn:lem:dilated} in \Cref{aux:sec:dilated-reduction}.
Therefore,
\begin{equation}
\Reg(\pi)\le\mathcal I_0(\pi)
+3\E\left[\sum_{t=1}^T V^{\pi_t}(s_0;b_t)\right]+\mathsf S(\pi)\,.
\label{kn:eq:master-after-dilation}
\end{equation}

\paragraph{Bounding $\mathsf{Estimator\text{-}Bias}^\pi(s)$}
As in the proof sketch, introduce the auxiliary loss
$\mathcal L_t^{\mathrm{bias}}(s,a)=r_t(s,a)+C_t(s,a)+c_t(s)$
and its Bellman residual
$\zeta_t(s,a)=\mathcal L_t^{\mathrm{bias}}(s,a)
-\E_{P,\pi_t}[\mathcal L_t^{\mathrm{bias}}(s',a')\mid s,a]$.
\Cref{kn:lem:signed-bias} proves $\zeta_t\ge0$ and identifies
$\mathcal L_t^{\mathrm{bias}}$ as the $Q$-function of $\pi_t$
for loss $\zeta_t$.  Adding the action-independent $c_t(s)$ to
the inner product has no effect.  The performance difference identity
and \eqref{kn:eq:signed-bias-global} therefore give
\begin{align}
\mathsf S(\pi)
&=\E\left[\sum_{t,s}\mu^\pi(s)
\ip{p_{t,s}-e_{\pi(s)}}{\mathcal L_t^{\mathrm{bias}}(s,\cdot)}\right]
=\E\left[\sum_{t,s,a}
\bigl(\mu^{\pi_t}(s,a)-\mu^\pi(s,a)\bigr)\zeta_t(s,a)\right]
\notag\\
&\le4\E\left[\sum_{t,s}\mu^{\pi_t}(s)c_t(s)\right]
\le8SH\Lsigma\sum_{t=1}^T\gamma_t\,.
\label{kn:eq:expanded-global-bias-sum}
\end{align}
Substitution into \eqref{kn:eq:master-after-dilation} gives
\begin{equation}
\Reg(\pi)\le\mathcal I_0(\pi)
+8SH\Lsigma\sum_{t=1}^T\gamma_t
+3\E\left[\sum_{t=1}^T V^{\pi_t}(s_0;b_t)\right]\,.
\label{kn:eq:expanded-master-start}
\end{equation}

\paragraph{Bounding $V^{\pi_t}(s_0;b_t)$}
The two components of this scalar value are controlled separately.
\Cref{kn:lem:nu-global} gives
$\E\left[\sum_tV^{\pi_t}(s_0;\nu_t)\right]\le4SH\Lsigma\GamSum$.
For $b_t-\nu_t$, the comparator-removal and clock estimates in the
proof of \Cref{kn:prop:bonus-count}, specifically
\eqref{kn:eq:expanded-bonus-two-components}, give
\begin{equation*}
\E\left[\sum_{t=1}^T V^{\pi_t}(s_0;b_t-\nu_t)\right]
\le\left(5^{1-\al}c_\beta+2K_{\mathrm{ht}}c_\beta^{1-\eps}\right)
H\Lsigma\LamT^{1-\al}
\sum_s\sum_{a\ne\pi(s)}\widetilde n_T(s,a)^\al\,.
\end{equation*}
Adding the two bounds is \eqref{kn:eq:bonus-count}.
Using $\sum_t\gamma_t\le\GamSum$ and
$c_{\mathrm{cnt},\eps}=3(5^{1-\al}c_\beta
+2K_{\mathrm{ht}}c_\beta^{1-\eps})$ in
\eqref{kn:eq:expanded-master-start} now yields
\begin{equation}
\Reg(\pi)\le
c_{\mathrm{cnt},\eps}H\Lsigma\LamT^{1-\al}
\sum_s\sum_{a\ne\pi(s)}\widetilde n_T(s,a)^\al
+\mathcal I_0(\pi)+20SH\Lsigma\GamSum\,.
\label{kn:eq:expanded-master-after-bonus}
\end{equation}
It remains to bound the initial regularizer term retained above.
Since $\gamma_1=1$, we have $1\le\mut_1(s)\le2$ and
$G_1(s)=1+\mut_1(s)^{1-\eps}\le2$, so
$\beta_1(s)\le\beta_0+2^\al c_\beta H\Lsigma$.
Concavity gives $\sum_a p_{1,s,a}^\al\le A^{1-\al}$ and hence
$h_1(s)\le A^{1-\al}/\al$.  Using $\sum_s\mu^\pi(s)=H$, we obtain
\begin{equation*}
\mathcal I_0(\pi)
\le\frac{HA^{1-\al}}\al
\bigl(\beta_0+2^\al c_\beta H\Lsigma\bigr)\,.
\end{equation*}
Inserting this into \eqref{kn:eq:expanded-master-after-bonus} and
using the definition of $\Rlow$ proves
\eqref{kn:eq:master-bound:formal}.
\end{proof}

\subsubsection{Adversarial Specialization}

\begin{proof}[Proof of \eqref{kn:eq:adv-explicit:formal}]
Fix a deterministic comparator policy $\pi$.  For every realization of the
algorithm, the total inflated state-action mass is
\begin{align}
\sum_{s,a}\sum_{t=1}^T
\mut_t(s){p_{t,s,a}}
&=
\sum_{t=1}^T\sum_s\mut_t(s)
\sum_a{p_{t,s,a}}
\notag\\
&=
\sum_{t=1}^T\sum_s
\bigl(\mu^{\pi_t}(s)+\gamma_t\bigr)
\notag\\
&=
\sum_{t=1}^T\sum_s\mu^{\pi_t}(s)
+S\sum_{t=1}^T\gamma_t
=HT+S\sum_{t=1}^T\gamma_t
\notag\\
&\le HT+S\GamSum\,.
\label{kn:eq:expanded-adversarial-mass-5}
\end{align}
Here the equalities use $\sum_a{p_{t,s,a}}=1$, the definition of $\mut_t(s)$ in Section~\ref{un:sec:algorithm}, and the occupancy identity $\sum_s\mu^{\pi_t}(s)=H$ for the layered model in Section~\ref{sec:preliminaries}; the inequality uses $\sum_t\gamma_t\le\GamSum$ from Section~\ref{sec:analysis}.

According to the definition of $\widetilde n_T(s,a)$ in
Section~\ref{sec:analysis}, taking expectations in
\eqref{kn:eq:expanded-adversarial-mass-5} gives
\begin{align}
\sum_{s,a}\widetilde n_T(s,a)
&=
\E\left[
\sum_{s,a}\sum_{t=1}^T
\mut_t(s){p_{t,s,a}}
\right]
\le HT+S\GamSum\,.
\label{kn:eq:expanded-adversarial-count-mass}
\end{align}
Let
$\mathcal I_\pi\coloneq \{(s,a):a\ne\pi(s)\}$.  The set
$\mathcal I_\pi$ has at most $SA$ elements.  H\"older's inequality with
exponents $1/\al$ and $1/(1-\al)$ therefore yields
\begin{align}
\sum_{s}\sum_{a\ne\pi(s)}\widetilde n_T(s,a)^\al
&=
\sum_{(s,a)\in\mathcal I_\pi}
\widetilde n_T(s,a)^\al\cdot1
\le
\left(
\sum_{(s,a)\in\mathcal I_\pi}
\widetilde n_T(s,a)
\right)^\al
|\mathcal I_\pi|^{1-\al}
\notag\\
&\le
(SA)^{1-\al}
\left(
\sum_{s,a}\widetilde n_T(s,a)
\right)^\al
\notag\\
&\le
(SA)^{1-\al}(HT+S\GamSum)^\al\,.
\label{kn:eq:expanded-adversarial-holder-4}
\end{align}
The penultimate inequality uses nonnegative counts and $|\mathcal I_\pi|\le SA$, and the last applies \eqref{kn:eq:expanded-adversarial-count-mass}.

Substituting \eqref{kn:eq:expanded-adversarial-holder-4} into the complete
master bound \eqref{kn:eq:master-bound:formal} gives
\begin{align}
\Reg(\pi)
&\le
c_{\mathrm{cnt},\eps} H\Lsigma\LamT^{1-\al}
(SA)^{1-\al}(HT+S\GamSum)^\al
+\Rlow\,.
\label{kn:eq:expanded-adversarial-fixed-comparator}
\end{align}
The right-hand side of
\eqref{kn:eq:expanded-adversarial-fixed-comparator} is independent of $\pi$.
Taking the maximum over deterministic comparators gives the first inequality in
\eqref{kn:eq:adv-explicit:formal}.

To retain all additive terms, use $0<\al<1$ and subadditivity:
\begin{align*}
\AT(SA)^{1-\al}(HT+S\GamSum)^\al+\Rlow
&\le \AT(SA)^{1-\al}(HT)^\al
   +\AT(SA)^{1-\al}(S\GamSum)^\al+\Rlow\\
&=\AT(SA)^{1-\al}(HT)^\al+\Rbar\,.
\end{align*}
The second equality is exactly the definition of
$\mathsf R_{\mathrm{infl}}$ and $\Rbar$ in \eqref{kn:eq:Rbar}.
Substituting $\AT=c_{\mathrm{cnt},\eps}H\Lsigma\LamT^{1-\al}$
and $\al=1/\eps$ proves \eqref{kn:eq:adv-explicit:formal}.
In particular, the inflated-count contribution cannot simply be dropped
on the grounds that it is logarithmic in $T$.
\end{proof}

\subsubsection{Self-bounding Specialization}

We use two elementary inequalities.

\begin{lemma}[Gap-weighted H\"older inequality]
\label{kn:lem:gap-holder}
Let $n_i\ge0$ and $\Delta_i>0$. Then
\begin{equation}
\label{kn:eq:gap-holder}
\sum_i n_i^{\frac{1}{\eps}}
\le
\left(\sum_i\Delta_i n_i\right)^{\frac{1}{\eps}}
\left(\sum_i\Delta_i^{-\frac{1}{\eps-1}}\right)^{\frac{\eps-1}{\eps}}\,.
\end{equation}
\end{lemma}

\begingroup
\begin{proof}
Write $n_i^{1/\eps}=(\Delta_i n_i)^{1/\eps}\Delta_i^{-1/\eps}$.
H\"older's inequality with conjugate exponents $\eps$ and
$\eps/(\eps-1)$ gives
\[
\sum_i(\Delta_i n_i)^{1/\eps}\Delta_i^{-1/\eps}
\le\left(\sum_i\Delta_i n_i\right)^{1/\eps}
   \left(\sum_i\Delta_i^{-1/(\eps-1)}\right)^{(\eps-1)/\eps}\,.
\]
\end{proof}
\endgroup

\begin{lemma}[Solving the self-bounding inequality]
\label{kn:lem:solve-selfbound}
Let $\al\in(0,1)$ and $x,D,\mathcal{C},R\ge0$. If
\begin{equation}
\label{kn:eq:abstract-selfbound}
x\le D(x+\mathcal{C})^\al+R\,,
\end{equation}
then
\begin{equation}
\label{kn:eq:abstract-solved}
x\le c_\al\left(
D^{\frac{1}{1-\al}}+D \mathcal{C}^\al+R
\right)\,,
\end{equation}
for a constant $c_\al$ depending only on $\al$.
\end{lemma}

\begingroup
\begin{proof}
Subadditivity gives $(x+\mathcal C)^\al\le x^\al+\mathcal C^\al$.
Young's inequality, with conjugate exponents $1/\al$ and $1/(1-\al)$,
gives the absorption bound
\[
Dx^\al
\le\frac{x}{2}
 +(1-\al)2^{\al/(1-\al)}D^{1/(1-\al)}\,.
\]
Substitute these two inequalities into \eqref{kn:eq:abstract-selfbound}
and move $x/2$ to the left:
\[
x\le2(1-\al)2^{\al/(1-\al)}D^{1/(1-\al)}
     +2D\mathcal C^\al+2R\,.
\]
Taking $c_\al=2\max\{(1-\al)2^{\al/(1-\al)},1\}$ proves the claim.
\end{proof}
\endgroup

\begin{proof}[Proof of \eqref{kn:eq:selfbound-result:formal}]
The right-hand side of \eqref{kn:eq:selfbound-result:formal} is nonnegative.  If
$\Reg(\pi^\star)<0$, the claimed inequality holds immediately.  We may
therefore assume
\begin{equation}
\Reg(\pi^\star)\ge0\,.
\label{kn:eq:expanded-selfbound-nonnegative-regret}
\end{equation}
The self-bounding condition \eqref{pre:eq:selfbound} and nonnegativity of the
gap sum also imply
$\Reg(\pi^\star)+\mathcal{C}\ge0$, so every fractional power below is well defined.

For every suboptimal pair $a\ne\pi^\star(s)$, define the expected floor
count
$f_T(s,a) \coloneq \E\left[ \sum_{t=1}^T\gamma_t{p_{t,s,a}} \right]$.
According to the definition of $\widetilde n_T(s,a)$ in
Section~\ref{sec:analysis}, substituting
$\mut_t(s)=\mu^{\pi_t}(s)+\gamma_t$ gives the exact identity
\begin{align*}
\widetilde n_T(s,a)
&=
\E\left[
\sum_{t=1}^T
\bigl(\mu^{\pi_t}(s)+\gamma_t\bigr)
{p_{t,s,a}}
\right]
\\
&=
\E\left[
\sum_{t=1}^T\mu^{\pi_t}(s){p_{t,s,a}}
\right]
+
\E\left[
\sum_{t=1}^T\gamma_t{p_{t,s,a}}
\right]
=n_T(s,a)+f_T(s,a)\,.
\end{align*}
Since $0<\al<1$, subadditivity of $x\mapsto x^\al$ gives
\begin{equation}
\widetilde n_T(s,a)^\al
=\bigl(n_T(s,a)+f_T(s,a)\bigr)^\al
\le n_T(s,a)^\al+f_T(s,a)^\al\,.
\label{kn:eq:count-split}
\end{equation}

We next bound the complete sum of floor counts.  Using
$\sum_a{p_{t,s,a}}=1$ and then the bound $\sum_{t=1}^T\gamma_t\le\GamSum$ in Section~\ref{sec:analysis},
\begin{align}
\sum_s\sum_{a\ne\pi^\star(s)}f_T(s,a)
&=
\sum_s\sum_{a\ne\pi^\star(s)}
\E\left[
\sum_{t=1}^T\gamma_t{p_{t,s,a}}
\right]
\notag\\
&\le
\sum_s\E\left[
\sum_{t=1}^T\gamma_t
\sum_{a\in\cA}{p_{t,s,a}}
\right]
=S\sum_{t=1}^T\gamma_t
\le S\GamSum\,.
\label{kn:eq:expanded-selfbound-floor-mass-3}
\end{align}
There are at most $SA$ suboptimal state-action pairs.  H\"older's
inequality therefore gives
\begin{align}
\sum_s\sum_{a\ne\pi^\star(s)}f_T(s,a)^\al
&\le
(SA)^{1-\al}
\left(
\sum_s\sum_{a\ne\pi^\star(s)}f_T(s,a)
\right)^\al
\label{kn:eq:expanded-selfbound-floor-holder-1}\\
&\le
(SA)^{1-\al}(S\GamSum)^\al\,.
\label{kn:eq:floor-count-bound}
\end{align}
Inequality \eqref{kn:eq:floor-count-bound} substitutes the total floor-count estimate \eqref{kn:eq:expanded-selfbound-floor-mass-3} into \eqref{kn:eq:expanded-selfbound-floor-holder-1}.

Apply the master bound \eqref{kn:eq:master-bound:formal} with comparator
$\pi^\star$, substitute \eqref{kn:eq:count-split} for every suboptimal pair,
and then substitute \eqref{kn:eq:floor-count-bound} into the entire floor
sum.  Using the definitions \eqref{kn:eq:AT} and \eqref{kn:eq:Rbar}, the complete
calculation is
\begin{align}
\Reg(\pi^\star)
&\le
\AT
\sum_s\sum_{a\ne\pi^\star(s)}
\widetilde n_T(s,a)^\al
+\Rlow
\notag\\
&\le
\AT
\sum_s\sum_{a\ne\pi^\star(s)}n_T(s,a)^\al
+\AT
\sum_s\sum_{a\ne\pi^\star(s)}f_T(s,a)^\al
+\Rlow
\notag\\
&\le
\AT
\sum_s\sum_{a\ne\pi^\star(s)}n_T(s,a)^\al
+\AT(SA)^{1-\al}(S\GamSum)^\al
+\Rlow
\notag\\
&=
\AT
\sum_s\sum_{a\ne\pi^\star(s)}n_T(s,a)^\al
+\Rbar\,.
\label{kn:eq:master-actual-count}
\end{align}
The first three lines apply the master bound, split each count using \eqref{kn:eq:count-split}, and bound the floor contribution by \eqref{kn:eq:floor-count-bound}; the last substitutes $\mathsf R_{\mathrm{infl}}$ and $\Rbar$ from \eqref{kn:eq:Rbar}.

Apply \Cref{kn:lem:gap-holder} to the index set
$i=(s,a)$ with $a\ne\pi^\star(s)$.  Since $\al=1/\eps$ and
$\omega_{1/\eps}(\Delta)$ is defined in \eqref{kn:eq:Wdelta}, the result is
\begin{align}
\sum_s\sum_{a\ne\pi^\star(s)}n_T(s,a)^\al
&\le
\left(
\sum_s\sum_{a\ne\pi^\star(s)}
\Delta(s,a)n_T(s,a)
\right)^\al
\left(
\sum_s\sum_{a\ne\pi^\star(s)}
\Delta(s,a)^{-\frac{1}{\eps-1}}
\right)^{1-\al}
\notag\\
&=
\omega_{1/\eps}(\Delta)^{1-\al}
\left(
\sum_s\sum_{a\ne\pi^\star(s)}
\Delta(s,a)n_T(s,a)
\right)^\al\,.
\label{kn:eq:gap-count-bound}
\end{align}

The gap-weighted actual count is exactly the expected gap sum in the
self-bounding condition.  Indeed, according to the definition of $n_T(s,a)$
in Section~\ref{sec:analysis} and because $\Delta(s,\pi^\star(s))=0$,
\begin{align}
\sum_s\sum_{a\ne\pi^\star(s)}
\Delta(s,a)n_T(s,a)
&=
\sum_s\sum_{a\ne\pi^\star(s)}
\Delta(s,a)
\E\left[
\sum_{t=1}^T\mu^{\pi_t}(s){p_{t,s,a}}
\right]
\notag\\
&=
\E\left[
\sum_{t=1}^T\sum_{s,a}
\mu^{\pi_t}(s,a)\Delta(s,a)
\right]
\le
\Reg(\pi^\star)+\mathcal{C}\,.
\label{kn:eq:gap-sum-reg}
\end{align}
Line \eqref{kn:eq:gap-sum-reg} is the rearranged self-bounding condition
\eqref{pre:eq:selfbound}.

Substitute \eqref{kn:eq:gap-count-bound} and
\eqref{kn:eq:gap-sum-reg} into the complete count term in
\eqref{kn:eq:master-actual-count}:
\begin{align}
\Reg(\pi^\star)
&\le
\AT\omega_{1/\eps}(\Delta)^{1-\al}
\bigl(\Reg(\pi^\star)+\mathcal{C}\bigr)^\al
+\Rbar\,.
\label{kn:eq:expanded-selfbound-abstract}
\end{align}
Define
\begin{equation}
D\coloneq \AT\omega_{1/\eps}(\Delta)^{1-\al}\,.
\label{kn:eq:expanded-selfbound-D}
\end{equation}
Equations \eqref{kn:eq:expanded-selfbound-nonnegative-regret} and
\eqref{kn:eq:expanded-selfbound-abstract} verify every hypothesis of
\Cref{kn:lem:solve-selfbound} with
$x=\Reg(\pi^\star)$ and $R=\Rbar$.  Hence
\begin{align}
\Reg(\pi^\star)
&\le
c_\al\left(
D^{\frac{1}{1-\al}}+D\mathcal{C}^\al+\Rbar
\right)\,.
\label{kn:eq:expanded-selfbound-after-absorption}
\end{align}
The two powers of $D$ can be identified directly from
\eqref{kn:eq:expanded-selfbound-D} and \eqref{kn:eq:Ueps}:
\begin{align}
D^{\frac{1}{1-\al}}
&=
\left(\AT\omega_{1/\eps}(\Delta)^{1-\al}\right)^{\frac{1}{1-\al}}
=\AT^{\frac{1}{1-\al}}\omega_{1/\eps}(\Delta)
=\mathcal U\,,
\label{kn:eq:expanded-selfbound-D-power}\\
D\mathcal{C}^\al
&=\AT\omega_{1/\eps}(\Delta)^{1-\al}\mathcal{C}^\al
=\mathcal U^{1-\al}\mathcal{C}^\al
=\mathcal U^{1-\frac{1}{\eps}}\mathcal{C}^{\frac{1}{\eps}}\,.
\label{kn:eq:expanded-selfbound-D-corruption}
\end{align}
Substituting \eqref{kn:eq:expanded-selfbound-D-power}--
\eqref{kn:eq:expanded-selfbound-D-corruption} into
\eqref{kn:eq:expanded-selfbound-after-absorption} proves
\eqref{kn:eq:selfbound-result:formal}, after renaming the constant
$c_\al$ as $c_\eps$.

\end{proof}

\subsection{\texorpdfstring{Bounding $\mathsf{FTRL\text{-}Regret}^{\pi}(s)$}{Bounding FTRL-Regret}}
\label{kn:sec:ftrl-regret}
The next four subsections follow the decomposition in
\eqref{eq:sketch:loc_decom}.  We begin with the moment and centered-kernel
estimates shared by the FTRL stability and clipping arguments.  We then
verify pointwise safety and bound the conditional stability cost.

\subsubsection{Heavy-tailed Estimator Properties}
\label{kn:sec:local-lemmas}
\paragraph{Moment of a Suffix Return}

Let $\cH_t^{\mathrm{path}}\coloneq\sigma((s_{t,h},a_{t,h})_{h=0}^{H-1},s_{t,H})$ be the sigma-field generated by the episode-$t$ trajectory, excluding losses.

\begin{lemma}[Heavy-tailed suffix return]
\label{kn:lem:return-moment}
For every layer $h$,
\begin{equation}
\label{kn:eq:return-moment}
\Et\!\left[
 |R_{t,h}|^\eps
 \;\middle|\;
 \cH_t^{\mathrm{path}}
\right]
\le (H-h)^\eps\sigma
\le H^\eps\sigma
\qquad\text{almost surely}\,.
\end{equation}
Equivalently, the same inequality holds after conditioning on any event in
$\cH_t^{\mathrm{path}}$ with positive conditional probability.
\end{lemma}

\begingroup
\begin{proof}
Fix $t,h$ and write $Z_{t,j}=Y_t(s_{t,j},a_{t,j})$.
Conditional on $\cF_{t-1}\vee\cH_t^{\mathrm{path}}$, the visited
coordinates are fixed. The conditional independence in the protocol
ensures that conditioning on the trajectory does not change the
pre-episode law of the loss table. Hence \Cref{pre:ass:moment} gives
\begin{equation}
\Et[|Z_{t,j}|^\eps\mid\cH_t^{\mathrm{path}}]
=\sum_{u,b}\ind\{(s_{t,j},a_{t,j})=(u,b)\}
       \Et[|Y_t(u,b)|^\eps]
\le\sigma\,.
\label{kn:eq:expanded-return-coordinate-3}
\end{equation}
Conditional Minkowski, which does not require independence among loss
coordinates, now yields
\[
\left(\Et[|R_{t,h}|^\eps\mid\cH_t^{\mathrm{path}}]\right)^{1/\eps}
\le\sum_{j=h}^{H-1}
 \left(\Et[|Z_{t,j}|^\eps\mid\cH_t^{\mathrm{path}}]\right)^{1/\eps}
\le(H-h)\sigma^{1/\eps}\,.
\]
Taking the $\eps$-th power proves \eqref{kn:eq:return-moment}.
For any event in $\cH_t^{\mathrm{path}}$ with positive conditional
probability, the same bound follows by the tower property.
\end{proof}
\endgroup

\paragraph{Algebra of the Centered Action Kernel}

\begin{lemma}[Kernel identities]
\label{kn:lem:kernel}
Fix $p\in\operatorname{int}(\DeltaA)$ and $a\in\cA$. Then
\begin{align}
\DL_p(a)
&=p_a^{1-\eps}(1-p_a)^\eps+(1-p_a)\,,
\label{kn:eq:D-explicit}\\
\DL_p(a)\bar p_a^{\eps-1}
&\le2\,,
\label{kn:eq:D-bound-one}\\
p_a\DL_p(a)\bar p_a^{(\eps-1)(1-\al)}
&\le2\bar p_a^\al\,.
\label{kn:eq:D-bound-two}
\end{align}
\end{lemma}

\begin{proof}
The centered kernel in \eqref{un:eq:centered-kernel} satisfies
\begin{align}
\Kcen_p(a,a)
&=\frac{1}{p_a}-1=\frac{1-p_a}{p_a}\,,
\label{kn:eq:expanded-kernel-values-1}\\
\Kcen_p(a,b)
&=-1,\qquad b\ne a\,.
\label{kn:eq:expanded-kernel-values-2}
\end{align}
Substituting \eqref{kn:eq:expanded-kernel-values-1}--
\eqref{kn:eq:expanded-kernel-values-2} directly into the definition of
$\DL_p(a)$ gives
\begin{align*}
\DL_p(a)
=p_a\left|\frac{1-p_a}{p_a}\right|^\eps
  +\sum_{b\ne a}p_b|-1|^\eps
=p_a^{1-\eps}(1-p_a)^\eps+(1-p_a)\,,
\notag
\end{align*}
This proves \eqref{kn:eq:D-explicit}.

Because $\bar p_a\le p_a$ and $\eps-1>0$, the map
$x\mapsto x^{\eps-1}$ is nondecreasing.  Hence
\begin{align*}
\DL_p(a)\bar p_a^{\eps-1}
\le \DL_p(a)p_a^{\eps-1}
=(1-p_a)^\eps+(1-p_a)p_a^{\eps-1}
\le 1+1=2\,.
\notag
\end{align*}
This proves \eqref{kn:eq:D-bound-one}.

To prove \eqref{kn:eq:D-bound-two}, put $\theta\coloneq (\eps-1)(1-\al)=\frac{(\eps-1)^2}{\eps}$ and consider the two cases in the definition of $\bar p_a$.

Suppose first that $\bar p_a=p_a$.  Direct substitution of
\eqref{kn:eq:D-explicit} gives
\begin{align*}
p_a\DL_p(a)\bar p_a^\theta
&=p_a\left[p_a^{1-\eps}(1-p_a)^\eps+(1-p_a)\right]p_a^\theta
\notag\\
&=p_a^{2-\eps+\theta}(1-p_a)^\eps
  +p_a^{1+\theta}(1-p_a)
=p_a^\al(1-p_a)^\eps
  +p_a^{1+\theta}(1-p_a)
\notag\\
&\le p_a^\al+p_a^\al
=2\bar p_a^\al\,.
\notag
\end{align*}

Suppose next that $\bar p_a<p_a$.  By the definition
$\bar p_a=\min\{p_a,\rho(p)\}$, this case can occur only when $a$ is a
maximizer of $p$, $p_a>1/2$, and
$\bar p_a=\rho(p)=1-p_a$.  Substituting
$\bar p_a=1-p_a$ and \eqref{kn:eq:D-explicit} gives
\begin{align*}
p_a\DL_p(a)\bar p_a^\theta
&=p_a\left[p_a^{1-\eps}(1-p_a)^\eps+(1-p_a)\right]
  (1-p_a)^\theta
\notag\\
&=p_a^{2-\eps}(1-p_a)^{\eps+\theta}
  +p_a(1-p_a)^{1+\theta}
\le (1-p_a)^\al+(1-p_a)^\al
=2\bar p_a^\al\,.
\notag
\end{align*}
The two cases prove \eqref{kn:eq:D-bound-two}.
\end{proof}

\paragraph{Mean, Moment, and Clipping Tail of the Advantage Function Estimator}

\begin{lemma}
\label{kn:lem:estimator-properties}
Fix an episode $t$, a state $s\in\cS_h$, and an action $a$. Conditional on $\cF_{t-1}$,
\begin{align}
\Et[\widetilde Q_t(s,a)]
&=\frac{\mu^{\pi_t}(s)}{\mut_t(s)}\bar Q_t(s,a)\,,
\label{kn:eq:est-mean}\\
\Et[|\widetilde Q_t(s,a)|^\eps]
&\le\Sigma_t(s)\DL_{p_{t,s}}(a)\,,
\label{kn:eq:est-moment}\\
\Et\bigl[|\widetilde Q_t(s,a)-\widehat Q_t(s,a)|\bigr]
&\le d_t(s,a)\,.
\label{kn:eq:tail-bound}
\end{align}
\end{lemma}

\begingroup
\begin{proof}
Fix $t,s\in\cS_h,a$ and abbreviate $p=p_{t,s}$ and $\mut=\mut_t(s)$.
The policy, positive denominator, centered kernel, and threshold are
$\cF_{t-1}$-measurable. Conditional independence of the loss table and
trajectory, followed by the Bellman recursion, gives
\begin{equation}
\Et[R_{t,h}\mid s_{t,h}=s,a_{t,h}=b]
=\ell_t(s,b)+\E_P[V_t^{\pi_t}(s')\mid s,b]
=Q_t^{\pi_t}(s,b)\,.
\label{kn:eq:expanded-estimator-return-mean-3}
\end{equation}
This is needed only for positive-probability conditioning events; other
terms have zero occupancy weight below.
Partitioning over the sampled action and using the centered kernel,
\begin{align}
\Et[\widetilde Q_t(s,a)]
&=\frac{\mu^{\pi_t}(s)}{\mut}
  \sum_b p_b\Kcen_p(a,b)Q_t^{\pi_t}(s,b)
\label{kn:eq:expanded-estimator-mean-2}\\
&=\frac{\mu^{\pi_t}(s)}{\mut}
 \left(Q_t^{\pi_t}(s,a)-\sum_b p_bQ_t^{\pi_t}(s,b)\right)
=\frac{\mu^{\pi_t}(s)}{\mut}\bar Q_t(s,a)\,.
\notag
\end{align}

For the moment, $\{s_{t,h}=s,a_{t,h}=b\}$ is a trajectory event, so
\Cref{kn:lem:return-moment} and the tower property give
\begin{equation}
\Et[|R_{t,h}|^\eps\mid s_{t,h}=s,a_{t,h}=b]\le H^\eps\sigma\,.
\label{kn:eq:expanded-estimator-return-moment}
\end{equation}
Consequently,
\begin{align}
\Et[|\widetilde Q_t(s,a)|^\eps]
&=\frac{\mu^{\pi_t}(s)}{\mut^\eps}
 \sum_b p_b|\Kcen_p(a,b)|^\eps
 \Et[|R_{t,h}|^\eps\mid s_{t,h}=s,a_{t,h}=b]
\notag\\
&\le\frac{\mu^{\pi_t}(s)}{\mut^\eps}H^\eps\sigma\DL_p(a)
\label{kn:eq:expanded-estimator-moment-4}\\
&\le H^\eps\sigma\mut^{1-\eps}\DL_p(a)
=\Sigma_t(s)\DL_p(a)\,.
\notag
\end{align}
Only the last inequality uses $\mu^{\pi_t}(s)\le\mut$; retaining the
previous line will allow the unknown-transition argument to keep the
exact occupancy ratio.

Finally, the clipping definition gives the pathwise tail bound
\begin{equation}
|\widetilde Q_t(s,a)-\widehat Q_t(s,a)|
=|\widetilde Q_t(s,a)|\ind\{|\widetilde Q_t(s,a)|>M_t(s,a)\}
\le|\widetilde Q_t(s,a)|^\eps M_t(s,a)^{1-\eps}\,.
\label{kn:eq:expanded-estimator-tail-2}
\end{equation}
Since $M_t(s,a)$ is predictable, taking $\Et[\cdot]$ and applying the moment
bound gives
\begin{equation}
\Et[|\widetilde Q_t(s,a)-\widehat Q_t(s,a)|]
\le\Sigma_t(s)\DL_p(a)M_t(s,a)^{1-\eps}
=d_t(s,a)\,.
\label{kn:eq:expanded-estimator-tail-3}
\end{equation}
\end{proof}
\endgroup

\subsubsection{Pointwise Safety}
\label{kn:sec:safety}
The following two lemmas verify that the compensated local loss lies in
the Tsallis stability region.

\begin{lemma}[Bounds on the action bonus]
\label{kn:lem:d-small}
For every $t,s,a$,
\begin{equation}
\label{kn:eq:d-small}
0\le d_t(s,a)\le M_t(s,a)\,.
\end{equation}
\end{lemma}

\begin{proof}
Fix $t,s,a$ and abbreviate
$p=p_{t,s}$, $\Sigma=\Sigma_t(s)$, $M_a=M_t(s,a)$,
$d_a=d_t(s,a)$, and $\beta=\beta_t(s)$.  All factors in the definition of
$d_a$ are nonnegative, so $d_a\ge0$.  Directly substituting
\eqref{un:eq:tail-bonus} and then the definition of $M_t(s,a)$ in Section~\ref{un:sec:algorithm} gives
\begin{align}
\frac{d_a}{M_a}
&=\Sigma\DL_p(a)M_a^{-\eps} =\frac{\Sigma}{(k_\al\beta)^\eps}
\DL_p(a)\bar p_a^{\eps-1} \le\frac{2\Sigma}{(k_\al\beta)^\eps}\,,
\label{kn:eq:expanded-d-small-3}
\end{align}
where the inequality follows from \eqref{kn:eq:D-bound-one}.

The clock definition gives $G_t(s)\ge\mut_t(s)^{1-\eps}$.  Since
$\beta_t(s)=\beta_0+c_\beta H\Lsigma G_t(s)^{1/\eps}$ and $\beta_0\ge0$,
\begin{align*}
\beta^\eps
&\ge (c_\beta H\Lsigma)^\eps G_t(s) \ge c_\beta^\eps H^\eps\Lsigma^\eps
\mut_t(s)^{1-\eps} =c_\beta^\eps H^\eps\sigma
\mut_t(s)^{1-\eps}
=c_\beta^\eps\Sigma\,.
\notag
\end{align*}
Substituting this bound into \eqref{kn:eq:expanded-d-small-3} yields
\begin{align*}
\frac{d_a}{M_a}
&\le
\frac{2}{k_\al^\eps c_\beta^\eps}
=\frac{2}{(k_\al c_\beta)^\eps}
=\frac{2}{64^\eps}
<1\,.
\notag
\end{align*}
The last equality uses $k_\al c_\beta=64$ from the definitions in Section~\ref{un:sec:algorithm}. Multiplying by $M_a>0$ proves \eqref{kn:eq:d-small}.
\end{proof}

\begin{lemma}[Pointwise size of $c_t,C_t,b_t,B_t$]
\label{kn:lem:safety}
For every episode $t$,
\begin{align}
0\le c_t(s)&\le2H\Lsigma\,,
\label{kn:eq:c-max}\\
0\le C_t(s,a)&\le4H^2\Lsigma\,,
\label{kn:eq:C-max}\\
b_t(s)&\le K_{\mathrm{saf}}H\Lsigma A^{1-\al}
\mut_t(s)^{-\frac{\eps-1}{\eps}}\,,
\label{kn:eq:b-pointwise}\\
0\le B_t(s,a)&\le
\frac{k_\al\beta_t(s)}{32H}
\le\frac{M_t(s,a)}{32H}\,,
\label{kn:eq:B-small}\\
0\le C_t(s,a)&\le\frac{M_t(s,a)}{16}\,.
\label{kn:eq:C-small}
\end{align}
Moreover,
\begin{equation}
\label{kn:eq:g-small}
|g_t(s,a)|
\le\frac{1-\al}{16}\beta_t(s)\bar p_{t,s,a}^{\al-1}\,.
\end{equation}
\end{lemma}

\begin{proof}
We prove the displayed bounds in the order in which they are stated.
Since
$\mut_t(s)=\mu^{\pi_t}(s)+\gamma_t$ and both summands are nonnegative,
\begin{align}
0\le \frac{\gamma_t}{\mut_t(s)}\le1\,.
\label{kn:eq:expanded-safety-floor-ratio}
\end{align}
Substituting \eqref{kn:eq:expanded-safety-floor-ratio} directly into
the definition of $c_t(s)$ in Section~\ref{un:sec:algorithm} gives
\begin{align}
0\le c_t(s)
&=2H\Lsigma\frac{\gamma_t}{\mut_t(s)}
\le2H\Lsigma\,,
\label{kn:eq:expanded-safety-c}
\end{align}
and equation \eqref{kn:eq:expanded-safety-c} establishes \eqref{kn:eq:c-max}.

Define the state-averaged continuation envelope
$\bar C_t(s)\coloneq \sum_{a\in\cA}{p_{t,s,a}}C_t(s,a)$.
The recursion \eqref{un:eq:C-recursion} can then be written as
\begin{equation}
C_t(s,a)=
\E_{s'\sim P(\cdot\mid s,a)}
\left[2c_t(s')+\bar C_t(s')\right]\,.
\label{kn:eq:expanded-safety-C-recursion}
\end{equation}
Repeatedly substituting \eqref{kn:eq:expanded-safety-C-recursion}, using the
terminal convention $C_t(s_H,\cdot)=c_t(s_H)=0$, and then applying
\eqref{kn:eq:c-max} yields
\begin{align}
C_t(s,a)
&=2\E_{P,\pi_t}\!\left[
\sum_{j=h(s)+1}^{H-1}c_t(s_j)
\middle|s_{h(s)}=s,a_{h(s)}=a
\right]
\label{kn:eq:expanded-safety-C-unroll-1}\\
&\le
2\bigl(H-h(s)-1\bigr)\max_x c_t(x)
\label{kn:eq:expanded-safety-C-unroll-2}\\
&\le4H^2\Lsigma\,.
\label{kn:eq:expanded-safety-C-unroll-3}
\end{align}
Line \eqref{kn:eq:expanded-safety-C-unroll-1} is the exact backward unrolling
of \eqref{kn:eq:expanded-safety-C-recursion}.  Line
\eqref{kn:eq:expanded-safety-C-unroll-2} bounds the number of future
nonterminal layers by $H-h(s)-1$.  Line
\eqref{kn:eq:expanded-safety-C-unroll-3} uses \eqref{kn:eq:c-max} and
$H-h(s)-1\le H$.  Thus \eqref{kn:eq:C-max} holds.

For the local scalar bonus, put
$x_t(s)\coloneq \mut_t(s)^{1-\eps}$.
The clock update is $G_t(s)=G_{t-1}(s)+x_t(s)$ and
$\beta_t(s)=\beta_0+c_\beta H\Lsigma G_t(s)^\al$.  Since
$0<\al\le1$ and $(u+v)^\al-u^\al\le v^\al$ for $u,v\ge0$,
\begin{equation*}
\beta_t(s)-\beta_{t-1}(s)
=c_\beta H\Lsigma
\left(G_t(s)^\al-G_{t-1}(s)^\al\right)
\le c_\beta H\Lsigma x_t(s)^\al\,.
\end{equation*}
Furthermore, concavity of $u\mapsto u^\al$ and
$\sum_a {p_{t,s,a}}=1$ imply
\begin{align*}
\sum_a({p_{t,s,a}})^\al
&\le A^{1-\al}\,,
\\
h_t(s)
&=\frac1\al\left(\sum_a({p_{t,s,a}})^\al-1\right)
\le\frac{A^{1-\al}}\al\,,
\\
z_t(s)
&=\sum_a\bar p_{t,s,a}^\al
\le\sum_a({p_{t,s,a}})^\al
\le A^{1-\al}\,.
\end{align*}
Consequently, the changing-rate part of $b_t(s)$ satisfies
\begin{align}
\ind\{t\ge2\}
(\beta_t(s)-\beta_{t-1}(s))h_t(s)
&\le
\frac{c_\beta}{\al}H\Lsigma A^{1-\al}x_t(s)^\al\,.
\label{kn:eq:expanded-safety-rate-part}
\end{align}

For the heavy-tail part, substitute
$\Sigma_t(s)=H^\eps\Lsigma^\eps x_t(s)$ and use
$\beta_t(s)\ge c_\beta H\Lsigma G_t(s)^\al$ together with
$G_t(s)\ge x_t(s)$.  Because $1-\eps<0$, these lower bounds on
$\beta_t(s)$ may be raised to the power $1-\eps$ in the reverse direction:
\begin{align}
K_{\mathrm{ht}}\Sigma_t(s)\beta_t(s)^{1-\eps}z_t(s)
&\le
K_{\mathrm{ht}}H^\eps\Lsigma^\eps x_t(s)
\left(c_\beta H\Lsigma x_t(s)^\al\right)^{1-\eps}
A^{1-\al}
\notag\\
&=
K_{\mathrm{ht}}c_\beta^{1-\eps}
H\Lsigma A^{1-\al}x_t(s)^\al\,.
\label{kn:eq:expanded-safety-heavy-2}
\end{align}
Line \eqref{kn:eq:expanded-safety-heavy-2} uses
$\al(1-\eps)=\al-1$ and hence
$1+\al(1-\eps)=\al$.

For the squared-bias correction, substitute
\eqref{kn:eq:C-max} into \eqref{un:eq:nu-def}, use
$\rho(p_{t,s})^{1-\al}\le1$ and $\beta_t(s)\ge\beta_0$, and obtain
\begin{equation}
\nu_t(s)
\le
\frac{16}{(1-\al)\beta_0}
\sum_a {p_{t,s,a}}(4H^2\Lsigma)^2
=\frac{256H^4\Lsigma^2}{(1-\al)\beta_0}\,.
\label{kn:eq:expanded-safety-nu-2}
\end{equation}
The definition of $\beta_0$ in Section~\ref{un:sec:algorithm} implies
$\beta_0\ge512H^3\Lsigma/(1-\al)$.  Moreover,
$\mut_t(s)\le\mu^{\pi_t}(s)+\gamma_t\le2$, so
\begin{align}
x_t(s)^\al
&=\mut_t(s)^{-\frac{\eps-1}{\eps}}
\ge2^{-\frac{\eps-1}{\eps}}
\ge\frac12\,.
\label{kn:eq:expanded-safety-x-lower}
\end{align}
Using \eqref{kn:eq:expanded-safety-x-lower}, $A^{1-\al}\ge1$, and the lower
bound on $\beta_0$ in \eqref{kn:eq:expanded-safety-nu-2} gives
\begin{align}
\nu_t(s)
&\le\frac12H\Lsigma
\le H\Lsigma A^{1-\al}x_t(s)^\al\,.
\label{kn:eq:expanded-safety-nu-3}
\end{align}
Substituting \eqref{kn:eq:expanded-safety-rate-part},
\eqref{kn:eq:expanded-safety-heavy-2}, and
\eqref{kn:eq:expanded-safety-nu-3} into the definition
\eqref{un:eq:b-local} gives the complete chain
\begin{equation}
b_t(s)
\le
\left(
\frac{c_\beta}{\al}
+K_{\mathrm{ht}}c_\beta^{1-\eps}
+1
\right)
H\Lsigma A^{1-\al}x_t(s)^\al
=K_{\mathrm{saf}}H\Lsigma A^{1-\al}
\mut_t(s)^{-\frac{\eps-1}{\eps}}\,,
\label{kn:eq:expanded-safety-b-2}
\end{equation}
and equation \eqref{kn:eq:expanded-safety-b-2} establishes \eqref{kn:eq:b-pointwise}.

Let $b_t^{\max}\coloneq \max_x b_t(x)$.  Unrolling the nonnegative recursion
\eqref{un:eq:B-recursion} over at most $H$ nonterminal layers gives
\begin{equation*}
0\le B_t(s,a)
\le
\sum_{j=0}^{H-1}\left(1+\frac1H\right)^j b_t^{\max}
\le H\left(1+\frac1H\right)^{H-1}b_t^{\max}
\le eH b_t^{\max}\,.
\end{equation*}
Because $\mut_t(x)\ge\gamma_t$ and the exponent in
\eqref{kn:eq:b-pointwise} is negative,
\begin{align}
B_t(s,a)
&\le eK_{\mathrm{saf}}H^2\Lsigma A^{1-\al}
\gamma_t^{-\frac{\eps-1}{\eps}}\,.
\label{kn:eq:B-crude-two}
\end{align}

If $t\le\Gamma$, then $\gamma_t=1$ and
$\beta_t(s)\ge\beta_0$.  Substituting the definition of $\beta_0$ in Section~\ref{un:sec:algorithm} and $k_\al=(1-\al)/64$ gives
\begin{equation*}
\frac{B_t(s,a)}{k_\al\beta_t(s)}
\le
\frac{eK_{\mathrm{saf}}H^2\Lsigma A^{1-\al}}
{k_\al\beta_0}
\le
\frac{eK_{\mathrm{saf}}H^2\Lsigma A^{1-\al}}
{64eK_{\mathrm{saf}}H^3\Lsigma A^{1-\al}}
=\frac1{64H}\,.
\notag
\end{equation*}

If $t>\Gamma$, then $\gamma_t=\Gamma/t$.  For every
$\tau\le t$, $\mut_\tau(s)\le2$, and because $1-\eps<0$,
$\mut_\tau(s)^{1-\eps}\ge2^{1-\eps}$.  Therefore
\begin{align}
G_t(s)
&\ge\sum_{\tau=1}^t2^{1-\eps}
=2^{1-\eps}t\,,
\notag\\
\beta_t(s)
&\ge c_\beta H\Lsigma
2^{\frac{1-\eps}{\eps}}t^{\frac{1}{\eps}}\,.
\label{kn:eq:expanded-safety-B-late-beta}
\end{align}
Substituting $\gamma_t=\Gamma/t$ into
\eqref{kn:eq:B-crude-two} and dividing by
\eqref{kn:eq:expanded-safety-B-late-beta} yields
\begin{align*}
\frac{B_t(s,a)}{k_\al\beta_t(s)}
&\le
\frac{2eK_{\mathrm{saf}}HA^{1-\al}}
{k_\al c_\beta}
\Gamma^{-\frac{\eps-1}{\eps}}t^{\frac{\eps-2}{\eps}}
\notag\\
&\le
\frac{2eK_{\mathrm{saf}}HA^{1-\al}}
{k_\al c_\beta}\Gamma^{-\frac{1}{\eps}}
\notag\\
&\le\frac1{32H}\,.
\notag
\end{align*}
The first inequality uses $2^{(\eps-1)/\eps}\le2$, the second uses $t\ge\Gamma$ and $(\eps-2)/\eps\le0$, and the third uses the definition of $\Gamma$ in Section~\ref{un:sec:algorithm} and $k_\al c_\beta=64$. Combining both cases gives
\begin{align*}
0\le B_t(s,a)\le\frac{k_\al\beta_t(s)}{32H}\,.
\end{align*}
Since $\bar p_{t,s,a}\le1$ and $\al-1<0$, the threshold definition of $M_t(s,a)$ in Section~\ref{un:sec:algorithm} gives
\begin{align}
M_t(s,a)
&=k_\al\beta_t(s)\bar p_{t,s,a}^{\al-1}
\ge k_\al\beta_t(s)\,,
\label{kn:eq:expanded-safety-threshold-lower}
\end{align}
and hence
\begin{align}
0\le B_t(s,a)
&\le\frac{k_\al\beta_t(s)}{32H}
\le\frac{M_t(s,a)}{32H}\,.
\label{kn:eq:expanded-safety-B-complete}
\end{align}
Equation \eqref{kn:eq:expanded-safety-B-complete} is exactly \eqref{kn:eq:B-small}.

For $C_t$, use \eqref{kn:eq:C-max}, $\beta_t(s)\ge\beta_0$, and the explicit
choice of $\beta_0$:
\begin{align}
\frac{C_t(s,a)}{k_\al\beta_t(s)}
&\le\frac{4H^2\Lsigma}{k_\al\beta_0}
\le\frac1{16}\,.
\label{kn:eq:expanded-safety-C-small}
\end{align}
Substituting \eqref{kn:eq:expanded-safety-threshold-lower} into \eqref{kn:eq:expanded-safety-C-small} gives the full chain
\begin{align*}
0\le C_t(s,a)
&\le\frac{k_\al\beta_t(s)}{16}
\le\frac{M_t(s,a)}{16}\,,
\end{align*}
which is \eqref{kn:eq:C-small}.

Finally, substituting the definition \eqref{un:eq:g-def} and then applying the
clipping bound $|\widehat Q_t(s,a)|\le M_t(s,a)$,
\Cref{kn:lem:d-small}, \eqref{kn:eq:B-small}, and \eqref{kn:eq:C-small} gives
\begin{align}
|g_t(s,a)|
&\le
|\widehat Q_t(s,a)|+d_t(s,a)+B_t(s,a)+C_t(s,a)
\label{kn:eq:expanded-safety-g-1}\\
&\le
M_t(s,a)+M_t(s,a)
+\frac{M_t(s,a)}{32H}
+\frac{M_t(s,a)}{16}
\notag\\
&<4M_t(s,a)
=\frac{1-\al}{16}\beta_t(s)\bar p_{t,s,a}^{\al-1}\,.
\label{kn:eq:expanded-safety-g-4}
\end{align}
Line \eqref{kn:eq:expanded-safety-g-4} uses
$M_t(s,a)=k_\al\beta_t(s)\bar p_{t,s,a}^{\al-1}$ and
$4k_\al=(1-\al)/16$.  Equations
\eqref{kn:eq:expanded-safety-g-1}--\eqref{kn:eq:expanded-safety-g-4}
establish \eqref{kn:eq:g-small}.
\end{proof}

\subsubsection{Conditional Stability and the FTRL Bound}

Fix a state $s$ for this section and abbreviate
$\beta_t\coloneq \beta_t(s)$, $\Sigma_t\coloneq \Sigma_t(s)$, $M_{t,a}\coloneq M_t(s,a)$.
Let $a^{\star}$ be an arbitrary comparator action at this state.  For each
$t$, let $\widetilde p_{t+1}$ denote the same-inverse-learning-rate look-ahead
point in \eqref{aux:eq:lookahead-point} for this state's realized local-loss
sequence.  It is used only in the stability analysis and is not
$\pi_{t+1}(\cdot\mid s)$.

\begin{lemma}[Conditional stability cost]
\label{kn:lem:conditional-stability}
For every $t$,
\begin{align}
&\quad\Et\left[
\ip{p_{t,s}-\widetilde p_{t+1}}{g_t(s,\cdot)}
-\beta_tD_{\psi_\al}(\widetilde p_{t+1},p_{t,s})
\right]
\notag\\
&\le
\left(
64(1-\al)^{-1}k_\al^{2-\eps}
\right)
\Sigma_t\beta_t^{1-\eps}z_t(s)
+\nu_t(s)
+\frac1H\ip{p_{t,s}}{B_t(s,\cdot)}\,.
\label{kn:eq:conditional-stability}
\end{align}
\end{lemma}

\begin{proof}
For the fixed state $s$, write $M_{t,a}\coloneq M_t(s,a)$ and define the pathwise
stability quantity
\begin{equation*}
\mathsf S_t(s)
\coloneq
\ip{p_{t,s}-\widetilde p_{t+1}}{g_t(s,\cdot)}
-\beta_tD_{\psi_\al}(\widetilde p_{t+1},p_{t,s})\,.
\notag
\end{equation*}
The pointwise estimate \eqref{kn:eq:g-small} verifies the hypothesis of
\Cref{aux:lem:vector-tsallis}.  Applying that lemma with
$p=p_{t,s}$, $q=\widetilde p_{t+1}$, $g=g_t(s,\cdot)$, and $\beta=\beta_t$ gives
\begin{align*}
\mathsf S_t(s)
&\le
\frac{4}{(1-\al)\beta_t}
\sum_{a\in\cA}\bar p_{t,s,a}^{2-\al}g_t(s,a)^2\,.
\end{align*}
Substituting the definition
$g_t(s,a)=\widehat Q_t(s,a)-d_t(s,a)-B_t(s,a)-C_t(s,a)$ and applying
$(x_1+x_2+x_3+x_4)^2\le4\sum_{j=1}^4x_j^2$ gives
\begin{align}
\mathsf S_t(s)
&\le
\frac{16}{(1-\al)\beta_t}
\sum_{a\in\cA}\bar p_{t,s,a}^{2-\al}
\Bigl(
\widehat Q_t(s,a)^2+d_t(s,a)^2
+B_t(s,a)^2+C_t(s,a)^2
\Bigr)\,.
\label{kn:eq:split-square}
\end{align}
All quantities in \eqref{kn:eq:split-square}, except the clipped estimator
$\widehat Q_t$, are $\cF_{t-1}$-measurable.  We bound the four displayed square
terms explicitly.

On the clipping event in \eqref{un:eq:tail-bonus}, the relation
$\eps\le2$ gives
\begin{equation}
\widehat Q_t(s,a)^2
=|\widetilde Q_t(s,a)|^2
\ind\{|\widetilde Q_t(s,a)|\le M_{t,a}\}
\le
|\widetilde Q_t(s,a)|^\eps M_{t,a}^{2-\eps}\,.
\label{kn:eq:expanded-stability-Q-2}
\end{equation}
Taking $\Et[\cdot]$ in \eqref{kn:eq:expanded-stability-Q-2} and applying
\eqref{kn:eq:est-moment} yields
\begin{equation}
\Et[\widehat Q_t(s,a)^2]
\le
\Sigma_t\DL_{p_{t,s}}(a)M_{t,a}^{2-\eps}\,.
\label{kn:eq:qhat-square}
\end{equation}
For the deterministic tail-compensation term, \Cref{kn:lem:d-small} and the
definition \eqref{un:eq:tail-bonus} give
\begin{equation}
d_t(s,a)^2
\le d_t(s,a)M_{t,a}
=\Sigma_t\DL_{p_{t,s}}(a)M_{t,a}^{2-\eps}\,.
\label{kn:eq:d-square}
\end{equation}

The common weighted factor in \eqref{kn:eq:qhat-square} and
\eqref{kn:eq:d-square} is evaluated by substituting the threshold before
applying \eqref{kn:eq:D-bound-one}:
\begin{align}
\bar p_{t,s,a}^{2-\al}\DL_{p_{t,s}}(a)M_{t,a}^{2-\eps}
&=
\bar p_{t,s,a}^{2-\al}\DL_{p_{t,s}}(a)
\left(k_\al\beta_t\bar p_{t,s,a}^{\al-1}\right)^{2-\eps}
\notag\\
&=(k_\al\beta_t)^{2-\eps}\DL_{p_{t,s}}(a)
\bar p_{t,s,a}^{2-\al+(\al-1)(2-\eps)}
\notag\\
&=(k_\al\beta_t)^{2-\eps}\DL_{p_{t,s}}(a)
\bar p_{t,s,a}^{\al+\eps-1}
\notag\\
&=(k_\al\beta_t)^{2-\eps}
\bigl(\DL_{p_{t,s}}(a)\bar p_{t,s,a}^{\eps-1}\bigr)
\bar p_{t,s,a}^{\al}
\le2(k_\al\beta_t)^{2-\eps}\bar p_{t,s,a}^{\al}\,.
\label{kn:eq:expanded-stability-common-5}
\end{align}
The exponent simplification uses $\al\eps=1$, and the last inequality applies \eqref{kn:eq:D-bound-one}.

Substituting \eqref{kn:eq:qhat-square}, \eqref{kn:eq:d-square}, and
\eqref{kn:eq:expanded-stability-common-5} into the complete
$\widehat Q_t$- and $d_t$-contribution from \eqref{kn:eq:split-square} gives
\begin{align}
&\quad\frac{16}{(1-\al)\beta_t}
\sum_a\bar p_{t,s,a}^{2-\al}
\left(\Et[\widehat Q_t(s,a)^2]+d_t(s,a)^2\right)
\notag\\
&\le
\frac{16}{(1-\al)\beta_t}
\sum_a
2\Sigma_t\bar p_{t,s,a}^{2-\al}
\DL_{p_{t,s}}(a)M_{t,a}^{2-\eps}
\notag\\
&\le
\frac{64}{1-\al}k_\al^{2-\eps}
\Sigma_t\beta_t^{1-\eps}
\sum_a\bar p_{t,s,a}^{\al}
\notag\\
&=
\frac{64}{1-\al}k_\al^{2-\eps}
\Sigma_t\beta_t^{1-\eps}z_t(s)\,.
\label{kn:eq:heavy-stab-part}
\end{align}
The first inequality applies \eqref{kn:eq:qhat-square} and \eqref{kn:eq:d-square}, producing a factor of two; the second uses \eqref{kn:eq:expanded-stability-common-5}, and the equality substitutes the definition of $z_t(s)$ in Section~\ref{un:sec:algorithm}.

For the $C_t$-square contribution, the following coordinatewise inequality holds for every action:
\begin{equation}
\bar p_{t,s,a}^{2-\al}
\le {p_{t,s,a}}\rho(p_{t,s})^{1-\al}\,.
\label{kn:eq:bar-rho-ineq}
\end{equation}
If $\bar p_{t,s,a}={p_{t,s,a}}$, then
${p_{t,s,a}}\le\rho(p_{t,s})$ and
${p_{t,s,a}}^{2-\al}\le
{p_{t,s,a}}\rho(p_{t,s})^{1-\al}$; if
$\bar p_{t,s,a}=\rho(p_{t,s})$, then
$\rho(p_{t,s})\le{p_{t,s,a}}$ and the same
inequality follows.  Substituting \eqref{kn:eq:bar-rho-ineq} into the
$C_t$-part of \eqref{kn:eq:split-square} yields
\begin{equation}
\frac{16}{(1-\al)\beta_t}
\sum_a\bar p_{t,s,a}^{2-\al}C_t(s,a)^2
\le
\frac{16\rho(p_{t,s})^{1-\al}}{(1-\al)\beta_t}
\sum_a{p_{t,s,a}}C_t(s,a)^2
=\nu_t(s)\,,
\label{kn:eq:expanded-stability-C-2}
\end{equation}
where the equality is the definition of $\nu_t(s)$ in \eqref{un:eq:nu-def}.

For the $B_t$-square contribution, nonnegativity of $B_t$, together with
\eqref{kn:eq:bar-rho-ineq} and \eqref{kn:eq:B-small}, gives
\begin{align}
\frac{16}{(1-\al)\beta_t}
\sum_a\bar p_{t,s,a}^{2-\al}B_t(s,a)^2
&\le
\frac{16\rho(p_{t,s})^{1-\al}}{(1-\al)\beta_t}
\left(\max_aB_t(s,a)\right)
\sum_a{p_{t,s,a}}B_t(s,a)
\notag\\
&\le
\frac{16\rho(p_{t,s})^{1-\al}}{(1-\al)\beta_t}
\frac{k_\al\beta_t}{32H}
\sum_a{p_{t,s,a}}B_t(s,a)
\notag\\
&=
\frac{\rho(p_{t,s})^{1-\al}}{128H}
\sum_a{p_{t,s,a}}B_t(s,a)
\notag\\
&\le
\frac1H\ip{p_{t,s}}{B_t(s,\cdot)}\,.
\label{kn:eq:expanded-stability-B-4}
\end{align}
The equality substitutes $k_\al=(1-\al)/64$, and the final inequality uses $\rho(p_{t,s})^{1-\al}\le1$ and $1/128\le1$.

Taking $\Et[\cdot]$ in \eqref{kn:eq:split-square} and substituting the complete
bounds \eqref{kn:eq:heavy-stab-part},
\eqref{kn:eq:expanded-stability-C-2}, and
\eqref{kn:eq:expanded-stability-B-4} gives
\begin{align*}
\Et[\mathsf S_t(s)]
&\le
\frac{64}{1-\al}k_\al^{2-\eps}
\Sigma_t\beta_t^{1-\eps}z_t(s)
+\nu_t(s)
+\frac1H\ip{p_{t,s}}{B_t(s,\cdot)}\,.
\notag
\end{align*}
This proves \eqref{kn:eq:conditional-stability}.
\end{proof}

Applying the variable-rate FTRL inequality \eqref{aux:eq:ftrl-vertex}
and summing the conditional stability bound gives the cumulative FTRL
estimate recorded in \eqref{kn:eq:expanded-one-state-after-stability}.
The clipping term is controlled in \Cref{kn:sec:clipping-bias};
the two estimates are combined in \eqref{kn:eq:one-state},
within \Cref{kn:sec:master-proof}.

\subsection{\texorpdfstring{Bounding $\mathsf{Clipping\text{-}Bias}^{\pi}(s)$}{Bounding Clipping-Bias}}
\label{kn:sec:clipping-bias}
Fix a state $s$ and a comparator action $a^{\star}$, and abbreviate
$\beta_t=\beta_t(s)$, $\Sigma_t=\Sigma_t(s)$, and $M_{t,a}=M_t(s,a)$.
We use the same look-ahead point $\widetilde p_{t+1}$ as in
\Cref{kn:sec:ftrl-regret}.  The clipping-tail estimate above is compensated
coordinatewise by $d_t$, giving the following comparator-sensitive bound.

\begin{lemma}[Clipping compensation]
\label{kn:lem:clipping-compensation}
Recall from Section~\ref{un:sec:algorithm} that
$\tau_t(s,a)=\Et[\widetilde Q_t(s,a)-\widehat Q_t(s,a)]$.
Then $|\tau_t(s,a)|\le d_t(s,a)$ and
\begin{equation}
\label{kn:eq:tail-inner-product}
\ip{p_{t,s}-e_{a^{\star}}}{\tau_t(s,\cdot)+d_t(s,\cdot)}
\le2\sum_{a\ne a^{\star}}{p_{t,s,a}}d_t(s,a)\,.
\end{equation}
Moreover,
\begin{equation}
\label{kn:eq:tail-z-bound}
2\sum_{a\ne a^{\star}}{p_{t,s,a}}d_t(s,a)
\le
4k_\al^{1-\eps}
\Sigma_t\beta_t^{1-\eps}z_t(s)\,.
\end{equation}
\end{lemma}

\begingroup
\begin{proof}
The clipping-tail bound \eqref{kn:eq:tail-bound} and conditional Jensen
give $|\tau_t(s,a)|\le d_t(s,a)$, and therefore
\begin{equation}
0\le\tau_t(s,a)+d_t(s,a)\le2d_t(s,a)\,.
\label{kn:eq:expanded-clipping-coordinate}
\end{equation}
This two-sided control is what makes the comparator-coordinate
contribution nonpositive, without a sign restriction on the losses:
\begin{align}
\ip{p_{t,s}-e_{a^{\star}}}{\tau_t(s,\cdot)+d_t(s,\cdot)}
&=\sum_{a\ne a^{\star}}p_{t,s,a}(\tau_t(s,a)+d_t(s,a))
\notag\\
&\quad+\underbrace{(p_{t,s,a^{\star}}-1)
      (\tau_t(s,a^{\star})+d_t(s,a^{\star}))}_{\le0}
\label{kn:eq:expanded-clipping-inner-1}\\
&\le2\sum_{a\ne a^{\star}}p_{t,s,a}d_t(s,a)\,.
\label{kn:eq:expanded-clipping-inner-2}
\end{align}
The policy-difference vector is $\cF_{t-1}$-measurable, so this
conditional bias bound can also be used inside the cumulative
expectation defining $\mathsf{Clipping\text{-}Bias}^\pi(s)$.

To retain the policy-dependent factor in the compensation cost,
substitute the threshold into $d_t$ and apply \eqref{kn:eq:D-bound-two}:
\begin{align}
p_{t,s,a}d_t(s,a)
&=k_\al^{1-\eps}\Sigma_t\beta_t^{1-\eps}
  p_{t,s,a}\DL_{p_{t,s}}(a)
  \bar p_{t,s,a}^{(\eps-1)(1-\al)}
\label{kn:eq:expanded-clipping-substitute-3}\\
&\le2k_\al^{1-\eps}\Sigma_t\beta_t^{1-\eps}
       \bar p_{t,s,a}^{\al}\,.
\label{kn:eq:expanded-clipping-substitute-4}
\end{align}
Thus
\[
2\sum_{a\ne a^{\star}}p_{t,s,a}d_t(s,a)
\le4k_\al^{1-\eps}\Sigma_t\beta_t^{1-\eps}
       \sum_{a\ne a^{\star}}\bar p_{t,s,a}^{\al}
\le4k_\al^{1-\eps}\Sigma_t\beta_t^{1-\eps}z_t(s)\,.
\]
The final bound is independent of the comparator action while retaining
$z_t(s)$, which vanishes as the policy approaches a deterministic policy.
\end{proof}
\endgroup

\subsection{\texorpdfstring{Bounding $\mathsf{Estimator\text{-}Bias}^{\pi}(s)$}{Bounding Estimator-Bias}}
\label{kn:sec:estimator-bias}
For known transitions, \eqref{kn:eq:est-mean} gives the exact bias
$r_t(s,a)=\gamma_t\bar Q_t(s,a)/\mut_t(s)$ in \eqref{kn:eq:r-def}.
We bound its contribution together with $C_t$ after weighting by the
comparator occupancies.  The signed Bellman-residual argument below
gives the known-transition bound \eqref{kn:eq:signed-bias-global}.

\begin{lemma}[Nonnegative Bellman residual for signed losses]
\label{kn:lem:signed-bias}
Fix an episode $t$. Recall from Section~\ref{un:sec:algorithm} that
\begin{equation}
\label{kn:eq:L-bias}
\mathcal L_t^{\mathrm{bias}}(s,a)=r_t(s,a)+C_t(s,a)+c_t(s)\,.
\end{equation}
Recall from Section~\ref{sec:analysis} that
\begin{equation}
\label{kn:eq:z-bias}
\zeta_t(s,a)
= \mathcal L_t^{\mathrm{bias}}(s,a)
-\E_{\substack{s'\sim P(\cdot\mid s,a)\\a'\sim p_{t,s'}}}
\left[\mathcal L_t^{\mathrm{bias}}(s',a')\right]\,.
\end{equation}
Then
\begin{equation}
\label{kn:eq:zeta-form}
\zeta_t(s,a)
=r_t(s,a)+c_t(s)
+\E_{\substack{s'\sim P(\cdot\mid s,a)\\a'\sim p_{t,s'}}}
[c_t(s')-r_t(s',a')]\,,
\end{equation}
and consequently
\begin{equation}
\label{kn:eq:zeta-bounds}
0\le\zeta_t(s,a)
\le2c_t(s)+2\E_{s'\sim P(\cdot\mid s,a)}\left[c_t(s')\right]\,.
\end{equation}
For every deterministic policy $\pi$,
\begin{equation}
\sum_s\mu^\pi(s)
\ip{p_{t,s}-\pi(\cdot\mid s)}
{r_t(s,\cdot)+C_t(s,\cdot)}
\le
4\sum_s\mu^{\pi_t}(s)c_t(s)
\le8SH\Lsigma\gamma_t\,.
\label{kn:eq:signed-bias-global}
\end{equation}
\end{lemma}

\begingroup
\begin{proof}
The raw-moment condition implies
$|Q_t^{\pi_t}(s,a)|,|V_t^{\pi_t}(s)|\le H\Lsigma$.
Hence the denominator bias has the envelope
\begin{equation}
|r_t(s,a)|
=\frac{\gamma_t}{\mut_t(s)}|\bar Q_t(s,a)|
\le2H\Lsigma\frac{\gamma_t}{\mut_t(s)}
=c_t(s)\,.
\label{kn:eq:expanded-bias-r-4}
\end{equation}
Write $\bar r_t(s)=\ip{p_{t,s}}{r_t(s,\cdot)}$ and
$\bar C_t(s)=\ip{p_{t,s}}{C_t(s,\cdot)}$.
The recursion
$C_t(s,a)=\E_P[2c_t(s')+\bar C_t(s')\mid s,a]$
then gives
\begin{align}
\zeta_t(s,a)
&=r_t(s,a)+c_t(s)+C_t(s,a)
 -\E_P[\bar r_t(s')+\bar C_t(s')+c_t(s')\mid s,a]
\notag\\
&=r_t(s,a)+c_t(s)
 +\E_P[\underbrace{2c_t(s')-c_t(s')}_{c_t(s')}
               -\bar r_t(s')\mid s,a]\,.
\label{kn:eq:expanded-bias-zeta-2}
\end{align}
Since \eqref{kn:eq:expanded-bias-r-4} also bounds the policy average
$|\bar r_t(s)|\le c_t(s)$,
\begin{align}
0\le r_t(s,a)+c_t(s)&\le2c_t(s),
\label{kn:eq:expanded-bias-local-bracket}\\
0\le c_t(s')-\bar r_t(s')&\le2c_t(s')\,.
\label{kn:eq:expanded-bias-next-bracket}
\end{align}
This proves both the nonnegative residual and its upper bound in
\eqref{kn:eq:zeta-bounds}.

The residual definition and terminal convention identify
$\mathcal L_t^{\mathrm{bias}}$ as the $Q$-function of $\pi_t$ for
the artificial loss $\zeta_t$:
\begin{equation}
\mathcal L_t^{\mathrm{bias}}(s,a)
=\zeta_t(s,a)+
\E_{P,\pi_t}[\mathcal L_t^{\mathrm{bias}}(s',a')\mid s,a]\,.
\label{kn:eq:expanded-bias-Q-recursion}
\end{equation}
Adding the action-independent $c_t(s)$ leaves the policy-difference
inner product unchanged. The performance difference identity
\Cref{un:lem:performance-difference} and $\zeta_t\ge0$ therefore give
\begin{align}
\sum_s\mu^\pi(s)\ip{p_{t,s}-\pi(\cdot\mid s)}
                       {r_t(s,\cdot)+C_t(s,\cdot)}
&=V^{\pi_t}(s_0;\zeta_t)-V^\pi(s_0;\zeta_t)
\label{kn:eq:expanded-bias-pd-1}\\
&\le\sum_{s,a}\mu^{\pi_t}(s,a)\zeta_t(s,a)\,.
\label{kn:eq:expanded-bias-pd-3}
\end{align}
This is where nonnegativity transfers the cost from comparator
occupancy to learner occupancy. To bound the latter, use
\eqref{kn:eq:zeta-bounds} and occupancy flow:
\begin{align}
\sum_{s,a}\mu^{\pi_t}(s,a)\zeta_t(s,a)
&\le2\sum_s\mu^{\pi_t}(s)c_t(s)
 +2\sum_{h=0}^{H-2}\sum_{s'\in\cS_{h+1}}\mu^{\pi_t}(s')c_t(s')
\label{kn:eq:expanded-bias-occupancy-2}\\
&\le4\sum_s\mu^{\pi_t}(s)c_t(s)
\le8SH\Lsigma\gamma_t\,.
\label{kn:eq:expanded-bias-occupancy-3}
\end{align}
The successor sum omits the initial layer and has zero terminal
contribution. The final inequality follows from
\begin{align}
\sum_s\mu^{\pi_t}(s)c_t(s)
&=2H\Lsigma\gamma_t
  \sum_s\frac{\mu^{\pi_t}(s)}{\mu^{\pi_t}(s)+\gamma_t}
\label{kn:eq:expanded-bias-c-sum-1}\\
&\le2SH\Lsigma\gamma_t\,.
\label{kn:eq:expanded-bias-c-sum-2}
\end{align}
\end{proof}
\endgroup

\subsection{\texorpdfstring{Bounding $V^{\pi_t}(s_0;b_t)$}{Bounding the scalar bonus value}}
\label{kn:sec:bonus-bound}
The remaining term in \eqref{kn:eq:expanded-master-start} is
$\E[\sum_{t=1}^T V^{\pi_t}(s_0;b_t)]$, since
$V^{\pi_t}(s_0;b_t)=\sum_s\mu^{\pi_t}(s)b_t(s)$.
The following proposition gives the complete count bound.  Its proof
uses the comparator-removal, clock, and squared-bias estimates
established in the subsections below.

\begin{proposition}[Global bonus-count bound]
\label{kn:prop:bonus-count}
Fix a deterministic comparator policy $\pi$. Then
\begin{align}
&\quad \E\left[
\sum_{t=1}^T\sum_s\mu^{\pi_t}(s)b_t(s)
\right] \\
&\le
\left(5^{1-\al}c_\beta
+2K_{\mathrm{ht}}c_\beta^{1-\eps}\right)
H\Lsigma\LamT^{1-\al}
\sum_s\sum_{a\ne\pi(s)}
\widetilde n_T(s,a)^\al
+4SH\Lsigma\GamSum\,.
\label{kn:eq:bonus-count}
\end{align}
\end{proposition}

\begin{proof}
Fix a state $s$ and abbreviate
$x_t\coloneq \mut_t(s)^{1-\eps}$, $G_t\coloneq G_t(s)$.
We first bound the changing-rate component of $b_t(s)$.  For $t\ge2$,
direct substitution of the clock definition \eqref{un:eq:clock} gives
\begin{align}
&\quad \mu^{\pi_t}(s)
(\beta_t(s)-\beta_{t-1}(s))h_t(s)
\notag\\
&=
\mu^{\pi_t}(s)c_\beta H\Lsigma
\bigl(G_t^\al-G_{t-1}^\al\bigr)h_t(s)
\notag\\
&\le
\mu^{\pi_t}(s)c_\beta H\Lsigma
\left(\al5^{1-\al}x_tG_t^{\al-1}\right)
\left(\frac1\al\sum_{a\ne\pi(s)}{p_{t,s,a}}^\al\right)
\label{kn:eq:expanded-bonus-penalty-2}\\
&=
5^{1-\al}c_\beta H\Lsigma
\mu^{\pi_t}(s)x_tG_t^{\al-1}
\sum_{a\ne\pi(s)}{p_{t,s,a}}^\al
\notag\\
&\le
5^{1-\al}c_\beta H\Lsigma
\mut_t(s)^{2-\eps}G_t^{\al-1}
\sum_{a\ne\pi(s)}{p_{t,s,a}}^\al\,.
\label{kn:eq:expanded-bonus-penalty-4}
\end{align}
Line \eqref{kn:eq:expanded-bonus-penalty-2} uses the clock increment
\eqref{kn:eq:clock-increment} and the comparator-sensitive entropy bound
\eqref{kn:eq:h-remove}.  Line \eqref{kn:eq:expanded-bonus-penalty-4} uses
$\mu^{\pi_t}(s)\le\mut_t(s)$ and then substitutes
$x_t=\mut_t(s)^{1-\eps}$.  When $t=1$, the changing-rate component in
\eqref{un:eq:b-local} is zero, while the right-hand side of
\eqref{kn:eq:expanded-bonus-penalty-4} is nonnegative.  Hence the same upper
bound holds after multiplying the left-hand side by $\ind\{t\ge2\}$ for
all $t$.

We next bound the heavy-tail component.  Substitute
$\Sigma_t(s)=H^\eps\Lsigma^\eps x_t$ and
$\beta_t(s)\ge c_\beta H\Lsigma G_t^\al$ before applying the comparator bound
on $z_t(s)$:
\begin{align}
&\quad \mu^{\pi_t}(s)K_{\mathrm{ht}}
\Sigma_t(s)\beta_t(s)^{1-\eps}z_t(s)
\notag\\
&=
\mu^{\pi_t}(s)K_{\mathrm{ht}}
H^\eps\Lsigma^\eps x_t
\beta_t(s)^{1-\eps}z_t(s)
\notag\\
&\le
\mu^{\pi_t}(s)K_{\mathrm{ht}}
H^\eps\Lsigma^\eps x_t
\left(c_\beta H\Lsigma G_t^\al\right)^{1-\eps}
\left(2\sum_{a\ne\pi(s)}{p_{t,s,a}}^\al\right)
\label{kn:eq:expanded-bonus-heavy-2}\\
&=
2K_{\mathrm{ht}}c_\beta^{1-\eps}H\Lsigma
\mu^{\pi_t}(s)x_tG_t^{\al-1}
\sum_{a\ne\pi(s)}{p_{t,s,a}}^\al
\label{kn:eq:expanded-bonus-heavy-3}\\
&\le
2K_{\mathrm{ht}}c_\beta^{1-\eps}H\Lsigma
\mut_t(s)^{2-\eps}G_t^{\al-1}
\sum_{a\ne\pi(s)}{p_{t,s,a}}^\al\,.
\label{kn:eq:expanded-bonus-heavy-4}
\end{align}
The inequality direction in \eqref{kn:eq:expanded-bonus-heavy-2} is reversed
when the lower bound on $\beta_t(s)$ is raised to the power
$1-\eps<0$; the same line uses \eqref{kn:eq:z-remove}.  Line
\eqref{kn:eq:expanded-bonus-heavy-3} uses
$H^\eps(H)^{1-\eps}=H$,
$\Lsigma^\eps\Lsigma^{1-\eps}=\Lsigma$, and
$\al(1-\eps)=\al-1$.  Line
\eqref{kn:eq:expanded-bonus-heavy-4} again uses
$\mu^{\pi_t}(s)x_t\le\mut_t(s)x_t=\mut_t(s)^{2-\eps}$.

Define the coefficient
\begin{equation}
c_{\mathrm{bon},\eps}
\coloneq 5^{1-\al}c_\beta
+2K_{\mathrm{ht}}c_\beta^{1-\eps}\,.
\label{kn:eq:expanded-bonus-coefficient}
\end{equation}
Adding the complete bounds
\eqref{kn:eq:expanded-bonus-penalty-4} and
\eqref{kn:eq:expanded-bonus-heavy-4}, and then summing over episodes, gives
\begin{align}
&\quad \sum_{t=1}^T\mu^{\pi_t}(s)
\Bigl[
\ind\{t\ge2\}(\beta_t(s)-\beta_{t-1}(s))h_t(s)
+K_{\mathrm{ht}}\Sigma_t(s)\beta_t(s)^{1-\eps}z_t(s)
\Bigr]
\notag\\
&\le
c_{\mathrm{bon},\eps} H\Lsigma
\sum_{a\ne\pi(s)}
\sum_{t=1}^T
\mut_t(s)^{2-\eps}{p_{t,s,a}}^\al G_t(s)^{\al-1}\,.
\label{kn:eq:expanded-bonus-before-clock-count}
\end{align}
For every fixed action $a$, the sequence
$q_t\coloneq{p_{t,s,a}}$ is nonnegative, bounded by one, and
predictable before the episode-$t$ trajectory is sampled.  Applying
\eqref{kn:eq:clock-count-pathwise} to each action separately gives the
explicit family of inequalities
\begin{align}
\sum_{t=1}^T
\mut_t(s)^{2-\eps}{p_{t,s,a}}^\al G_t(s)^{\al-1}
&\le
\left(\sum_{t=1}^T\mut_t(s){p_{t,s,a}}\right)^\al
\LamT^{1-\al}\,,
\qquad a\ne\pi(s)\,.
\label{kn:eq:expanded-bonus-clock-count-action}
\end{align}
Substituting every inequality in
\eqref{kn:eq:expanded-bonus-clock-count-action} into the entire right-hand
side of \eqref{kn:eq:expanded-bonus-before-clock-count} yields the pathwise
bound
\begin{align}
&\quad \sum_{t=1}^T\mu^{\pi_t}(s)
\Bigl[
\ind\{t\ge2\}(\beta_t(s)-\beta_{t-1}(s))h_t(s)
+K_{\mathrm{ht}}\Sigma_t(s)\beta_t(s)^{1-\eps}z_t(s)
\Bigr]
\notag\\
&\le
c_{\mathrm{bon},\eps} H\Lsigma\LamT^{1-\al}
\sum_{a\ne\pi(s)}
\left(\sum_{t=1}^T\mut_t(s){p_{t,s,a}}\right)^\al\,.
\label{kn:eq:expanded-bonus-state-pathwise}
\end{align}

According to the definition of $\widetilde n_T(s,a)$ in
Section~\ref{sec:analysis}, taking expectations in
\eqref{kn:eq:expanded-bonus-state-pathwise} and applying Jensen's inequality,
valid because $x\mapsto x^\al$ is concave on $\mathbb R_+$, gives, for each
pair $(s,a)$,
\begin{equation}
\E\left[
\left(\sum_{t=1}^T\mut_t(s){p_{t,s,a}}\right)^\al
\right]
\le
\left(
\E\left[\sum_{t=1}^T\mut_t(s){p_{t,s,a}}\right]
\right)^\al
=\widetilde n_T(s,a)^\al\,.
\label{kn:eq:expanded-bonus-jensen-2}
\end{equation}
Substituting \eqref{kn:eq:expanded-bonus-jensen-2} into the expected version
of \eqref{kn:eq:expanded-bonus-state-pathwise} and summing over states gives
\begin{align}
&\quad \E\left[
\sum_{t=1}^T\sum_s\mu^{\pi_t}(s)
\Bigl(
\ind\{t\ge2\}(\beta_t(s)-\beta_{t-1}(s))h_t(s)
+K_{\mathrm{ht}}\Sigma_t(s)\beta_t(s)^{1-\eps}z_t(s)
\Bigr)
\right]
\notag\\
&\le
c_{\mathrm{bon},\eps} H\Lsigma\LamT^{1-\al}
\sum_s\sum_{a\ne\pi(s)}\widetilde n_T(s,a)^\al\,.
\label{kn:eq:expanded-bonus-two-components}
\end{align}

The bound \eqref{kn:eq:expanded-bonus-two-components} accounts for the changing-rate and heavy-tail summands of $b_t(s)$ in \eqref{un:eq:b-local}.  We now bound the remaining squared-bias summand $\nu_t(s)$.  Summing
\eqref{kn:eq:nu-global} over $t$, taking expectation, and applying
the bound $\sum_{t=1}^T\gamma_t\le\GamSum$ in Section~\ref{sec:analysis} gives
\begin{equation}
\E\left[
\sum_{t=1}^T\sum_s\mu^{\pi_t}(s)\nu_t(s)
\right]
\le
4SH\Lsigma\sum_{t=1}^T\gamma_t
\le4SH\Lsigma\GamSum\,.
\label{kn:eq:expanded-bonus-nu-sum}
\end{equation}
Finally, substitute the three-term definition \eqref{un:eq:b-local} into the
left-hand side of the proposition and apply
\eqref{kn:eq:expanded-bonus-two-components} and
\eqref{kn:eq:expanded-bonus-nu-sum} to the complete sum:
\begin{align*}
\E\left[
\sum_{t=1}^T\sum_s\mu^{\pi_t}(s)b_t(s)
\right]
&\le
c_{\mathrm{bon},\eps} H\Lsigma\LamT^{1-\al}
\sum_s\sum_{a\ne\pi(s)}\widetilde n_T(s,a)^\al
+4SH\Lsigma\GamSum
\notag\\
&=
\left(5^{1-\al}c_\beta
+2K_{\mathrm{ht}}c_\beta^{1-\eps}\right)
H\Lsigma\LamT^{1-\al}
\sum_s\sum_{a\ne\pi(s)}\widetilde n_T(s,a)^\al
\!+\!4SH\Lsigma\GamSum\,.
\notag
\end{align*}
The last equality substitutes $c_{\mathrm{bon},\eps}$ from \eqref{kn:eq:expanded-bonus-coefficient}, proving \eqref{kn:eq:bonus-count}.
\end{proof}

\subsubsection{Comparator-sensitive Tsallis Quantities}

\begin{lemma}[Removing an arbitrary comparator action]
\label{kn:lem:remove-comparator}
For every $p\in\DeltaA$ and every action $a^{\star}$,
\begin{align}
h_\al(p)
&\le\frac1\al\sum_{a\ne a^{\star}}p_a^\al\,,
\label{kn:eq:h-remove}\\
z_\al(p)
&\le2\sum_{a\ne a^{\star}}p_a^\al\,.
\label{kn:eq:z-remove}
\end{align}
\end{lemma}

\begingroup
\begin{proof}
Separating the comparator coordinate immediately gives
\[
h_\al(p)=\frac1\al
 \left(p_{a^{\star}}^{\al}-1+\sum_{a\ne a^{\star}}p_a^\al\right)
\le\frac1\al\sum_{a\ne a^{\star}}p_a^\al\,.
\]
For every $a$, the definition of $\bar p_a$ implies both
$\bar p_a\le p_a$ and $\bar p_a\le1-p_a$.
Indeed, when $p_a\le1/2$ the first bound implies the second; when
$p_a>1/2$, that coordinate is the unique maximizer and
$\bar p_a=1-p_a$.
Therefore, for any comparator action,
\[
z_\al(p)
=\bar p_{a^{\star}}^{\al}+\sum_{a\ne a^{\star}}\bar p_a^\al
\le(1-p_{a^{\star}})^\al+\sum_{a\ne a^{\star}}p_a^\al
\le2\sum_{a\ne a^{\star}}p_a^\al\,.
\]
The last inequality uses subadditivity of $x^\al$.
\end{proof}
\endgroup

\subsubsection{The Occupancy-adaptive Clock}

\begin{lemma}[Clock increment and logarithmic potential]
\label{kn:lem:clock}
Fix a state $s$ and put
$x_t\coloneq \mut_t(s)^{1-\eps}$, $G_t\coloneq 1+\sum_{\tau=1}^t x_\tau$.
For every $t\ge2$,
\begin{equation}
\label{kn:eq:x-G-comparable}
x_t\le4G_{t-1}\,,
\end{equation}
and consequently
\begin{equation}
\label{kn:eq:clock-increment}
G_t^\al-G_{t-1}^\al
\le\al5^{1-\al}x_tG_t^{\al-1}\,.
\end{equation}
Moreover,
\begin{equation}
\label{kn:eq:log-clock}
\sum_{t=1}^T\frac{x_t}{G_t}
\le\log G_T
\le\LamT\,.
\end{equation}
\end{lemma}

\begingroup
\begin{proof}
Write $r=\eps-1\in(0,1]$.
Since $\gamma_t\le\mut_t(s)\le2$,
$x_t=\mut_t(s)^{-r}\ge2^{-r}$ and
$G_{t-1}\ge1+(t-1)2^{-r}$.
The floor controls the size of each new clock increment relative to
the accumulated clock. For $t\ge2$,
\[
\frac{x_t}{G_{t-1}}\le
\begin{cases}
1,&t\le\Gamma,\quad\gamma_t=1,\\[2pt]
\displaystyle\frac{(t/\Gamma)^r}{(t-1)2^{-r}}\le4,
&t>\Gamma,\quad\gamma_t=\Gamma/t
\end{cases}\,.
\]
The second bound uses $r\le1$, $\Gamma\ge1$, and $t/(t-1)\le2$.
Thus $x_t\le4G_{t-1}$ and $G_t\le5G_{t-1}$.
Concavity of $u^\al$, with $\al-1<0$, yields
\[
G_t^\al-G_{t-1}^\al
\le\al x_tG_{t-1}^{\al-1}
\le\al5^{1-\al}x_tG_t^{\al-1}\,,
\]
proving the increment bound.

For the logarithmic potential, integration gives
$x_t/G_t\le\int_{G_{t-1}}^{G_t}u^{-1}\,du$.
Since $G_0=1$ and $\gamma_t\ge1/t$,
\[
\sum_{t=1}^T\frac{x_t}{G_t}
\le\log G_T,\qquad
G_T\le1+\sum_{t=1}^T\gamma_t^{1-\eps}
\le1+\sum_{t=1}^Tt^{\eps-1}
\le1+T^\eps\,.
\]
It follows that $\log G_T\le\eps\log(eT)\le\LamT$.
\end{proof}
\endgroup

\begin{lemma}[Weighted clock-to-count inequality]
\label{kn:lem:clock-count}
Fix a state $s$, an action $a$, and any nonnegative predictable sequence $q_t\in[0,1]$. Then
\begin{equation}
\label{kn:eq:clock-count-pathwise}
\sum_{t=1}^T
\mut_t(s)^{2-\eps}q_t^\al G_t(s)^{\al-1}
\le
\left(\sum_{t=1}^T\mut_t(s)q_t\right)^\al
\LamT^{1-\al}\,.
\end{equation}
\end{lemma}

\begingroup
\begin{proof}
Abbreviate $G_t=G_t(s)$ and $x_t=\mut_t(s)^{1-\eps}$.
The relation $\al=1/\eps$ gives
$\al+(1-\eps)(1-\al)=2-\eps$, so
\begin{equation}
\mut_t(s)^{2-\eps}q_t^\al G_t^{\al-1}
=\bigl(\mut_t(s)q_t\bigr)^\al
 \left(\frac{x_t}{G_t}\right)^{1-\al}\,.
\label{kn:eq:factorization}
\end{equation}
This factorization places the visitation mass in the first factor and
the normalized clock increment in the second. H\"older's inequality
with exponents $1/\al$ and $1/(1-\al)$, followed by \eqref{kn:eq:log-clock},
gives the pathwise chain
\begin{align*}
\sum_t\mut_t(s)^{2-\eps}q_t^\al G_t^{\al-1}
&\le
\left(\sum_t\mut_t(s)q_t\right)^\al
\left(\sum_t\frac{x_t}{G_t}\right)^{1-\al}\\
&\le\left(\sum_t\mut_t(s)q_t\right)^\al\LamT^{1-\al}\,.
\end{align*}
\end{proof}
\endgroup

\subsubsection{The Squared-bias Correction}

\begin{lemma}[Global cost of the signed-bias square correction]
\label{kn:lem:nu-global}
For every episode $t$,
\begin{equation}
\label{kn:eq:nu-global}
\sum_s\mu^{\pi_t}(s)\nu_t(s)
\le4SH\Lsigma\gamma_t\,.
\end{equation}
\end{lemma}

\begin{proof}
Fix episode $t$.  The pointwise envelope \eqref{kn:eq:C-max} gives
$0\le C_t(s,a)\le4H^2\Lsigma$, and therefore
\begin{equation}
C_t(s,a)^2\le4H^2\Lsigma\,C_t(s,a)
\qquad\text{for every }s,a\,.
\label{kn:eq:expanded-nu-square-linear}
\end{equation}
Substituting \eqref{kn:eq:expanded-nu-square-linear} into the definition
\eqref{un:eq:nu-def}, and only then applying
$\rho(p_{t,s})^{1-\al}\le1$ and $\beta_t(s)\ge\beta_0$, gives
\begin{align*}
\nu_t(s)
&=
\frac{16\rho(p_{t,s})^{1-\al}}{(1-\al)\beta_t(s)}
\sum_a{p_{t,s,a}}C_t(s,a)^2
\\
&\le
\frac{64H^2\Lsigma\rho(p_{t,s})^{1-\al}}
{(1-\al)\beta_t(s)}
\sum_a{p_{t,s,a}}C_t(s,a)
\le
\frac{64H^2\Lsigma}{(1-\al)\beta_0}
\sum_a{p_{t,s,a}}C_t(s,a)\,.
\end{align*}
The choice of $\beta_0$ in Section~\ref{un:sec:algorithm} implies
\begin{align*}
\frac{64H^2\Lsigma}{(1-\al)\beta_0}
=
\frac{64H^2\Lsigma}
{2^{12}eK_{\mathrm{saf}}H^3A^{1-\al}\Lsigma}
=
\frac{1}{64eK_{\mathrm{saf}}HA^{1-\al}}
\le\frac1H\,.
\notag
\end{align*}
The equalities substitute $\beta_0$ and simplify, and the inequality uses $K_{\mathrm{saf}}\ge1$ and $A^{1-\al}\ge1$. Consequently,
\begin{equation}
\nu_t(s)
\le\frac1H\sum_a{p_{t,s,a}}C_t(s,a)\,.
\label{kn:eq:expanded-nu-local-final}
\end{equation}

We now evaluate the occupancy-weighted continuation term in
\eqref{kn:eq:expanded-nu-local-final}.  Direct backward unrolling of
\eqref{un:eq:C-recursion} gives, for $s\in\cS_h$,
\begin{align}
C_t(s,a)
&=2\E_{P,\pi_t}\!\left[
\sum_{j=h+1}^{H-1}c_t(s_j)
\middle|s_h=s,a_h=a
\right]\,.
\label{kn:eq:expanded-nu-C-unroll}
\end{align}
Multiplying \eqref{kn:eq:expanded-nu-C-unroll} by
$\mu^{\pi_t}(s){p_{t,s,a}}$, summing over state-action pairs, and then
reordering the two layer sums gives
\begin{align}
\sum_s\mu^{\pi_t}(s)
\sum_a{p_{t,s,a}}C_t(s,a)
&=
2\E_{P,\pi_t}\left[
\sum_{h=0}^{H-2}\sum_{j=h+1}^{H-1}c_t(s_j)
\right]
\notag\\
&=
2\E_{P,\pi_t}\left[
\sum_{j=1}^{H-1}j\,c_t(s_j)
\right]
\notag\\
&\le
2H\E_{P,\pi_t}\left[
\sum_{j=1}^{H-1}c_t(s_j)
\right]
\le
2H\sum_s\mu^{\pi_t}(s)c_t(s)\,.
\label{kn:eq:expanded-nu-occupancy-4}
\end{align}
The first equality takes the occupancy expectation of \eqref{kn:eq:expanded-nu-C-unroll}; the second counts the $j$ predecessor layers of layer $j$. The inequalities use $j\le H$, convert back to occupancies, and include all nonterminal states.

Substituting \eqref{kn:eq:expanded-nu-occupancy-4} into the sum of
\eqref{kn:eq:expanded-nu-local-final} over states gives
\begin{equation}
\sum_s\mu^{\pi_t}(s)\nu_t(s)
\le
\frac1H
\sum_s\mu^{\pi_t}(s)
\sum_a{p_{t,s,a}}C_t(s,a)
\le
2\sum_s\mu^{\pi_t}(s)c_t(s)\,.
\label{kn:eq:expanded-nu-after-unroll}
\end{equation}
Finally, the direct calculation
\eqref{kn:eq:expanded-bias-c-sum-1}--
\eqref{kn:eq:expanded-bias-c-sum-2} gives
$\sum_s\mu^{\pi_t}(s)c_t(s)\le2SH\Lsigma\gamma_t$.  Substituting this bound
into \eqref{kn:eq:expanded-nu-after-unroll} yields
\begin{align*}
\sum_s\mu^{\pi_t}(s)\nu_t(s)
&\le4SH\Lsigma\gamma_t\,,
\notag
\end{align*}
which is \eqref{kn:eq:nu-global}.
\end{proof}

\clearpage
\section{Proofs for the Unknown-transition Case}
\label{app:unknown}

The following formal statements specialize the unified results in
\Cref{sec:analysis} to unknown transitions and include all additive
remainders.
The exact coordinatewise conversion is stated
here as a supporting theorem.
{Throughout this appendix, HT-PPO (Algorithm~\ref{un:alg:uob-htpo}) is used
with the unknown-transition modifications in
Appendix~\ref{un:sec:other-algorithmic-details}.}

\paragraph{Notation and Explicit Remainder Budgets}
The order summaries below use $H\le S$, $1<\eps\le2$, and
$\mathcal L_T=\gO(\log(eHSAT)\log(eT))$.
Set
\begin{equation}
\label{un:eq:Gamma-Lambda}
\GamSum\coloneq \Gamma(1+\log(eT))\,,
\qquad
\LamT\coloneq 1+\eps\log(eT)\,,
\qquad
\mathcal L_T\coloneq \iota(2+\log(eT))\,.
\end{equation}
Let $c_{\mathrm{occ}}$ be a sufficiently large universal constant used in
\Cref{un:lem:weighted-occupancy} and in the quadratic conversion below, and define
\begin{align}
\label{un:eq:Xi-Upsilon-Theta}
&\XiT\coloneq c_{\mathrm{occ}}HS^2A\mathcal L_T\,,
\qquad
\UpsilonT\coloneq c_{\mathrm{occ}}HS^4A\mathcal L_T\,,
\qquad
\ThetaT\coloneq 2\bigl(\UpsilonT+\GamSum+1\bigr)\,,\\*
&\ThetaT=\gO_{\eps}\!\left(HS^4A\log(eHSAT)\log(eT)\right)\,.
\notag
\end{align}
For a deterministic policy $\pi$, recall the definition of $\Dcomp(\pi)$ from
Section~\ref{sec:analysis}.
Let
\begin{equation}
\label{un:eq:Ceps-AT}
c_{\mathrm{cnt},\eps}
\coloneq
3\left(5^{1-\al}c_\beta
+2K_{\mathrm{ht}}c_\beta^{1-\eps}\right)\,,
\qquad
\AT\coloneq c_{\mathrm{cnt},\eps} H\Lsigma\LamT^{1-\al}\,.
\end{equation}

For the adversarial specialization, define the complete additive budget
\begin{equation}
\label{un:eq:Radv-complete}
\mathsf R_{\mathrm{adv}}^{U}
\coloneq \Rzero+\AT(SA)^{1-\al}
\left[(SA\ThetaT)^\al+\frac{(SA\XiT)^\al}{4}\right]\,.
\end{equation}
The definition of $\Rzero$ is given in \eqref{un:eq:Rzero-def} below.

For the full-sequence analysis, define the deterministic inverse-learning-rate
cap
\begin{equation}
\label{un:eq:beta-max}
\beta_{\max}
\coloneq
\beta_0+c_\beta H\Lsigma
\left(
1+\sum_{t=1}^T\gamma_t^{1-\eps}
\right)^{\frac{1}{\eps}}\,.
\end{equation}
The deterministic envelopes below have two different scopes.  The quantities
$\mathsf F_{\mathrm{stab}}$, $\mathsf F_{\mathrm{clip}}$, and
$\mathsf F_{\mathrm{bias}}$ are uniform one-state bounds: the first two
dominate $\mathsf e_t^{\mathrm{stab}}(s)$ and
$\mathsf e_t^{\mathrm{clip}}(s)$, while the third dominates the fixed-state
signed-bias inner product.  By contrast, $\mathsf F_{\mathrm{dil}}$ and
$\mathsf F_\nu$ directly dominate complete one-episode quantities.  This
distinction is reflected in the definition of $\mathsf F_{\mathrm{seq}}$:
\begin{align}
\mathsf F_{\mathrm{stab}}
&\coloneq
\frac{64}{1-\al}\,\beta_{\max}A^{1-\al}\,,
\label{un:eq:Fstab-def}\\
\mathsf F_{\mathrm{clip}}
&\coloneq
4k_\al^{1-\eps}H^\eps\sigma\beta_0^{1-\eps}
A^{1-\al}\Tbar^\eps
+2H\Lsigma\Tbar\,,
\label{un:eq:Fclip-def}\\
\mathsf F_{\mathrm{bias}}
&\coloneq
4H\Lsigma(1+\Tbar)+8H^2\Lsigma\,,
\label{un:eq:Fbias-def}\\
\mathsf F_{\mathrm{dil}}
&\coloneq
(1+3e)K_{\mathrm{saf}}H^3\Lsigma
A^{1-\al}\Tbar^{1-\al}\,,
\label{un:eq:Fdil-def}\\
\mathsf F_{\nu}
&\coloneq
K_{\mathrm{saf}}H^2\Lsigma
A^{1-\al}\Tbar^{1-\al}\,,
\label{un:eq:Fnu-def}\\
\mathsf F_{\mathrm{seq}}
&\coloneq
H\bigl(
\mathsf F_{\mathrm{stab}}
+\mathsf F_{\mathrm{clip}}
+\mathsf F_{\mathrm{bias}}
\bigr)
+\mathsf F_{\mathrm{dil}}
+3\mathsf F_{\nu}
\label{un:eq:Fseq-def}\\*
&=\gO_{\eps}\!\left(\sigma^{\frac{1}{\eps}}\left[
H^4A^{2-\frac{2}{\eps}}+H^2A^{1-\frac{1}{\eps}}\Tbar
+H^{4-2\eps}A^{(1-\frac{1}{\eps})(2-\eps)}\Tbar^\eps
\right]\right)\,.
\notag
\end{align}
In \eqref{un:eq:Fseq-def}, $\sum_s\mu^\pi(s)=H$ converts the first
three statewise envelopes into episodewise bounds, while
$\mathsf F_{\mathrm{dil}}$ and $\mathsf F_\nu$ are already episodewise;
the factor three is the coefficient of the squared-$C_t$ correction in
the global reduction.

There is a constant $c_{\nu,\eps}>0$, depending only on $\eps$, such that
\begin{align}
\Rnu
&\coloneq
c_{\nu,\eps}H^3\Lsigma
\left(
\sqrt{H\XiT(1+\log(eT))}
+\UpsilonT+S(\Gamma+1)
\right)
\label{un:eq:Rnu-def}\\*
&=\gO_{\eps}\!\left(
\sigma^{\frac{1}{\eps}}H^4S^4A\log(eHSAT)\log T
\right)\,.
\notag
\end{align}

To prevent distinct proof coefficients from being hidden under the same
symbol, fix positive constants
$c_{\eps,0},c_{\eps,1},c_{\eps,2},c_{\eps,3},c_{\eps,4}$, all depending only
on $\eps$, with
\begin{equation}
\label{un:eq:distinguished-epsilon-constants}
c_{\eps,2}\coloneq 2c_{\eps,1}^{\,2}\,.
\end{equation}
The roles of these constants are fixed as follows: $c_{\eps,0}$ multiplies
the aggregate additive remainder budget, $c_{\eps,1}$ multiplies the transition
term in the master bound, $c_{\eps,2}$ defines $\mathcal Z$,
$c_{\eps,3}$ multiplies the coordinatewise conversion remainder, and
$c_{\eps,4}$ is the constant in the final absorption bound.  Define

\begin{align}
\Rzero
&\coloneq
c_{\eps,0}\Bigl[
HA^{1-\al}\beta_0
+SH\Lsigma\GamSum
+\Lsigma H^2S^4A^2\mathcal L_T
+\Rnu
+T\delta\,\mathsf F_{\mathrm{seq}}
+1
\Bigr]
\label{un:eq:Rzero-def}\\*
&=\gO_{\eps}\!\left(
1+\sigma^{\frac{1}{\eps}}H^2S^4A(H^2+A)\log(HSAT)\log T
\right)\,.
\notag
\end{align}

\paragraph{Explicit Parameter Dependence of the Additive Remainder Budgets}
Recall from %
{Appendix~\ref{un:sec:confidence-setup}} that $\iota=\log\!\bigl(16HS^2A\Tbar^{66}\bigr)$ and $\Tbar=\max\{2,T\}$. Consequently,
\begin{equation}
\label{un:eq:explicit-log-factors}
\mathcal L_T=\iota(2+\log(eT))\,,
\qquad
\GamSum=\Gamma(1+\log(eT))\,.
\end{equation}
The recalled expression for $\iota$ follows by substituting
$\delta=\Tbar^{-64}$ into its definition in %
{Appendix~\ref{un:sec:confidence-setup}}.
Introduce the
$\eps$-only constants
\begin{align*}
b_{0,\eps}\coloneq \frac{2^{12}eK_{\mathrm{saf}}}{1-\al}\,,
\qquad
g_{0,\eps}\coloneq
\left(\frac{2^{12}eK_{\mathrm{saf}}}
{(1-\al)c_\beta}\right)^{\!\eps}\,.
\end{align*}
Substituting the definitions of $\beta_0$ and $\Gamma$ in
\Cref{un:sec:algorithm}, $\al=1/\eps$, and $\Lsigma=\sigma^{1/\eps}$ gives
\begin{align}
\beta_0
&=b_{0,\eps}H^3A^{1-\frac{1}{\eps}}\sigma^{\frac{1}{\eps}}\,,
\label{un:eq:beta0-fully-expanded}\\
\Gamma
&=\left\lceil
 g_{0,\eps}H^{2\eps}A^{\eps-1}
 \right\rceil
=\gO_\eps\!\left(1+H^{2\eps}A^{\eps-1}\right)\,.
\label{un:eq:Gamma-fully-expanded}
\end{align}
Moreover, the definition $\gamma_t=\min\{1,\Gamma/t\}$ yields
\begin{align}
1+\sum_{t=1}^T\gamma_t^{1-\eps}
&=1+\sum_{t=1}^T
\left(\max\left\{1,\frac{t}{\Gamma}\right\}\right)^{\eps-1}
\notag\\
&\le
1+\min\{T,\Gamma\}
+\Gamma^{1-\eps}\sum_{\Gamma<t\le T}t^{\eps-1}
\le
1+\Gamma+\frac{\Tbar^\eps}{\Gamma^{\eps-1}}\,.
\label{un:eq:gamma-negative-power-explicit}
\end{align}
Substituting \eqref{un:eq:beta0-fully-expanded} and
\eqref{un:eq:gamma-negative-power-explicit} into \eqref{un:eq:beta-max} gives
\begin{align*}
\beta_{\max}
&\le
\sigma^{\frac{1}{\eps}}
\left[
b_{0,\eps}H^3A^{1-\frac{1}{\eps}}
+c_\beta H
\left(
1+\Gamma+
\frac{\Tbar^\eps}{\Gamma^{\eps-1}}
\right)^{\frac{1}{\eps}}
\right]\,.
\end{align*}
The subadditivity of $x\mapsto x^{1/\eps}$, the lower bound $\Gamma\ge1$,
and \eqref{un:eq:Gamma-fully-expanded} further imply the parameter-only form
\begin{align*}
\beta_{\max}
&=\gO_\eps\!\left(
\sigma^{\frac{1}{\eps}}
\left[H^3A^{1-\frac{1}{\eps}}+H\Tbar\right]
\right)\,.
\end{align*}
Indeed,
$(1+\Gamma+\Tbar^\eps/\Gamma^{\eps-1})^{1/\eps}
\le 1+\Gamma^{1/\eps}+\Tbar$ and
$\Gamma^{1/\eps}=\gO_\eps(H^2A^{1-1/\eps})$.

Using \eqref{un:eq:Xi-Upsilon-Theta} and
\eqref{un:eq:Rnu-def}, one obtains
\begin{align}
\Rnu
&=\gO_\eps\!\left(
\sigma^{\frac{1}{\eps}}
\left[
H^4S\sqrt{A\mathcal L_T(1+\log(eT))}
+H^4S^4A\mathcal L_T
+H^3S\bigl(1+H^{2\eps}A^{\eps-1}\bigr)
\right]
\right)\,.
\label{un:eq:Rnu-fully-expanded}
\end{align}
The full-sequence confidence-failure budget has the following explicit
parameter dependence.  Direct substitution of
\eqref{un:eq:beta0-fully-expanded} into the first term of
\eqref{un:eq:Fclip-def} gives
\begin{align}
H^\eps\sigma\beta_0^{1-\eps}A^{1-\al}
=
H^\eps\Lsigma^\eps
\left(
 b_{0,\eps}H^3A^{1-\frac{1}{\eps}}\Lsigma
\right)^{1-\eps}
A^{1-\frac{1}{\eps}}
=
 b_{0,\eps}^{1-\eps}\Lsigma
 H^{3-2\eps}
 A^{(1-\frac{1}{\eps})(2-\eps)}\,.
\label{un:eq:Fclip-direct-substitution}
\end{align}
The first equality in \eqref{un:eq:Fclip-direct-substitution} uses
$\sigma=\Lsigma^\eps$ and substitutes
\eqref{un:eq:beta0-fully-expanded}; the second equality collects the powers of
$H$, $A$, and $\Lsigma$.  Substituting
\eqref{un:eq:Fclip-direct-substitution} and the parameter-only bound on
$\beta_{\max}$ into
\eqref{un:eq:Fstab-def}--\eqref{un:eq:Fseq-def} yields
\begin{align}
\mathsf F_{\mathrm{seq}}
=\gO_\eps\!\Bigl(
\Lsigma\bigl[&
H^4A^{2-\frac{2}{\eps}}
+H^2A^{1-\frac{1}{\eps}}\Tbar
+H^{4-2\eps}A^{(1-\frac{1}{\eps})(2-\eps)}\Tbar^\eps
\notag\\
&+H^2\Tbar+H^3
+H^3A^{1-\frac{1}{\eps}}\Tbar^{1-\frac{1}{\eps}}
\bigr]
\Bigr)\,.
\label{un:eq:Fseq-fully-expanded}
\end{align}
The shorter summary in \eqref{un:eq:Fseq-def} uses
$\Tbar^{1-1/\eps}\le\sqrt{\Tbar}$ and $2xy\le x^2+y^2$
to absorb the last term into the first two terms.
Since $T\le\Tbar$ and $\delta=\Tbar^{-64}$, multiplying
\eqref{un:eq:Fseq-fully-expanded} by $T\delta$ gives
\begin{align}
T\delta\,\mathsf F_{\mathrm{seq}}
&=\gO_\eps\!\Bigl(
\sigma^{\frac{1}{\eps}}\bigl[
H^4A^{2-\frac{2}{\eps}}\Tbar^{-63}
+H^2A^{1-\frac{1}{\eps}}\Tbar^{-62}
+H^{4-2\eps}A^{(1-\frac{1}{\eps})(2-\eps)}
 \Tbar^{\eps-63}
\notag\\
&\qquad\quad
+H^2\Tbar^{-62}
+H^3\Tbar^{-63}
+H^3A^{1-\frac{1}{\eps}}\Tbar^{-62-\frac{1}{\eps}}
\bigr]
\Bigr)
\label{un:eq:Fseq-delta-expanded}\\
&=\gO_{\eps}\!\left(
\sigma^{\frac{1}{\eps}}H^4A^{2-\frac{2}{\eps}}\Tbar^{\eps-63}
\right)\,.
\notag
\end{align}
Finally, substituting
\eqref{un:eq:beta0-fully-expanded},
\eqref{un:eq:Gamma-fully-expanded},
\eqref{un:eq:Rnu-fully-expanded}, and
\eqref{un:eq:Fseq-delta-expanded} into
\eqref{un:eq:Rzero-def} gives
\begin{align}
\Rzero
&=\gO_\eps\Biggl(1+
\sigma^{\frac{1}{\eps}}\Biggl[
H^4A^{2-\frac{2}{\eps}}
+SH\bigl(1+H^{2\eps}A^{\eps-1}\bigr)(1+\log(eT))
+H^2S^4A^2\mathcal L_T
\notag\\
&\qquad\quad
+H^4S\sqrt{A\mathcal L_T(1+\log T)}
+H^4S^4A\mathcal L_T
+H^3S\bigl(1+H^{2\eps}A^{\eps-1}\bigr)
+H^4A^{2-\frac{2}{\eps}}\Tbar^{-63}
\notag\\
&\qquad\quad
+H^2A^{1-\frac{1}{\eps}}\Tbar^{-62}
+H^{4-2\eps}A^{(1-\frac{1}{\eps})(2-\eps)}\Tbar^{\eps-63}
+H^2\Tbar^{-62}+H^3\Tbar^{-63}
\notag\\
&\qquad\quad
+H^3A^{1-\frac{1}{\eps}}\Tbar^{-62-\frac{1}{\eps}}
\Biggr]\Biggr)\,.
\label{un:eq:Rzero-fully-expanded}
\end{align}
The shorter summaries at the definitions follow because
$\Gamma=\gO_{\eps}(H^{2\eps}A^{\eps-1})$ and $H\le S$ imply
$\Gamma=\gO_{\eps}(HS^4A)$ and
$H^3S\Gamma=\gO_{\eps}(H^4S^4A)$.
The confidence-failure contribution is absorbed by
$\sigma^{1/\eps}H^4A^{2-2/\eps}$ since $\Tbar^{\eps-63}\le1$.

\begin{theorem}[Formal Version of \Cref{kn:thm:master} for Unknown Transitions]
\label{un:thm:master-unknown:formal}
Under \Cref{pre:ass:moment}, HT-PPO (Algorithm~\ref{un:alg:uob-htpo}) satisfies, for every
deterministic policy $\pi$,
\begin{equation}
\label{un:eq:master-unknown:formal}
\Reg(\pi)
\le
\AT
\sum_s\sum_{a\ne\pi(s)}
\widetilde n_T(s,a)^\al
+c_{\eps,1}H\Lsigma
\sqrt{\XiT\,\Dcomp(\pi)}
+\Rzero\,.
\end{equation}
\end{theorem}

\begin{theorem}[Coordinatewise upper-occupancy conversion]
\label{un:thm:uob-conversion}
For every state-action pair,
\begin{equation}
\label{un:eq:uob-conversion}
\widetilde n_T(s,a)
\le
n_T(s,a)+\sqrt{\XiT\,n_T(s,a)}+\ThetaT\,.
\end{equation}
Consequently,
\begin{equation}
\label{un:eq:uob-power}
\widetilde n_T(s,a)^\al
\le
n_T(s,a)^\al
+\XiT^{\frac{\al}{2}}n_T(s,a)^{\frac{\al}{2}}
+\ThetaT^\al\,.
\end{equation}
\end{theorem}

For the fast-rate result under \Cref{pre:def:selfbound}, set
\begin{equation}
\label{un:eq:qhalf}
\qhalf\coloneq \frac{\al}{2}=\frac1{2\eps}\,.
\end{equation}
Over all pairs $i=(s,a)$ with $a\ne\pi^\star(s)$, recall from Section~\ref{sec:introduction} that
\begin{align}
\omega_{1/\eps}(\Delta)
&=
\sum_i\Delta_i^{-\frac{\al}{1-\al}}
=
\sum_i\Delta_i^{-\frac{1}{\eps-1}}\,,
\label{un:eq:Walpha}\\
\omega_{1/(2\eps)}(\Delta)
&=
\sum_i\Delta_i^{-\frac{\qhalf}{1-\qhalf}}
=
\sum_i\Delta_i^{-\frac{1}{2\eps-1}}\,.
\label{un:eq:Wq}
\end{align}
We also recall the definition of $\Delta_{\min}$ from Section~\ref{sec:introduction}.
Let
\begin{align}
\mathcal U
&\coloneq \AT^{\frac{1}{1-\al}}\omega_{1/\eps}(\Delta)\,,
\label{un:eq:Ueps-unknown}\\
\BT
&\coloneq \AT\XiT^{\frac{\al}{2}}\,,
\label{un:eq:BT}\\
\mathcal V
&\coloneq \BT^{\frac{1}{1-\qhalf}}\omega_{1/(2\eps)}(\Delta)\,,
\label{un:eq:Veps}\\
\mathcal Z
&\coloneq
\frac{c_{\eps,2}\Lsigma^2H^3\XiT}{\Delta_{\min}}\,,
\label{un:eq:Zeps}\\
\mathsf R_{\mathrm{const}}
&\coloneq
\Rzero+c_{\eps,3}\AT S(A-1)\ThetaT^\al
\label{un:eq:Rconst}\\*
&=\Rzero+\gO_{\eps}\!\left(
\sigma^{\frac{1}{\eps}}H^{1+\frac{1}{\eps}}S^{1+\frac{4}{\eps}}A^{1+\frac{1}{\eps}}
\bigl(\log(eHSAT)\bigr)^{\frac{1}{\eps}}\log T
\right)\,.
\notag
\end{align}

\begin{theorem}[Formal Version of \Cref{un:thm:regret} for Unknown Transitions]
\label{un:thm:regret:formal}
Under \Cref{pre:ass:moment} and unknown transitions,
HT-PPO (\Cref{un:alg:uob-htpo}) satisfies the following regret guarantees.
Let $m\coloneq S(A-1)\le SA$.  For every adaptive adversarial loss sequence,
\begin{align}
\max_\pi\Reg(\pi)
&\le
\AT m^{1-\al}
\left(
HT+\sqrt{SA\,\XiT\,HT}+SA\,\ThetaT
\right)^\al
\notag\\
&\quad+
c_{\eps,1}\sqrt{c_{\mathrm{occ}}}\Lsigma H^2S\sqrt{AT\mathcal L_T}
+\Rzero\,.
\label{un:eq:adv-unknown-explicit:formal}
\end{align}
In particular,
\begin{equation}
\label{un:eq:adv-unknown-leading}
\max_\pi\Reg(\pi)
=
\widetilde \gO_\eps\!\left(
\sigma^{\frac{1}{\eps}}
\left[
H^{1+\frac{1}{\eps}}(SA)^{1-\frac{1}{\eps}}T^{\frac{1}{\eps}}
+H^2S\sqrt{AT}
\right]\right)
+\mathsf R_{\mathrm{adv}}^{U}\,.
\end{equation}

If \Cref{pre:def:selfbound} further holds, then
\begin{equation}
\Reg(\pi^\star)
\le c_{\eps,4}\Bigl(
\mathcal U+\mathcal U^{1-\al}\mathcal{C}^\al
+\mathcal V+\mathcal V^{1-\qhalf}\mathcal{C}^{\qhalf}
+\mathcal Z+\sqrt{\mathcal Z \mathcal{C}}
+\mathsf R_{\mathrm{const}}
\Bigr)\,.
\label{un:eq:selfbound-unknown:formal}
\end{equation}

The four named complexity quantities in
\eqref{un:eq:selfbound-unknown:formal} have the explicit parameter dependence
\begin{align}
\mathcal U
&=\gO_\eps\!\left(
H^{\frac{\eps}{\eps-1}}
\sigma^{\frac{1}{\eps-1}}
\LamT \omega_{1/\eps}(\Delta)
\right)\,,
\label{un:eq:U-leading}\\
\mathcal V
&=\gO_\eps\!\left(
H^{\frac{2\eps+1}{2\eps-1}}
\sigma^{\frac{2}{2\eps-1}}
S^{\frac{2}{2\eps-1}}A^{\frac{1}{2\eps-1}}
\LamT^{\frac{2(\eps-1)}{2\eps-1}}
\mathcal L_T^{\frac{1}{2\eps-1}}
\omega_{1/(2\eps)}(\Delta)
\right)\,,
\label{un:eq:V-leading}\\
\mathcal Z
&=\gO_\eps\!\left(
\frac{\sigma^{\frac{2}{\eps}}H^4S^2A\mathcal L_T}{\Delta_{\min}}
\right)\,,
\label{un:eq:Z-leading}\\
\mathsf R_{\mathrm{const}}
&
=\Rzero+\gO_\eps\!\Bigl(
\sigma^{\frac{1}{\eps}}\LamT^{1-\frac{1}{\eps}}
\bigl[
H^{1+\frac{1}{\eps}}S^{1+\frac{4}{\eps}}A^{1+\frac{1}{\eps}}
 \mathcal L_T^{\frac{1}{\eps}}
+H^3SA^{2-\frac{1}{\eps}}(1+\log(eT))^{\frac{1}{\eps}}
\bigr]
\Bigr)\,.
\label{un:eq:Rconst-leading}
\end{align}
\end{theorem}

\begin{remark}[Known-transition specialization]
If the transition kernel is known, take $\cP_t=\{P\}$ and redo the confidence
lemmas with zero occupancy width.  Then $\XiT=\UpsilonT=0$ in the analysis,
and the transition-width terms $\mathcal V$ and $\mathcal Z$ disappear.  Moreover,
$\cE_t$ and $\cE$ hold surely, so every term multiplied by
$\ind\{\cE_t^c\}$ or $\ind\{\cE^c\}$---and hence the entire
$T\delta\mathsf F_{\mathrm{seq}}$ correction---vanishes exactly rather than
merely being negligible.  The remaining visitation-floor compensation is the
one already present in the known-transition construction.
\end{remark}

\subsection{Proof of the Main Results}
\label{un:sec:main-proofs}
\subsubsection{Proof of the Master Bound}
\label{un:sec:master-proof}
\label{un:sec:global-unknown}
\label{un:sec:local-regret}

\begin{proof}[Proof of \Cref{un:thm:master-unknown:formal}]
Fix an arbitrary deterministic comparator policy $\pi$.
We expand the proof sketch of \Cref{kn:thm:master} in the
same order, retaining the initial regularizer and confidence-failure
terms.  Write $\cE_t=\{P\in\cP_t\}$ and
$\cE=\bigcap_{t=1}^T\cE_t$; \eqref{un:eq:confidence-prob} gives
$\sP(\cE^c)\le\delta$.
All state sums range over nonterminal states, and occupancies without
an explicit kernel use $P$.  Recall $p_{t,s}=\pi_t(\cdot\mid s)$,
and write $B_t^\pi(s)\coloneq B_t(s,\pi(s))$,
$\overline B_t(s)\coloneq\ip{p_{t,s}}{B_t(s,\cdot)}$, and
$\kappa_H\coloneq1+1/H$.
We start with the regret decomposition:
\begin{align}
\Reg(\pi)
&=\E\left[\sum_{t=1}^T
\bigl(V_t^{\pi_t}(s_0)-V_t^\pi(s_0)\bigr)\right]
=\E\left[\sum_{t,s}\mu^\pi(s)
\ip{p_{t,s}-e_{\pi(s)}}{\bar Q_t(s,\cdot)}\right]
\notag\\*
&=\sum_s\mu^\pi(s)
\bigl(\mathsf{Loc}^\pi(s)+\mathsf{Bon}^\pi(s)\bigr)\,,
\label{un:eq:master-regret-decomposition}
\end{align}
where
\begin{align*}
\mathsf{Loc}^\pi(s)
&\coloneq\E\left[\sum_{t=1}^T
\ip{p_{t,s}-e_{\pi(s)}}{\bar Q_t(s,\cdot)-B_t(s,\cdot)}\right]\,,\\
\mathsf{Bon}^\pi(s)
&\coloneq\E\left[\sum_{t=1}^T
\ip{p_{t,s}-e_{\pi(s)}}{B_t(s,\cdot)}\right]
=\E\left[\sum_{t=1}^T\bigl(\overline B_t(s)-B_t^\pi(s)\bigr)\right]\,.
\end{align*}
The performance difference identity proves the second equality in
\eqref{un:eq:master-regret-decomposition}; subtracting
$V_t^{\pi_t}(s)\one$ from the $Q$-vector has no effect since
$\ip{p_{t,s}-e_{\pi(s)}}{\one}=0$.
As in the sketch, we first control the local learning term and then
use dilation to cancel the comparator-weighted bonus terms.

The estimator mean in \Cref{un:lem:estimator-properties} gives,
on every history,
\begin{equation}
r_t(s,a)=\bar Q_t(s,a)-\Et[\widetilde Q_t(s,a)]
=\frac{\mut_t(s)-\mu^{\pi_t}(s)}{\mut_t(s)}\bar Q_t(s,a)\,.
\label{un:eq:r-def}
\end{equation}
Recall $\tau_t(s,\cdot)=
\Et[\widetilde Q_t(s,\cdot)-\widehat Q_t(s,\cdot)]$.
Substituting these definitions into \eqref{un:eq:g-def} gives
\begin{equation}
\bar Q_t(s,\cdot)-B_t(s,\cdot)
=\Et[g_t(s,\cdot)]+\tau_t(s,\cdot)+d_t(s,\cdot)
+r_t(s,\cdot)+C_t(s,\cdot)\,.
\label{un:eq:master-vector-decomposition}
\end{equation}
Taking the inner product with the $\cF_{t-1}$-measurable vector
$p_{t,s}-e_{\pi(s)}$ and using the tower property therefore yields
\begin{equation}
\mathsf{Loc}^\pi(s)
=\mathsf{FTRL\text{-}Regret}^\pi(s)
+\mathsf{Clipping\text{-}Bias}^\pi(s)
+\mathsf{Estimator\text{-}Bias}^\pi(s)\,,
\label{un:eq:master-local-decomposition}
\end{equation}
where
\begin{align*}
\mathsf{FTRL\text{-}Regret}^\pi(s)
&\coloneq\E\left[\sum_{t=1}^T\ip{p_{t,s}-e_{\pi(s)}}{g_t(s,\cdot)}\right]\,,\\
\mathsf{Clipping\text{-}Bias}^\pi(s)
&\coloneq\E\left[\sum_{t=1}^T\ip{p_{t,s}-e_{\pi(s)}}{\tau_t(s,\cdot)+d_t(s,\cdot)}\right]\,,\\
\mathsf{Estimator\text{-}Bias}^\pi(s)
&\coloneq\E\left[\sum_{t=1}^T\ip{p_{t,s}-e_{\pi(s)}}{r_t(s,\cdot)+C_t(s,\cdot)}\right]\,.
\end{align*}

\paragraph{Bounding $\mathsf{FTRL\text{-}Regret}^\pi(s)$}
Apply \Cref{aux:lem:ftrl-decomp} to the entire realized loss
sequence at state $s$.  With $\widetilde p_{t+1}$ defined using
$\beta_t(s)$ as in \eqref{aux:eq:lookahead-point}, put
\begin{equation*}
\mathsf S_t(s)\coloneq
\ip{p_{t,s}-\widetilde p_{t+1}}{g_t(s,\cdot)}
-\beta_t(s)D_{\psi_\al}(\widetilde p_{t+1},p_{t,s})\,.
\end{equation*}
The inverse learning rates are nondecreasing by \eqref{un:eq:clock},
so \eqref{aux:eq:ftrl-vertex} gives
\begin{equation*}
\sum_{t=1}^T\ip{p_{t,s}-e_{\pi(s)}}{g_t(s,\cdot)}
\le\beta_1(s)h_1(s)
+\sum_{t=2}^T(\beta_t(s)-\beta_{t-1}(s))h_t(s)
+\sum_{t=1}^T\mathsf S_t(s)\,.
\end{equation*}
For each episode, \Cref{un:lem:conditional-stability} bounds
$\Et[\mathsf S_t(s)]$ on the predictable event $\cE_t$ and retains
the correction $\ind\{\cE_t^c\}\mathsf e_t^{\mathrm{stab}}(s)$.
Taking expectations gives
\begin{align}
&\quad\mathsf{FTRL\text{-}Regret}^\pi(s)
\le\E[\beta_1(s)h_1(s)]
+\E\left[\sum_{t=2}^T(\beta_t(s)-\beta_{t-1}(s))h_t(s)\right]
\notag\\
&+\E\left[\sum_{t=1}^T\left[
\frac{64k_\al^{2-\eps}}{1-\al}\Sigma_t(s)\beta_t(s)^{1-\eps}z_t(s)
+\nu_t(s)+\frac{\overline B_t(s)}H
+\ind\{\cE_t^c\}\mathsf e_t^{\mathrm{stab}}(s)\right]\right]\,.
\label{un:eq:expanded-one-state-after-stability}
\end{align}
This calculation takes expectations of the full pathwise FTRL
inequality; it does not condition that inequality on the
whole-horizon event $\cE$.

\paragraph{Bounding $\mathsf{Clipping\text{-}Bias}^\pi(s)$}
On $\cE_t$, \Cref{un:lem:estimator-properties} gives
$|\tau_t(s,a)|\le d_t(s,a)$.
Thus, for $a^{\star}=\pi(s)$, the comparator coordinate contributes a nonpositive term,
and \Cref{un:lem:clipping-compensation} gives
\begin{equation*}
\ip{p_{t,s}-e_{a^{\star}}}{\tau_t(s,\cdot)+d_t(s,\cdot)}
\le2\sum_{a\ne a^{\star}}p_{t,s,a}d_t(s,a)
\le4k_\al^{1-\eps}\Sigma_t(s)\beta_t(s)^{1-\eps}z_t(s)
\quad\text{on }\cE_t\,.
\end{equation*}
The same lemma controls the complementary event by
$\mathsf e_t^{\mathrm{clip}}(s)$.  Summing its full-sequence bound
\eqref{un:eq:tail-z-bound} yields
\begin{equation}
\mathsf{Clipping\text{-}Bias}^\pi(s)
\le\E\left[\sum_{t=1}^T\left[
4k_\al^{1-\eps}\Sigma_t(s)\beta_t(s)^{1-\eps}z_t(s)
+\ind\{\cE_t^c\}\mathsf e_t^{\mathrm{clip}}(s)\right]\right]\,.
\label{un:eq:expanded-one-state-after-clipping}
\end{equation}
By \eqref{kn:eq:expanded-one-state-coefficient}, the sum of the
stability and clipping coefficients is at most $K_{\mathrm{ht}}$.
The changing-rate term, both heavy-tail terms, and $\nu_t(s)$
therefore fit into $b_t(s)$ in \eqref{un:eq:b-local}.
Substituting into \eqref{un:eq:master-local-decomposition} gives
\begin{align}
\mathsf{Loc}^\pi(s)
&\le\E[\beta_1(s)h_1(s)]
+\E\left[\sum_{t=1}^T\left(b_t(s)+\frac{\overline B_t(s)}H\right)\right]
+\mathsf{Estimator\text{-}Bias}^\pi(s)
\notag\\
&\quad+\E\left[\sum_{t=1}^T\ind\{\cE_t^c\}
\bigl(\mathsf e_t^{\mathrm{stab}}(s)+\mathsf e_t^{\mathrm{clip}}(s)\bigr)\right]\,.
\label{un:eq:one-state}
\end{align}
The argument also holds with any comparator action $a^{\star}$.

Substituting \eqref{un:eq:one-state} into
\eqref{un:eq:master-regret-decomposition} now gives
\begin{equation}
\Reg(\pi)\le\mathcal I_0(\pi)
+\E\left[\sum_{t=1}^T\mathcal D_t(\pi)\right]+\mathsf S(\pi)
+\mathcal F_{\mathrm{loc}}(\pi)\,,
\label{un:eq:routeA-global-four-parts}
\end{equation}
where $\mathcal I_0(\pi)\coloneq
\E\left[\sum_s\mu^\pi(s)\beta_1(s)h_1(s)\right]$,
$\mathsf S(\pi)\coloneq\sum_s\mu^\pi(s)
\mathsf{Estimator\text{-}Bias}^\pi(s)$, and
$\mathcal D_t(\pi)\coloneq\sum_s\mu^\pi(s)
[b_t(s)+\kappa_H\overline B_t(s)-B_t^\pi(s)]$.
Here $\mathcal F_{\mathrm{loc}}(\pi)$ is exactly
\eqref{un:eq:failure-local-def}, the comparator-weighted sum of
the last line of \eqref{un:eq:one-state}.
\Cref{un:lem:failure-budget} gives
$\mathcal F_{\mathrm{loc}}(\pi)
\le HT\delta(\mathsf F_{\mathrm{stab}}+\mathsf F_{\mathrm{clip}})$.

On $\cE_t$, the true kernel is feasible in %
{\eqref{un:eq:B-recursion-unknown}}.
Consequently,
$B_t^\pi(s)\ge b_t(s)+\kappa_H
\E_{s'\sim P(\cdot\mid s,\pi(s))}\left[\overline B_t(s')\right]$.
The comparator occupancy flow then cancels the noninitial terms,
and unrolling under the maximizing kernel $P_t^B$ gives
\begin{equation*}
\mathcal D_t(\pi)\le\kappa_H\overline B_t(s_0)
\le\kappa_H^H V^{P_t^B,\pi_t}(s_0;b_t)
\le3V^{P_t^B,\pi_t}(s_0;b_t)
\qquad\text{on }\cE_t\,.
\end{equation*}
This is \Cref{un:lem:robust-dilated} in
\Cref{aux:sec:dilated-reduction}.  On $\cE_t^c$, take
$|\mathcal D_t(\pi)|$ and use \eqref{un:eq:failure-dil-budget}.
Since $b_t\ge0$, the good-event indicator can be dropped from its
value, yielding
\begin{equation*}
\E\left[\sum_{t=1}^T\mathcal D_t(\pi)\right]
\le3\E\left[\sum_{t=1}^T V^{P_t^B,\pi_t}(s_0;b_t)\right]
+T\delta\mathsf F_{\mathrm{dil}}\,.
\end{equation*}
Thus \eqref{un:eq:routeA-global-four-parts} becomes
\begin{align}
\Reg(\pi)
&
\le\mathcal I_0(\pi)
+3\E\left[\sum_{t=1}^T V^{P_t^B,\pi_t}(s_0;b_t)\right]+\mathsf S(\pi)
+T\delta\left[
H(\mathsf F_{\mathrm{stab}}+\mathsf F_{\mathrm{clip}})
+\mathsf F_{\mathrm{dil}}\right]\,.
\label{un:eq:master-after-dilation}
\end{align}

\paragraph{Bounding $\mathsf{Estimator\text{-}Bias}^\pi(s)$}
Introduce $\mathcal L_t^{\mathrm{bias}}(s,a)
=r_t(s,a)+C_t(s,a)+c_t(s)$ and its Bellman residual
$\zeta_t(s,a)=\mathcal L_t^{\mathrm{bias}}(s,a)
-\E_{P,\pi_t}[\mathcal L_t^{\mathrm{bias}}(s',a')\mid s,a]$.
On $\cE$, \Cref{un:lem:signed-residual} gives $\zeta_t\ge0$
for every $t$, and $\mathcal L_t^{\mathrm{bias}}$ is the
$Q$-function of $\pi_t$ for loss $\zeta_t$.
Adding $c_t(s)\one$ has no effect on the local inner product.
The performance difference identity therefore gives, on $\cE$,
\begin{align*}
\sum_s\mu^\pi(s)
\ip{p_{t,s}-e_{\pi(s)}}{r_t(s,\cdot)+C_t(s,\cdot)}
&=\sum_{s,a}\bigl(\mu^{\pi_t}(s,a)-\mu^\pi(s,a)\bigr)\zeta_t(s,a)\\
&\le\sum_{s,a}
[\mu^{\pi_t}(s,a)-\mu^\pi(s,a)]_+\,\zeta_t(s,a)\,.
\end{align*}
Keeping this positive occupancy discrepancy is what gives the
comparator-sensitive bound in \Cref{un:lem:signed-bias-global}.
Apply that lemma on $\cE$, and bound the absolute contribution of
$\cE^c$ by \eqref{un:eq:failure-bias-budget}.  We obtain
\begin{align}
\mathsf S(\pi)
&\le c_{\eps,1}H\Lsigma\sqrt{\XiT\,\Dcomp(\pi)}
+c_\eps\Lsigma H^2S^4A^2\mathcal L_T
\notag\\
&\quad+c_\eps H\Lsigma(\UpsilonT+S\GamSum)
+HT\delta\mathsf F_{\mathrm{bias}}\,.
\label{un:eq:routeA-signed-substitution}
\end{align}
Substituting this into \eqref{un:eq:master-after-dilation} yields
\begin{align}
\Reg(\pi)
&\le\mathcal I_0(\pi)
+c_{\eps,1}H\Lsigma\sqrt{\XiT\,\Dcomp(\pi)}
+3\E\left[\sum_{t=1}^T V^{P_t^B,\pi_t}(s_0;b_t)\right]
+c_\eps\Lsigma H^2S^4A^2\mathcal L_T
\notag\\
&\quad
+c_\eps H\Lsigma(\UpsilonT+S\GamSum)
+T\delta\left[
H(\mathsf F_{\mathrm{stab}}+\mathsf F_{\mathrm{clip}}+\mathsf F_{\mathrm{bias}})
+\mathsf F_{\mathrm{dil}}\right]\,.
\label{un:eq:global-reduction}
\end{align}

\paragraph{Bounding $V^{P_t^B,\pi_t}(s_0;b_t)$}
\Cref{un:lem:nu-optimistic} controls the squared-confidence part:
\begin{equation*}
\E\left[\sum_{t=1}^T V^{P_t^B,\pi_t}(s_0;\nu_t)\right]
\le\Rnu+T\delta\mathsf F_\nu\,.
\end{equation*}
For the remaining changing-rate and heavy-tail parts,
\Cref{un:lem:penalty-heavy-global} gives
\begin{equation*}
\E\left[\sum_{t=1}^T V^{P_t^B,\pi_t}(s_0;b_t-\nu_t)\right]
\le\left(5^{1-\al}c_\beta+2K_{\mathrm{ht}}c_\beta^{1-\eps}\right)
H\Lsigma\LamT^{1-\al}
\sum_s\sum_{a\ne\pi(s)}\widetilde n_T(s,a)^\al\,.
\end{equation*}
Adding these two component bounds, as in
\Cref{un:prop:bonus-count}, and using
$\AT=3(5^{1-\al}c_\beta+2K_{\mathrm{ht}}c_\beta^{1-\eps})
H\Lsigma\LamT^{1-\al}$, gives
\begin{equation*}
3\E\left[\sum_{t=1}^T V^{P_t^B,\pi_t}(s_0;b_t)\right]
\le\AT\sum_s\sum_{a\ne\pi(s)}\widetilde n_T(s,a)^\al
+3\Rnu+3T\delta\mathsf F_\nu\,.
\end{equation*}
Substituting into \eqref{un:eq:global-reduction} gives
\begin{equation}
\Reg(\pi)\le\AT\sum_s\sum_{a\ne\pi(s)}\widetilde n_T(s,a)^\al
+c_{\eps,1}H\Lsigma\sqrt{\XiT\,\Dcomp(\pi)}
+\mathcal R_{\mathrm{rem}}\,,
\label{un:eq:expanded-master-full-substitution}
\end{equation}
where, with $\mathsf F_{\mathrm{seq}}$ from \eqref{un:eq:Fseq-def},
\begin{equation}
\mathcal R_{\mathrm{rem}}\coloneq\mathcal I_0(\pi)
+c_\eps\Lsigma H^2S^4A^2\mathcal L_T
+c_\eps H\Lsigma(\UpsilonT+S\GamSum)
+3\Rnu+T\delta\mathsf F_{\mathrm{seq}}\,.
\label{un:eq:expanded-master-remainder-def}
\end{equation}
To finish, $\gamma_1=1$ and $0\le\mubar_1(s)\le1$ give
$1\le\mut_1(s)\le2$, $G_1(s)\le2$, and
$\beta_1(s)\le\beta_0+2^\al c_\beta H\Lsigma\le2\beta_0$.
The last inequality follows from
$2^\al c_\beta H\Lsigma/\beta_0
=2^\al/(eK_{\mathrm{saf}}H^2A^{1-\al})\le1$.
Using $h_1(s)\le A^{1-\al}/\al$ and
$\sum_s\mu^\pi(s)=H$, we obtain
\begin{equation*}
\mathcal I_0(\pi)\le\frac{2}{\al}HA^{1-\al}\beta_0\,,
\qquad
H\Lsigma\UpsilonT
\le c_{\mathrm{occ}}\Lsigma H^2S^4A^2\mathcal L_T\,.
\end{equation*}
Here the second bound uses \eqref{un:eq:Xi-Upsilon-Theta} and
$A\ge1$.  Thus, for the sufficiently large constant $c_{\eps,0}$
in \eqref{un:eq:Rzero-def},
\begin{align*}
\mathcal R_{\mathrm{rem}}
&\le c_{\eps,0}\left[
HA^{1-\al}\beta_0+\Lsigma H^2S^4A^2\mathcal L_T
+SH\Lsigma\GamSum+\Rnu+T\delta\mathsf F_{\mathrm{seq}}+1\right]
=\Rzero\,.
\end{align*}
Combining this with \eqref{un:eq:expanded-master-full-substitution}
proves \eqref{un:eq:master-unknown:formal}.
\end{proof}

\paragraph{Confidence-Failure Corrections}
We now bound the four confidence-failure contributions used in the
global reduction and the bonus-count bound.  The deterministic
envelopes are established in \Cref{un:sec:ftrl-regret,un:sec:clipping-bias}.

\begin{lemma}[Full-sequence confidence-failure corrections]
\label{un:lem:failure-budget}
For every deterministic comparator policy $\pi$, define
\begin{align}
\mathcal F_{\mathrm{loc}}(\pi)
&\coloneq
\E\left[
\sum_{t=1}^T\sum_s\mu^\pi(s)\ind\{\cE_t^c\}
\left(
\mathsf e_t^{\mathrm{clip}}(s)
+\mathsf e_t^{\mathrm{stab}}(s)
\right)
\right]\,,
\label{un:eq:failure-local-def}\\
\mathcal F_{\mathrm{bias}}(\pi)
&\coloneq
\E\left[
\ind\{\cE^c\}
\left|
\sum_{t=1}^T\sum_s\mu^\pi(s)
\ip{p_{t,s}-e_{\pi(s)}}
{r_t(s,\cdot)+C_t(s,\cdot)}
\right|
\right]\,,
\label{un:eq:failure-bias-def}\\
\mathcal F_{\mathrm{dil}}(\pi)
&\coloneq
\E\left[
\sum_{t=1}^T\ind\{\cE_t^c\}
|\mathcal D_t(\pi)|
\right]\,,
\notag\\
\mathcal F_{\nu}
&\coloneq
\E\left[
\ind\{\cE^c\}
\sum_{t=1}^T\sum_s
\mu^{P_t^B,\pi_t}(s)\nu_t(s)
\right]\,,
\label{un:eq:failure-nu-def}
\end{align}
where
\begin{equation}
\label{un:eq:failure-D-def}
\mathcal D_t(\pi)
\coloneq
\sum_s\mu^\pi(s)
\left[
 b_t(s)+\left(1+\frac1H\right)
 \ip{p_{t,s}}{B_t(s,\cdot)}
 -B_t(s,\pi(s))
\right]\,.
\end{equation}
Then
\begin{align}
\mathcal F_{\mathrm{loc}}(\pi)
&\le
HT\delta\left(
\mathsf F_{\mathrm{clip}}+\mathsf F_{\mathrm{stab}}
\right)\,,
\label{un:eq:failure-local-budget}\\
\mathcal F_{\mathrm{bias}}(\pi)
&\le HT\delta\,\mathsf F_{\mathrm{bias}}\,,
\label{un:eq:failure-bias-budget}\\
\mathcal F_{\mathrm{dil}}(\pi)
&\le T\delta\,\mathsf F_{\mathrm{dil}}\,,
\label{un:eq:failure-dil-budget}\\
\mathcal F_{\nu}
&\le T\delta\,\mathsf F_{\nu}\,.
\label{un:eq:failure-nu-budget}
\end{align}
In particular, the confidence-failure corrections are controlled without a
lower bound on any action probability.
\end{lemma}

\begingroup
\begin{proof}
The deterministic envelopes allow the confidence-failure probability
to be used without conditioning the FTRL algorithm on the full-horizon
event $\cE$. Since $\cE=\bigcap_t\cE_t$,
\begin{equation}
\ind\{\cE_t^c\}\le\ind\{\cE^c\},\qquad
\E\!\left[\sum_t\ind\{\cE_t^c\}\right]\le T\sP(\cE^c)\le T\delta\,.
\label{un:eq:failure-indicator-comparison}
\end{equation}
For the local corrections, \eqref{un:eq:local-bad-envelopes} and
$\sum_s\mu^\pi(s)=H$ give directly
\[
\mathcal F_{\mathrm{loc}}(\pi)
\le H(\mathsf F_{\mathrm{clip}}+\mathsf F_{\mathrm{stab}})
       \E\!\left[\sum_t\ind\{\cE_t^c\}\right]
\le HT\delta(\mathsf F_{\mathrm{clip}}+\mathsf F_{\mathrm{stab}})\,.
\]

For the signed-bias correction, \eqref{un:eq:C-max},
\eqref{un:eq:sequence-r-nu}, and
$\|p_{t,s}-e_{\pi(s)}\|_1\le2$ imply the event-free bound
\[
\left|\sum_s\mu^\pi(s)\ip{p_{t,s}-e_{\pi(s)}}
 {r_t(s,\cdot)+C_t(s,\cdot)}\right|
\le H\bigl[4H\Lsigma(1+\Tbar)+8H^2\Lsigma\bigr]
=H\mathsf F_{\mathrm{bias}}\,.
\]
After summing over $t$, multiplication by $\ind\{\cE^c\}$ and
expectation yield $\mathcal F_{\mathrm{bias}}(\pi)
\le HT\delta\mathsf F_{\mathrm{bias}}$.

The robust-dilation bracket and squared correction are controlled by
the same event-free bonus envelopes:
\begin{align*}
|\mathcal D_t(\pi)|
&\le H b_t^{\max}+(2+H^{-1})H\max_{s,a}B_t(s,a)\\
&\le(1+3e)H^2b_t^{\max}\le\mathsf F_{\mathrm{dil}},\\
\sum_s\mu^{P_t^B,\pi_t}(s)\nu_t(s)
&\le H b_t^{\max}\le\mathsf F_\nu\,.
\end{align*}
Here \eqref{un:eq:sequence-b-B} bounds $B_t$ and $b_t^{\max}$,
while \eqref{un:eq:sequence-r-nu} gives $\nu_t\le b_t^{\max}$.
Both inequalities hold under every history and every selected layered
kernel. Applying \eqref{un:eq:failure-indicator-comparison} to the first,
and $\sP(\cE^c)\le\delta$ to the second after summing over $t$, proves
$\mathcal F_{\mathrm{dil}}(\pi)\le T\delta\mathsf F_{\mathrm{dil}}$
and $\mathcal F_\nu\le T\delta\mathsf F_\nu$.
None of these envelopes uses a lower bound on an action probability.
\end{proof}
\endgroup

\subsubsection{Adversarial Specialization}

\begin{proof}[Proof of \eqref{un:eq:adv-unknown-explicit:formal}]
Fix an arbitrary deterministic comparator policy $\pi$ and define
$\mathcal I_\pi\coloneq \{(s,a):a\ne\pi(s)\}$, $m_\pi\coloneq |\mathcal I_\pi|\le S(A-1)=m$.
The count-summation argument in the proof of
\eqref{kn:eq:adv-explicit:formal} in \Cref{kn:sec:proof-main} applies to any
nonnegative vector $(x_i)_{i\in\mathcal I_\pi}$.  Keeping the sharper
cardinality bound $m_\pi\le m$ gives
\begin{align}
\sum_{i\in\mathcal I_\pi}x_i^\al
&\le m_\pi^{1-\al}
\left(\sum_{i\in\mathcal I_\pi}x_i\right)^\al
\le m^{1-\al}
\left(\sum_{i\in\mathcal I_\pi}x_i\right)^\al\,.
\label{un:eq:concave-count}
\end{align}
The repeated H\"older calculation is omitted.
Applying \eqref{un:eq:concave-count} with
$x_i=\widetilde n_T(i)$ yields the comparator-sensitive count bound needed
below.

We next control the total upper count.  Summing the coordinatewise inequality
\eqref{un:eq:uob-conversion} over all $SA$ nonterminal state-action pairs gives
the direct substitution
\begin{align}
\sum_{s,a}\widetilde n_T(s,a)
&\le\sum_{s,a}n_T(s,a)
 +\sqrt{\XiT}\sum_{s,a}\sqrt{n_T(s,a)}
 +SA\ThetaT\,.
\label{un:eq:expanded-adversarial-uob-sum-direct}
\end{align}
The occupancy-mass calculation in the proof of
\eqref{kn:eq:adv-explicit:formal} in \Cref{kn:sec:proof-main} also gives
\begin{equation}
\sum_{s,a}n_T(s,a)=HT\,.
\label{un:eq:expanded-adversarial-actual-mass}
\end{equation}
Cauchy--Schwarz and
\eqref{un:eq:expanded-adversarial-actual-mass} imply
\begin{equation}
\sum_{s,a}\sqrt{n_T(s,a)}
\le\sqrt{
 \left(\sum_{s,a}1\right)
 \left(\sum_{s,a}n_T(s,a)\right)}
=\sqrt{SA\,HT}\,.
\label{un:eq:expanded-adversarial-root-count}
\end{equation}
Substituting \eqref{un:eq:expanded-adversarial-actual-mass} and
\eqref{un:eq:expanded-adversarial-root-count} into
\eqref{un:eq:expanded-adversarial-uob-sum-direct} gives
\begin{align*}
\sum_{s,a}\widetilde n_T(s,a)
&\le HT+\sqrt{SA\,\XiT\,HT}+SA\ThetaT\,.
\end{align*}
Since $\mathcal I_\pi$ is a subset of all state-action pairs and all counts
are nonnegative,
\begin{align}
\sum_{i\in\mathcal I_\pi}\widetilde n_T(i)
&\le\sum_{s,a}\widetilde n_T(s,a)
\le HT+\sqrt{SA\,\XiT\,HT}+SA\ThetaT\,.
\label{un:eq:expanded-adversarial-suboptimal-upper}
\end{align}
Combining \eqref{un:eq:concave-count} and
\eqref{un:eq:expanded-adversarial-suboptimal-upper} yields
\begin{align}
\sum_s\sum_{a\ne\pi(s)}\widetilde n_T(s,a)^\al
&\le m^{1-\al}
 \left(HT+\sqrt{SA\,\XiT\,HT}+SA\ThetaT\right)^\al\,.
\label{un:eq:expanded-adversarial-fractional-count}
\end{align}

The comparator-deviation term is bounded episodewise by the learner's total
occupancy mass:
\begin{align}
\sum_{s,a}
[\mu^{\pi_t}(s,a)-\mu^\pi(s,a)]_+
&\le\sum_{s,a}\mu^{\pi_t}(s,a)
 =H\,.
\label{un:eq:expanded-adversarial-D-episode}
\end{align}
Taking expectations and summing \eqref{un:eq:expanded-adversarial-D-episode}
over $t$ gives
\begin{align}
\Dcomp(\pi)
&=\E\left[
 \sum_{t=1}^T\sum_{s,a}
 [\mu^{\pi_t}(s,a)-\mu^\pi(s,a)]_+
 \right]
\le HT\,.
\label{un:eq:expanded-adversarial-D-total}
\end{align}

Substitute \eqref{un:eq:expanded-adversarial-fractional-count} and
\eqref{un:eq:expanded-adversarial-D-total} into the master bound
\eqref{un:eq:master-unknown:formal}.  The complete substituted inequality is
\begin{align}
\Reg(\pi)
&\le
\AT m^{1-\al}
 \left(HT+\sqrt{SA\,\XiT\,HT}+SA\ThetaT\right)^\al
\notag\\
&\quad+c_{\eps,1}H\Lsigma\sqrt{\XiT\,HT}+\Rzero\,.
\label{un:eq:expanded-adversarial-master-substitution}
\end{align}
Using the definition
$\XiT=c_{\mathrm{occ}}HS^2A\mathcal L_T$, the transition term in
\eqref{un:eq:expanded-adversarial-master-substitution} becomes
\begin{align}
c_{\eps,1}H\Lsigma\sqrt{\XiT\,HT}
&=c_{\eps,1}H\Lsigma
 \sqrt{c_{\mathrm{occ}}HS^2A\mathcal L_T\,HT}
\notag\\
&=c_{\eps,1}\sqrt{c_{\mathrm{occ}}}\,
 \Lsigma H^2S\sqrt{AT\mathcal L_T}
=\gO_\eps\!\left(
 \Lsigma H^2S\sqrt{AT\mathcal L_T}
 \right)\,.
\label{un:eq:expanded-adversarial-transition-explicit}
\end{align}
Substituting
\eqref{un:eq:expanded-adversarial-transition-explicit} into
\eqref{un:eq:expanded-adversarial-master-substitution} proves
\eqref{un:eq:adv-unknown-explicit:formal}.  Since the bound holds for every
deterministic comparator, taking the maximum over $\pi$ preserves the same
right-hand side.

We finally verify the displayed leading-order form.  From
\eqref{un:eq:Ceps-AT},
\begin{align*}
\AT
&=c_{\mathrm{cnt},\eps} H\Lsigma\LamT^{1-\al}
 =\widetilde \gO_\eps(H\Lsigma)\,,
\qquad
\XiT=\widetilde \gO(HS^2A)\,,
\qquad
\ThetaT=\widetilde \gO(HS^4A+\Gamma)\,.
\end{align*}
Since $0<\al<1$, subadditivity gives
\begin{equation}
\left(HT+\sqrt{SA\,\XiT\,HT}+SA\ThetaT\right)^\al
\le(HT)^\al
 +(SA\,\XiT\,HT)^{\frac{\al}{2}}
 +(SA\ThetaT)^\al\,.
\label{un:eq:expanded-adversarial-subadditive}
\end{equation}
The contribution $\AT m^{1-\al}(HT)^\al$ generated by the summand
$(HT)^\al$ in \eqref{un:eq:expanded-adversarial-subadditive} satisfies
\begin{equation}
\AT m^{1-\al}(HT)^\al
\le c_{\mathrm{cnt},\eps} H\Lsigma\LamT^{1-\al}
 (SA)^{1-\al}H^\al T^\al
=\widetilde \gO_\eps\left(
 \Lsigma H^{1+\al}(SA)^{1-\al}T^\al
 \right)\,.
\label{un:eq:expanded-adversarial-heavy-leading}
\end{equation}
With $\al=1/\eps$ and $\Lsigma=\sigma^{1/\eps}$, the expression in
\eqref{un:eq:expanded-adversarial-heavy-leading} equals the heavy-tail
leading contribution displayed in \eqref{un:eq:adv-unknown-leading}.

For the contribution generated by
$(SA\XiT HT)^{\al/2}$, use $m\le SA$ and
$uv\le u^2+v^2/4$ with $u=(HT)^{\al/2}$ and
$v=(SA\XiT)^{\al/2}$:
\begin{align}
\AT m^{1-\al}(SA\XiT HT)^{\al/2}
&\le\AT(SA)^{1-\al}
\left[(HT)^\al+\frac{(SA\XiT)^\al}{4}\right]\,.
\label{un:eq:expanded-adversarial-young-lower-order}
\end{align}
The remaining count contribution is at most
$\AT(SA)^{1-\al}(SA\ThetaT)^\al$.
Combining these bounds with
\eqref{un:eq:expanded-adversarial-subadditive} and
\eqref{un:eq:expanded-adversarial-transition-explicit} gives the complete inequality
\begin{align}
\max_\pi\Reg(\pi)
&\le 2\AT(SA)^{1-\al}(HT)^\al
+c_{\eps,1}\sqrt{c_{\mathrm{occ}}}\Lsigma H^2S\sqrt{AT\mathcal L_T}
+\mathsf R_{\mathrm{adv}}^{U}\,.
\label{un:eq:adv-unknown-complete-leading}
\end{align}
This proves \eqref{un:eq:adv-unknown-leading} with the explicit budget
\eqref{un:eq:Radv-complete}; its logarithmic dependence on $T$ has not
been discarded. It also gives the unknown-transition specialization
of \eqref{kn:eq:adv-explicit}.
\end{proof}

\subsubsection{Self-bounding Specialization}

\paragraph{Occupancy Variation under a Policy Change}

\begin{lemma}[Policy-to-occupancy variation]
\label{un:lem:policy-occupancy-variation}
For any two policies $\pi,\pi'$ under the same transition kernel,
\begin{equation}
\label{un:eq:policy-occupancy-variation}
\sum_{s,a}
|\mu^\pi(s,a)-\mu^{\pi'}(s,a)|
\le
2H
\sum_s\mu^\pi(s)
\sum_a|\pi(a\mid s)-\pi'(a\mid s)|\,.
\end{equation}
Consequently, if $\pi^\star$ is deterministic,
\begin{equation}
\label{un:eq:Dcomp-sub-count}
\Dcomp(\pi^\star)
\le
2H
\sum_s\sum_{a\ne\pi^\star(s)}n_T(s,a)\,.
\end{equation}
\end{lemma}

\begingroup
\begin{proof}
\citet[Lemma~C.5]{DannWeiZimmert2023} gives
\[
\sum_{s,a}|\mu^\pi(s,a)-\mu^{\pi'}(s,a)|
\le H\sum_s\mu^\pi(s)\|\pi(\cdot\mid s)-\pi'(\cdot\mid s)\|_1\,,
\]
which implies \eqref{un:eq:policy-occupancy-variation} with its stated,
looser constant $2H$.
To obtain the count consequence, both occupancy vectors have total
mass $H$, so their positive discrepancy is half their $\ell_1$ distance.
For a deterministic $\pi^\star$,
$\|p_{t,s}-e_{\pi^\star(s)}\|_1
=2\sum_{a\ne\pi^\star(s)}p_{t,s,a}$. Consequently,
\begin{align*}
\sum_{s,a}[\mu^{\pi_t}(s,a)-\mu^{\pi^\star}(s,a)]_+
&=\tfrac12\|\mu^{\pi_t}-\mu^{\pi^\star}\|_1\\
&\le H\sum_s\mu^{\pi_t}(s)\|p_{t,s}-e_{\pi^\star(s)}\|_1\\
&=2H\sum_s\sum_{a\ne\pi^\star(s)}\mu^{\pi_t}(s,a)\,.
\end{align*}
Here we used the stated constant in \eqref{un:eq:policy-occupancy-variation}
to keep the downstream bound unchanged.
Summing over $t$ and taking expectations proves
\eqref{un:eq:Dcomp-sub-count}.
\end{proof}
\endgroup

\paragraph{A Three-Exponent Absorption Lemma}

\begin{lemma}[Absorption]
\label{un:lem:absorption}
Let $p,q\in(0,1)$ and let $R,\mathcal{C},U,V,Z,K\ge0$.  If
\begin{equation}
\label{un:eq:absorption-assumption}
R
\le
U^{1-p}(R+\mathcal{C})^p
+V^{1-q}(R+\mathcal{C})^q
+\sqrt{Z(R+\mathcal{C})}
+K\,,
\end{equation}
then
\begin{align}
R
\le
c_{p,q}\Bigl(
&U+U^{1-p}\mathcal{C}^p
+V+V^{1-q}\mathcal{C}^q
+Z+\sqrt{Z\mathcal{C}}+K
\Bigr)\,.
\label{un:eq:absorption-conclusion}
\end{align}
\end{lemma}

\begin{proof}
Since $p,q\in(0,1)$, the maps $x\mapsto x^p$ and
$x\mapsto x^q$ are subadditive on $\mathbb R_+$, and the square-root map is
also subadditive.  Therefore
\begin{align}
(R+\mathcal{C})^p&\le R^p+\mathcal{C}^p\,,
& (R+\mathcal{C})^q&\le R^q+\mathcal{C}^q\,,
& \sqrt{R+\mathcal{C}}&\le\sqrt R+\sqrt{\mathcal{C}}\,.
\label{un:eq:expanded-absorption-subadditivity}
\end{align}
Substituting \eqref{un:eq:expanded-absorption-subadditivity} into
\eqref{un:eq:absorption-assumption} gives
\begin{align}
R
&\le U^{1-p}R^p+U^{1-p}\mathcal{C}^p
 +V^{1-q}R^q+V^{1-q}\mathcal{C}^q
 +\sqrt{ZR}+\sqrt{Z\mathcal{C}}+K\,.
\label{un:eq:expanded-absorption-six-terms}
\end{align}

We next absorb the three $R$-dependent quantities
$U^{1-p}R^p$, $V^{1-q}R^q$, and $\sqrt{ZR}$ appearing in
\eqref{un:eq:expanded-absorption-six-terms}.  The weighted Young
factorization is the same as in the proof of
\Cref{kn:lem:solve-selfbound} in \Cref{kn:sec:proof-main}.
With the scaling parameter $\lambda>0$, it gives
\begin{align}
U^{1-p}R^p
&\le p\lambda R
+(1-p)\lambda^{-\frac{p}{1-p}}U\,.
\label{un:eq:expanded-absorption-young-U}
\end{align}
To absorb each of the three terms using $R/6$, choose
$\lambda_U\coloneq 1/(6p)$ in \eqref{un:eq:expanded-absorption-young-U}:
\begin{align}
U^{1-p}R^p
&\le\frac16R
 +(1-p)(6p)^{\frac{p}{1-p}}U\,.
\label{un:eq:expanded-absorption-U-choice}
\end{align}

Applying the same weighted Young inequality with $(V,q)$ and choosing
$\lambda_V\coloneq 1/(6q)$ gives, explicitly,
\begin{align}
V^{1-q}R^q
&=(\lambda_V R)^q
 \left(\lambda_V^{-\frac{q}{1-q}}V\right)^{1-q}
\le q\lambda_V R
 +(1-q)\lambda_V^{-\frac{q}{1-q}}V
\notag\\
&=\frac16R
 +(1-q)(6q)^{\frac{q}{1-q}}V\,.
\label{un:eq:expanded-absorption-V-choice}
\end{align}

For the square-root term, the elementary inequality
$ab\le\lambda a^2+b^2/(4\lambda)$, valid for every $\lambda>0$, with
$a=\sqrt R$ and $b=\sqrt Z$ gives
\begin{align}
\sqrt{ZR}
&\le\lambda R+\frac{Z}{4\lambda}\,.
\label{un:eq:expanded-absorption-root-young}
\end{align}
Taking $\lambda_Z\coloneq 1/6$ in
\eqref{un:eq:expanded-absorption-root-young} yields
\begin{align}
\sqrt{ZR}
&\le\frac16R+\frac32Z\,.
\label{un:eq:expanded-absorption-root-choice}
\end{align}

Substituting \eqref{un:eq:expanded-absorption-U-choice},
\eqref{un:eq:expanded-absorption-V-choice}, and
\eqref{un:eq:expanded-absorption-root-choice} into
\eqref{un:eq:expanded-absorption-six-terms} gives
\begin{align}
R
&\le
 \left(\frac16+\frac16+\frac16\right)R
 +(1-p)(6p)^{\frac{p}{1-p}}U
 +U^{1-p}\mathcal{C}^p
\notag\\
&\quad+(1-q)(6q)^{\frac{q}{1-q}}V
 +V^{1-q}\mathcal{C}^q
 +\frac32Z+\sqrt{Z\mathcal{C}}+K
\notag\\
&=\frac12R
 +(1-p)(6p)^{\frac{p}{1-p}}U
 +U^{1-p}\mathcal{C}^p
\notag\\
&\quad+(1-q)(6q)^{\frac{q}{1-q}}V
 +V^{1-q}\mathcal{C}^q
 +\frac32Z+\sqrt{Z\mathcal{C}}+K\,.
\label{un:eq:expanded-absorption-full-substitution}
\end{align}
Subtracting $R/2$ from both sides of
\eqref{un:eq:expanded-absorption-full-substitution} and multiplying by two
gives
\begin{align}
R
&\le2(1-p)(6p)^{\frac{p}{1-p}}U
 +2U^{1-p}\mathcal{C}^p
\notag\\
&\quad+2(1-q)(6q)^{\frac{q}{1-q}}V
 +2V^{1-q}\mathcal{C}^q
 +3Z+2\sqrt{Z\mathcal{C}}+2K\,.
\label{un:eq:expanded-absorption-after-moving}
\end{align}
Define
\begin{align*}
c_{p,q}
\coloneq \max\Bigl\{
&2(1-p)(6p)^{\frac{p}{1-p}}\,,
 2(1-q)(6q)^{\frac{q}{1-q}},3,2
\Bigr\}\,.
\end{align*}
which bounds every coefficient in
\eqref{un:eq:expanded-absorption-after-moving} and proves
\eqref{un:eq:absorption-conclusion}.
\end{proof}

\begin{proof}[Proof of \eqref{un:eq:selfbound-unknown:formal}]
If $\Reg(\pi^\star)<0$, \eqref{un:eq:selfbound-unknown:formal} follows
from its nonnegative right-hand side; hence assume $\Reg(\pi^\star)\ge0$.

Let
$\mathcal I^\star \coloneq \{i=(s,a):a\ne\pi^\star(s)\}$, $n_i\coloneq n_T(s,a)$, $\widetilde n_i\coloneq \widetilde n_T(s,a)$, $\Delta_i\coloneq \Delta(s,a)$,
and define the total expected gap charge
$\mathsf{Gap}_T\coloneq \sum_{i\in\mathcal I^\star}\Delta_i n_i$.
The gap-charge calculation in the proof of
\eqref{kn:eq:selfbound-result:formal} in \Cref{kn:sec:proof-main}, specifically
\eqref{kn:eq:gap-sum-reg}, applies without any transition assumption.
It gives
\begin{equation}
0\le \mathsf{Gap}_T\le\Reg(\pi^\star)+\mathcal{C}\,.
\label{un:eq:G-le-reg}
\end{equation}
We omit the repeated rearrangement of the self-bounding condition.

We first convert the upper counts in the leading term of the master bound.
For each $i\in\mathcal I^\star$, the power inequality
\eqref{un:eq:uob-power} gives
\begin{align}
\widetilde n_i^\al
&\le n_i^\al+\XiT^{\frac{\al}{2}}n_i^{\frac{\al}{2}}+\ThetaT^\al\,.
\label{un:eq:expanded-selfbound-uob-coordinate}
\end{align}
Multiply \eqref{un:eq:expanded-selfbound-uob-coordinate} by $\AT$ and sum over
$i\in\mathcal I^\star$.  The direct substitution is
\begin{align}
\AT\sum_{i\in\mathcal I^\star}\widetilde n_i^\al
&\le\AT\sum_{i\in\mathcal I^\star}n_i^\al
 +\AT\XiT^{\frac{\al}{2}}
  \sum_{i\in\mathcal I^\star}n_i^{\frac{\al}{2}}
 +\AT|\mathcal I^\star|\ThetaT^\al
\notag\\
&=\AT\sum_{i\in\mathcal I^\star}n_i^\al
 +\BT\sum_{i\in\mathcal I^\star}n_i^{\qhalf}
 +\AT|\mathcal I^\star|\ThetaT^\al\,,
\label{un:eq:split-uob-powers}
\end{align}
where the equality uses $\qhalf=\al/2$ from \eqref{un:eq:qhalf} and
$\BT=\AT\XiT^{\al/2}$ from \eqref{un:eq:BT}.

The proof of \Cref{kn:lem:gap-holder} in \Cref{kn:sec:proof-main}
applies verbatim to any $r\in(0,1)$, using the conjugate exponents
$1/r$ and $1/(1-r)$.  Thus
\begin{equation}
\sum_{i\in\mathcal I^\star}n_i^r
\le \mathsf{Gap}_T^r
\left(\sum_{i\in\mathcal I^\star}\Delta_i^{-\frac{r}{1-r}}\right)^{1-r}\,.
\label{un:eq:holder-gap}
\end{equation}
We omit the repeated factorization and H\"older calculation, and retain
the applications to the two different exponents below.

Apply \eqref{un:eq:holder-gap} first with $r=\al$.  By
\eqref{un:eq:Walpha} and \eqref{un:eq:Ueps-unknown},
\begin{equation}
\AT\sum_{i\in\mathcal I^\star}n_i^\al
\le\AT \mathsf{Gap}_T^\al \omega_{1/\eps}(\Delta)^{1-\al}
=\left[
 \AT^{\frac{1}{1-\al}}\omega_{1/\eps}(\Delta)
 \right]^{1-\al}\mathsf{Gap}_T^\al
=\mathcal U^{1-\al}\mathsf{Gap}_T^\al\,.
\label{un:eq:U-term}
\end{equation}
Here, the last equality uses \eqref{un:eq:Ueps-unknown}.

Apply \eqref{un:eq:holder-gap} next with
$r=\qhalf$.  By \eqref{un:eq:Wq} and \eqref{un:eq:Veps},
\begin{equation}
\BT\sum_{i\in\mathcal I^\star}n_i^{\qhalf}
\le\BT \mathsf{Gap}_T^{\qhalf}\omega_{1/(2\eps)}(\Delta)^{1-\qhalf}
=\left[
 \BT^{\frac{1}{1-\qhalf}}\omega_{1/(2\eps)}(\Delta)
 \right]^{1-\qhalf}\mathsf{Gap}_T^{\qhalf}
=\mathcal V^{1-\qhalf}\mathsf{Gap}_T^{\qhalf}\,.
\label{un:eq:V-term}
\end{equation}

Substitute \eqref{un:eq:U-term} and
\eqref{un:eq:V-term} into
\eqref{un:eq:split-uob-powers}.  Since
$|\mathcal I^\star|\le S(A-1)$, the entire upper-count contribution obeys
\begin{align}
\AT\sum_{i\in\mathcal I^\star}\widetilde n_i^\al
&\le \mathcal U^{1-\al}\mathsf{Gap}_T^\al
 +\mathcal V^{1-\qhalf}\mathsf{Gap}_T^{\qhalf}
 +\AT S(A-1)\ThetaT^\al\,.
\label{un:eq:expanded-selfbound-upper-count-final}
\end{align}
The three terms respectively account for the actual count, the
fractional transition correction, and the additive conversion remainder.

We now control the transition-sensitive comparator-deviation term.  By
\eqref{un:eq:Dcomp-sub-count},
\begin{equation}
\Dcomp(\pi^\star)
\le2H\sum_{i\in\mathcal I^\star}n_i
=2H\sum_{i\in\mathcal I^\star}
 \Delta_i n_i\,\Delta_i^{-1}
\le\frac{2H}{\Delta_{\min}}
 \sum_{i\in\mathcal I^\star}\Delta_i n_i
 =\frac{2H}{\Delta_{\min}}\mathsf{Gap}_T\,.
\label{un:eq:expanded-selfbound-D-to-G}
\end{equation}
      Here, \Cref{pre:def:selfbound} and finiteness of the state
and action spaces give $\Delta_i\ge\Delta_{\min}>0$ for every
$i\in\mathcal I^\star$, which justifies the last inequality.
Substituting this bound into the transition term and using
$c_{\eps,2}=2c_{\eps,1}^{\,2}$ gives
\begin{align}
c_{\eps,1}H\Lsigma\sqrt{\XiT\,\Dcomp(\pi^\star)}
&\le c_{\eps,1}H\Lsigma
 \sqrt{\XiT\frac{2H}{\Delta_{\min}}\mathsf{Gap}_T}
=\sqrt{
 \frac{2c_{\eps,1}^{\,2}\Lsigma^2H^3\XiT}
      {\Delta_{\min}}\mathsf{Gap}_T
 }
\notag\\
&=\sqrt{
 \frac{c_{\eps,2}\Lsigma^2H^3\XiT}{\Delta_{\min}}\mathsf{Gap}_T
 }
=\sqrt{\mathcal Z\mathsf{Gap}_T}\,.
\label{un:eq:Z-term}
\end{align}
Here, the inequality uses \eqref{un:eq:expanded-selfbound-D-to-G}
and the final equality uses the definition of $\mathcal Z$ in \eqref{un:eq:Zeps}.

Set $R\coloneq \Reg(\pi^\star)$.  Substituting
\eqref{un:eq:expanded-selfbound-upper-count-final} and \eqref{un:eq:Z-term}
into \eqref{un:eq:master-unknown:formal} gives
\begin{align}
R
&\le \mathcal U^{1-\al}\mathsf{Gap}_T^\al
 +\mathcal V^{1-\qhalf}\mathsf{Gap}_T^{\qhalf}
 +\sqrt{\mathcal Z\mathsf{Gap}_T}
+\AT S(A-1)\ThetaT^\al+\Rzero
\notag\\
&\le \mathcal U^{1-\al}\mathsf{Gap}_T^\al
 +\mathcal V^{1-\qhalf}\mathsf{Gap}_T^{\qhalf}
 +\sqrt{\mathcal Z\mathsf{Gap}_T}
 +\mathsf R_{\mathrm{const}}\,.
\label{un:eq:expanded-selfbound-master-G}
\end{align}
Here, the last inequality uses \eqref{un:eq:Rconst} with
$c_{\eps,3}\ge1$, so that
$\AT S(A-1)\ThetaT^\al+\Rzero\le \mathsf R_{\mathrm{const}}$.

By \eqref{un:eq:G-le-reg}, $0\le \mathsf{Gap}_T\le R+\mathcal{C}$.  Monotonicity of
$x^\al$, $x^{\qhalf}$, and $\sqrt x$ on $\mathbb R_+$ therefore gives
\begin{align}
\mathsf{Gap}_T^\al&\le(R+\mathcal{C})^\al\,,
& \mathsf{Gap}_T^{\qhalf}&\le(R+\mathcal{C})^{\qhalf}\,,
& \sqrt{\mathsf{Gap}_T}&\le\sqrt{R+\mathcal{C}}\,.
\label{un:eq:expanded-selfbound-monotone-substitution}
\end{align}
Substituting all three inequalities from
\eqref{un:eq:expanded-selfbound-monotone-substitution} into
\eqref{un:eq:expanded-selfbound-master-G} yields the exact absorption premise
\begin{align}
R
&\le \mathcal U^{1-\al}(R+\mathcal{C})^\al
 +\mathcal V^{1-\qhalf}(R+\mathcal{C})^{\qhalf}
 +\sqrt{\mathcal Z(R+\mathcal{C})}
 +\mathsf R_{\mathrm{const}}\,.
\label{un:eq:expanded-selfbound-absorption-premise}
\end{align}
Apply \Cref{un:lem:absorption} to
\eqref{un:eq:expanded-selfbound-absorption-premise} with
$p=\al$, $q=\qhalf$, $U=\mathcal U$, $V=\mathcal V$, $Z=\mathcal Z$, $K=\mathsf R_{\mathrm{const}}$.
The concrete conclusion \eqref{un:eq:absorption-conclusion} is
\begin{equation}
R
\le c_{\eps,4}\Bigl(
\mathcal U+\mathcal U^{1-\al}\mathcal{C}^\al
 +\mathcal V+\mathcal V^{1-\qhalf}\mathcal{C}^{\qhalf}
+\mathcal Z+\sqrt{\mathcal Z \mathcal{C}}+\mathsf R_{\mathrm{const}}
\Bigr)\,,
\label{un:eq:expanded-selfbound-after-absorption}
\end{equation}
which is exactly \eqref{un:eq:selfbound-unknown:formal}.

For the parameter dependence of $\mathcal U$, substituting
$\AT=c_{\mathrm{cnt},\eps} H\Lsigma\LamT^{1-\al}$ from \eqref{un:eq:Ceps-AT},
$\Lsigma=\sigma^{1/\eps}$, and $\al=1/\eps$ gives
\begin{equation*}
\AT^{\frac{1}{1-\al}}
=\gO_\eps\!\left(
H^{\frac{\eps}{\eps-1}}\sigma^{\frac{1}{\eps-1}}\LamT
\right)\,,
\notag
\end{equation*}
and hence
\begin{equation}
\mathcal U
=\gO_\eps\!\left(
H^{\frac{\eps}{\eps-1}}\sigma^{\frac{1}{\eps-1}}
\LamT\omega_{1/\eps}(\Delta)
\right)\,.
\label{un:eq:expanded-selfbound-U-leading}
\end{equation}
This proves \eqref{un:eq:U-leading}.
The remaining named terms depend on transition uncertainty and are
expanded below.

For $\mathcal V$, first substitute $\BT=\AT\XiT^{\al/2}$ from
\eqref{un:eq:BT} into \eqref{un:eq:Veps} without any intervening relaxation:
\begin{equation}
\mathcal V
=\left(\AT\XiT^{\frac{\al}{2}}\right)^{\frac{1}{1-\qhalf}}
\omega_{1/(2\eps)}(\Delta)
=\AT^{\frac{2\eps}{2\eps-1}}
\XiT^{\frac{1}{2\eps-1}}\omega_{1/(2\eps)}(\Delta)\,.
\label{un:eq:expanded-selfbound-V-direct}
\end{equation}
Substituting
$\AT=c_{\mathrm{cnt},\eps} H\sigma^{1/\eps}\LamT^{1-1/\eps}$ and
$\XiT=c_{\mathrm{occ}}HS^2A\mathcal L_T$ into
\eqref{un:eq:expanded-selfbound-V-direct} gives
\begin{align}
\mathcal V
&=\gO_\eps\!\left(
H^{\frac{2\eps}{2\eps-1}}
\sigma^{\frac{2}{2\eps-1}}
\LamT^{\frac{2(\eps-1)}{2\eps-1}}
H^{\frac{1}{2\eps-1}}S^{\frac{2}{2\eps-1}}
A^{\frac{1}{2\eps-1}}\mathcal L_T^{\frac{1}{2\eps-1}}
\omega_{1/(2\eps)}(\Delta)
\right)
\notag\\
&=\gO_\eps\!\left(
H^{\frac{2\eps+1}{2\eps-1}}
\sigma^{\frac{2}{2\eps-1}}S^{\frac{2}{2\eps-1}}A^{\frac{1}{2\eps-1}}
\LamT^{\frac{2(\eps-1)}{2\eps-1}}
\mathcal L_T^{\frac{1}{2\eps-1}}\omega_{1/(2\eps)}(\Delta)
\right)\,,
\label{un:eq:expanded-selfbound-V-leading}
\end{align}
which is \eqref{un:eq:V-leading}.

For $\mathcal Z$, directly substitute $\Lsigma=\sigma^{1/\eps}$ and
$\XiT=c_{\mathrm{occ}}HS^2A\mathcal L_T$ into \eqref{un:eq:Zeps}:
\begin{equation}
\mathcal Z
=\frac{c_{\eps,2}\Lsigma^2H^3\XiT}{\Delta_{\min}}
=\frac{c_{\eps,2}c_{\mathrm{occ}}
\sigma^{\frac{2}{\eps}}H^3(HS^2A\mathcal L_T)}{\Delta_{\min}}
=\gO_\eps\!\left(
\frac{\sigma^{\frac{2}{\eps}}H^4S^2A\mathcal L_T}{\Delta_{\min}}
\right)\,,
\label{un:eq:expanded-selfbound-Z-leading}
\end{equation}
which is \eqref{un:eq:Z-leading}.

For $\mathsf R_{\mathrm{const}}$, first substitute its definition and only then use subadditivity of $x^{1/\eps}$:
\begin{align}
&\quad \mathsf R_{\mathrm{const}} \notag \\
&=\Rzero+c_{\eps,3}\AT S(A-1)\ThetaT^{\frac{1}{\eps}}
\notag\\
&\le\Rzero+\gO_\eps\!\left(
H\sigma^{\frac{1}{\eps}}\LamT^{1-\frac{1}{\eps}}SA
\bigl(\UpsilonT^{\frac{1}{\eps}}+\GamSum^{\frac{1}{\eps}}+1\bigr)
\right)
\notag\\
&=\Rzero+\gO_\eps\!\Bigl(
\sigma^{\frac{1}{\eps}}\LamT^{1-\frac{1}{\eps}}
\bigl[
H^{1+\frac{1}{\eps}}S^{1+\frac{4}{\eps}}A^{1+\frac{1}{\eps}}
 \mathcal L_T^{\frac{1}{\eps}}
+H^3SA^{2-\frac{1}{\eps}}(1+\log(eT))^{\frac{1}{\eps}}
\bigr]
\Bigr)\,.
\label{un:eq:expanded-selfbound-Rconst-leading}
\end{align}
The first inequality in
\eqref{un:eq:expanded-selfbound-Rconst-leading} uses $A-1\le A$,
$\ThetaT=2(\UpsilonT+\GamSum+1)$, and
$(x+y+z)^{1/\eps}\le x^{1/\eps}+y^{1/\eps}+z^{1/\eps}$.  The final line
substitutes $\UpsilonT=c_{\mathrm{occ}}HS^4A\mathcal L_T$ and
$\GamSum=\Gamma(1+\log(eT))$, and then uses
$\Gamma^{1/\eps}=\gO_\eps(H^2A^{1-1/\eps})$.  This proves
\eqref{un:eq:Rconst-leading}, while $\Rzero$ itself is expanded in
\eqref{un:eq:Rzero-fully-expanded}.

The two corruption interactions follow by direct exponentiation of the
definitions of $\mathcal U$ and $\mathcal V$:
\begin{align}
\mathcal U^{1-\al}\mathcal{C}^\al
&=\AT \omega_{1/\eps}(\Delta)^{1-\al}\mathcal{C}^\al
=\gO_\eps\!\left(
H\sigma^{\frac{1}{\eps}}\LamT^{1-\frac{1}{\eps}}
\omega_{1/\eps}(\Delta)^{1-\frac{1}{\eps}}\mathcal{C}^{\frac{1}{\eps}}
\right)\,,
\label{un:eq:expanded-selfbound-U-corruption}\\
\mathcal V^{1-\qhalf}\mathcal{C}^{\qhalf}
&=\BT \omega_{1/(2\eps)}(\Delta)^{1-\qhalf}\mathcal{C}^{\qhalf}
=\AT\XiT^{\frac{1}{2\eps}}
\omega_{1/(2\eps)}(\Delta)^{1-\frac{1}{2\eps}}\mathcal{C}^{\frac{1}{2\eps}}
\notag\\
&=\gO_\eps\!\left(
H^{1+\frac{1}{2\eps}}\sigma^{\frac{1}{\eps}}S^{\frac{1}{\eps}}A^{\frac{1}{2\eps}}
\LamT^{1-\frac{1}{\eps}}\mathcal L_T^{\frac{1}{2\eps}}
\omega_{1/(2\eps)}(\Delta)^{1-\frac{1}{2\eps}}\mathcal{C}^{\frac{1}{2\eps}}
\right)\,.
\notag
\end{align}
Finally, \eqref{un:eq:expanded-selfbound-Z-leading} gives
\begin{align}
\sqrt{\mathcal Z \mathcal{C}}
&=\gO_\eps\!\left(
\sigma^{\frac{1}{\eps}}H^2S
\sqrt{\frac{A\mathcal L_T\mathcal{C}}{\Delta_{\min}}}
\right)\,.
\label{un:eq:expanded-selfbound-Z-corruption}
\end{align}
\end{proof}

\subsection{\texorpdfstring{Bounding $\mathsf{FTRL\text{-}Regret}^{\pi}(s)$}{Bounding FTRL-Regret}}
\label{un:sec:ftrl-regret}
We follow the four-part proof structure of \Cref{app:known}.
The FTRL decomposition is applied to the full realized loss sequence;
the conditional moment and stability estimates distinguish the predictable
events $\cE_t$ and $\cE_t^c$.

\subsubsection{Heavy-tailed Estimator Properties}
\label{un:sec:local-lemmas}
The suffix-return and centered-kernel estimates are shared prerequisites
for the stability argument here and the clipping argument in
\Cref{un:sec:clipping-bias}.

\paragraph{Moment of a Suffix Return}

The suffix-return moment bound \eqref{kn:eq:return-moment} from
\Cref{kn:lem:return-moment} in Appendix~\ref{kn:sec:ftrl-regret} applies
here: its proof uses only \Cref{pre:ass:moment}, conditional independence
of the loss table and trajectory randomization given $\cF_{t-1}$,
and conditional Minkowski's inequality.

\paragraph{Algebra of the Centered Action Kernel}

The centered-kernel identities \eqref{kn:eq:D-explicit}--\eqref{kn:eq:D-bound-two}
are supplied directly by \Cref{kn:lem:kernel} in
Appendix~\ref{kn:sec:ftrl-regret}, since the centered kernel and $\DL_p(a)$
have the same definitions here.

\paragraph{Mean, Moment, and Clipping Tail of the Advantage Function Estimator}

\begin{lemma}
\label{un:lem:estimator-properties}
Fix an episode $t$, a state $s\in\cS_h$, and an action $a$.  Conditional on
$\cF_{t-1}$,
\begin{align}
\Et[\widetilde Q_t(s,a)]
&=
\frac{\mu^{\pi_t}(s)}{\mut_t(s)}\bar Q_t(s,a)\,,
\label{un:eq:est-mean}\\
\Et[|\widetilde Q_t(s,a)|^\eps]
&\le
\frac{\mu^{\pi_t}(s)}{\mut_t(s)}
\Sigma_t(s)\DL_{p_{t,s}}(a)\,.
\label{un:eq:est-moment-exact}
\end{align}
Consequently, on $\cE_t$,
\begin{align}
\Et[|\widetilde Q_t(s,a)|^\eps]
&\le\Sigma_t(s)\DL_{p_{t,s}}(a)\,,
\label{un:eq:est-moment}\\
\Et\bigl[
|\widetilde Q_t(s,a)-\widehat Q_t(s,a)|
\bigr]
&\le d_t(s,a)\,,
\label{un:eq:tail-bound}
\end{align}
whereas on every history, without assuming $\cE_t$,
\begin{align}
\Et[|\widetilde Q_t(s,a)|^\eps]
&\le\gamma_t^{-1}\Sigma_t(s)\DL_{p_{t,s}}(a)\,,
\label{un:eq:est-moment-safe}\\
\Et\bigl[
|\widetilde Q_t(s,a)-\widehat Q_t(s,a)|
\bigr]
&\le\gamma_t^{-1}d_t(s,a)\,.
\label{un:eq:tail-bound-safe}
\end{align}
\end{lemma}

\begingroup
\begin{proof}
Condition on $\cF_{t-1}$.
The mean calculation and the moment calculation through
\eqref{kn:eq:expanded-estimator-moment-4} in
\Cref{kn:lem:estimator-properties} use only a positive predictable
denominator. They therefore apply to the present $\mut_t(s)$ and give
\eqref{un:eq:est-mean} together with
\[
\Et[|\widetilde Q_t(s,a)|^\eps]
\le\frac{\mu^{\pi_t}(s)}{\mut_t(s)}
     \Sigma_t(s)\DL_{p_{t,s}}(a)\,.
\]
The remaining distinction is exactly the occupancy ratio:
\begin{align}
\frac{\mu^{\pi_t}(s)}{\mut_t(s)}
&\le1 &&\text{on }\cE_t,
\label{un:eq:expanded-est-good-ratio}\\
\frac{\mu^{\pi_t}(s)}{\mut_t(s)}
&\le\gamma_t^{-1} &&\text{on every history}\,.
\label{un:eq:expanded-est-safe-ratio}
\end{align}
The first bound uses $P\in\cP_t$ and
$\mu^{\pi_t}(s)\le\mubar_t(s)\le\mut_t(s)$.
The second uses $\mu^{\pi_t}(s)\le1$ and $\mut_t(s)\ge\gamma_t$,
so it remains valid when confidence fails.
Importantly, $\cE_t$ is $\cF_{t-1}$-measurable: these are bounds on the
conditional moments for the corresponding histories, not moments
conditioned on the future-dependent event $\cE$.
Finally, apply the predictable-threshold inequality
\eqref{kn:eq:expanded-estimator-tail-2} to the two moment bounds.
It gives $d_t(s,a)$ on $\cE_t$ and $\gamma_t^{-1}d_t(s,a)$ on every
history, proving the two clipping-tail claims.
\end{proof}
\endgroup

\subsubsection{Pointwise Safety}
\label{un:sec:safety}
We next verify the pointwise stability condition and the deterministic
envelopes needed on confidence-failure histories.

The action-bonus bound \eqref{kn:eq:d-small} from \Cref{kn:lem:d-small}
in Appendix~\ref{kn:sec:ftrl-regret} applies on every history: the
threshold and tail-bonus definitions, \eqref{kn:eq:D-bound-one}, and
$G_t(s)\ge\mut_t(s)^{1-\eps}$ also hold for the denominator $\mut_t(s)$
defined in %
{\eqref{un:eq:unknown-inflated-occupancy}}.

\begin{lemma}[Pointwise size of $c_t,C_t,b_t,B_t$]
\label{un:lem:safety}
For every episode $t$,
\begin{align}
0\le c_t(s)&\le2H\Lsigma\,,
\label{un:eq:c-max}\\
0\le C_t(s,a)&\le4H^2\Lsigma\,,
\label{un:eq:C-max}\\
b_t(s)&\le K_{\mathrm{saf}}H\Lsigma A^{1-\al}
\mut_t(s)^{-\frac{\eps-1}{\eps}}\,,
\label{un:eq:b-pointwise}\\
0\le B_t(s,a)&\le
\frac{k_\al\beta_t(s)}{32H}
\le\frac{M_t(s,a)}{32H}\,,
\label{un:eq:B-small}\\
0\le C_t(s,a)&\le\frac{M_t(s,a)}{16}\,.
\label{un:eq:C-small}
\end{align}
Moreover,
\begin{equation}
\label{un:eq:g-small}
|g_t(s,a)|
\le\frac{1-\al}{16}\beta_t(s)\bar p_{t,s,a}^{\al-1}\,.
\end{equation}
\end{lemma}

\begin{proof}
We prove the displayed bounds in the order in which they are stated.

First, $w_t(s)=\mubar_t(s)-\mulow_t(s)+\gamma_t$ is nonnegative, and
$\mulow_t(s)\ge0$ implies
\begin{align}
0\le w_t(s)
&\le \mubar_t(s)+\gamma_t
=\mut_t(s)\,.
\label{un:eq:expanded-safety-w}
\end{align}
Substituting \eqref{un:eq:expanded-safety-w} into the definition of
$c_t(s)$ in %
{\eqref{un:eq:unknown-bias-envelope}} gives
\begin{align*}
0\le c_t(s)
&=2H\Lsigma\frac{w_t(s)}{\mut_t(s)}
\le2H\Lsigma\,,
\notag
\end{align*}
which proves \eqref{un:eq:c-max}.

Let $\bar C_t(s)\coloneq \sum_a{p_{t,s,a}}C_t(s,a)$.  Rectangularity gives a
single selector $P_t^C$ for which
\begin{equation}
C_t(s,a)=
\E_{s'\sim P_t^C(\cdot\mid s,a)}
\left[2c_t(s')+\bar C_t(s')\right]\,.
\label{un:eq:expanded-safety-C-recursion}
\end{equation}
Repeated substitution of \eqref{un:eq:expanded-safety-C-recursion}, together
with the terminal convention, yields
\begin{align}
C_t(s,a)
&=2\E_{P_t^C,\pi_t}\!\left[
\sum_{j=h(s)+1}^{H-1}c_t(s_j)
\middle|s_{h(s)}=s,a_{h(s)}=a
\right]
\label{un:eq:expanded-safety-C-unroll-1}\\
&\le
2(H-h(s)-1)\max_x c_t(x)
\le 4H^2\Lsigma\,.
\label{un:eq:expanded-safety-C-unroll-3}
\end{align}
Line \eqref{un:eq:expanded-safety-C-unroll-3} uses
\eqref{un:eq:c-max} and $H-h(s)-1\le H$.  Equations
\eqref{un:eq:expanded-safety-C-unroll-1}--\eqref{un:eq:expanded-safety-C-unroll-3}
establish \eqref{un:eq:C-max}.

The remaining scalar-bonus calculation is the same as in the proof of
\Cref{kn:lem:safety} in Appendix~\ref{kn:sec:ftrl-regret}.  Indeed, with
$x_t(s)=\mut_t(s)^{1-\eps}$, the definitions of $G_t$, $\beta_t$,
$\Sigma_t$, $h_t$, $z_t$, and $\nu_t$ are unchanged, while
$\gamma_t\le\mut_t(s)=\mubar_t(s)+\gamma_t\le2$ and
\eqref{un:eq:C-max} provide the same bounds used there.  Thus the
changing-rate, heavy-tail, and squared-confidence estimates in that proof
give \eqref{un:eq:b-pointwise}; we omit their repeated algebra.

Let $b_t^{\max}\coloneq \max_x b_t(x)$.  The optimistic recursion takes maxima of expectations of nonnegative
quantities.  Unrolling the nonnegative recursion %
{\eqref{un:eq:B-recursion-unknown}} over at most $H$ nonterminal layers gives
\begin{equation}
0\le B_t(s,a)
\le
\sum_{j=0}^{H-1}\left(1+\frac1H\right)^j b_t^{\max}
\le H\left(1+\frac1H\right)^{H-1}b_t^{\max}
\le eH b_t^{\max}\,.
\label{un:eq:B-crude}
\end{equation}
Because $\mut_t(x)\ge\gamma_t$ and the exponent in
\eqref{un:eq:b-pointwise} is negative,
\begin{align}
B_t(s,a)
&\le eK_{\mathrm{saf}}H^2\Lsigma A^{1-\al}
\gamma_t^{-\frac{\eps-1}{\eps}}\,.
\label{un:eq:B-crude-two}
\end{align}

Starting from \eqref{un:eq:B-crude-two}, the cases $t\le\Gamma$ and
$t>\Gamma$ are exactly the corresponding cases in the proof of
\Cref{kn:lem:safety}.  Their only occupancy inputs are
$\mut_t(s)\ge\gamma_t$ and $\mut_t(s)\le2$, which hold here on every
history.  They therefore give \eqref{un:eq:B-small} with the same constants.
The final comparisons for $C_t$ and $g_t$ in that proof use only
\eqref{un:eq:C-max}, \Cref{kn:lem:d-small}, and the threshold and constant
definitions, so they also apply unchanged and establish
\eqref{un:eq:C-small} and \eqref{un:eq:g-small}.
\end{proof}

\begin{lemma}[Event-free deterministic envelopes for the full sequence]
\label{un:lem:sequence-envelope}
For every episode $t$, state $s$, and action $a$, the quantities used by the
full-sequence FTRL analysis satisfy
\begin{align}
\beta_t(s)&\le\beta_{\max}\,,
&
\gamma_t^{-1}&\le\Tbar\,,
\label{un:eq:sequence-beta-gamma}\\
b_t^{\max}\coloneq \max_x b_t(x)
&\le
K_{\mathrm{saf}}H\Lsigma A^{1-\al}\Tbar^{1-\al}\,,
&
\max_{x,b}B_t(x,b)&\le eH b_t^{\max}\,,
\label{un:eq:sequence-b-B}\\
|r_t(s,a)|
&\le2H\Lsigma\bigl(1+\gamma_t^{-1}\bigr)
\le4H\Lsigma\Tbar\,,
&
0\le\nu_t(s)&\le b_t(s)\le b_t^{\max}\,.
\label{un:eq:sequence-r-nu}
\end{align}
Consequently, all quantities in
\eqref{un:eq:Fstab-def}--\eqref{un:eq:Fnu-def} are finite deterministic
envelopes that do not use a lower bound on any action probability.
\end{lemma}

\begingroup
\begin{proof}
All bounds below hold without assuming $P\in\cP_t$.
Since $\mut_\tau(s)\ge\gamma_\tau$ and $1-\eps<0$,
\[
G_t(s)\le1+\sum_{\tau=1}^T\gamma_\tau^{1-\eps},
\qquad
\beta_t(s)\le
\beta_0+c_\beta H\Lsigma
 \left(1+\sum_{\tau=1}^T\gamma_\tau^{1-\eps}\right)^{1/\eps}
=\beta_{\max}\,.
\]
Moreover, $\Gamma\ge1$ implies $\gamma_t\ge1/t\ge1/\Tbar$.
Substituting these deterministic bounds into \eqref{un:eq:b-pointwise}
and the Bellman bound \eqref{un:eq:B-crude} gives
\[
b_t^{\max}\le K_{\mathrm{saf}}H\Lsigma A^{1-\al}
                 \gamma_t^{-(1-\al)}
\le K_{\mathrm{saf}}H\Lsigma A^{1-\al}\Tbar^{1-\al},
\qquad
\max_{x,b}B_t(x,b)\le eH b_t^{\max}\,.
\]
For the signed denominator bias, keeping the absolute value is
necessary on confidence-failure histories:
\begin{align*}
|r_t(s,a)|
&=\frac{|\mut_t(s)-\mu^{\pi_t}(s)|}{\mut_t(s)}|\bar Q_t(s,a)|\\
&\le2H\Lsigma\left(1+\frac{\mu^{\pi_t}(s)}{\mut_t(s)}\right)
\le2H\Lsigma(1+\gamma_t^{-1})
\le4H\Lsigma\Tbar\,.
\end{align*}
Finally, $\nu_t(s)$ is a nonnegative summand of $b_t(s)$, so
$0\le\nu_t(s)\le b_t(s)\le b_t^{\max}$.
Together these prove \eqref{un:eq:sequence-beta-gamma}--\eqref{un:eq:sequence-r-nu}
using only the state-denominator floor, not an action-probability floor.
\end{proof}
\endgroup

\subsubsection{Conditional Stability and the FTRL Bound}

Fix a state $s$ and abbreviate
$\beta_t\coloneq \beta_t(s)$, $\Sigma_t\coloneq \Sigma_t(s)$, $M_{t,a}\coloneq M_t(s,a)$.
Let $a^{\star}$ be an arbitrary comparator action at this state.  For each $t$,
let $\widetilde p_{t+1}$ denote the same-inverse-learning-rate look-ahead
point in \eqref{aux:eq:lookahead-point} for this state's cumulative loss
sequence.
Define the analysis-only confidence-failure corrections
\begin{align}
\mathsf e_t^{\mathrm{clip}}(s)
&\coloneq
2\bigl(1+\gamma_t^{-1}\bigr)
 k_\al^{1-\eps}\Sigma_t(s)\beta_t(s)^{1-\eps}z_t(s)
+\frac{2H\Lsigma}{\gamma_t}\,,
\label{un:eq:eclip-def}\\
\mathsf e_t^{\mathrm{stab}}(s)
&\coloneq
\frac{32k_\al^2}{1-\al}\,
\beta_t(s)z_t(s)\,.
\label{un:eq:estab-def}
\end{align}
The deterministic envelopes in
\eqref{un:eq:Fstab-def}--\eqref{un:eq:Fclip-def} satisfy
\begin{equation}
\label{un:eq:local-bad-envelopes}
\mathsf e_t^{\mathrm{clip}}(s)\le\mathsf F_{\mathrm{clip}}\,,
\qquad
\mathsf e_t^{\mathrm{stab}}(s)\le\mathsf F_{\mathrm{stab}}
\qquad\text{for every }t,s\,.
\end{equation}

\begin{lemma}[Conditional stability on the full FTRL sequence]
\label{un:lem:conditional-stability}
For every $t$,
\begin{align}
&\quad\Et\left[
\ip{p_{t,s}-\widetilde p_{t+1}}{g_t(s,\cdot)}
-\beta_tD_{\psi_\al}(\widetilde p_{t+1},p_{t,s})
\right]
\notag\\
&\le
\frac{64}{1-\al}k_\al^{2-\eps}
\Sigma_t\beta_t^{1-\eps}z_t(s)
+\nu_t(s)
+\frac1H\ip{p_{t,s}}{B_t(s,\cdot)}
+\ind\{\cE_t^c\}\mathsf e_t^{\mathrm{stab}}(s)\,.
\label{un:eq:conditional-stability}
\end{align}
Moreover,
$\mathsf e_t^{\mathrm{stab}}(s)\le\mathsf F_{\mathrm{stab}}$.
\end{lemma}

\begingroup
\begin{proof}
Let
$\mathsf S_t(s)=\ip{p_{t,s}-\widetilde p_{t+1}}{g_t(s,\cdot)}
-\beta_tD_{\psi_\al}(\widetilde p_{t+1},p_{t,s})$.
The event-free safety bound \eqref{un:eq:g-small} allows
\Cref{aux:lem:vector-tsallis} to be applied on the full realized FTRL
sequence. As in \Cref{kn:lem:conditional-stability}, square splitting gives
\begin{equation}
\mathsf S_t(s)\le\frac{16}{(1-\al)\beta_t}
\sum_a\bar p_{t,s,a}^{2-\al}
 \bigl(\widehat Q_t(s,a)^2+d_t(s,a)^2+B_t(s,a)^2+C_t(s,a)^2\bigr)\,.
\label{un:eq:split-square}
\end{equation}
On $\cE_t$, the moment bound \eqref{un:eq:est-moment},
$d_t\le M_t$, and \eqref{kn:eq:D-bound-one} are exactly the inputs
to the known-transition calculation, and hence
\begin{equation}
\frac{16}{(1-\al)\beta_t}
\sum_a\bar p_{t,s,a}^{2-\al}
 \bigl(\Et[\widehat Q_t(s,a)^2]+d_t(s,a)^2\bigr)
\le\frac{64k_\al^{2-\eps}}{1-\al}
       \Sigma_t\beta_t^{1-\eps}z_t(s)\,.
\label{un:eq:expanded-stability-heavy-3}
\end{equation}
On $\cE_t^c$, use the deterministic bounds
$|\widehat Q_t(s,a)|,d_t(s,a)\le M_{t,a}$ instead:
\begin{equation}
\frac{16}{(1-\al)\beta_t}
\sum_a\bar p_{t,s,a}^{2-\al}
 \bigl(\widehat Q_t(s,a)^2+d_t(s,a)^2\bigr)
\le\frac{32k_\al^2}{1-\al}\beta_t z_t(s)
=\mathsf e_t^{\mathrm{stab}}(s)\,.
\label{un:eq:expanded-stability-bad-final}
\end{equation}
The square costs of the two predictable bonuses obey, on every history,
\begin{align}
\frac{16}{(1-\al)\beta_t}
\sum_a\bar p_{t,s,a}^{2-\al}C_t(s,a)^2&\le\nu_t(s),
\label{un:eq:expanded-stability-C-2}\\
\frac{16}{(1-\al)\beta_t}
\sum_a\bar p_{t,s,a}^{2-\al}B_t(s,a)^2
&\le H^{-1}\ip{p_{t,s}}{B_t(s,\cdot)}\,.
\label{un:eq:expanded-stability-B-4}
\end{align}
These are the weighted square bounds from
\Cref{kn:lem:conditional-stability}, using \eqref{un:eq:nu-def} and
\eqref{un:eq:B-small}; neither requires the confidence event.

Because $\cE_t\in\cF_{t-1}$, its indicator can be taken outside $\Et[\cdot]$.
Taking conditional expectations in \eqref{un:eq:split-square} and using
the corresponding bounds on $\cE_t$ and $\cE_t^c$ proves
\eqref{un:eq:conditional-stability}. No episodes are removed from the
FTRL update sequence. Finally,
\[
\mathsf e_t^{\mathrm{stab}}(s)
\le\frac{32k_\al^2}{1-\al}\beta_{\max}A^{1-\al}
\le\mathsf F_{\mathrm{stab}}\,,
\]
by \Cref{un:lem:sequence-envelope} and \eqref{un:eq:Fstab-def}.
\end{proof}
\endgroup

The variable-rate FTRL inequality \eqref{aux:eq:ftrl-vertex}, together
with the preceding conditional stability bound, controls the cumulative
FTRL term.  We combine it with clipping compensation in
\Cref{un:sec:local-regret}, retaining both confidence-failure corrections.

\subsection{\texorpdfstring{Bounding $\mathsf{Clipping\text{-}Bias}^{\pi}(s)$}{Bounding Clipping-Bias}}
\label{un:sec:clipping-bias}
Fix a state $s$ and comparator action $a^{\star}$, and use the abbreviations
$\beta_t=\beta_t(s)$, $\Sigma_t=\Sigma_t(s)$, and $M_{t,a}=M_t(s,a)$.
The look-ahead point $\widetilde p_{t+1}$ and the corrections
$\mathsf e_t^{\mathrm{clip}}(s)$ and $\mathsf e_t^{\mathrm{stab}}(s)$
are those defined in \Cref{un:sec:ftrl-regret}.

\begin{lemma}[Clipping compensation on the full FTRL sequence]
\label{un:lem:clipping-compensation}
Let
$\tau_t(s,a) \coloneq \Et[\widetilde Q_t(s,a)-\widehat Q_t(s,a)]$.
Then, for every comparator action $a^{\star}$,
\begin{align}
\ip{p_{t,s}-e_{a^{\star}}}{\tau_t(s,\cdot)+d_t(s,\cdot)}
&\le
4k_\al^{1-\eps}
\Sigma_t\beta_t^{1-\eps}z_t(s)
+\ind\{\cE_t^c\}\mathsf e_t^{\mathrm{clip}}(s)\,.
\label{un:eq:tail-z-bound}
\end{align}
Moreover, the confidence-failure correction in
\eqref{un:eq:tail-z-bound} obeys the first inequality in
\eqref{un:eq:local-bad-envelopes}.
\end{lemma}

\begingroup
\begin{proof}
On the predictable event $\cE_t$, \eqref{un:eq:tail-bound} gives
$|\tau_t(s,a)|\le d_t(s,a)$, so
\Cref{kn:lem:clipping-compensation} applies unchanged.
In particular, the threshold and centered-kernel calculation gives,
on every history,
\begin{equation}
p_{t,s,a}d_t(s,a)
\le2k_\al^{1-\eps}\Sigma_t\beta_t^{1-\eps}\bar p_{t,s,a}^{\al}\,.
\label{un:eq:expanded-clipping-substitute-4}
\end{equation}
Thus the good-event bound is
$4k_\al^{1-\eps}\Sigma_t\beta_t^{1-\eps}z_t(s)$.

On $\cE_t^c$, the envelope $|\tau_t(s,a)|\le\gamma_t^{-1}d_t(s,a)$
does not make $\tau_t+d_t$ nonnegative.
We instead control the comparator coordinate through the first absolute
moment of the centered kernel:
\begin{equation}
\sum_b p_{t,s,b}|\Kcen_{p_{t,s}}(a,b)|
=2(1-p_{t,s,a})\le2\,.
\label{un:eq:centered-kernel-first-moment}
\end{equation}
Conditional Jensen and \Cref{kn:lem:return-moment} then give
\begin{equation}
|\tau_t(s,a)|
\le\Et[|\widetilde Q_t(s,a)|]
\le\frac{\mu^{\pi_t}(s)}{\mut_t(s)}
       H\Lsigma\sum_b p_{t,s,b}|\Kcen_{p_{t,s}}(a,b)|
\le\frac{2H\Lsigma}{\gamma_t}\,.
\label{un:eq:expanded-clipping-comparator-first-moment}
\end{equation}
There is no factor $1/p_{t,s,a}$ in this envelope.
Expanding the inner product and using $-d_t(s,a^{\star})\le0$ yields
\begin{align}
\ip{p_{t,s}-e_{a^{\star}}}{\tau_t(s,\cdot)+d_t(s,\cdot)}
&\le\sum_a p_{t,s,a}(|\tau_t(s,a)|+d_t(s,a))
       +|\tau_t(s,a^{\star})|-d_t(s,a^{\star})
\notag\\
&\le(1+\gamma_t^{-1})\sum_a p_{t,s,a}d_t(s,a)
       +\frac{2H\Lsigma}{\gamma_t}
\notag\\
&\le2(1+\gamma_t^{-1})k_\al^{1-\eps}
       \Sigma_t\beta_t^{1-\eps}z_t(s)
       +\frac{2H\Lsigma}{\gamma_t}
=\mathsf e_t^{\mathrm{clip}}(s)\,.
\label{un:eq:expanded-clipping-bad-final}
\end{align}
Combining the two predictable cases proves \eqref{un:eq:tail-z-bound}
for the full sequence.
For the deterministic envelope, $\Sigma_t\le H^\eps\sigma\gamma_t^{1-\eps}$,
$\beta_t^{1-\eps}\le\beta_0^{1-\eps}$,
$z_t(s)\le A^{1-\al}$, and $\gamma_t^{-1}\le\Tbar$ imply
\[
\mathsf e_t^{\mathrm{clip}}(s)
\le4k_\al^{1-\eps}H^\eps\sigma\beta_0^{1-\eps}
       A^{1-\al}\Tbar^\eps+2H\Lsigma\Tbar
=\mathsf F_{\mathrm{clip}}\,.
\]
\end{proof}
\endgroup

\subsection{\texorpdfstring{Bounding $\mathsf{Estimator\text{-}Bias}^{\pi}(s)$}{Bounding Estimator-Bias}}
\label{un:sec:estimator-bias}
We now control the comparator-occupancy-weighted signed estimator bias.
We first state and prove the aggregate signed-bias bound, then establish
the Bellman-residual estimate used in its proof.  The robust dilated
reduction is given in \Cref{aux:sec:dilated-reduction}, and the
confidence-failure contributions are controlled in
\Cref{un:lem:failure-budget} within \Cref{un:sec:master-proof}.

For a deterministic comparator $\pi$, abbreviate
\begin{equation}
\label{un:eq:positive-occupancy}
d_t^\pi(s,a)
\coloneq
[\mu^{\pi_t}(s,a)-\mu^\pi(s,a)]_+\,,
\qquad
d_t^\pi(s)\coloneq \sum_a d_t^\pi(s,a)\,.
\end{equation}
Notice that
\begin{equation}
\label{un:eq:d-less-mu}
d_t^\pi(s,a)\le\mu^{\pi_t}(s,a)\,,
\qquad
d_t^\pi(s)\le\mu^{\pi_t}(s)\,.
\end{equation}

\begin{lemma}[Comparator-sensitive signed-bias bound]\label{un:lem:signed-bias-global}
For every deterministic policy $\pi$,
\begin{align}
&\quad\E\left[
\ind\{\cE\}
\sum_{t=1}^T\sum_s\mu^\pi(s)
\ip{p_{t,s}-e_{\pi(s)}}
{r_t(s,\cdot)+C_t(s,\cdot)}
\right]
\notag\\
&\le
c_{\eps,1}H\Lsigma\sqrt{\XiT\,\Dcomp(\pi)}
+c_\eps\Lsigma H^2S^4A^2\mathcal L_T
+c_\eps H\Lsigma\bigl(\UpsilonT+S\GamSum\bigr)\,.
\label{un:eq:signed-bias-global}
\end{align}
\end{lemma}

\begingroup
\begin{proof}
On $\cE_t$, \Cref{un:lem:signed-residual} identifies
$\mathcal L_t^{\mathrm{bias}}$ as the $Q$-function of $\pi_t$ for
the nonnegative loss $\zeta_t$.
Adding the statewise scalar $c_t$ cancels in the policy difference.
Applying \Cref{un:lem:performance-difference} as in
\eqref{kn:eq:expanded-bias-pd-1}, we retain the positive occupancy
discrepancy:
\begin{align}
&\quad\sum_s\mu^\pi(s)
\ip{p_{t,s}-e_{\pi(s)}}{r_t(s,\cdot)+C_t(s,\cdot)}
\notag\\
&=
\sum_{s,a}
\bigl(\mu^{\pi_t}(s,a)-\mu^\pi(s,a)\bigr)\zeta_t(s,a)
\le
\sum_{s,a}d_t^\pi(s,a)\zeta_t(s,a)\,.
\label{un:eq:bias-to-positive}
\end{align}
Line \eqref{un:eq:bias-to-positive} follows from
$\zeta_t(s,a)\ge0$ and the definition
$d_t^\pi(s,a)=[\mu^{\pi_t}(s,a)-\mu^\pi(s,a)]_+$.

Substituting the three summands from \eqref{un:eq:zeta-upper} into
\eqref{un:eq:bias-to-positive}, multiplying by
$\ind\{\cE\}$, summing over $t$, and taking expectations gives
\begin{equation}
\E\left[
\ind\{\cE\}
\sum_{t,s}\mu^\pi(s)
\ip{p_{t,s}-e_{\pi(s)}}{r_t(s,\cdot)+C_t(s,\cdot)}
\right]
\le 2\mathsf C_{\mathrm{cur}}
+2\mathsf C_{\mathrm{next}}
+2\mathsf C_{\mathrm{rad}}\,,
\label{un:eq:expanded-signed-bias-three}
\end{equation}
where
\begin{align}
\mathsf C_{\mathrm{cur}}
&\coloneq
\E\left[
\ind\{\cE\}\sum_{t,s}d_t^\pi(s)c_t(s)
\right]\,,
\notag\\
\mathsf C_{\mathrm{next}}
&\coloneq
\E\left[
\ind\{\cE\}
\sum_{t,s,a}d_t^\pi(s,a)
\E_{s'\sim P(\cdot\mid s,a)}\left[c_t(s')\right]
\right]\,,
\label{un:eq:expanded-signed-bias-next-def}\\
\mathsf C_{\mathrm{rad}}
&\coloneq
\E\left[
\ind\{\cE\}
\sum_{t,s,a}d_t^\pi(s,a)
\sum_{x}|P_t^C(x\mid s,a)-P(x\mid s,a)|
F_t(x)
\right]\,,
\label{un:eq:expanded-signed-bias-radius-def}\\
F_t(x)
&\coloneq
\E_{P_t^C,\pi_t}\!\left[
\sum_{j=h(x)}^{H-1}c_t(s_j)
\middle|s_{h(x)}=x
\right]\,.
\notag
\end{align}
We bound the three quantities in
\eqref{un:eq:expanded-signed-bias-three} separately and then substitute all
three bounds back into that formula.

\paragraph{Bounding $\mathsf C_{\mathrm{cur}}$}
Define on every history the predictable bounded weight
\begin{equation}
g_t(s)=\min\{1,d_t^\pi(s)/\mut_t(s)\}\,.
\label{un:eq:expanded-signed-bias-g}
\end{equation}
The true occupancy, fixed comparator, and algorithmic quantities are
$\cF_{t-1}$-measurable. On $\cE$,
$d_t^\pi(s)\le\mu^{\pi_t}(s)\le\mut_t(s)$, so the minimum is inactive.
Writing $w_t=\mubar_t-\mulow_t+\gamma_t$ gives
\begin{equation}
\mathsf C_{\mathrm{cur}}
=2H\Lsigma\,\E\!\left[\ind\{\cE\}\sum_{t,s}g_t(s)w_t(s)\right]\,.
\label{un:eq:expanded-signed-bias-current-substitute}
\end{equation}
Let $P_t^{\mathrm{up},s}$ and $P_t^{\mathrm{low},s}$ be the fixed measurable
upper and lower occupancy selectors. On $\cE$,
\begin{equation}
\mubar_t(s)-\mulow_t(s)
=|\mu^{P_t^{\mathrm{up},s},\pi_t}(s)-\mu^{\pi_t}(s)|
 +|\mu^{P_t^{\mathrm{low},s},\pi_t}(s)-\mu^{\pi_t}(s)|\,.
\label{un:eq:expanded-signed-bias-width}
\end{equation}
The quadratic weight is controlled by the discrepancy itself:
\begin{equation}
X_g
=\E\!\left[\ind\{\cE\}\sum_{t,s}
 \mu^{\pi_t}(s)\frac{d_t^\pi(s)^2}{\mut_t(s)^2}\right]
\le\E\!\left[\ind\{\cE\}\sum_{t,s}d_t^\pi(s)\right]
\le\Dcomp(\pi)\,.
\label{un:eq:expanded-signed-bias-Xg-current-4}
\end{equation}
Indeed, $\mu^{\pi_t}(s)d_t^\pi(s)/\mut_t(s)^2\le1$ on $\cE$.
Apply \Cref{un:lem:weighted-occupancy} to each selector in
\eqref{un:eq:expanded-signed-bias-width}, with this same weight.
Each contributes at most $\sqrt{\XiT\Dcomp(\pi)}+\UpsilonT$.
The floor contributes at most $S\GamSum$ because $g_t\le1$. Therefore
\begin{equation}
\mathsf C_{\mathrm{cur}}
\le2H\Lsigma\left[
 2\sqrt{\XiT\Dcomp(\pi)}+2\UpsilonT+S\GamSum\right]\,.
\label{un:eq:bias-current}
\end{equation}

\paragraph{Bounding $\mathsf C_{\mathrm{next}}$}
Transport the discrepancy through one true transition:
\[
\widetilde d_t^\pi(x)=\sum_{s,a}d_t^\pi(s,a)P(x\mid s,a)\,,
\]
where only the layer immediately preceding $x$ contributes.
True occupancy flow and $d_t^\pi(s,a)\le\mu^{\pi_t}(s,a)$ give
\begin{align}
\widetilde d_t^\pi(x)&\le\mu^{\pi_t}(x),
\label{un:eq:expanded-signed-bias-dtilde-pointwise}\\
\sum_x\widetilde d_t^\pi(x)&\le\sum_{s,a}d_t^\pi(s,a)\,.
\label{un:eq:expanded-signed-bias-dtilde-mass}
\end{align}
Now
$\mathsf C_{\mathrm{next}}
=\E[\ind\{\cE\}\sum_{t,x}\widetilde d_t^\pi(x)c_t(x)]$.
Define the predictable weight
$\widetilde g_t(x)=\min\{1,\widetilde d_t^\pi(x)/\mut_t(x)\}$.
The preceding pointwise and mass bounds imply
\[
X_{\widetilde g}
=\E\!\left[\ind\{\cE\}\sum_{t,x}
 \mu^{\pi_t}(x)\frac{\widetilde d_t^\pi(x)^2}{\mut_t(x)^2}\right]
\le\E\!\left[\ind\{\cE\}\sum_{t,x}\widetilde d_t^\pi(x)\right]
\le\Dcomp(\pi)\,.
\]
Thus the two selector applications and the floor bound from the
current-state argument apply with $\widetilde g_t$, giving
\begin{equation}
\mathsf C_{\mathrm{next}}
\le2H\Lsigma\left[
 2\sqrt{\XiT\Dcomp(\pi)}+2\UpsilonT+S\GamSum\right]\,.
\label{un:eq:expanded-signed-bias-next-final}
\end{equation}

\paragraph{Bounding $\mathsf C_{\mathrm{rad}}$}
For the transition-radius quantity, \eqref{un:eq:c-max} implies
\begin{equation}
0\le F_t(x)\le H\max_y c_t(y)\le2H^2\Lsigma\,.
\label{un:eq:expanded-signed-bias-F-bound}
\end{equation}

We then bound $\mathsf C_{\mathrm{rad}}$ in the following steps.
\begin{enumerate}[leftmargin=2.2em,label=(\roman*)]
\item
\emph{Selector-relative radius via Young's inequality.}
We adapt the transition-bias argument of
\citet[Appendix~F]{DannWeiZimmert2023} to the positive discrepancy
$d_t^\pi$ and the present heavy-tail scale $\Lsigma$.
Write $Q_t=P_t^C$ and $\rho_t(s,a)=\iota/N_t^+(s,a)$.

Fix $(t,s,a,x)$ on $\cE$, abbreviate
$e=|Q_t(x\mid s,a)-P(x\mid s,a)|$ and $\rho=\rho_t(s,a)$.
The true-radius bound, $P(x\mid s,a)\le Q_t(x\mid s,a)+e$, and Young's
inequality give
\[
e\le8\sqrt{P(x\mid s,a)\rho}+56\rho
\le8\sqrt{Q_t(x\mid s,a)\rho}+\tfrac12e+88\rho\,.
\]
Rearranging and applying Young's inequality once more yields, for
$0<\lambda\le1$,
\begin{align}
|Q_t(x\mid s,a)-P(x\mid s,a)|
&\le16\sqrt{Q_t(x\mid s,a)\rho_t(s,a)}+176\rho_t(s,a)
\notag\\
&\le\lambda Q_t(x\mid s,a)
  +(64/\lambda+176)\rho_t(s,a)
\notag\\
&\le\lambda Q_t(x\mid s,a)+\frac{240}{\lambda}\rho_t(s,a)\,.
\label{un:eq:sito-selector-relative-radius}
\end{align}
Multiplying \eqref{un:eq:sito-selector-relative-radius} by the nonnegative
weight $d_t^\pi(s,a)F_t(x)$ (recall $c_t\ge0$, hence $F_t\ge0$), summing
over $(t,s,a,x)$, and taking expectations on $\cE$, the definition
\eqref{un:eq:expanded-signed-bias-radius-def} separates the radius cost into
a propagated term and a reciprocal-count term:
\begin{align}
\mathsf C_{\mathrm{rad}}
&\le\lambda\E\!\left[\ind\{\cE\}
\sum_{t,s,a}d_t^\pi(s,a)\sum_x Q_t(x\mid s,a)F_t(x)\right]\notag\\
&\quad
+\frac{240}{\lambda}\E\!\left[\ind\{\cE\}
\sum_{t,s,a}d_t^\pi(s,a)\rho_t(s,a)\sum_x F_t(x)\right]\,.
\label{un:eq:expanded-signed-bias-radius-split}
\end{align}
All successor sums here are over $x\in\cS_{h(s)+1}$, with $F_t=0$
on the terminal layer.

\item
\emph{Propagation through a feasible suffix kernel.}
For $h(y)>h(s)$, let
$K_t(y\mid s,a)$ be the probability of visiting $y$ in layer $h(y)$
when starting from $(s,a)$ and then following $Q_t,\pi_t$.
Set this quantity to zero when $h(y)\le h(s)$, and define, for nonterminal $y$,
\begin{equation}
\widehat d_t^\pi(y)
\coloneq\sum_{\substack{s,a:\ h(s)<h(y)}}
 d_t^\pi(s,a)K_t(y\mid s,a)\,.
\label{un:eq:sito-propagated-discrepancy}
\end{equation}
By the definition of $F_t$, $\sum_xQ_t(x\mid s,a)F_t(x)$ is the expected
sum of $c_t$ over the nonterminal states visited after $(s,a)$ under
$(Q_t,\pi_t)$, which equals $\sum_{y\notin\cS_H}K_t(y\mid s,a)c_t(y)$.
Multiplying by $d_t^\pi(s,a)$ and interchanging the finite nonnegative sums
over $(s,a)$ and $y$ gives, on every history,
\begin{equation}
\sum_{s,a}d_t^\pi(s,a)\sum_xQ_t(x\mid s,a)F_t(x)
=\sum_{y\notin\cS_H}\widehat d_t^\pi(y)c_t(y)\,.
\label{un:eq:sito-propagation-identity}
\end{equation}
Next, fix a predecessor layer $h<h(y)$, and let $P_t^{(h)}$ be the hybrid
kernel that uses $P$ for transitions out of layers below $h$ and $Q_t$ from
layer $h$ onward. On $\cE$,
\begin{align}
\sum_{s\in\cS_h,a}d_t^\pi(s,a)K_t(y\mid s,a)
&\le\sum_{s\in\cS_h,a}\mu^{P,\pi_t}(s,a)K_t(y\mid s,a)\notag\\
&=\mu^{P_t^{(h)},\pi_t}(y)\le\mubar_t(y)\,,
\label{un:eq:sito-hybrid-domination}
\end{align}
where the first inequality uses
$d_t^\pi(s,a)\le\mu^{\pi_t}(s,a)=\mu^{P,\pi_t}(s,a)$ from
\eqref{un:eq:d-less-mu};
the equality holds because $P_t^{(h)}$ coincides with $P$ before layer $h$,
so that $\mu^{P_t^{(h)},\pi_t}(s,a)=\mu^{P,\pi_t}(s,a)$ for $s\in\cS_h$,
and coincides with $Q_t$ from layer $h$ onward, so that the probability of
reaching $y$ from $(s,a)$ is exactly $K_t(y\mid s,a)$;
and the last inequality holds because both $P$ and $Q_t$ belong to $\cP_t$
on $\cE$, so the rowwise rectangularity of $\cP_t$ implies
$P_t^{(h)}\in\cP_t$, while $\mubar_t(y)$ is the maximal occupancy of $y$
over $\cP_t$.
Summing \eqref{un:eq:sito-hybrid-domination} over the at most $H$
predecessor layers $h<h(y)$ and using
$\mut_t(y)=\mubar_t(y)+\gamma_t\ge\mubar_t(y)$ yields
\begin{equation}
0\le\widehat d_t^\pi(y)\le H\mubar_t(y)\le H\mut_t(y)
\quad\text{on }\cE\,.
\label{un:eq:sito-propagated-domination}
\end{equation}
Moreover, a suffix started from $(s,a)$ visits at most one state in each of
at most $H$ nonterminal layers, so that $\sum_{y}K_t(y\mid s,a)\le H$ and
hence
\begin{equation}
\sum_{y\notin\cS_H}\widehat d_t^\pi(y)
\le H\sum_{s,a}d_t^\pi(s,a)\,.
\label{un:eq:sito-propagated-mass}
\end{equation}

\item
\emph{Normalized weights and the sharp square-root term.}
Define on every history, including confidence-failure histories,
\begin{equation}
g_t^{\mathrm{rad}}(y)
\coloneq\min\left\{1,\frac{\widehat d_t^\pi(y)}{H\mut_t(y)}\right\}\,.
\label{un:eq:sito-rad-weight}
\end{equation}
This is a $[0,1]$-valued $\cF_{t-1}$-measurable weight: $Q_t$, $\pi_t$,
the true occupancies, and the fixed comparator are determined before
the episode-$t$ randomization. The definition does not condition the
algorithm on the future-dependent event $\cE$.
Its quadratic quantity in \Cref{un:lem:weighted-occupancy} satisfies
\begin{align}
X_{g^{\mathrm{rad}}}
&=\E\!\left[\ind\{\cE\}\sum_{t,y}
 \mu^{\pi_t}(y)\frac{\widehat d_t^\pi(y)^2}{H^2\mut_t(y)^2}\right]
\notag\\
&\le\E\!\left[\ind\{\cE\}\sum_{t,y}
 \frac{\widehat d_t^\pi(y)^2}{H^2\mut_t(y)}\right]
\le\frac1H\E\!\left[\ind\{\cE\}\sum_{t,y}\widehat d_t^\pi(y)\right]
\notag\\
&\le\E\!\left[\ind\{\cE\}\sum_{t,s,a}d_t^\pi(s,a)\right]
\le\Dcomp(\pi)\,,
\label{un:eq:sito-rad-Xg}
\end{align}
where the equality combines the definition \eqref{un:eq:Xg} of $X_g$ with
\eqref{un:eq:sito-propagated-domination}, which makes the minimum in
\eqref{un:eq:sito-rad-weight} inactive on $\cE$;
the first inequality uses $\mu^{\pi_t}(y)\le\mubar_t(y)\le\mut_t(y)$ on
$\cE$;
the second inequality uses $\widehat d_t^\pi(y)/(H\mut_t(y))\le1$, again by
\eqref{un:eq:sito-propagated-domination};
the third inequality is \eqref{un:eq:sito-propagated-mass};
and the last inequality follows from the definition of $\Dcomp(\pi)$,
since $d_t^\pi(s,a)=[\mu^{\pi_t}(s,a)-\mu^\pi(s,a)]_+$ and
$\ind\{\cE\}\le1$.
Write $w_t(y)=\mubar_t(y)-\mulow_t(y)+\gamma_t$, so that
$c_t(y)=2H\Lsigma w_t(y)/\mut_t(y)$. Then
\begin{align}
\E\!\left[\ind\{\cE\}\sum_{t,y}g_t^{\mathrm{rad}}(y)w_t(y)\right]
&\le2\left(\sqrt{\XiT X_{g^{\mathrm{rad}}}}+\UpsilonT\right)
+S\sum_{t=1}^T\gamma_t
\notag\\
&\le2\sqrt{\XiT\Dcomp(\pi)}+2\UpsilonT+S\GamSum\,,
\label{un:eq:sito-rad-weighted-width}
\end{align}
where the first inequality decomposes $w_t(y)$ by
\eqref{un:eq:expanded-signed-bias-width}, applies
\Cref{un:lem:weighted-occupancy} with $g_{\max}=1$ separately to the upper
and lower occupancy selectors, and bounds the floor part by
$\sum_y g_t^{\mathrm{rad}}(y)\gamma_t\le S\gamma_t$ because
$g_t^{\mathrm{rad}}\le1$; and the second inequality uses
\eqref{un:eq:sito-rad-Xg} and $\sum_t\gamma_t\le\GamSum$.
Consequently, the first term of
\eqref{un:eq:expanded-signed-bias-radius-split} is bounded by
\begin{align}
&\quad\lambda\E\!\left[\ind\{\cE\}\sum_{t,s,a}d_t^\pi(s,a)
\sum_x Q_t(x\mid s,a)F_t(x)\right]
\notag\\
&=\lambda\E\!\left[\ind\{\cE\}\sum_{t,y}\widehat d_t^\pi(y)c_t(y)\right]
=2\lambda H^2\Lsigma\E\!\left[\ind\{\cE\}
\sum_{t,y}g_t^{\mathrm{rad}}(y)w_t(y)\right]
\notag\\
&\le2\lambda H^2\Lsigma
\left[2\sqrt{\XiT\Dcomp(\pi)}+2\UpsilonT+S\GamSum\right]\,,
\label{un:eq:expanded-signed-bias-root-absorb}
\end{align}
where the first equality is \eqref{un:eq:sito-propagation-identity};
the second equality substitutes $c_t(y)=2H\Lsigma w_t(y)/\mut_t(y)$ and
uses $\widehat d_t^\pi(y)/(H\mut_t(y))=g_t^{\mathrm{rad}}(y)$ on $\cE$;
and the inequality is \eqref{un:eq:sito-rad-weighted-width}.

\item
\emph{Reciprocal-count remainder and the choice of $\lambda$.}
We use the envelope \eqref{un:eq:expanded-signed-bias-F-bound}
\emph{only} for the second term of
\eqref{un:eq:expanded-signed-bias-radius-split}:
\begin{align}
&\quad\frac{240}{\lambda}\E\!\left[\ind\{\cE\}
\sum_{t,s,a}d_t^\pi(s,a)\rho_t(s,a)\sum_x F_t(x)\right]
\notag\\
&\le\frac{480H^2\Lsigma S\iota}{\lambda}
\E\!\left[\sum_{t,s,a}\frac{\mu^{\pi_t}(s,a)}{N_t^+(s,a)}\right]
\le\frac{480}{\lambda}\Lsigma H^2S^2A\mathcal L_T\,,
\label{un:eq:expanded-signed-bias-linear-absorb}
\end{align}
where the first inequality uses $0\le F_t(x)\le2H^2\Lsigma$ from
\eqref{un:eq:expanded-signed-bias-F-bound}, the fact that each $(s,a)$ has
at most $S$ successors $x$, $\rho_t(s,a)=\iota/N_t^+(s,a)$,
$d_t^\pi(s,a)\le\mu^{\pi_t}(s,a)$ from \eqref{un:eq:d-less-mu}, and
$\ind\{\cE\}\le1$;
and the second inequality applies \Cref{un:lem:reciprocal-count} to each
of the at most $SA$ nonterminal pairs and uses
$\mathcal L_T=\iota(2+\log(eT))$.
Substituting \eqref{un:eq:expanded-signed-bias-root-absorb} and
\eqref{un:eq:expanded-signed-bias-linear-absorb} into
\eqref{un:eq:expanded-signed-bias-radius-split} gives
\begin{align}
\mathsf C_{\mathrm{rad}}
&\le2\lambda H^2\Lsigma\left[2\sqrt{\XiT\Dcomp(\pi)}+2\UpsilonT+S\GamSum\right]
+\frac{480}{\lambda}\Lsigma H^2S^2A\mathcal L_T
\notag\\
&=2H\Lsigma\left[2\sqrt{\XiT\Dcomp(\pi)}+2\UpsilonT+S\GamSum\right]
+480\Lsigma H^3S^2A\mathcal L_T
\notag\\
&\le2H\Lsigma\left[2\sqrt{\XiT\Dcomp(\pi)}+2\UpsilonT+S\GamSum\right]
+480\Lsigma H^2S^4A^2\mathcal L_T\,,
\label{un:eq:expanded-signed-bias-radius-final}
\end{align}
where the equality chooses $\lambda=1/H\in(0,1]$, and the last inequality
uses $H\le S$, which holds because there is at least one nonterminal state
per layer, so that $H^3S^2A\le H^2S^4A^2$.
This step uses $H\le S$ only to bound the
\emph{additive reciprocal-count remainder}; it does not compare the
two square-root coefficients. The extra terms are already covered by
$\Rzero$ in \eqref{un:eq:Rzero-def} after choosing its $\eps$-only
constant sufficiently large.
\end{enumerate}

      \paragraph{Putting Everything Together}
Finally, substitute
\eqref{un:eq:bias-current},
\eqref{un:eq:expanded-signed-bias-next-final}, and
\eqref{un:eq:expanded-signed-bias-radius-final} into the complete decomposition
\eqref{un:eq:expanded-signed-bias-three}:
\begin{align*}
&\quad\E\left[
\ind\{\cE\}
\sum_{t,s}\mu^\pi(s)
\ip{p_{t,s}-e_{\pi(s)}}{r_t(s,\cdot)+C_t(s,\cdot)}
\right]
\notag\\
&\le
      12H\Lsigma\left[
2\sqrt{\XiT\Dcomp(\pi)}+2\UpsilonT+S\GamSum
\right]
+960\Lsigma H^2S^4A^2\mathcal L_T
\notag\\
&\le
c_{\eps,1}H\Lsigma\sqrt{\XiT\Dcomp(\pi)}
+c_\eps\Lsigma H^2S^4A^2\mathcal L_T
+c_\eps H\Lsigma(\UpsilonT+S\GamSum)\,,
\notag
\end{align*}
which is \eqref{un:eq:signed-bias-global}.
\end{proof}
\endgroup

The following Bellman-residual estimate supplies the nonnegativity
and pointwise upper bound used in \Cref{un:lem:signed-bias-global}.

\begin{lemma}[Nonnegative Bellman residual for a signed bias]
\label{un:lem:signed-residual}
On $\cE_t$, recall from Section~\ref{un:sec:algorithm} that
\begin{equation}
\label{un:eq:L-signed}
\mathcal L_t^{\mathrm{bias}}(s,a)=r_t(s,a)+C_t(s,a)+c_t(s)\,,
\end{equation}
and recall from Section~\ref{sec:analysis} that
\begin{equation}
\label{un:eq:zeta-signed}
\zeta_t(s,a)
=
\mathcal L_t^{\mathrm{bias}}(s,a)
-
\E_{\substack{s'\sim P(\cdot\mid s,a)\\
a'\sim p_{t,s'}}}\left[\mathcal L_t^{\mathrm{bias}}(s',a')\right]\,.
\end{equation}
Then $\zeta_t(s,a)\ge0$ for every state-action pair.  Moreover,
\begin{align}
\zeta_t(s,a)
&\le
2c_t(s)
+2\E_{s'\sim P(\cdot\mid s,a)}\left[c_t(s')\right]
\notag\\
&\quad+
2\sum_{s'}
|P_t^C(s'\mid s,a)-P(s'\mid s,a)|
\E_{P_t^C,\pi_t}\left[
\sum_{j=h(s')}^{H-1}c_t(s_j)
\,\middle|\,s_{h(s')}=s'
\right]\,.
\label{un:eq:zeta-upper}
\end{align}
\end{lemma}

\begingroup
\begin{proof}
Work on $\cE_t$. True-kernel feasibility gives
$\mulow_t(s)\le\mu^{\pi_t}(s)\le\mubar_t(s)$.
Consequently, the centered-value bound used in
\Cref{kn:lem:signed-bias} gives
\begin{equation}
|r_t(s,a)|
=\frac{|\mut_t(s)-\mu^{\pi_t}(s)|}{\mut_t(s)}|\bar Q_t(s,a)|
\le2H\Lsigma\frac{w_t(s)}{\mut_t(s)}
=c_t(s)\,.
\label{un:eq:r-le-c}
\end{equation}
Write $\bar r_t(s)=\ip{p_{t,s}}{r_t(s,\cdot)}$ and
$\bar C_t(s)=\ip{p_{t,s}}{C_t(s,\cdot)}$.
The rectangular maximizing selector satisfies
$C_t(s,a)=\E_{P_t^C}[2c_t(s')+\bar C_t(s')\mid s,a]$.
Substitution into the residual separates the known-transition terms
from the additional selection term:
\begin{align}
\zeta_t(s,a)
&=\underbrace{r_t(s,a)+c_t(s)}_{\ge0}
 +\underbrace{\E_P[
       \overbrace{2c_t(s')-c_t(s')}^{c_t(s')}
       -\bar r_t(s')\mid s,a]}_{\ge0}
\notag\\
&\quad+\underbrace{\E_{P_t^C}[2c_t(s')+\bar C_t(s')\mid s,a]
 -\E_P[2c_t(s')+\bar C_t(s')\mid s,a]}_{\ge0}\,.
\label{un:eq:expanded-residual-zeta-2}
\end{align}
The first two signs follow from \eqref{un:eq:r-le-c}, as in the
known-transition proof. The last follows because the true row is feasible
and $P_t^C$ maximizes the same continuation envelope.
Hence $\zeta_t\ge0$ without imposing a sign on the original losses.

For the upper bound, the first two terms are at most
$2c_t(s)+2\E_P[c_t(s')\mid s,a]$. The new term satisfies
\begin{equation}
\begin{aligned}
&\E_{P_t^C}[2c_t(s')+\bar C_t(s')\mid s,a]
 -\E_P[2c_t(s')+\bar C_t(s')\mid s,a]\\
&\le\sum_{s'}|P_t^C(s'\mid s,a)-P(s'\mid s,a)|
             (2c_t(s')+\bar C_t(s'))\,.
\end{aligned}
\label{un:eq:expanded-residual-transition-upper}
\end{equation}
Bellman unrolling under the single selector $P_t^C$ gives
\begin{equation}
2c_t(s')+\bar C_t(s')
=2\E_{P_t^C,\pi_t}\!\left[
  \sum_{j=h(s')}^{H-1}c_t(s_j)\,\middle|\,s_{h(s')}=s'\right]\,.
\label{un:eq:expanded-residual-Cbar-unroll-2}
\end{equation}
These two displays prove \eqref{un:eq:zeta-upper}.
Finally, the residual definition and zero terminal value give the same
Bellman identification as \eqref{kn:eq:expanded-bias-Q-recursion}:
$\mathcal L_t^{\mathrm{bias}}$ is the $Q$-function of $\pi_t$ for $\zeta_t$.
\end{proof}
\endgroup

\subsection{\texorpdfstring{Bounding $V^{P_t^B,\pi_t}(s_0;b_t)$}{Bounding the optimistic scalar bonus value}}
\label{un:sec:bonus-bound}
The remaining bonus term in \eqref{un:eq:global-reduction} is
$\E[\sum_{t=1}^T V^{P_t^B,\pi_t}(s_0;b_t)]$, where
$V^{P_t^B,\pi_t}(s_0;b_t)=\sum_s\mu^{P_t^B,\pi_t}(s)b_t(s)$.
The following proposition gives the complete count bound.  Its proof
uses the changing-rate, heavy-tail, and squared-confidence estimates
established in the subsections below.

\begin{proposition}[Optimistic bonus-count bound]
\label{un:prop:bonus-count}
For every deterministic policy $\pi$,
\begin{align}
3\E\left[
\sum_{t=1}^T\sum_s
\mu^{P_t^B,\pi_t}(s)b_t(s)
\right]
&\le
\AT
\sum_s\sum_{a\ne\pi(s)}
\widetilde n_T(s,a)^\al
\notag\\
&\quad+
c_\eps SH\Lsigma\GamSum
+3\Rnu+3T\delta\,\mathsf F_{\nu}\,.
\label{un:eq:bonus-count}
\end{align}
\end{proposition}

\begin{proof}
Use the same three-component decomposition of $b_t(s)$ as in the final
step of the proof of \Cref{kn:prop:bonus-count} in
Appendix~\ref{kn:sec:bonus-bound}.  Write
$b_t^{\mathrm{rate}}(s)=\ind\{t\ge2\}
(\beta_t(s)-\beta_{t-1}(s))h_t(s)$ and
$b_t^{\mathrm{ht}}(s)=K_{\mathrm{ht}}\Sigma_t(s)
\beta_t(s)^{1-\eps}z_t(s)$ for the first two components.
The optimistic occupancy weight and the squared-confidence component give
\begin{align}
3\E\left[
 \sum_{t=1}^T\sum_s\mu^{P_t^B,\pi_t}(s)b_t(s)
 \right]
&=
3\E\left[
 \sum_{t=1}^T\sum_s\mu^{P_t^B,\pi_t}(s)
 \bigl(b_t^{\mathrm{rate}}(s)+b_t^{\mathrm{ht}}(s)\bigr)
 \right]
\notag\\
&\qquad+
3\E\left[
 \sum_{t=1}^T\sum_s\mu^{P_t^B,\pi_t}(s)\nu_t(s)
 \right]\,.
\label{un:eq:expanded-bonus-count-direct-split}
\end{align}

Apply \eqref{un:eq:penalty-heavy-global} to the first expectation in
\eqref{un:eq:expanded-bonus-count-direct-split}, with
$q_t(s,a)=\mut_t(s){p_{t,s,a}}$ and $a_s^\star=\pi(s)$:
\begin{align}
&\quad 3\E\left[
 \sum_{t=1}^T\sum_s\mu^{P_t^B,\pi_t}(s)
 \bigl(b_t^{\mathrm{rate}}(s)+b_t^{\mathrm{ht}}(s)\bigr)
 \right]
\notag\\
&\le
3\left(5^{1-\al}c_\beta
 +2K_{\mathrm{ht}}c_\beta^{1-\eps}\right)
H\Lsigma\LamT^{1-\al}
\sum_s\sum_{a\ne\pi(s)}\widetilde n_T(s,a)^\al
\notag\\
&=\AT
\sum_s\sum_{a\ne\pi(s)}\widetilde n_T(s,a)^\al\,.
\label{un:eq:expanded-bonus-count-rate-ht}
\end{align}
Here, the last equality uses the definitions of $c_{\mathrm{cnt},\eps}$ and
$\AT$ in \eqref{un:eq:Ceps-AT}.

Apply \Cref{un:lem:nu-optimistic} to the second expectation in
\eqref{un:eq:expanded-bonus-count-direct-split}.  Multiplying
\eqref{un:eq:nu-optimistic} by three gives
\begin{align}
3\E\left[
 \sum_{t=1}^T\sum_s\mu^{P_t^B,\pi_t}(s)\nu_t(s)
 \right]
&\le3\Rnu+3T\delta\,\mathsf F_{\nu}\,.
\label{un:eq:expanded-bonus-count-nu}
\end{align}

Substituting both \eqref{un:eq:expanded-bonus-count-rate-ht} and
\eqref{un:eq:expanded-bonus-count-nu} into
\eqref{un:eq:expanded-bonus-count-direct-split} produces the complete bound
\begin{align*}
3\E\left[
 \sum_{t=1}^T\sum_s\mu^{P_t^B,\pi_t}(s)b_t(s)
 \right]
&\le
\AT\sum_s\sum_{a\ne\pi(s)}\widetilde n_T(s,a)^\al
 +3\Rnu+3T\delta\,\mathsf F_{\nu}
\notag\\
&\le
\AT\sum_s\sum_{a\ne\pi(s)}\widetilde n_T(s,a)^\al
 +c_\eps SH\Lsigma\GamSum+3\Rnu+3T\delta\,\mathsf F_{\nu}\,.
\notag
\end{align*}
Here, the last inequality adds $c_\eps SH\Lsigma\GamSum\ge0$,
giving \eqref{un:eq:bonus-count}.
\end{proof}

\subsubsection{Comparator-sensitive Tsallis Quantities}

We directly invoke \Cref{kn:lem:remove-comparator} in
Appendix~\ref{kn:sec:bonus-bound}, since $h_\al$, $z_\al$, and $\rho$
have the same definitions here.  Thus the comparator-removal bounds
\eqref{kn:eq:h-remove} and \eqref{kn:eq:z-remove} are available for every
comparator action.

\subsubsection{The Occupancy-adaptive Clock}

The clock estimates \eqref{kn:eq:x-G-comparable}--\eqref{kn:eq:log-clock}
from \Cref{kn:lem:clock} in Appendix~\ref{kn:sec:bonus-bound} apply on
every history: they use only the definition of $G_t$,
$\gamma_t=\min\{1,\Gamma/t\}$ with $\Gamma\ge1$, and
$\gamma_t\le\mut_t(s)=\mubar_t(s)+\gamma_t\le2$, which follows from
$0\le\mubar_t(s)\le1$ and $\gamma_t\le1$.

We also use the weighted clock-to-count inequality
\eqref{kn:eq:clock-count-pathwise} from \Cref{kn:lem:clock-count} in
Appendix~\ref{kn:sec:bonus-bound}, with the present $\mut_t(s)$ and
$G_t(s)$.  Its factorization and H\"older argument require only the
logarithmic-potential estimate \eqref{kn:eq:log-clock} just established.

\subsubsection{Changing-rate and Heavy-tail Parts}

\begin{lemma}[Optimistic penalty and heavy-tail bonus]
\label{un:lem:penalty-heavy-global}
Fix a deterministic comparator policy $\pi$.  Then
\begin{align}
&\quad\E\left[
\sum_{t=1}^T\sum_s
\mu^{P_t^B,\pi_t}(s)
\left(
\ind\{t\ge2\}
(\beta_t(s)-\beta_{t-1}(s))h_t(s)
+
K_{\mathrm{ht}}\Sigma_t(s)\beta_t(s)^{1-\eps}z_t(s)
\right)
\right]
\notag\\
&\le
\left(
5^{1-\al}c_\beta
+
2K_{\mathrm{ht}}c_\beta^{1-\eps}
\right)
H\Lsigma\LamT^{1-\al}
\sum_s\sum_{a\ne\pi(s)}
\widetilde n_T(s,a)^\al\,.
\label{un:eq:penalty-heavy-global}
\end{align}
\end{lemma}

\begin{proof}
Fix a state $s$ and use the abbreviations
$\mu_t^B(s)\coloneq \mu^{P_t^B,\pi_t}(s)$, $x_t\coloneq \mut_t(s)^{1-\eps}$, $G_t\coloneq G_t(s)$.
Because $P_t^B\in\cP_t$ and $\mubar_t(s)$ is the maximum state occupancy
over all kernels in $\cP_t$, one has, pathwise,
\begin{align}
\mu_t^B(s)
&=\mu^{P_t^B,\pi_t}(s)
 \le\max_{\widetilde P\in\cP_t}
       \mu^{\widetilde P,\pi_t}(s)
 =\mubar_t(s)
 \le\mubar_t(s)+\gamma_t
 =\mut_t(s)\,.
\label{un:eq:optimistic-less-upper}
\end{align}
Here, the middle equality follows from the definition of $\mubar_t(s)$ in %
{Appendix~\ref{un:sec:confidence-setup}}, and the last equality follows from the
definition of $\mut_t(s)$ %
{in \eqref{un:eq:unknown-inflated-occupancy}}.

The changing-rate and heavy-tail calculations in
\Cref{kn:prop:bonus-count}, Appendix~\ref{kn:sec:bonus-bound}, use only
an occupancy weight bounded by $\mut_t(s)$, so
\eqref{un:eq:optimistic-less-upper} permits the weight $\mu_t^B(s)$.
Applying \eqref{kn:eq:expanded-bonus-penalty-4},
\eqref{kn:eq:expanded-bonus-heavy-4}, and
\eqref{kn:eq:expanded-bonus-state-pathwise} with the present clock gives
\begin{align}
&\quad\sum_{t=1}^T\mu_t^B(s)
 \left[
 \ind\{t\ge2\}(\beta_t(s)-\beta_{t-1}(s))h_t(s)
 +K_{\mathrm{ht}}\Sigma_t(s)\beta_t(s)^{1-\eps}z_t(s)
 \right]
\notag\\
&\le
 c_{\mathrm{ph}}H\Lsigma\LamT^{1-\al}
 \sum_{a\ne\pi(s)}
 \left(\sum_{t=1}^T\mut_t(s){p_{t,s,a}}\right)^\al\,,
\label{un:eq:expanded-ph-after-clock}
\end{align}
where
$c_{\mathrm{ph}}=5^{1-\al}c_\beta
+2K_{\mathrm{ht}}c_\beta^{1-\eps}$.

The Jensen step \eqref{kn:eq:expanded-bonus-jensen-2} also applies to the
present count, whose expectation is, according to the definition of
$\widetilde n_T(s,a)$ in Section~\ref{sec:analysis},
$\E\left[\sum_{t=1}^T\mut_t(s){p_{t,s,a}}\right] =\widetilde n_T(s,a)$.
Taking expectations in
\eqref{un:eq:expanded-ph-after-clock}, applying this same Jensen step, and
summing over states gives \eqref{un:eq:penalty-heavy-global}.
\end{proof}

\subsubsection{The Squared-confidence Correction}

\begin{lemma}[Optimistic cost of $\nu_t$]\label{un:lem:nu-optimistic}
The squared-confidence correction satisfies
\begin{equation}
\label{un:eq:nu-optimistic}
\E\left[
\sum_{t=1}^T\sum_s
\mu^{P_t^B,\pi_t}(s)\nu_t(s)
\right]
\le
\Rnu+T\delta\,\mathsf F_{\nu}\,.
\end{equation}
\end{lemma}

\begin{proof}
We first derive an event-free pointwise upper bound for $\nu_t(s)$.
The square-to-linear step in the proof of \Cref{kn:lem:nu-global} in
Appendix~\ref{kn:sec:bonus-bound} applies unchanged, since
\eqref{un:eq:C-max} gives the same envelope
$0\le C_t(s,a)\le4H^2\Lsigma$ on every history.  We therefore use
\eqref{kn:eq:expanded-nu-square-linear} and omit its repeated derivation.
The unknown-transition bound additionally needs decay in $t$.
Since $\mut_\tau(s)\le2$ for every $\tau$, one has
$\mut_\tau(s)^{1-\eps}\ge2^{1-\eps}$.  Directly from the clock definition,
\begin{align}
G_t(s)
&=1+\sum_{\tau=1}^t\mut_\tau(s)^{1-\eps}
 \ge1+t2^{1-\eps}
 \ge t2^{1-\eps}\,,
\notag\\
\beta_t(s)
&=\beta_0+c_\beta H\Lsigma G_t(s)^\al
 \ge c_\beta H\Lsigma\bigl(t2^{1-\eps}\bigr)^\al
=c_\beta2^{(1-\eps)\al}H\Lsigma t^\al
 =:c_{\beta,\eps}'H\Lsigma t^\al\,.
\label{un:eq:expanded-nu-beta-time-lower}
\end{align}
Here, the bound on $G_t(s)$ uses the clock-increment bound and that
on $\beta_t(s)$ uses \eqref{un:eq:clock}; $c_{\beta,\eps}'>0$ depends only on $\eps$.

After the common square-to-linear step and
$\rho(p_{t,s})^{1-\al}\le1$, retain $\beta_t(s)$ in the
denominator and apply \eqref{un:eq:expanded-nu-beta-time-lower}:
\begin{align}
\nu_t(s)
&\le\frac{64H^2\Lsigma}{(1-\al)\beta_t(s)}
 \sum_a{p_{t,s,a}}C_t(s,a)
\notag\\
&\le\frac{64H^2\Lsigma}{(1-\al)c_{\beta,\eps}'H\Lsigma t^\al}
 \sum_a{p_{t,s,a}}C_t(s,a)
\le c_\eps Ht^{-\al}
 \sum_a{p_{t,s,a}}C_t(s,a)\,.
\label{un:eq:nu-first}
\end{align}
The second inequality in \eqref{un:eq:nu-first} substitutes the lower bound
for $\beta_t(s)$; the last inequality absorbs only constants depending on
$\eps$.

We next convert the $C_t$-cost weighted by the occupancy of the robust-bonus
selector $P_t^B$ into an upper-occupancy width.  For each predecessor layer
$h\in\{0,\ldots,H-2\}$, define the hybrid kernel
$P_t^{B\to C,h}$ to use $P_t^B$ on rows whose states lie in layers
$0,\ldots,h-1$ and to use $P_t^C$ on rows whose states lie in layers
$h,\ldots,H-1$.  Rectangularity implies
$P_t^{B\to C,h}\in\cP_t$.  Iterating the recursion %
{\eqref{un:eq:C-recursion-unknown}} from a state $s\in\cS_h$ gives
\begin{align}
\sum_a{p_{t,s,a}}C_t(s,a)
&=2\sum_{j=h+1}^{H-1}
 \E_{P_t^C,\pi_t}
 \left[c_t(s_{t,j})\mid s_{t,h}=s\right]\,.
\label{un:eq:expanded-nu-C-unroll-state}
\end{align}
Here, the terminal continuation is zero and the factor two in %
{\eqref{un:eq:C-recursion-unknown}} appears at each future state.

Multiply \eqref{un:eq:expanded-nu-C-unroll-state} by
$\mu^{P_t^B,\pi_t}(s)$, sum first over states in layer $h$, and then over
$h$.  The resulting hybrid occupancies satisfy
\begin{align}
&\quad\sum_s\mu^{P_t^B,\pi_t}(s)
 \sum_a{p_{t,s,a}}C_t(s,a)
\notag\\
&=
 2\sum_{h=0}^{H-2}\sum_{j=h+1}^{H-1}
 \sum_{x\in\cS_j}
 \mu^{P_t^{B\to C,h},\pi_t}(x)c_t(x)
\notag\\
&\le
 2\sum_{h=0}^{H-2}\sum_{j=h+1}^{H-1}
 \sum_{x\in\cS_j}\mubar_t(x)c_t(x)
=
 2\sum_{j=1}^{H-1}j
 \sum_{x\in\cS_j}\mubar_t(x)c_t(x)
\le2H\sum_x\mubar_t(x)c_t(x)\,.
\label{un:eq:C-unroll-optimistic}
\end{align}
Here, the first equality uses the hybrid-kernel construction;
the first inequality uses rectangularity, which gives
$P_t^{B\to C,h}\in\cP_t$ and hence hybrid occupancy at most
$\mubar_t(x)$ on every history; the next equality counts the $j$
predecessor layers, and the last inequality uses $j\le H$.

The definition of $c_t$ in %
{\eqref{un:eq:unknown-bias-envelope}} and
$\mubar_t(x)\le\mut_t(x)=\mubar_t(x)+\gamma_t$ give
\begin{equation}
\mubar_t(x)c_t(x)
=2H\Lsigma\mubar_t(x)
 \frac{\mubar_t(x)-\mulow_t(x)+\gamma_t}{\mut_t(x)}
\le2H\Lsigma
 \bigl(\mubar_t(x)-\mulow_t(x)+\gamma_t\bigr)\,.
\label{un:eq:expanded-nu-mubar-c}
\end{equation}
Here, the inequality uses $\mubar_t(x)/\mut_t(x)\le1$.

Multiplying \eqref{un:eq:nu-first} by
$\mu^{P_t^B,\pi_t}(s)$, summing over $s$, and substituting
\eqref{un:eq:C-unroll-optimistic} and
\eqref{un:eq:expanded-nu-mubar-c} gives the complete episodewise bound
\begin{align}
\sum_s\mu^{P_t^B,\pi_t}(s)\nu_t(s)
&\le
 c_\eps Ht^{-\al}
 \sum_s\mu^{P_t^B,\pi_t}(s)
 \sum_a{p_{t,s,a}}C_t(s,a)
\notag\\
&\le
 c_\eps Ht^{-\al}
 \left(2H\sum_x\mubar_t(x)c_t(x)\right)
\notag\\
&\le
 c_\eps Ht^{-\al}
 \left(4H^2\Lsigma
 \sum_x[\mubar_t(x)-\mulow_t(x)+\gamma_t]
 \right)
\notag\\
&\le
 c_\eps H^3\Lsigma t^{-\al}
 \sum_x\bigl(\mubar_t(x)-\mulow_t(x)+\gamma_t\bigr)\,.
\label{un:eq:nu-width}
\end{align}
Here, the three inequalities use \eqref{un:eq:nu-first},
\eqref{un:eq:C-unroll-optimistic}, and
\eqref{un:eq:expanded-nu-mubar-c}, respectively.

We now bound the two occupancy-width terms in
\eqref{un:eq:nu-width} by applying
\Cref{un:lem:weighted-occupancy} explicitly to the upper and lower selectors.
For every state $x$, let $P_t^{\mathrm{up},x}$ and
$P_t^{\mathrm{low},x}$ be the measurable selectors satisfying
\[
\mu^{P_t^{\mathrm{up},x},\pi_t}(x)=\mubar_t(x)\,,
\qquad
\mu^{P_t^{\mathrm{low},x},\pi_t}(x)=\mulow_t(x)\,.
\]
On $\cE$, the true occupancy lies between these two extrema, so
\begin{equation}
\mubar_t(x)-\mulow_t(x)
=\bigl|\mu^{P_t^{\mathrm{up},x},\pi_t}(x)
       -\mu^{\pi_t}(x)\bigr|
+
 \bigl|\mu^{P_t^{\mathrm{low},x},\pi_t}(x)
       -\mu^{\pi_t}(x)\bigr|\,.
\label{un:eq:expanded-nu-width-two-selectors}
\end{equation}
Take the predictable weight $g_t(x)\coloneq t^{-\al}\in[0,1]$.  Its quadratic
quantity in \eqref{un:eq:Xg} satisfies
\begin{align*}
X_g
&=\E\left[
 \ind\{\cE\}\sum_{t=1}^T\sum_x
 \mu^{\pi_t}(x)t^{-2\al}
 \right]
\\
&\le\sum_{t=1}^Tt^{-2\al}\sum_x\mu^{\pi_t}(x)
=H\sum_{t=1}^Tt^{-2\al}
\le H(1+\log(eT))\,.
\end{align*}
Here, the equality uses $\sum_x\mu^{\pi_t}(x)=H$ and the last
inequality uses $2\al=2/\eps\ge1$ to bound the power sum by the
harmonic sum.

Applying \eqref{un:eq:weighted-occupancy} to the concrete upper selector gives
\begin{align}
&\quad\E\left[
 \ind\{\cE\}\sum_{t=1}^T\sum_x t^{-\al}
 \bigl|\mu^{P_t^{\mathrm{up},x},\pi_t}(x)
       -\mu^{\pi_t}(x)\bigr|
 \right]
\notag\\
&\le\sqrt{\XiT X_g}+\UpsilonT
\le\sqrt{H\XiT(1+\log(eT))}+\UpsilonT\,.
\label{un:eq:expanded-nu-upper-selector-application}
\end{align}
For the concrete lower selector, the weighted occupancy lemma yields the
distinct inequality
\begin{align}
&\quad\E\left[
 \ind\{\cE\}\sum_{t=1}^T\sum_x t^{-\al}
 \bigl|\mu^{P_t^{\mathrm{low},x},\pi_t}(x)
       -\mu^{\pi_t}(x)\bigr|
 \right]
\notag\\
&\le\sqrt{\XiT X_g}+\UpsilonT
\le\sqrt{H\XiT(1+\log(eT))}+\UpsilonT\,.
\label{un:eq:expanded-nu-lower-selector-application}
\end{align}
Thus, substituting both
\eqref{un:eq:expanded-nu-upper-selector-application} and
\eqref{un:eq:expanded-nu-lower-selector-application} into
\eqref{un:eq:expanded-nu-width-two-selectors} yields
\begin{equation}
\E\left[
 \ind\{\cE\}\sum_{t=1}^T\sum_x
 t^{-\al}(\mubar_t(x)-\mulow_t(x))
 \right]
\le
 2\sqrt{H\XiT(1+\log(eT))}+2\UpsilonT\,.
\label{un:eq:expanded-nu-width-selector-sum}
\end{equation}
Both selectors contribute to this bound.

For the floor term, split the sum at $\Gamma$.  Since
$\gamma_t=1$ for $t\le\Gamma$ and $\gamma_t=\Gamma/t$ for
$t>\Gamma$, the integral comparison gives
\begin{align}
\sum_{t=1}^Tt^{-\al}\gamma_t
&\le\sum_{t=1}^{\lceil\Gamma\rceil}t^{-\al}
 +\Gamma\sum_{t>\Gamma}t^{-1-\al}
\le\lceil\Gamma\rceil
 +\Gamma\int_{\Gamma}^{\infty}x^{-1-\al}\,dx
\notag\\
&=\lceil\Gamma\rceil+\frac{\Gamma^{1-\al}}\al
\le c_\eps(\Gamma+1)\,.
\label{un:eq:expanded-nu-floor-sum}
\end{align}
The last inequality in \eqref{un:eq:expanded-nu-floor-sum} uses
$\Gamma\ge1$ and $\al$ depending only on $\eps$.  Therefore
\begin{align}
\sum_{t=1}^T\sum_x t^{-\al}\gamma_t
&=S\sum_{t=1}^Tt^{-\al}\gamma_t
\le c_\eps S(\Gamma+1)\,.
\label{un:eq:expanded-nu-floor-state-sum}
\end{align}

Multiplying \eqref{un:eq:nu-width} by $\ind\{\cE\}$, summing over
$t$, taking expectations, and using
\eqref{un:eq:expanded-nu-width-selector-sum} and
\eqref{un:eq:expanded-nu-floor-state-sum} gives
\begin{align*}
&\quad\E\left[
 \ind\{\cE\}\sum_{t=1}^T\sum_s
 \mu^{P_t^B,\pi_t}(s)\nu_t(s)
 \right]
\\
&\le
 c_\eps H^3\Lsigma
 \left[
 2\sqrt{H\XiT(1+\log(eT))}
 +2\UpsilonT+c_\eps S(\Gamma+1)
 \right]
\le\Rnu\,,
\end{align*}
where the last line is the definition \eqref{un:eq:Rnu-def} after choosing
$c_{\nu,\eps}$ sufficiently large.

Finally, split the full expectation into $\cE$ and $\cE^c$.  The bad-event
$\nu_t$ term is the quantity bounded in \eqref{un:eq:failure-nu-budget}; hence
\begin{align}
&\quad\E\left[
 \sum_{t=1}^T\sum_s\mu^{P_t^B,\pi_t}(s)\nu_t(s)
 \right]
\notag\\
&=
 \E\left[
 \ind\{\cE\}\sum_{t,s}\mu^{P_t^B,\pi_t}(s)\nu_t(s)
 \right]
 +\E\left[
 \ind\{\cE^c\}\sum_{t,s}\mu^{P_t^B,\pi_t}(s)\nu_t(s)
 \right]
\le\Rnu+T\delta\,\mathsf F_{\nu}\,.
\label{un:eq:expanded-nu-full-substitution}
\end{align}
Equation \eqref{un:eq:expanded-nu-full-substitution} is exactly
\eqref{un:eq:nu-optimistic}.
\end{proof}

\clearpage
\section{Auxiliary Lemmas}\label{app:auxiliary}

\subsection{Connections between FTRL with Time-varying Learning Rates and Proximal Updates}
  In the following proposition, we fix a state $s$ and suppress its index.
Denote
$p_t=\pi_t(\cdot\mid s)$, $g_t=g_t(s,\cdot)$, and $\beta_t=\beta_t(s)$.
  \begin{proposition}
    \label{prop:tsallis-ppo-equivalence}
For $1\le t<T$, the update \eqref{un:eq:ftrl-update} is equivalent to
\begin{equation}\label{ppo:eq:proximal-update2}
p_{t+1}
=\argmin_{p\in\DeltaA}
\left\{
\ip p{g_t}
+\beta_t D_{\psi_\al}(p,p_t)
+(\beta_{t+1}-\beta_t)\psi_\al(p)
\right\} \,.
\end{equation}
\end{proposition}
\begin{proof}
Let $L_{t-1}=\sum_{\tau<t}g_\tau$.
Since $\partial_a\psi_\al(p)=\al^{-1}-p_a^{\al-1}$ tends to $-\infty$ as $p_a\downarrow0$, the FTRL minimizer lies in the interior of the simplex for finite $L_{t-1}$ and $\beta_t>0$.
Its first-order condition gives
$L_{t-1}+\beta_t\nabla\psi_\al(p_t)=\xi_t\one$
for a scalar $\xi_t$.
Hence, for every $p\in\DeltaA$,
\begin{align*}
\ip p{L_{t-1}+g_t}+\beta_{t+1}\psi_\al(p)
&
=\ip p{g_t}-\beta_t\ip{\nabla\psi_\al(p_t)}p
  +\beta_{t+1}\psi_\al(p)+\xi_t\\
&
=\ip p{g_t}+\beta_t D_{\psi_\al}(p,p_t)
  +(\beta_{t+1}-\beta_t)\psi_\al(p)+k_t \,,
\end{align*}
where $k_t$ does not depend on $p$.
The two objectives therefore have the same minimizer.
\end{proof}

\subsection{Value-difference and Performance difference Identities}

\begin{lemma}[Value-difference identity]
\label{aux:lem:value-difference}
Fix a layered kernel $P$, a policy $\pi$, and two deterministic one-step loss functions $g,g':(\cS\setminus\cS_H)\times\cA\to\mathbb R$.  Let $V_g^{P,\pi}$ and $V_{g'}^{P,\pi}$ be their finite-horizon value functions.  Then
\begin{equation}
\label{aux:eq:value-difference}
V_g^{P,\pi}(s_0)-V_{g'}^{P,\pi}(s_0)
=
\sum_{s,a}\mu^{P,\pi}(s,a)\bigl(g(s,a)-g'(s,a)\bigr)\,.
\end{equation}
\end{lemma}

\begingroup
\begin{proof}
By linearity of expectation and the definition of occupancy,
\[
V_g^{P,\pi}(s_0)-V_{g'}^{P,\pi}(s_0)
=\E_{P,\pi}\!\left[\sum_{h=0}^{H-1}(g-g')(s_h,a_h)\right]
=\sum_{s,a}\mu^{P,\pi}(s,a)(g-g')(s,a)\,.
\]
\end{proof}
\endgroup
\subsubsection{Performance Difference}

\begin{lemma}[Performance difference identity{%
; finite-horizon version of \citealp[Lemma~6.1]{KakadeLangford2002}}]
\label{un:lem:performance-difference}
For any deterministic policy $\pi$,
\begin{align}
V_t^{\pi_t}(s_0)-V_t^\pi(s_0)
&=
\sum_s\mu^\pi(s)
\ip{p_{t,s}-e_{\pi(s)}}
{Q_t^{\pi_t}(s,\cdot)}
\label{un:eq:pd-q}\\
&=
\sum_s\mu^\pi(s)
\ip{p_{t,s}-e_{\pi(s)}}
{\bar Q_t(s,\cdot)}\,.
\label{un:eq:pd-centered}
\end{align}
\end{lemma}

\begingroup
\begin{proof}
For the finite-horizon adaptation, fix the pre-episode history, so that
$\pi_t$ and the mean loss $\ell_t$ are fixed. Replace the discounted
occupancy in the cited identity by the layer visitation probabilities
$\mu^\pi(s)$. The Bellman equations and the zero terminal value give
\begin{align}
\sum_s\mu^\pi(s)\ip{p_{t,s}-e_{\pi(s)}}{Q_t^{\pi_t}(s,\cdot)}
&=\E_{P,\pi}\!\left[\sum_{h=0}^{H-1}
 \bigl(V_t^{\pi_t}(s_h)-\ell_t(s_h,a_h)
       -V_t^{\pi_t}(s_{h+1})\bigr)\right]
\notag\\
&=V_t^{\pi_t}(s_0)-V_t^\pi(s_0)\,.
\label{un:eq:expanded-pd-layer-3}
\end{align}
Thus the discounted normalization is replaced by a finite sum with
$V_t^{\pi_t}(s_H)=0$, yielding \eqref{un:eq:pd-q} for losses.
For the centered form, subtracting the statewise value has no effect:
\[
\ip{p_{t,s}-e_{\pi(s)}}{\bar Q_t(s,\cdot)}
=\ip{p_{t,s}-e_{\pi(s)}}{Q_t^{\pi_t}(s,\cdot)}
 -V_t^{\pi_t}(s)\underbrace{\ip{p_{t,s}-e_{\pi(s)}}{\one}}_{=0}\,.
\]
Substituting into \eqref{un:eq:pd-q} proves \eqref{un:eq:pd-centered}.
\end{proof}
\endgroup

\subsection{Dilated-bonus Reduction}
\label{aux:sec:dilated-reduction}
This section presents the reduction from the global regret to local regret guarantees at each state, by leveraging the dilated bonus function proposed by \citet{LuoWeiLee2021,DannWeiZimmert2023}.
These reductions convert statewise policy-regret inequalities into
bounds on the cumulative scalar bonus.  We first treat a fixed known
kernel, then give the one-episode version for the optimistic kernel
used with unknown transitions.  All occupancies without an explicit
kernel are evaluated under the true transition kernel $P$.

\paragraph{Known Transitions}
\begin{lemma}[Dilated local-to-global reduction]
\label{kn:lem:dilated}
Fix a layered transition kernel $P$. Let $b_t(s)\ge0$ and let $B_t$
satisfy \eqref{un:eq:B-recursion}. Suppose that
for every state $s$ and deterministic action $a^{\star}$,
\begin{align}
\E\left[
\sum_t\ip{p_{t,s}-e_{a^{\star}}}
{Q_t^{\pi_t}(s,\cdot)-B_t(s,\cdot)}
\right]
\le X_{a^{\star}}(s)
+
\E\left[\sum_t
b_t(s)+\frac1H\ip{p_{t,s}}{B_t(s,\cdot)}
\right]\,.
\label{kn:eq:dilated-assumption}
\end{align}
Then every deterministic policy $\pi$ satisfies
\begin{equation}
\label{kn:eq:dilated-conclusion}
\Reg(\pi)
\le
\sum_s\mu^\pi(s)X_{\pi(s)}(s)
+3\E\left[
\sum_{t=1}^T\sum_s\mu^{\pi_t}(s)b_t(s)
\right]\,.
\end{equation}
\end{lemma}

\begingroup
\begin{proof}
This is the known-transition specialization of
\citet[Lemma~4.4]{DannWeiZimmert2023}.
Take their transition sets to be $\{P\}$ and set their local remainder to
$X^\pi(s)=X_{\pi(s)}(s)$.
The bonus recursion is then \eqref{un:eq:B-recursion}, and
\eqref{kn:eq:dilated-assumption}, with $a^{\star}=\pi(s)$, is exactly their
statewise hypothesis. Since the true kernel belongs to every singleton
set, their confidence-failure term is zero. Their conclusion is therefore
\eqref{kn:eq:dilated-conclusion}.
The reduction uses nonnegativity of $b_t$; it does not require the original
losses to be nonnegative.
\end{proof}
\endgroup

\paragraph{Optimistic Transitions}
\begin{lemma}[One-episode robust dilated-bonus inequality]
\label{un:lem:robust-dilated}
Let $b_t(s)\ge0$ and let $B_t$ satisfy %
{\eqref{un:eq:B-recursion-unknown}}
over the rectangular confidence set $\cP_t$, with maximizing kernel
$P_t^B$. On $\cE_t=\{P\in\cP_t\}$, every deterministic policy $\pi$ satisfies
\begin{align}
&\sum_s\mu^\pi(s)
\left[
b_t(s)
+\left(1+\frac1H\right)
\ip{p_{t,s}}{B_t(s,\cdot)}
-B_t(s,\pi(s))
\right]
\notag\\
&\qquad\le
3\sum_s
\mu^{P_t^B,\pi_t}(s)b_t(s)\,.
\label{un:eq:robust-dilated}
\end{align}
\end{lemma}

\begingroup
\begin{proof}
We extract the one-episode bonus comparison from the proof of
\citet[Lemma~B.1]{LuoWeiLee2021}, taking their selected kernel to be $P_t^B$
and their action-dependent base bonus to be the statewise $b_t$.
Fix a history in $\cE_t$, and write
$d=1+H^{-1}$ and $\overline B_t(s)=\ip{p_{t,s}}{B_t(s,\cdot)}$.
Feasibility of the true row and the maximizing-selector property give
\begin{align}
B_t(s,\pi(s))
&\ge b_t(s)+d\,\E_P[\overline B_t(s')\mid s,\pi(s)],
\label{un:eq:expanded-robust-row-feasibility}\\
\overline B_t(s)
&=b_t(s)+d\,\E_{P_t^B,\pi_t}[\overline B_t(s')\mid s]\,.
\label{un:eq:expanded-robust-selected-bellman}
\end{align}
The first relation transports the comparator occupancy through the true
kernel. Summing it over layers cancels all noninitial bonus terms:
\begin{equation}
\sum_s\mu^\pi(s)
\bigl[b_t(s)+d\overline B_t(s)-B_t(s,\pi(s))\bigr]
\le d\overline B_t(s_0)\,.
\label{un:eq:expanded-robust-comparator-cancellation}
\end{equation}
The terminal bonus is zero. Unrolling the second relation under the
single rectangular selector $P_t^B$ yields
\[
d\overline B_t(s_0)
=\E_{P_t^B,\pi_t}\!\left[\sum_{h=0}^{H-1}d^{h+1}b_t(s_h)\right]
\le d^H\sum_s\mu^{P_t^B,\pi_t}(s)b_t(s)
\le3\sum_s\mu^{P_t^B,\pi_t}(s)b_t(s)\,,
\]
where $b_t\ge0$ and $d^H<e<3$ justify the last two bounds.
Combining the displays proves the claim pathwise on $\cE_t$.
\end{proof}
\endgroup

\subsection{Tsallis Stability and FTRL on the Full Simplex}
\label{aux:sec:tsallis-ftrl}
\subsubsection{A Self-contained Tsallis Stability Inequality}

For the scalar function
$\phi_\al(x)\coloneq -\frac{x^\al-x}{\al}$, $x\ge0$,
write
$d_\al(y,x)\coloneq \phi_\al(y)-\phi_\al(x)-\phi_\al'(x)(y-x)$.
Then
$\phi_\al''(x)=(1-\al)x^{\al-2}$, $x>0$.

\begin{lemma}[Scalar Tsallis conjugate bound]
\label{aux:lem:scalar-tsallis}
Let $x>0$ and $u\in\mathbb R$ satisfy
\begin{equation}
\label{aux:eq:scalar-condition}
|u|\le\frac{1-\al}{8}x^{\al-1}\,.
\end{equation}
Then
\begin{equation}
\label{aux:eq:scalar-stability}
\sup_{y\ge0}
\bigl\{u(x-y)-d_\al(y,x)\bigr\}
\le\frac{2}{1-\al}x^{2-\al}u^2\,.
\end{equation}
\end{lemma}

\begingroup
\begin{proof}
Set $F(y)=u(x-y)-d_\al(y,x)$ and $v=u/x^{\al-1}$.
Strict concavity and
$F'(y)=-u+y^{\al-1}-x^{\al-1}$ show that the unique maximizer is
$y_\star=x(1+v)^{-1/(1-\al)}$: by \eqref{aux:eq:scalar-condition},
$1+v>0$, and the derivative changes from positive to negative at this point.
The same condition controls its distance from $x$:
\[
\left|\log\frac{y_\star}{x}\right|
\le\frac{|v|}{(1-\al)(1-|v|)}
\le\frac17\,.
\]
Thus the interval between $x$ and $y_\star$ lies in $[3x/4,4x/3]$,
where
\[
\phi_\al''(z)\ge m,\qquad
m\coloneq\tfrac9{16}(1-\al)x^{\al-2}\,.
\]
The integral formula for the Bregman divergence gives
$d_\al(y_\star,x)\ge m(y_\star-x)^2/2$. Consequently,
\[
\sup_{y\ge0}F(y)
=F(y_\star)
\le |u|\,|x-y_\star|-\tfrac m2|x-y_\star|^2
\le\frac{u^2}{2m}
\le\frac{2}{1-\al}x^{2-\al}u^2\,.
\]
\end{proof}
\endgroup

Let $p\in\operatorname{int}(\DeltaA)$. Recall that $\rho(p)\coloneq\min\{\|p\|_\infty,1-\|p\|_\infty\}$ and $\bar p_a\coloneq\min\{p_a,\rho(p)\}$.
\begin{lemma}[Vector Tsallis stability]
\label{aux:lem:vector-tsallis}
If $g\in\mathbb R^A$ satisfies
\begin{equation}
\label{aux:eq:vector-condition}
|g_a|
\le\frac{1-\al}{16}\,\beta\bar p_a^{\al-1}
\qquad\text{for every }a\,,
\end{equation}
then, for every $q\in\DeltaA$,
\begin{equation}
\label{aux:eq:vector-stability}
\ip{p-q}{g}-\beta D_{\psi_\al}(q,p)
\le
\frac{4}{(1-\al)\beta}
\sum_a\bar p_a^{2-\al}g_a^2\,.
\end{equation}
\end{lemma}

\begingroup
\begin{proof}
Separability gives $D_{\psi_\al}(q,p)=\sum_a d_\al(q_a,p_a)$.
If $\|p\|_\infty\le1/2$, then $\bar p_a=p_a$ for all $a$.
Enlarging the simplex to independent nonnegative coordinates and applying
\Cref{aux:lem:scalar-tsallis} with $u=g_a/\beta$ gives
\[
\ip{p-q}{g}-\beta D_{\psi_\al}(q,p)
\le\beta\sum_a\sup_{y\ge0}
\left\{\frac{g_a}{\beta}(p_a-y)-d_\al(y,p_a)\right\}
\le\frac{2}{(1-\al)\beta}\sum_a p_a^{2-\al}g_a^2\,,
\]
which is stronger than the stated bound.

If $p_j=\|p\|_\infty>1/2$, then
$\bar p_j=\rho=1-p_j$ and $\bar p_a=p_a$ for $a\ne j$.
The simplex constraint permits shifting every loss by $g_j$:
\[
\ip{p-q}{g}=\sum_{a\ne j}(p_a-q_a)(g_a-g_j)\,.
\]
For $a\ne j$, $p_a\le\rho$ and $\al-1<0$, so the shifted losses still
satisfy the scalar stability condition:
\[
|g_a-g_j|
\le\frac{1-\al}{16}\beta
       (p_a^{\al-1}+\rho^{\al-1})
\le\frac{1-\al}{8}\beta p_a^{\al-1}\,.
\]
Discarding the nonnegative divergence in coordinate $j$ and applying the
scalar lemma to the remaining coordinates therefore yields
\begin{align*}
\ip{p-q}{g}-\beta D_{\psi_\al}(q,p)
&\le\frac{2}{(1-\al)\beta}
       \sum_{a\ne j}p_a^{2-\al}(g_a-g_j)^2\\
&\le\frac{4}{(1-\al)\beta}
 \left(\sum_{a\ne j}p_a^{2-\al}g_a^2
       +g_j^2\sum_{a\ne j}p_a^{2-\al}\right)\\
&\le\frac{4}{(1-\al)\beta}\sum_a\bar p_a^{2-\al}g_a^2\,.
\end{align*}
The last step uses
$\sum_{a\ne j}p_a^{2-\al}\le(\sum_{a\ne j}p_a)^{2-\al}
=\rho^{2-\al}$. This is the step that replaces the dominant coordinate
$p_j$ by its complementary mass $\bar p_j$.
\end{proof}
\endgroup

\subsubsection{FTRL Decomposition with Changing Inverse Learning Rate}

\begin{lemma}[FTRL decomposition on the full simplex{%
; adapted from \citealp[Lemma~D.1]{DannWeiZimmert2023}}]
\label{aux:lem:ftrl-decomp}
Let $g_1,\ldots,g_T\in\mathbb R^A$, let
$0<\beta_1\le\cdots\le\beta_T$, and define
\[
p_t\in\argmin_{p\in\DeltaA}
\left\{\ip p{\sum_{\tau<t}g_\tau}+\beta_t\psi_\al(p)\right\}\,.
\]
For every $t$, define the \emph{same-inverse-learning-rate look-ahead point}
\begin{equation}
\label{aux:eq:lookahead-point}
\widetilde p_{t+1}
\in\argmin_{p\in\DeltaA}
\left\{\ip p{\sum_{\tau\le t}g_\tau}+\beta_t\psi_\al(p)\right\}\,.
\end{equation}
Then, for every $u\in\DeltaA$,
\begin{align}
\sum_{t=1}^T\ip{p_t-u}{g_t}
&\le
\beta_1\bigl(\psi_\al(u)-\psi_\al(p_1)\bigr)
+\sum_{t=2}^T(\beta_t-\beta_{t-1})
\bigl(\psi_\al(u)-\psi_\al(p_t)\bigr)
\notag\\
&\quad+
\sum_{t=1}^T
\left(
\ip{p_t-\widetilde p_{t+1}}{g_t}
-\beta_tD_{\psi_\al}(\widetilde p_{t+1},p_t)
\right)\,.
\label{aux:eq:ftrl-decomp}
\end{align}
In particular, if $u=e_{a^{\star}}$ is a simplex vertex, then
$\psi_\al(u)=0$ and
\begin{align}
\sum_{t=1}^T\ip{p_t-e_{a^{\star}}}{g_t}
&\le
\beta_1h_\al(p_1)
+\sum_{t=2}^T(\beta_t-\beta_{t-1})h_\al(p_t)
\notag\\
&\quad+
\sum_{t=1}^T
\left(
\ip{p_t-\widetilde p_{t+1}}{g_t}
-\beta_tD_{\psi_\al}(\widetilde p_{t+1},p_t)
\right)\,.
\label{aux:eq:ftrl-vertex}
\end{align}
The point $\widetilde p_{t+1}$ is analysis-only.  It is not the next
executed policy, whose inverse learning rate is $\beta_{t+1}$.
\end{lemma}

\begingroup
\begin{proof}
Apply the cited lemma with $\Omega=\DeltaA$, losses $g_t$, and
regularizers
\[
\Psi_t(p)=\beta_t\psi_\al(p)\quad(t\ge1),
\qquad \Psi_0(p)=\Psi_1(p)\,.
\]
Since $p_1$ minimizes $\psi_\al$, the initial term and the regularizer
increments in its penalty become
\begin{align}
&\Psi_0(u)-\min_{p\in\DeltaA}\Psi_0(p)
 +\sum_{t=1}^T\bigl[(\Psi_t-\Psi_{t-1})(u)
                    -(\Psi_t-\Psi_{t-1})(p_t)\bigr]
\notag\\
&\qquad=\beta_1\bigl(\psi_\al(u)-\psi_\al(p_1)\bigr)
 +\sum_{t=2}^T(\beta_t-\beta_{t-1})
       \bigl(\psi_\al(u)-\psi_\al(p_t)\bigr)\,.
\label{aux:eq:expanded-ftrl-penalty-2}
\end{align}
Here the $t=1$ increment vanishes by the choice $\Psi_0=\Psi_1$.

It remains to identify the maximizer in the cited stability term with
our same-inverse-learning-rate look-ahead point. Put
$L_t=\sum_{\tau\le t}g_\tau$, with $L_0=0$.
For finite losses, the Tsallis derivative at a zero coordinate is
$-\infty$, so $p_t$ lies in the relative interior of the full simplex.
Its first-order condition therefore gives a scalar $\lambda_t$ such that
\[
L_{t-1}+\beta_t\nabla\psi_\al(p_t)=\lambda_t\one\,.
\]
Consequently, for every $q\in\DeltaA$,
\begin{align*}
\ip{p_t-q}{g_t}-\beta_tD_{\psi_\al}(q,p_t)
&=\ip{p_t}{L_t}+\beta_t\psi_\al(p_t)
  -\bigl(\ip q{L_t}+\beta_t\psi_\al(q)\bigr)\,.
\end{align*}
Maximizing the left-hand side is thus equivalent to the minimization
in \eqref{aux:eq:lookahead-point}, with $\beta_t$ held fixed. In particular,
\begin{equation}
\max_{q\in\DeltaA}
 \bigl\{\ip{p_t-q}{g_t}-D_{\Psi_t}(q,p_t)\bigr\}
=\ip{p_t-\widetilde p_{t+1}}{g_t}
 -\beta_tD_{\psi_\al}(\widetilde p_{t+1},p_t)\,.
\label{aux:eq:ftrl-stability-adaptation}
\end{equation}
Substituting these penalty and stability expressions into the cited
lemma proves \eqref{aux:eq:ftrl-decomp}.
For $u=e_{a^{\star}}$, the identities
$\psi_\al(e_{a^{\star}})=0$ and $-\psi_\al(p_t)=h_\al(p_t)$ give
\eqref{aux:eq:ftrl-vertex} directly.
\end{proof}
\endgroup

\subsection{Transition Concentration and Occupancy Comparison}
\label{un:sec:transition-concentration}
\begin{lemma}[Uniform empirical Bernstein confidence event]
\label{un:lem:confidence-event}
The event $\cE=\cap_{t=1}^T\{P\in\cP_t\}$ satisfies
\begin{equation}
\label{un:eq:confidence-prob}
\sP(\cE)\ge1-\delta\,.
\end{equation}
Moreover, on $\cE$, every $\widetilde P\in\cP_t$ satisfies
\begin{equation}
\label{un:eq:true-radius}
|\widetilde P(s'\mid s,a)-P(s'\mid s,a)|
\le
8\sqrt{\frac{P(s'\mid s,a)\iota}{N_t^+(s,a)}}
+\frac{56\iota}{N_t^+(s,a)}\,,
\end{equation}
for all $t,s,a,s'$.
\end{lemma}

\begingroup
\begin{proof}
We use the empirical-Bernstein confidence construction of
\citet[Lemma~2]{JinEtAl2020}, verifying below the count convention and
constants used here.
Fix $(s,a,s')$, put $p=P(s'\mid s,a)$, and enumerate the visits to $(s,a)$.
The next-state indicator $X_j$ at visit $j$ has conditional mean $p$
given the information before that transition. Thus $X_j-p$ is a bounded
martingale difference even when visits are selected adaptively.
The Bernstein--Freedman bound gives
\begin{equation}
\sP\!\left(
|\widehat p_n-p|>\sqrt{2px/n}+2x/(3n)
\right)\le2e^{-x}\,.
\label{un:eq:bernstein-fixed}
\end{equation}
With $d=|\widehat p_n-p|$ and $a_x=x/n$, the conversion to the empirical
radius is
\begin{align}
d
&\le\sqrt{2pa_x}+\tfrac23a_x
\label{un:eq:expanded-confidence-empirical-1}\\
&\le\sqrt{2\widehat p_na_x}+\sqrt{2da_x}+\tfrac23a_x
\le\sqrt{2\widehat p_na_x}+\tfrac14d+\tfrac83a_x,
\notag\\
d&\le2\sqrt{\widehat p_na_x}+\tfrac{14}{3}a_x\,.
\label{un:eq:empirical-bernstein}
\end{align}
Apply the fixed-sample bound with $x=\iota$ to every $n\le T$ and
admissible triple. The union probability is at most
$2HS^2ATe^{-\iota}\le\delta$.
This uniform-in-$n$ event permits substituting the random visit count
$n=N_t(s,a)$. For $N_t(s,a)=0$, the confidence constraint holds
automatically since $14\iota/3>1$.
Hence $P\in\cP_t$ for all $t$ with probability at least $1-\delta$.

On this event, take $n=N_t^+(s,a)$ and $a_\iota=\iota/n$.
For positive counts, the true-variance bound above also gives
$\sqrt{\widehat p_n a_\iota}\le2\sqrt{pa_\iota}+2a_\iota$.
Since both $P$ and $\widetilde P$ satisfy the empirical constraint,
\begin{align*}
|\widetilde P(s'\mid s,a)-p|
&\le4\sqrt{\widehat p_n a_\iota}+\tfrac{28}{3}a_\iota\\
&\le8\sqrt{pa_\iota}+\tfrac{52}{3}a_\iota
\le8\sqrt{pa_\iota}+56a_\iota\,.
\end{align*}
For zero counts, the claimed true-radius bound exceeds one and is
automatic. This proves \eqref{un:eq:true-radius} with the stated constants.
\end{proof}
\endgroup

\begin{lemma}[Expected reciprocal count]
\label{un:lem:reciprocal-count}
For every state-action pair,
\begin{equation}
\label{un:eq:reciprocal-count}
\E\left[
\sum_{t=1}^T
\frac{\mu^{\pi_t}(s,a)}{N_t^+(s,a)}
\right]
\le2+\log(eT)\,.
\end{equation}
\end{lemma}

\begingroup
\begin{proof}
Let $I_t$ indicate a visit to $(s,a)$ in episode $t$.
Since $N_t^+(s,a)$ is $\cF_{t-1}$-measurable and
$\E[I_t\mid\cF_{t-1}]=\mu^{\pi_t}(s,a)$, the tower property gives
\[
\E\!\left[\sum_t\frac{\mu^{\pi_t}(s,a)}{N_t^+(s,a)}\right]
=\E\!\left[\sum_t\frac{I_t}{N_t^+(s,a)}\right]\,.
\]
On a path with $M$ visits, the successive denominators at visits are
$\max\{1,j-1\}$, $j=1,\ldots,M$. Hence, with an empty sum when $M=0$,
\[
\sum_t\frac{I_t}{N_t^+(s,a)}
=\sum_{j=1}^{M}\frac1{\max\{1,j-1\}}
\le2+\log(eT)\,.
\]
Taking expectations proves the claim.
\end{proof}
\endgroup

For kernels $P,P'$ and a policy $\pi$, let
$\mu^{P',\pi}(s\mid w)$ be the probability of reaching $s$ from $w$ when the
future kernel is $P'$ and the future policy is $\pi$.  More precisely, when
$w\in\cS_j$ and $s\in\cS_k$ with $j\le k$,
$\mu^{P',\pi}(s\mid w)$ is the conditional probability of the event
$s_k=s$ given $s_j=w$; it equals $\ind\{w=s\}$ when $j=k$ and is defined as
zero when $j>k$.  Consequently, every next-state index $w$ associated with a
predecessor $u$ in the occupancy-difference identity below ranges over
\begin{equation}
\label{un:eq:w-next-layer-range}
w\in\cS_{h(u)+1}\,.
\end{equation}

\begin{lemma}[Occupancy-difference identity]
\label{un:lem:occupancy-difference}
For every state $s$,
\begin{equation}
\label{un:eq:occupancy-difference}
\mu^{P',\pi}(s)-\mu^{P,\pi}(s)
=
\sum_{\substack{u:\,h(u)<h(s)\\a,w}}
\mu^{P,\pi}(u,a)
\bigl(P'(w\mid u,a)-P(w\mid u,a)\bigr)
\mu^{P',\pi}(s\mid w)\,.
\end{equation}
\end{lemma}

\begingroup
\begin{proof}
This is the occupancy-measure difference identity in
\citet[Lemma~C.3]{DannWeiZimmert2023}, using the form with the true-kernel
prefix $\mu^{P,\pi}(u,a)$ and the $P'$-suffix
$\mu^{P',\pi}(s\mid w)$.
Only predecessors $h(u)<h(s)$ contribute in a layered MDP, and their
successors lie in $\cS_{h(u)+1}$. With these ranges, that identity is
exactly \eqref{un:eq:occupancy-difference}.
\end{proof}
\endgroup

\begin{lemma}[Pointwise occupancy confidence radius]
\label{un:lem:pointwise-occupancy}
On $\cE$, for every policy $\pi$, every state $s$, every $t$, and every
$\widetilde P\in\cP_t$,
\begin{align}
|\mu^{\widetilde P,\pi}(s)-\mu^{P,\pi}(s)|
&\le
c_0
\sum_{\substack{u:\,h(u)<h(s)\\a,\ w\in\cS_{h(u)+1}}}
\mu^{P,\pi}(u,a)
\sqrt{\frac{P(w\mid u,a)\iota}{N_t^+(u,a)}}
\mu^{\widetilde P,\pi}(s\mid w)
\notag\\
&\qquad+
c_0S
\sum_{\substack{u:\,h(u)<h(s)\\a}}
\mu^{P,\pi}(u,a)
\frac{\iota}{N_t^+(u,a)}\,,
\label{un:eq:pointwise-occupancy}
\end{align}
where $c_0$ is universal.
\end{lemma}

\begingroup
\begin{proof}
Apply \Cref{un:lem:occupancy-difference} with $P'=\widetilde P$ and then
the true-radius bound \eqref{un:eq:true-radius}. On $\cE$ this gives
\begin{align}
|\mu^{\widetilde P,\pi}(s)-\mu^{P,\pi}(s)|
&\le\sum_{\substack{u:\,h(u)<h(s)\\a,\ w\in\cS_{h(u)+1}}}
\mu^{P,\pi}(u,a)|\widetilde P(w\mid u,a)-P(w\mid u,a)|
\mu^{\widetilde P,\pi}(s\mid w)
\label{un:eq:expanded-pointwise-start}\\
&\le8\sum_{\substack{u:\,h(u)<h(s)\\a,\ w\in\cS_{h(u)+1}}}
\mu^{P,\pi}(u,a)
\sqrt{\frac{P(w\mid u,a)\iota}{N_t^+(u,a)}}
\mu^{\widetilde P,\pi}(s\mid w)
\notag\\
&\quad+56S\sum_{\substack{u:\,h(u)<h(s)\\a}}
\mu^{P,\pi}(u,a)\frac{\iota}{N_t^+(u,a)}\,.
\notag
\end{align}
The linear term contains only one next-state sum:
$\sum_{w\in\cS_{h(u)+1}}\mu^{\widetilde P,\pi}(s\mid w)
\le|\cS_{h(u)+1}|\le S$.
Thus $c_0\ge56$ proves \eqref{un:eq:pointwise-occupancy}.
\end{proof}
\endgroup

\begin{lemma}[Weighted occupancy mismatch]
\label{un:lem:weighted-occupancy}
Let $g_t(s)\in[0,g_{\max}]$ be $\cF_{t-1}$-measurable.  For every $t,s$, let
$\widetilde p_{t,s}\in\cP_t$ be an arbitrary measurable selector, possibly
depending on $s$.  Define
\begin{equation}
\label{un:eq:Xg}
X_g
\coloneq
\E\left[
\ind\{\cE\}
\sum_{t=1}^T\sum_s
\mu^{\pi_t}(s)g_t(s)^2
\right]\,.
\end{equation}
Then
\begin{equation}
\E\left[
\ind\{\cE\}
\sum_{t=1}^T\sum_s
g_t(s)
\left|
\mu^{\widetilde p_{t,s},\pi_t}(s)-\mu^{\pi_t}(s)
\right|
\right]
\le
\sqrt{\XiT X_g}+g_{\max}\UpsilonT\,.
\label{un:eq:weighted-occupancy}
\end{equation}
The same conclusion holds when $\widetilde p_{t,s}$ is a maximizing or a
minimizing occupancy selector.
\end{lemma}

\begingroup
\begin{proof}
We adapt the proof of \citet[Lemma~C.4]{DannWeiZimmert2023} to an
expectation bound. Their pointwise expansion allows a different selected
kernel for each target state, as required here. Their final high-probability
count bound is replaced by \Cref{un:lem:reciprocal-count}; we do not enlarge
$\cE$ by an additional count-concentration event.

\paragraph{True-Suffix Expansion}
Fix $t,s$ on $\cE$, and put $\kappa_t(u,a)=\iota/N_t^+(u,a)$.
The transition bound \eqref{un:eq:true-radius}, capped at one, has the same
form used in that proof. Its pointwise estimate (equation~(32) there)
therefore gives
\begin{align}
|\mu^{\widetilde p_{t,s},\pi_t}(s)-\mu^{\pi_t}(s)|
&\le c_1
\sum_{\substack{u:\,h(u)<h(s)\\a,\ w\in\cS_{h(u)+1}}}
\mu^{\pi_t}(u,a)\sqrt{P(w\mid u,a)\kappa_t(u,a)}
\mu^{\pi_t}(s\mid w)
\notag\\
&\quad+c_1HS^2
\sum_{\substack{u:\,h(u)<h(s)\\a}}
\mu^{\pi_t}(u,a)\kappa_t(u,a)\,.
\label{un:eq:true-suffix-pointwise}
\end{align}
Here $c_1$ absorbs our confidence-radius constants.
To identify the role of this estimate, the occupancy-difference identity
first gives a prefix transition error multiplied by a selected-kernel
suffix. Adding and subtracting the true suffix decomposes it into
\[
\begin{aligned}
&\phantom{{}+{}}
\sum_{u,a,w}\mu^{\pi_t}(u,a)|\widetilde p_{t,s}-P|(w\mid u,a)
\mu^{\pi_t}(s\mid w)\\
&{}+{}
\sum_{u,a,w}\mu^{\pi_t}(u,a)|\widetilde p_{t,s}-P|(w\mid u,a)
|\mu^{\widetilde p_{t,s},\pi_t}-\mu^{\pi_t}|(s\mid w)\,.
\end{aligned}
\]
The cited proof bounds the second, quadratic transition-error term by the
$HS^2$ remainder in \eqref{un:eq:true-suffix-pointwise}.
Thus the leading term uses the true suffix and can be summed through true
occupancy flow. We retain this distinction because it determines the
state dependence of the resulting bound.

\paragraph{Weighted Expectation Bound}
If $g_{\max}=0$, the claim is immediate; otherwise multiply
\eqref{un:eq:true-suffix-pointwise} by $g_t(s)$ and sum.
For a predecessor layer $h$, define
\begin{align}
\mathsf R_h
&=\sum_{\substack{t,\ u\in\cS_h,\ a,\ w\in\cS_{h+1}\\s:\,h(s)>h}}
\mu^{\pi_t}(u,a)\sqrt{P(w\mid u,a)\kappa_t(u,a)}
\mu^{\pi_t}(s\mid w)g_t(s),
\label{un:eq:weighted-layer-root}\\
\mathsf L
&=HS^2\sum_{t,s}g_t(s)
\sum_{\substack{u:\,h(u)<h(s)\\a}}
\mu^{\pi_t}(u,a)\kappa_t(u,a)\,.\notag
\end{align}
The desired left-hand side is at most
$c_1\sum_h\E[\ind\{\cE\}\mathsf R_h]+c_1\E[\ind\{\cE\}\mathsf L]$.
For any deterministic $\lambda>0$, Young's inequality gives
\[
\mathsf R_h\le\tfrac\lambda2\mathsf A_h+\tfrac1{2\lambda}\mathsf B_h\,,
\]
where, over the same index ranges,
\begin{align*}
\mathsf A_h
&=\sum_{t,u,a,w,s}
\mu^{\pi_t}(u,a)P(w\mid u,a)\mu^{\pi_t}(s\mid w)g_t(s)^2
=\sum_t\sum_{s:\,h(s)>h}\mu^{\pi_t}(s)g_t(s)^2,\\
\mathsf B_h
&=\sum_{t,u,a,w,s}
\mu^{\pi_t}(u,a)\kappa_t(u,a)\mu^{\pi_t}(s\mid w)
\le H|\cS_{h+1}|\iota
\sum_t\sum_{u\in\cS_h,a}\frac{\mu^{\pi_t}(u,a)}{N_t^+(u,a)}\,.
\end{align*}
The equality is true occupancy flow, and the inequality uses at most $H$
units of suffix occupancy from each $w$.
Consequently, by \eqref{un:eq:Xg} and \Cref{un:lem:reciprocal-count},
\[
\E[\ind\{\cE\}\mathsf A_h]\le X_g,\qquad
\E[\ind\{\cE\}\mathsf B_h]
\le H|\cS_h||\cS_{h+1}|A\mathcal L_T\,.
\]
For the second bound we discard $\ind\{\cE\}$ before applying the
unconditional reciprocal-count bound; no measurability of the
full-horizon event $\cE$ at time $t-1$ is assumed.
Taking expectations first and optimizing the deterministic $\lambda$
gives
\[
\E[\ind\{\cE\}\mathsf R_h]
\le\sqrt{H|\cS_h||\cS_{h+1}|A\mathcal L_TX_g}\,.
\]
If $X_g=0$, the same conclusion follows by letting $\lambda\to\infty$.
Summing over $h$ and using
$\sum_h\sqrt{|\cS_h||\cS_{h+1}|}\le S+1\le2S$ yields
\begin{equation}
\sum_h\E[\ind\{\cE\}\mathsf R_h]
\le2\sqrt{HS^2A\mathcal L_TX_g}\,.
\label{un:eq:weighted-root-final}
\end{equation}
The linear remainder satisfies
\begin{equation}
\E[\ind\{\cE\}\mathsf L]
\le HS^3g_{\max}\iota
\sum_{u,a}\E\!\left[\sum_t\frac{\mu^{\pi_t}(u,a)}{N_t^+(u,a)}\right]
\le HS^4A\mathcal L_Tg_{\max}\,.
\label{un:eq:weighted-linear-final}
\end{equation}
Choosing the universal $c_{\mathrm{occ}}$ in
\eqref{un:eq:Xi-Upsilon-Theta} to absorb $c_1$ proves
$\sqrt{\XiT X_g}+g_{\max}\UpsilonT$.
The pointwise expansion is uniform over the confidence set, so it also
applies to the stipulated measurable maximizing and minimizing selectors.
\end{proof}
\endgroup

\begingroup
\begin{proof}[Proof of \Cref{un:thm:uob-conversion}]
Fix $(s,a)$ and choose the measurable $P_{t,s}^+\in\cP_t$ satisfying
$\mu^{P_{t,s}^+,\pi_t}(s)=\mubar_t(s)$.
The count difference decomposes before any fractional power is taken:
\begin{equation}
\widetilde n_T(s,a)
=n_T(s,a)
+\E\!\left[\sum_t p_{t,s,a}
  \bigl(\mubar_t(s)-\mu^{\pi_t}(s)\bigr)\right]
+\E\!\left[\sum_t\gamma_t p_{t,s,a}\right]\,.
\label{un:eq:expanded-uob-count-2}
\end{equation}
On $\cE$, true-kernel feasibility makes the occupancy difference
nonnegative. On $\cE^c$, its positive part after multiplication by
$p_{t,s,a}$ is at most one. Thus
\begin{equation}
\widetilde n_T(s,a)
\le n_T(s,a)
+\E\!\left[\ind\{\cE\}\sum_t p_{t,s,a}
  \bigl(\mubar_t(s)-\mu^{\pi_t}(s)\bigr)\right]
+\GamSum+T\delta\,.
\label{un:eq:expanded-uob-count-5}
\end{equation}
Apply \Cref{un:lem:weighted-occupancy} with the predictable weight
$g_t(x)=\ind\{x=s\}p_{t,s,a}$ and the selector $P_{t,s}^+$ at $s$
(choose any admissible measurable selectors at the other states).
The use of true occupancy in $X_g$ is essential here:
\[
X_g=\E\!\left[\ind\{\cE\}\sum_t\mu^{\pi_t}(s)p_{t,s,a}^2\right]
\le\E\!\left[\sum_t\mu^{\pi_t}(s)p_{t,s,a}\right]
=n_T(s,a)\,.
\]
Since $g_{\max}\le1$, the lemma gives
\begin{equation}
\E\!\left[\ind\{\cE\}\sum_t p_{t,s,a}
  \bigl(\mubar_t(s)-\mu^{\pi_t}(s)\bigr)\right]
\le\sqrt{\XiT n_T(s,a)}+\UpsilonT\,.
\label{un:eq:expanded-uob-weighted-result}
\end{equation}
Substituting into \eqref{un:eq:expanded-uob-count-5}, using $T\delta\le1$
and $\ThetaT=2(\UpsilonT+\GamSum+1)$, proves
\begin{equation}
\widetilde n_T(s,a)
\le n_T(s,a)+\sqrt{\XiT n_T(s,a)}+\ThetaT\,.
\label{un:eq:expanded-uob-final-direct}
\end{equation}
Only now apply subadditivity of $x^\al$, $0<\al<1$:
\[
\widetilde n_T(s,a)^\al
\le n_T(s,a)^\al
+\XiT^{\al/2}n_T(s,a)^{\al/2}+\ThetaT^\al\,.
\]
This proves both \eqref{un:eq:uob-conversion} and \eqref{un:eq:uob-power}
while retaining the coordinatewise count dependence.
\end{proof}
\endgroup


\clearpage
\begin{thebibliography}{85}
\providecommand{\natexlab}[1]{#1}
\providecommand{\url}[1]{\texttt{#1}}
\expandafter\ifx\csname urlstyle\endcsname\relax
  \providecommand{\doi}[1]{doi: #1}\else
  \providecommand{\doi}{doi: \begingroup \urlstyle{rm}\Url}\fi

\bibitem[Agarwal et~al.(2020)Agarwal, Henaff, Kakade, and Sun]{AgarwalEtAl2020}
Alekh Agarwal, Mikael Henaff, Sham Kakade, and Wen Sun.
\newblock {PC-PG}: Policy cover directed exploration for provable policy
  gradient learning.
\newblock In \emph{Advances in Neural Information Processing Systems},
  volume~33, pp.\  13399--13412, 2020.

\bibitem[Agrawal et~al.(2018)Agrawal, Verschueren, Diamond, and
  Boyd]{AgrawalEtAl2018}
Akshay Agrawal, Robin Verschueren, Steven Diamond, and Stephen Boyd.
\newblock A rewriting system for convex optimization problems.
\newblock \emph{Journal of Control and Decision}, 5\penalty0 (1):\penalty0
  42--60, 2018.

\bibitem[Agrawal et~al.(2021)Agrawal, Juneja, and
  Koolen]{AgrawalJunejaKoolen2021}
Shubhada Agrawal, Sandeep~K Juneja, and Wouter~M Koolen.
\newblock Regret minimization in heavy-tailed bandits.
\newblock In \emph{Conference on Learning Theory}, pp.\  26--62. PMLR, 2021.

\bibitem[Ashutosh et~al.(2021)Ashutosh, Nair, Kagrecha, and
  Jagannathan]{AshutoshEtAl2021}
Kumar Ashutosh, Jayakrishnan Nair, Anmol Kagrecha, and Krishna Jagannathan.
\newblock Bandit algorithms: Letting go of logarithmic regret for statistical
  robustness.
\newblock In \emph{International Conference on Artificial Intelligence and
  Statistics}, pp.\  622--630. PMLR, 2021.

\bibitem[Auer \& Chiang(2016)Auer and Chiang]{AuerChiang2016}
Peter Auer and Chao-Kai Chiang.
\newblock An algorithm with nearly optimal pseudo-regret for both stochastic
  and adversarial bandits.
\newblock In \emph{Conference on Learning Theory}, pp.\  116--120. PMLR, 2016.

\bibitem[Bubeck \& Slivkins(2012)Bubeck and Slivkins]{BubeckSlivkins2012}
S{\'e}bastien Bubeck and Aleksandrs Slivkins.
\newblock The best of both worlds: Stochastic and adversarial bandits.
\newblock In \emph{Conference on Learning Theory}, pp.\  42--1. JMLR Workshop
  and Conference Proceedings, 2012.

\bibitem[Bubeck et~al.(2013)Bubeck, Cesa-Bianchi, and
  Lugosi]{BubeckCesaBianchiLugosi2013}
S{\'e}bastien Bubeck, Nicolo Cesa-Bianchi, and G{\'a}bor Lugosi.
\newblock Bandits with heavy tail.
\newblock \emph{IEEE Transactions on Information Theory}, 59\penalty0
  (11):\penalty0 7711--7717, 2013.

\bibitem[Cai et~al.(2020)Cai, Yang, Jin, and Wang]{CaiEtAl2020}
Qi~Cai, Zhuoran Yang, Chi Jin, and Zhaoran Wang.
\newblock Provably efficient exploration in policy optimization.
\newblock In \emph{Proceedings of the 37th International Conference on Machine
  Learning}, volume 119 of \emph{Proceedings of Machine Learning Research},
  pp.\  1283--1294. PMLR, 2020.

\bibitem[Chen et~al.(2022)Chen, Zhao, and Li]{ChenZL22}
Cheng Chen, Canzhe Zhao, and Shuai Li.
\newblock Simultaneously learning stochastic and adversarial bandits under the
  position-based model.
\newblock In \emph{Proceedings of the AAAI Conference on Artificial
  Intelligence}, number~6, 2022.

\bibitem[Chen et~al.(2025)Chen, Huang, Dai, and Huang]{chen2025uniinf}
Yu~Chen, Jiatai Huang, Yan Dai, and Longbo Huang.
\newblock uniinf: Best-of-both-worlds algorithm for parameter-free heavy-tailed
  mabs.
\newblock In \emph{International Conference on Learning Representations},
  volume 2025, pp.\  71762--71798, 2025.

\bibitem[Chen et~al.(2026)Chen, Liu, Huang, Du, and Huang]{ChenEtAl2026}
Yu~Chen, Yuhao Liu, Jiatai Huang, Yihan Du, and Longbo Huang.
\newblock Best-of-both-worlds for heavy-tailed markov decision processes.
\newblock \emph{arXiv preprint arXiv:2602.01295}, 2026.

\bibitem[Cheng et~al.(2024)Cheng, Zhou, and Ji]{ChengZhouJi2024}
Duo Cheng, Xingyu Zhou, and Bo~Ji.
\newblock Taming heavy-tailed losses in adversarial bandits and the
  best-of-both-worlds setting.
\newblock \emph{Advances in Neural Information Processing Systems},
  37:\penalty0 48083--48129, 2024.

\bibitem[Dai et~al.(2023)Dai, Luo, Wei, and Zimmert]{DaiEtAl2023}
Yan Dai, Haipeng Luo, Chen-Yu Wei, and Julian Zimmert.
\newblock Refined regret for adversarial {MDPs} with linear function
  approximation.
\newblock In \emph{Proceedings of the 40th International Conference on Machine
  Learning}, volume 202 of \emph{Proceedings of Machine Learning Research},
  pp.\  6726--6759. PMLR, 2023.

\bibitem[Dann et~al.(2023{\natexlab{a}})Dann, Wei, and Zimmert]{DannWZ23}
Christoph Dann, Chen{-}Yu Wei, and Julian Zimmert.
\newblock A blackbox approach to best of both worlds in bandits and beyond.
\newblock In \emph{The Thirty Sixth Annual Conference on Learning Theory,
  {COLT} 2023, 12-15 July 2023, Bangalore, India}, Proceedings of Machine
  Learning Research. {PMLR}, 2023{\natexlab{a}}.

\bibitem[Dann et~al.(2023{\natexlab{b}})Dann, Wei, and
  Zimmert]{DannWeiZimmert2023}
Christoph Dann, Chen-Yu Wei, and Julian Zimmert.
\newblock Best of both worlds policy optimization.
\newblock In \emph{International Conference on Machine Learning}, pp.\
  6968--7008. PMLR, 2023{\natexlab{b}}.

\bibitem[Diamond \& Boyd(2016)Diamond and Boyd]{DiamondBoyd2016}
Steven Diamond and Stephen Boyd.
\newblock {CVXPY}: {A} {P}ython-embedded modeling language for convex
  optimization.
\newblock \emph{Journal of Machine Learning Research}, 17\penalty0
  (83):\penalty0 1--5, 2016.

\bibitem[Erez \& Koren(2021)Erez and Koren]{ErezK21}
Liad Erez and Tomer Koren.
\newblock Towards best-of-all-worlds online learning with feedback graphs.
\newblock \emph{Advances in Neural Information Processing Systems}, 2021.

\bibitem[Fei et~al.(2020)Fei, Yang, Wang, and Xie]{FeiEtAl2020}
Yingjie Fei, Zhuoran Yang, Zhaoran Wang, and Qiaomin Xie.
\newblock Dynamic regret of policy optimization in non-stationary environments.
\newblock In \emph{Advances in Neural Information Processing Systems},
  volume~33, pp.\  6743--6754, 2020.

\bibitem[Feng et~al.(2021)Feng, Yin, Agarwal, and Yang]{FengEtAl2021}
Fei Feng, Wotao Yin, Alekh Agarwal, and Lin Yang.
\newblock Provably correct optimization and exploration with non-linear
  policies.
\newblock In \emph{Proceedings of the 38th International Conference on Machine
  Learning}, volume 139 of \emph{Proceedings of Machine Learning Research},
  pp.\  3263--3273. PMLR, 2021.

\bibitem[Genalti et~al.(2024)Genalti, Marsigli, Gatti, and
  Metelli]{genalti2024varepsilon}
Gianmarco Genalti, Lupo Marsigli, Nicola Gatti, and Alberto~Maria Metelli.
\newblock ($\varepsilon$, u)-adaptive regret minimization in heavy-tailed
  bandits.
\newblock In \emph{The Thirty Seventh Annual Conference on Learning Theory},
  pp.\  1882--1915. PMLR, 2024.

\bibitem[Goulart \& Chen(2026)Goulart and Chen]{GoulartChen2026}
Paul~J. Goulart and Yuwen Chen.
\newblock Clarabel: An interior-point solver for conic programs with quadratic
  objectives.
\newblock \emph{Mathematical Programming Computation}, 2026.
\newblock \doi{10.1007/s12532-026-00320-7}.

\bibitem[Haarnoja et~al.(2018)Haarnoja, Zhou, Abbeel, and
  Levine]{HaarnojaEtAl2018}
Tuomas Haarnoja, Aurick Zhou, Pieter Abbeel, and Sergey Levine.
\newblock Soft actor-critic: Off-policy maximum entropy deep reinforcement
  learning with a stochastic actor.
\newblock In \emph{Proceedings of the 35th International Conference on Machine
  Learning}, volume~80 of \emph{Proceedings of Machine Learning Research}, pp.\
   1861--1870. PMLR, 2018.

\bibitem[He et~al.(2022)He, Zhou, and Gu]{HeZhouGu2022}
Jiafan He, Dongruo Zhou, and Quanquan Gu.
\newblock Near-optimal policy optimization algorithms for learning adversarial
  linear mixture {MDPs}.
\newblock In \emph{Proceedings of the 25th International Conference on
  Artificial Intelligence and Statistics}, volume 151 of \emph{Proceedings of
  Machine Learning Research}, pp.\  4259--4280. PMLR, 2022.

\bibitem[Huang et~al.(2022)Huang, Dai, and Huang]{HuangDaiHuang2022}
Jiatai Huang, Yan Dai, and Longbo Huang.
\newblock Adaptive best-of-both-worlds algorithm for heavy-tailed multi-armed
  bandits.
\newblock In \emph{international conference on machine learning}, pp.\
  9173--9200. PMLR, 2022.

\bibitem[Huang et~al.(2023)Huang, Zhong, Wang, and Yang]{HuangEtAl2023}
Jiayi Huang, Han Zhong, Liwei Wang, and Lin Yang.
\newblock Tackling heavy-tailed rewards in reinforcement learning with function
  approximation: Minimax optimal and instance-dependent regret bounds.
\newblock \emph{Advances in Neural Information Processing Systems},
  36:\penalty0 56576--56588, 2023.

\bibitem[Ito(2021{\natexlab{a}})]{Ito21}
Shinji Ito.
\newblock Parameter-free multi-armed bandit algorithms with hybrid
  data-dependent regret bounds.
\newblock In \emph{Conference on Learning Theory, {COLT} 2021, 15-19 August
  2021, Boulder, Colorado, {USA}}, Proceedings of Machine Learning Research.
  {PMLR}, 2021{\natexlab{a}}.

\bibitem[Ito(2021{\natexlab{b}})]{Ito21Hybrid}
Shinji Ito.
\newblock Hybrid regret bounds for combinatorial semi-bandits and adversarial
  linear bandits.
\newblock In \emph{Advances in Neural Information Processing Systems 34: Annual
  Conference on Neural Information Processing Systems 2021, NeurIPS 2021,
  December 6-14, 2021, virtual}, 2021{\natexlab{b}}.

\bibitem[Ito \& Takemura(2023{\natexlab{a}})Ito and Takemura]{ItoT23}
Shinji Ito and Kei Takemura.
\newblock Best-of-three-worlds linear bandit algorithm with variance-adaptive
  regret bounds.
\newblock In \emph{The Thirty Sixth Annual Conference on Learning Theory,
  {COLT} 2023, 12-15 July 2023, Bangalore, India}, Proceedings of Machine
  Learning Research. {PMLR}, 2023{\natexlab{a}}.

\bibitem[Ito \& Takemura(2023{\natexlab{b}})Ito and Takemura]{ItoT23EXO}
Shinji Ito and Kei Takemura.
\newblock An exploration-by-optimization approach to best of both worlds in
  linear bandits.
\newblock In \emph{Advances in Neural Information Processing Systems 36: Annual
  Conference on Neural Information Processing Systems 2023, NeurIPS 2023, New
  Orleans, LA, USA, December 10 - 16, 2023}, 2023{\natexlab{b}}.

\bibitem[Ito et~al.(2022)Ito, Tsuchiya, and Honda]{Ito2022nearly}
Shinji Ito, Taira Tsuchiya, and Junya Honda.
\newblock Nearly optimal best-of-both-worlds algorithms for online learning
  with feedback graphs.
\newblock In \emph{Advances in Neural Information Processing Systems}, 2022.

\bibitem[Ito et~al.(2024{\natexlab{a}})Ito, Tsuchiya, and
  Honda]{ItoTsuchiyaHonda2024}
Shinji Ito, Taira Tsuchiya, and Junya Honda.
\newblock Adaptive learning rate for follow-the-regularized-leader: Competitive
  analysis and best-of-both-worlds.
\newblock In \emph{The Thirty Seventh Annual Conference on Learning Theory},
  pp.\  2522--2563. PMLR, 2024{\natexlab{a}}.

\bibitem[Ito et~al.(2024{\natexlab{b}})Ito, Tsuchiya, and
  Honda]{ito2024adaptive}
Shinji Ito, Taira Tsuchiya, and Junya Honda.
\newblock Adaptive learning rate for follow-the-regularized-leader: Competitive
  analysis and best-of-both-worlds.
\newblock In \emph{The Thirty Seventh Annual Conference on Learning Theory}.
  PMLR, 2024{\natexlab{b}}.

\bibitem[Jin et~al.(2020)Jin, Jin, Luo, Sra, and Yu]{JinEtAl2020}
Chi Jin, Tiancheng Jin, Haipeng Luo, Suvrit Sra, and Tiancheng Yu.
\newblock Learning adversarial markov decision processes with bandit feedback
  and unknown transition.
\newblock In \emph{International Conference on Machine Learning}, pp.\
  4860--4869. PMLR, 2020.

\bibitem[Jin \& Luo(2020)Jin and Luo]{JinLuo2020}
Tiancheng Jin and Haipeng Luo.
\newblock Simultaneously learning stochastic and adversarial episodic mdps with
  known transition.
\newblock \emph{Advances in neural information processing systems},
  33:\penalty0 16557--16566, 2020.

\bibitem[Jin et~al.(2021)Jin, Huang, and Luo]{JinHuangLuo2021}
Tiancheng Jin, Longbo Huang, and Haipeng Luo.
\newblock The best of both worlds: stochastic and adversarial episodic mdps
  with unknown transition.
\newblock \emph{Advances in Neural Information Processing Systems},
  34:\penalty0 20491--20502, 2021.

\bibitem[Jin et~al.(2023)Jin, Liu, and Luo]{JinLiuLuo2023}
Tiancheng Jin, Junyan Liu, and Haipeng Luo.
\newblock Improved best-of-both-worlds guarantees for multi-armed bandits: Ftrl
  with general regularizers and multiple optimal arms.
\newblock \emph{Advances in Neural Information Processing Systems},
  36:\penalty0 30918--30978, 2023.

\bibitem[Kagrecha et~al.(2019)Kagrecha, Nair, and
  Jagannathan]{KagrechaNairJagannathan2019}
Anmol Kagrecha, Jayakrishnan Nair, and Krishna~P. Jagannathan.
\newblock Distribution oblivious, risk-aware algorithms for multi-armed bandits
  with unbounded rewards.
\newblock In \emph{Advances in Neural Information Processing Systems},
  volume~32, pp.\  11269--11278, 2019.

\bibitem[Kakade \& Langford(2002)Kakade and Langford]{KakadeLangford2002}
Sham Kakade and John Langford.
\newblock Approximately optimal approximate reinforcement learning.
\newblock In \emph{Proceedings of the Nineteenth International Conference on
  Machine Learning}, pp.\  267--274. Morgan Kaufmann, 2002.

\bibitem[Kakade(2001)]{Kakade2001}
Sham~M. Kakade.
\newblock A natural policy gradient.
\newblock In \emph{Advances in Neural Information Processing Systems},
  volume~14, 2001.

\bibitem[Kang \& Kim(2023)Kang and Kim]{KangKim2023}
Minhyun Kang and Gi-Soo Kim.
\newblock Heavy-tailed linear bandit with huber regression.
\newblock In \emph{Uncertainty in Artificial Intelligence}, pp.\  1027--1036.
  PMLR, 2023.

\bibitem[Kong et~al.(2022)Kong, Zhou, and Li]{0002ZL22}
Fang Kong, Yichi Zhou, and Shuai Li.
\newblock Simultaneously learning stochastic and adversarial bandits with
  general graph feedback.
\newblock In \emph{International Conference on Machine Learning, {ICML} 2022,
  17-23 July 2022, Baltimore, Maryland, {USA}}, Proceedings of Machine Learning
  Research. {PMLR}, 2022.

\bibitem[Kong et~al.(2023{\natexlab{a}})Kong, Zhang, Wang, and
  Li]{KongEtAl2023}
Fang Kong, Xiangcheng Zhang, Baoxiang Wang, and Shuai Li.
\newblock Improved regret bounds for linear adversarial {MDPs} via linear
  optimization.
\newblock \emph{arXiv preprint arXiv:2302.06834}, 2023{\natexlab{a}}.

\bibitem[Kong et~al.(2023{\natexlab{b}})Kong, Zhao, and Li]{KongZ023}
Fang Kong, Canzhe Zhao, and Shuai Li.
\newblock Best-of-three-worlds analysis for linear bandits with
  follow-the-regularized-leader algorithm.
\newblock In \emph{The Thirty Sixth Annual Conference on Learning Theory,
  {COLT} 2023, 12-15 July 2023, Bangalore, India}, Proceedings of Machine
  Learning Research. {PMLR}, 2023{\natexlab{b}}.

\bibitem[Lee et~al.(2021)Lee, Luo, Wei, Zhang, and Zhang]{LeeEtAl2021}
Chung-Wei Lee, Haipeng Luo, Chen-Yu Wei, Mengxiao Zhang, and Xiaojin Zhang.
\newblock Achieving near instance-optimality and minimax-optimality in
  stochastic and adversarial linear bandits simultaneously.
\newblock In \emph{International Conference on Machine Learning}, pp.\
  6142--6151. PMLR, 2021.

\bibitem[Lee \& Lim(2022)Lee and Lim]{LeeLim2024}
Kyungjae Lee and Sungbin Lim.
\newblock Minimax optimal bandits for heavy tail rewards.
\newblock \emph{IEEE Transactions on Neural Networks and Learning Systems},
  35\penalty0 (4):\penalty0 5280--5294, 2022.

\bibitem[Lee et~al.(2020)Lee, Yang, Lim, and Oh]{LeeEtAl2020}
Kyungjae Lee, Hongjun Yang, Sungbin Lim, and Songhwai Oh.
\newblock Optimal algorithms for stochastic multi-armed bandits with heavy
  tailed rewards.
\newblock \emph{Advances in Neural Information Processing Systems},
  33:\penalty0 8452--8462, 2020.

\bibitem[Li \& Sun(2024)Li and Sun]{LiSun2024}
Xiang Li and Qiang Sun.
\newblock Variance-aware decision making with linear function approximation
  under heavy-tailed rewards.
\newblock \emph{Transactions on Machine Learning Research}, 2024.

\bibitem[Lillicrap et~al.(2016)Lillicrap, Hunt, Pritzel, Heess, Erez, Tassa,
  Silver, and Wierstra]{LillicrapEtAl2016}
Timothy~P. Lillicrap, Jonathan~J. Hunt, Alexander Pritzel, Nicolas Heess, Tom
  Erez, Yuval Tassa, David Silver, and Daan Wierstra.
\newblock Continuous control with deep reinforcement learning.
\newblock In \emph{International Conference on Learning Representations}, 2016.

\bibitem[Liu et~al.(2024{\natexlab{a}})Liu, Mhammedi, Wei, and
  Zimmert]{LiuEtAl2024LowRank}
Haolin Liu, Zakaria Mhammedi, Chen-Yu Wei, and Julian Zimmert.
\newblock Beating adversarial low-rank {MDPs} with unknown transition and
  bandit feedback.
\newblock In \emph{Advances in Neural Information Processing Systems},
  volume~37, 2024{\natexlab{a}}.

\bibitem[Liu et~al.(2024{\natexlab{b}})Liu, Wei, and
  Zimmert]{LiuWeiZimmert2024}
Haolin Liu, Chen-Yu Wei, and Julian Zimmert.
\newblock Towards optimal regret in adversarial linear {MDPs} with bandit
  feedback.
\newblock In \emph{The Twelfth International Conference on Learning
  Representations}, 2024{\natexlab{b}}.

\bibitem[Lu et~al.(2019)Lu, Wang, Hu, and Zhang]{LuEtAl2019}
Shiyin Lu, Guanghui Wang, Yao Hu, and Lijun Zhang.
\newblock Optimal algorithms for lipschitz bandits with heavy-tailed rewards.
\newblock In \emph{international conference on machine learning}, pp.\
  4154--4163. PMLR, 2019.

\bibitem[Luo et~al.(2021)Luo, Wei, and Lee]{LuoWeiLee2021}
Haipeng Luo, Chen-Yu Wei, and Chung-Wei Lee.
\newblock Policy optimization in adversarial mdps: Improved exploration via
  dilated bonuses.
\newblock \emph{Advances in Neural Information Processing Systems},
  34:\penalty0 22931--22942, 2021.

\bibitem[Lykouris et~al.(2018)Lykouris, Mirrokni, and
  Paes~Leme]{lykouris2018stochastic}
Thodoris Lykouris, Vahab Mirrokni, and Renato Paes~Leme.
\newblock Stochastic bandits robust to adversarial corruptions.
\newblock In \emph{Proceedings of the 50th annual ACM SIGACT symposium on
  theory of computing}, pp.\  114--122, 2018.

\bibitem[Medina \& Yang(2016)Medina and Yang]{MedinaYang2016}
Andres~Munoz Medina and Scott Yang.
\newblock No-regret algorithms for heavy-tailed linear bandits.
\newblock In \emph{International Conference on Machine Learning}, pp.\
  1642--1650. PMLR, 2016.

\bibitem[Neu \& Olkhovskaya(2021)Neu and Olkhovskaya]{NeuOlkhovskaya2021}
Gergely Neu and Julia Olkhovskaya.
\newblock Online learning in {MDPs} with linear function approximation and
  bandit feedback.
\newblock In \emph{Advances in Neural Information Processing Systems},
  volume~34, pp.\  10407--10417, 2021.

\bibitem[Rouyer et~al.(2022)Rouyer, van~der Hoeven, Cesa{-}Bianchi, and
  Seldin]{Rouyer2022nearoptimal}
Chlo{\'{e}} Rouyer, Dirk van~der Hoeven, Nicol{\`{o}} Cesa{-}Bianchi, and
  Yevgeny Seldin.
\newblock A near-optimal best-of-both-worlds algorithm for online learning with
  feedback graphs.
\newblock \emph{CoRR}, 2022.

\bibitem[Schulman et~al.(2015)Schulman, Levine, Abbeel, Jordan, and
  Moritz]{schulman2015trust}
John Schulman, Sergey Levine, Pieter Abbeel, Michael Jordan, and Philipp
  Moritz.
\newblock Trust region policy optimization.
\newblock In \emph{International conference on machine learning}, pp.\
  1889--1897. Pmlr, 2015.

\bibitem[Schulman et~al.(2017)Schulman, Wolski, Dhariwal, Radford, and
  Klimov]{SchulmanEtAl2017}
John Schulman, Filip Wolski, Prafulla Dhariwal, Alec Radford, and Oleg Klimov.
\newblock Proximal policy optimization algorithms.
\newblock \emph{arXiv preprint arXiv:1707.06347}, 2017.

\bibitem[Seldin \& Lugosi(2017)Seldin and Lugosi]{SeldinLugosi2017}
Yevgeny Seldin and G{\'a}bor Lugosi.
\newblock An improved parametrization and analysis of the exp3++ algorithm for
  stochastic and adversarial bandits.
\newblock In \emph{Conference on Learning Theory}, pp.\  1743--1759. PMLR,
  2017.

\bibitem[Seldin \& Slivkins(2014)Seldin and Slivkins]{SeldinSlivkins2014}
Yevgeny Seldin and Aleksandrs Slivkins.
\newblock One practical algorithm for both stochastic and adversarial bandits.
\newblock In \emph{International Conference on Machine Learning}, pp.\
  1287--1295. PMLR, 2014.

\bibitem[Shani et~al.(2020)Shani, Efroni, Rosenberg, and Mannor]{ShaniEtAl2020}
Lior Shani, Yonathan Efroni, Aviv Rosenberg, and Shie Mannor.
\newblock Optimistic policy optimization with bandit feedback.
\newblock In \emph{Proceedings of the 37th International Conference on Machine
  Learning}, volume 119 of \emph{Proceedings of Machine Learning Research},
  pp.\  8604--8613. PMLR, 2020.

\bibitem[Shao et~al.(2018)Shao, Yu, King, and Lyu]{ShaoEtAl2018}
Han Shao, Xiaotian Yu, Irwin King, and Michael~R Lyu.
\newblock Almost optimal algorithms for linear stochastic bandits with
  heavy-tailed payoffs.
\newblock \emph{Advances in Neural Information Processing Systems}, 31, 2018.

\bibitem[Sherman et~al.(2023)Sherman, Koren, and Mansour]{ShermanEtAl2023}
Uri Sherman, Tomer Koren, and Yishay Mansour.
\newblock Improved regret for efficient online reinforcement learning with
  linear function approximation.
\newblock In \emph{Proceedings of the 40th International Conference on Machine
  Learning}, volume 202 of \emph{Proceedings of Machine Learning Research},
  pp.\  31117--31150. PMLR, 2023.

\bibitem[Silver et~al.(2016)Silver, Huang, Maddison, Guez, Sifre, Van
  Den~Driessche, Schrittwieser, Antonoglou, Panneershelvam, Lanctot,
  et~al.]{silver2016mastering}
David Silver, Aja Huang, Chris~J Maddison, Arthur Guez, Laurent Sifre, George
  Van Den~Driessche, Julian Schrittwieser, Ioannis Antonoglou, Veda
  Panneershelvam, Marc Lanctot, et~al.
\newblock Mastering the game of go with deep neural networks and tree search.
\newblock \emph{nature}, 529\penalty0 (7587):\penalty0 484--489, 2016.

\bibitem[Silver et~al.(2017)Silver, Schrittwieser, Simonyan, Antonoglou, Huang,
  Guez, Hubert, Baker, Lai, Bolton, et~al.]{silver2017mastering}
David Silver, Julian Schrittwieser, Karen Simonyan, Ioannis Antonoglou, Aja
  Huang, Arthur Guez, Thomas Hubert, Lucas Baker, Matthew Lai, Adrian Bolton,
  et~al.
\newblock Mastering the game of go without human knowledge.
\newblock \emph{nature}, 550\penalty0 (7676):\penalty0 354--359, 2017.

\bibitem[Sutton \& Barto(2018)Sutton and Barto]{SuttonBarto2018}
Richard~S. Sutton and Andrew~G. Barto.
\newblock \emph{Reinforcement Learning: An Introduction}.
\newblock The MIT Press, Cambridge, Massachusetts, 2 edition, 2018.

\bibitem[Tajdini et~al.(2025)Tajdini, Scarlett, and Jamieson]{TajdiniEtAl2025}
Artin Tajdini, Jonathan Scarlett, and Kevin Jamieson.
\newblock Improved regret bounds for linear bandits with heavy-tailed rewards.
\newblock \emph{arXiv preprint arXiv:2506.04775}, 2025.

\bibitem[Tsuchiya \& Ito(2024)Tsuchiya and Ito]{tsuchiyasimple}
Taira Tsuchiya and Shinji Ito.
\newblock A simple and adaptive learning rate for ftrl in online learning with
  minimax regret of {$\Theta(T^{2/3})$} and its application to
  best-of-both-worlds.
\newblock In \emph{The Thirty-eighth Annual Conference on Neural Information
  Processing Systems}, 2024.

\bibitem[Tsuchiya et~al.(2023)Tsuchiya, Ito, and Honda]{TsuchiyaIH23}
Taira Tsuchiya, Shinji Ito, and Junya Honda.
\newblock Further adaptive best-of-both-worlds algorithm for combinatorial
  semi-bandits.
\newblock In \emph{International Conference on Artificial Intelligence and
  Statistics, 25-27 April 2023, Palau de Congressos, Valencia, Spain},
  Proceedings of Machine Learning Research. {PMLR}, 2023.

\bibitem[Vakili et~al.(2013)Vakili, Liu, and Zhao]{VakiliLiuZhao2013}
Sattar Vakili, Keqin Liu, and Qing Zhao.
\newblock Deterministic sequencing of exploration and exploitation for
  multi-armed bandit problems.
\newblock \emph{IEEE Journal of Selected Topics in Signal Processing},
  7\penalty0 (5):\penalty0 759--767, 2013.

\bibitem[Wang et~al.(2025)Wang, Zhang, Zhao, and Zhou]{WangEtAl2025}
Jing Wang, Yu-Jie Zhang, Peng Zhao, and Zhi-Hua Zhou.
\newblock Heavy-tailed linear bandits: Huber regression with one-pass update.
\newblock \emph{arXiv preprint arXiv:2503.00419}, 2025.

\bibitem[Wei \& Luo(2018)Wei and Luo]{WeiLuo2018}
Chen-Yu Wei and Haipeng Luo.
\newblock More adaptive algorithms for adversarial bandits.
\newblock In \emph{Conference On Learning Theory}, pp.\  1263--1291. PMLR,
  2018.

\bibitem[Wei \& Srivastava(2020)Wei and Srivastava]{WeiSrivastava2021}
Lai Wei and Vaibhav Srivastava.
\newblock Minimax policy for heavy-tailed bandits.
\newblock \emph{IEEE Control Systems Letters}, 5\penalty0 (4):\penalty0
  1423--1428, 2020.

\bibitem[Wu et~al.(2022)Wu, Yang, Zhong, Wang, Du, and Jiao]{WuEtAl2022}
Tianhao Wu, Yunchang Yang, Han Zhong, Liwei Wang, Simon Du, and Jiantao Jiao.
\newblock Nearly optimal policy optimization with stable at any time guarantee.
\newblock In \emph{Proceedings of the 39th International Conference on Machine
  Learning}, volume 162 of \emph{Proceedings of Machine Learning Research},
  pp.\  24243--24265. PMLR, 2022.

\bibitem[Xue et~al.(2020)Xue, Wang, Wang, and Zhang]{XueEtAl2020}
Bo~Xue, Guanghui Wang, Yimu Wang, and Lijun Zhang.
\newblock Nearly optimal regret for stochastic linear bandits with heavy-tailed
  payoffs.
\newblock In \emph{Proceedings of the Twenty-Ninth International Joint
  Conference on Artificial Intelligence}, pp.\  2936--2942. ijcai.org, 2020.

\bibitem[Zanette et~al.(2021)Zanette, Cheng, and Agarwal]{ZanetteEtAl2021}
Andrea Zanette, Ching-An Cheng, and Alekh Agarwal.
\newblock Cautiously optimistic policy optimization and exploration with linear
  function approximation.
\newblock In \emph{Proceedings of the 34th Conference on Learning Theory},
  volume 134 of \emph{Proceedings of Machine Learning Research}, pp.\
  4473--4525. PMLR, 2021.

\bibitem[Zhao et~al.(2023)Zhao, Yang, Wang, Zhang, and Li]{ZhaoEtAl2023}
Canzhe Zhao, Ruofeng Yang, Baoxiang Wang, Xuezhou Zhang, and Shuai Li.
\newblock Learning adversarial low-rank {Markov} decision processes with
  unknown transition and full-information feedback.
\newblock In \emph{Advances in Neural Information Processing Systems},
  volume~36, 2023.

\bibitem[Zhao et~al.(2025)Zhao, Ito, and Li]{ZhaoItoLi2025}
Canzhe Zhao, Shinji Ito, and Shuai Li.
\newblock Heavy-tailed linear bandits: Adversarial robustness,
  best-of-both-worlds, and beyond.
\newblock \emph{arXiv preprint arXiv:2508.13679}, 2025.

\bibitem[Zhong \& Zhang(2023)Zhong and Zhang]{ZhongZhang2023}
Han Zhong and Tong Zhang.
\newblock A theoretical analysis of optimistic proximal policy optimization in
  linear {Markov} decision processes.
\newblock In \emph{Advances in Neural Information Processing Systems},
  volume~36, 2023.

\bibitem[Zhong et~al.(2021{\natexlab{a}})Zhong, Huang, Yang, and
  Wang]{ZhongEtAl2021}
Han Zhong, Jiayi Huang, Lin Yang, and Liwei Wang.
\newblock Breaking the moments condition barrier: No-regret algorithm for
  bandits with super heavy-tailed payoffs.
\newblock \emph{Advances in Neural Information Processing Systems},
  34:\penalty0 15710--15720, 2021{\natexlab{a}}.

\bibitem[Zhong et~al.(2021{\natexlab{b}})Zhong, Yang, Wang, and
  Szepesv{\'a}ri]{ZhongEtAl2021Nonstationary}
Han Zhong, Zhuoran Yang, Zhaoran Wang, and Csaba Szepesv{\'a}ri.
\newblock Optimistic policy optimization is provably efficient in
  non-stationary {MDPs}.
\newblock \emph{arXiv preprint arXiv:2110.08984}, 2021{\natexlab{b}}.

\bibitem[Zhou et~al.(2021)Zhou, Gu, and Szepesv{\'a}ri]{ZhouGuSzepesvari2021}
Dongruo Zhou, Quanquan Gu, and Csaba Szepesv{\'a}ri.
\newblock Nearly minimax optimal reinforcement learning for linear mixture
  {Markov} decision processes.
\newblock In \emph{Proceedings of the 34th Conference on Learning Theory},
  volume 134 of \emph{Proceedings of Machine Learning Research}, pp.\
  4532--4576. PMLR, 2021.

\bibitem[Zhuang \& Sui(2021)Zhuang and Sui]{ZhuangSui2021}
Vincent Zhuang and Yanan Sui.
\newblock No-regret reinforcement learning with heavy-tailed rewards.
\newblock In \emph{International Conference on Artificial Intelligence and
  Statistics}, pp.\  3385--3393. PMLR, 2021.

\bibitem[Zimmert \& Seldin(2021)Zimmert and Seldin]{ZimmertSeldin2021}
Julian Zimmert and Yevgeny Seldin.
\newblock Tsallis-inf: An optimal algorithm for stochastic and adversarial
  bandits.
\newblock \emph{Journal of Machine Learning Research}, 22\penalty0
  (28):\penalty0 1--49, 2021.

\bibitem[Zimmert et~al.(2019)Zimmert, Luo, and Wei]{ZimmertLuoWei2019}
Julian Zimmert, Haipeng Luo, and Chen-Yu Wei.
\newblock Beating stochastic and adversarial semi-bandits optimally and
  simultaneously.
\newblock In \emph{International Conference on Machine Learning}, pp.\
  7683--7692. PMLR, 2019.

\end{thebibliography}
\end{document}